\documentclass{article}

\usepackage{impeccable_arxiv}

\usepackage{url}
\usepackage{bm}
\usepackage{multirow}
\usepackage{array}
\usepackage{placeins}
\usepackage{graphicx}
\usepackage{tikz}
\usetikzlibrary{arrows.meta,positioning,calc,fit,backgrounds,decorations.pathreplacing}
\usepackage{algorithm}
\usepackage{algpseudocode}
\usepackage{enumitem}
\usepackage[unicode=true,
            colorlinks=true,
            linkcolor=ImpPetrol,
            citecolor=ImpTeal,
            urlcolor=ImpRose]{hyperref}
\hypersetup{
  pdftitle={Watermarking Post-Trained Language Models on the Entropy Frontier},
  pdfauthor={Zheng Gao, Xiaoyu Li, Feng Xu, Xun Li, Jiaojiao Jiang, Yulei Sui, Zhenchang Xing},
  pdfsubject={Machine Learning, Language Model Alignment, Statistical Watermarking},
  pdfkeywords={Large language models, distortion-free watermarking, post-training alignment, DPO, RLHF, RLVR, contextual entropy frontier, SynthID-Text, inference-time decoding}
}

\theoremstyle{impthmstyle}
\newtheorem{theorem}{Theorem}[section]

\theoremstyle{implemstyle}
\newtheorem{lemma}[theorem]{Lemma}
\newtheorem{proposition}[theorem]{Proposition}
\newtheorem{corollary}[theorem]{Corollary}

\theoremstyle{impdefstyle}
\newtheorem{definition}{Definition}[section]

\theoremstyle{impremstyle}

\newtheorem{remark}[theorem]{Remark}

\theoremstyle{impprobstyle}
\newtheorem{openproblem}{Open Problem}[section]

\wrapimpeccablebox{theorem}{ImpThmBg}{ImpThmBorder}{ImpPetrol}
\wrapimpeccablebox{lemma}{ImpLemBg}{ImpLemBorder}{ImpTeal}
\wrapimpeccablebox{proposition}{ImpLemBg}{ImpLemBorder}{ImpTeal}
\wrapimpeccablebox{corollary}{ImpLemBg}{ImpLemBorder}{ImpTeal}
\wrapimpeccablebox{definition}{ImpDefBg}{ImpDefBorder}{ImpIndigo}
\wrapimpeccablebox{example}{ImpRemBg}{ImpRemBorder}{ImpAmber}
\wrapimpeccablebox{assumption}{ImpRemBg}{ImpRemBorder}{ImpAmber}
\wrapimpeccablebox{remark}{ImpRemBg}{ImpRemBorder}{ImpAmber}
\wrapimpeccablebox{openproblem}{ImpProbBg}{ImpProbBorder}{ImpRose}

\newcommand{\R}{\mathbb{R}}
\newcommand{\E}{\mathbb{E}}
\newcommand{\V}{\mathcal{V}}
\newcommand{\X}{\mathcal{X}}

\newcommand{\simplex}{\Delta}
\newcommand{\KL}[2]{D(#1\,\|\,#2)}
\newcommand{\Hb}{\bar H}
\newcommand{\Rb}{\bar R}
\newcommand{\Bb}{\bar B}
\newcommand{\Hs}{\bar H^{\star}}
\newcommand{\qs}{q^{\star}}
\newcommand{\qme}{q^{\mathrm{ME}}}
\newcommand{\Bmin}{B_{\min}}
\newcommand{\Bsat}{B_{\mathrm{sat}}}
\newcommand{\rmax}{\bar r_{\max}}
\newcommand{\Var}{\operatorname{Var}}
\newcommand{\Cov}{\operatorname{Cov}}
\newcommand{\ind}{\mathbf{1}}
\newcommand{\Hedge}{H_{\mathrm{edge}}}
\newcommand{\Gpol}{G_{\mathrm{policy}}}
\newcommand{\Gcpl}{G_{\mathrm{coupling}}}
\newcommand{\piref}{\pi_{\mathrm{ref}}}
\newcommand{\pialn}{\pi_{\mathrm{align}}}
\newcommand{\pitilde}{\tilde{\pi}_{\mathrm{ref},\theta}^{\mathrm{tok}}}

\paperdate{December 2026}
\runningtitle{Watermarking Post-Trained Language Models on the Entropy Frontier}
\newcommand{\kwsep}{\nobreak\hspace{0.45em}$\cdot$\hspace{0.45em}\allowbreak}
\keywords{\mbox{Large language models}\kwsep\mbox{Distortion-free watermarking}\kwsep\mbox{Post-training alignment (DPO, RLHF, RLVR)}\kwsep\mbox{Contextual entropy frontier}\kwsep\texttt{SynthID-Text}\kwsep\mbox{Inference-time decoding}}

\coverhighlights{%
  \noindent
  \begin{tcbraster}[raster columns=3, raster equal height=rows, raster column skip=9pt]
  \begin{tcolorbox}[enhanced, frame hidden, colback=ImpThmBg, boxrule=0pt, arc=4.8pt, left=9.5pt, right=9.5pt, top=8.5pt, bottom=8.5pt]
    {\sffamily\fontsize{8.35}{10.4}\selectfont\bfseries\color{ImpPetrol}1.\enspace Policy-Gap Diagnosis}\par\vspace{3.5pt}%
    {\fontsize{8.65}{11.75}\selectfont\color{ImpInk}Across $14{,}000$ dialogue contexts on $1\text{B}$--$32.8\text{B}$ models, outer policy sharpening explains \textbf{70.6\%--81.7\%} of $30$-layer \texttt{SynthID-Text} watermark loss.}
  \end{tcolorbox}
  \begin{tcolorbox}[enhanced, frame hidden, colback=ImpLemBg, boxrule=0pt, arc=4.8pt, left=9.5pt, right=9.5pt, top=8.5pt, bottom=8.5pt]
    {\sffamily\fontsize{8.35}{10.4}\selectfont\bfseries\color{ImpTeal}2.\enspace Native-Speed Frontier-DPO}\par\vspace{3.5pt}%
    {\fontsize{8.65}{11.75}\selectfont\color{ImpInk}Step-normalized tempered prior merges into \textbf{1 checkpoint} running at \textbf{98.7\%--99.0\%} native speed while sustaining \textbf{84.0\%--95.0\%} \texttt{GSM8K}.}
  \end{tcolorbox}
  \begin{tcolorbox}[enhanced, frame hidden, colback=ImpRemBg, boxrule=0pt, arc=4.8pt, left=9.5pt, right=9.5pt, top=8.5pt, bottom=8.5pt]
    {\sffamily\fontsize{8.35}{10.4}\selectfont\bfseries\color{ImpAmber}3.\enspace GPU Bellman-Frontier}\par\vspace{3.5pt}%
    {\fontsize{8.65}{11.75}\selectfont\color{ImpInk}Training-free implicit Bellman dual solver executes in \textbf{3.6\,$\bm{\mu}$s/ctx} (\textbf{738.5$\times$} faster than CPU) with \textbf{zero} external reward-model calls.}
  \end{tcolorbox}
  \end{tcbraster}%
}

\title{Watermarking Post-Trained Language Models\\on the Entropy Frontier}

\author{%
  \textbf{Zheng~Gao}\textsuperscript{1,$*$} \hspace{0.95em}%
  \textbf{Xiaoyu~Li}\textsuperscript{1,$*$} \hspace{0.95em}%
  \textbf{Feng~Xu}\textsuperscript{1} \hspace{0.95em}%
  \textbf{Xun~Li}\textsuperscript{2} \hspace{0.95em}%
  \textbf{Jiaojiao~Jiang}\textsuperscript{1} \hspace{0.95em}%
  \textbf{Yulei~Sui}\textsuperscript{1} \hspace{0.95em}%
  \textbf{Zhenchang~Xing}\textsuperscript{2}%
}
\affiliations{%
  \textsuperscript{1}University of New South Wales \hspace{1.4em}%
  \textsuperscript{2}CSIRO \hspace{1.4em}%
  {\color{ImpAmber}\textbf{$*$}}\textit{Equal contribution}\\[2.5pt]%
  \texttt{\{zheng.gao1,\,xiaoyu.li2\}@unsw.edu.au}%
}

\begin{document}

\maketitle
\begin{abstract}
Distortion-free watermarks such as \texttt{SynthID-Text} certify language-model provenance without altering output distributions, yet their statistical power is bounded above by next-token entropy—a resource severely compressed during preference and reasoning post-training. Standard workarounds force costly trade-offs: post-hoc temperature scaling erodes reasoning accuracy, green-list bias breaks distortion-freeness and falters on sharp large-model logits, and per-token reward-model search slows serving by $7\times$--$11\times$. We show that most post-training watermark loss is an avoidable artifact of standard KL-regularized alignment, which suppresses low-reward continuations yet preserves arbitrary pretraining frequency skew among equally good phrasings. Characterizing the \emph{contextual entropy frontier}—the maximum token entropy achievable at a target reward within a reference KL budget—collapses millions of context-action probabilities via convex duality to two global scalars decoupling prior flattening from reward enforcement, yielding a steep square-root capacity surge at negligible extra KL divergence. Decomposing watermark shortfall into an outer \emph{policy gap} and an inner \emph{coupling gap} further shows that iterated tournament couplings contract inner loss geometrically with sampler depth, leaving outer policy sharpening as the dominant bottleneck. We compile this frontier into two reward-model-free production mechanisms: \emph{Frontier-DPO} (with an online RLVR/GRPO counterpart), a step-normalized tempered-reference objective merging into one checkpoint at $98.7\%$--$99.0\%$ of native speed at $7.6\text{B}$--$32.8\text{B}$ ($92.6\%$--$99.6\%$ across scales); and \emph{Bellman-Frontier}, a training-free GPU dual decoder ($3.6\,\mu$s/context, $738.5\times$ faster than CPU solvers) using implicit Bellman advantages. Across nine open-weight pairs from $0.5\text{B}$ to $32.8\text{B}$ (\texttt{OLMo-2}, \texttt{Qwen2.5}, \texttt{Meta-Llama-3.1}, and \texttt{Gemma-2}), post-training compresses entropy down to $0.40$\,nats/tok while outer policy gaps explain $70.6\%$--$81.7\%$ of $30$-layer \texttt{SynthID-Text} loss. \emph{Bellman-Frontier} boosts short-text detection across $1\text{B}$--$32.8\text{B}$ at matched reward, while single-checkpoint \emph{Frontier-DPO} selectively restores phrasing entropy while keeping deterministic reasoning tokens sharp—sustaining $84.0\%$ \texttt{GSM8K} at $7.6\text{B}$ and $95.0\%$ at $32.8\text{B}$ while more than doubling $16$--$32$ token watermark power.
\end{abstract}

\rendereditorialtoc

\section{Introduction}
\label{sec:intro}

Production language models deployed across consumer assistants, enterprise APIs, and code-generation platforms increasingly require statistical provenance watermarks to support content attribution, regulatory compliance, and synthetic-data hygiene. For industrial serving stacks, a deployable watermark must satisfy two strict operational invariants: it must neither degrade response quality nor add latency or memory overhead to batched KV-cached decoding. Distortion-free watermarks—including continuous-key Gumbel-max sampling~\citep{aaronson2022watermark}, inverse-transform and pseudorandom couplings~\citep{kuditipudi2024robust,christ2024undetectable}, and Google's production \texttt{SynthID-Text} tournament sampler~\citep{dathathri2024scalable}—achieve exact quality preservation by coupling token draws to a secret cryptographic key while keeping the key-averaged next-token distribution identical to the host language model. Because the output distribution is unchanged, however, fundamental information-theoretic bounds dictate that the expected watermark evidence extractable from each token cannot exceed the host policy's next-token Shannon entropy~\citep{cover2006elements,huang2023optimal,li2025statistical}.

This fundamental entropy ceiling collides directly with modern preference post-training. Whereas pretrained and supervised fine-tuned (SFT) base checkpoints retain $0.85$--$1.48$\,nats/tok of next-token entropy on open-ended prompts, multi-stage alignment via Reinforcement Learning from Human Feedback (RLHF), Direct Preference Optimization (DPO), and online Reinforcement Learning with Verifiable Rewards (RLVR / GRPO)~\citep{stiennon2020learning,ouyang2022training,rafailov2023direct,shao2024deepseekmath} aggressively sharpens conditional token probabilities. Across open-weight model families from $0.5\text{B}$ to $32.8\text{B}$ parameters (\texttt{OLMo-2}, \texttt{Qwen2.5}, \texttt{Meta-Llama-3.1}, and \texttt{Gemma-2}), post-training compresses dialogue entropy down to $0.40$--$0.58$\,nats/tok at $7\text{B}$--$32.8\text{B}$ scale—and below $0.05$\,nats/tok on mathematical steps—dropping prompt-free $16$-token \texttt{SynthID-Text} true-positive rates (TPR at $1\%$ false-positive rate) to $11\%$--$12\%$~\citep{cui2025entropy,verma2026watermarking,bahri2026improving}. Crucially, short responses ($16$--$32$ tokens), single-turn factual answers, and concise code blocks represent precisely the traffic regime where provenance verification is hardest and most operationally consequential.

\begin{figure}[t]
\centering
\includegraphics[width=0.96\textwidth]{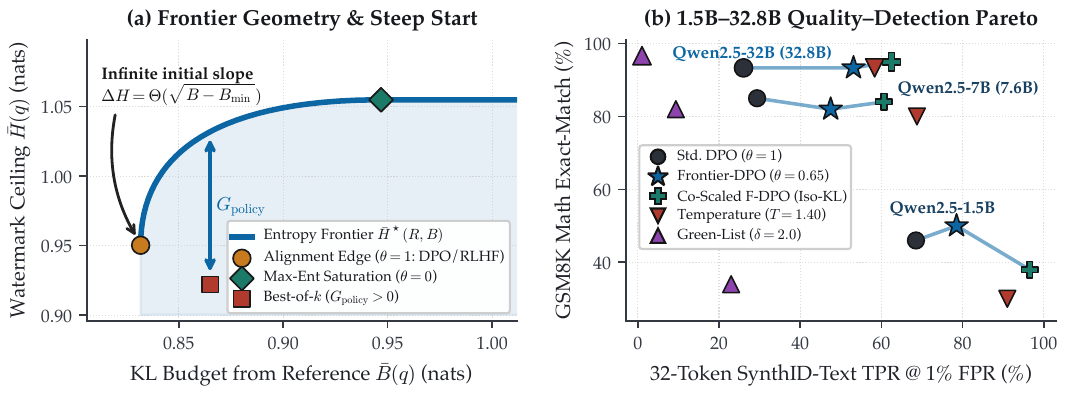}
\caption{\textbf{Entropy-frontier geometry and $1.5\text{B}$--$32.8\text{B}$ quality--detection Pareto.} (a) Standard KL-regularized alignment (DPO, RLHF) sits at the minimum-KL edge and preserves pretraining skew among equally good actions; the contextual entropy frontier departs with infinite initial slope (square-root gain in extra KL), exposing the outer policy gap. (b) Across \texttt{Qwen2.5-1.5B}, \texttt{7B} ($7.6\text{B}$), and \texttt{32B} ($32.8\text{B}$), single-checkpoint \emph{Frontier-DPO} sustains \texttt{GSM8K} accuracy ($50.0\%$, $84.0\%$, $95.0\%$) while more than doubling $32$-token \texttt{SynthID-Text} TPR at $92.6\%$--$99.0\%$ native speed.}
\label{fig:pipeline}
\end{figure}

Existing workarounds force practitioners into costly three-way trade-offs among reasoning quality, distribution fidelity, and serving throughput:
\begin{itemize}[leftmargin=1.4em, itemsep=2.5pt, topsep=3pt]
\item \emph{Post-hoc temperature scaling ($T>1$):} Dividing aligned logits by $T>1$ flattens low-reward errors and high-reward tokens indiscriminately. Because reward margins on arithmetic digits and syntax delimiters are weakened alongside phrasing tokens, raising $T$ erodes multi-step mathematical reasoning (\texttt{GSM8K}) and held-out preference scores across $1.5\text{B}$--$32.8\text{B}$ models (Figure~\ref{fig:pipeline}(b)).
\item \emph{Distortionary green-list logit bias ($\delta>0$)~\citep{kirchenbauer2023watermark}:} Adding fixed logit bias $\delta$ to a keyed token subset alters the model's output distribution and still collapses to $0.0\%$--$1.0\%$ short-text power at $32.8\text{B}$, where confident post-trained logit margins ($\Delta\ell>10$) overwhelm $+2.0$ green-list shifts.
\item \emph{Decode-time reward-model search (\texttt{ARGS}, \texttt{BoN}-$k$)~\citep{khanov2024args,beirami2024bon}:} Querying an external reward model across candidate continuations slows batched GPU serving by $7.2\times$--$11.0\times$, multiplies KV-cache memory under best-of-$k$, and suffers prefix-level reward misspecification.
\item \emph{Fixed-policy inner-coupling optimization~\citep{he2025theoretically,tsur2025heavywater}:} Recent low-entropy watermarks refine the inner coupling kernel for a fixed aligned generator. Yet our cross-scale audit across $14{,}000$ dialogue contexts ($1\text{B}$--$32.8\text{B}$) demonstrates that $30$-layer \texttt{SynthID-Text} already extracts $87.8\%$--$89.8\%$ of available token entropy—leaving $70.6\%$--$81.7\%$ of lost watermark capacity locked inside the \emph{outer post-trained policy} itself.
\end{itemize}

Why does standard alignment discard so much usable entropy when many natural-language phrasings are equally helpful? The root cause lies in the geometry of standard Kullback--Leibler (KL) regularization. Minimizing $\KL{q_x}{p_x}$ subject to an expected reward target $R$ yields the exponential tilt $q_R(y\mid x)\propto p_x(y)e^{\lambda_R r(x,y)}$~\citep{csiszar1975idivergence}. Multiplying by $e^{\lambda_R r(x,y)}$ suppresses low-reward continuations as intended, but retaining the raw reference factor $p_x(y)^1$ verbatim locks in arbitrary pretraining frequency skew across \emph{equally good} phrasing choices. Consider a single context with reference probabilities $p_x=(0.80,0.15,0.05)$ and rewards $r=(0,1,1)$ at target reward $R=0.80$: standard KL-minimizing alignment preserves the $3{:}1$ pretraining ratio between the two optimal actions, yielding $q_R=(0.20,0.60,0.20)$ at minimum KL $\Bmin=0.832$\,nats and entropy $0.950$\,nats. Rebalancing those two equally rewarded actions toward $(0.20,0.40,0.40)$ preserves expected reward $0.80$ identically while raising entropy by $+0.105$\,nats for $+0.115$\,nats of extra KL—with the first $+0.026$\,nats of KL capturing $72\%$ of the entire entropy gain due to an infinite initial frontier slope (Figure~\ref{fig:pipeline}(a)). Conversely, whenever a reasoning step admits a unique correct token—such as an arithmetic digit in \texttt{GSM8K}—its positive reward gap automatically keeps token entropy near zero, expanding phrasing diversity selectively without corrupting multi-step computation.

Turning this variational principle into production training and serving requires overcoming two sequence-level obstacles. First, naively raising autoregressive reference probabilities to a power $\theta\in(0,1)$ produces per-step sums $\sum_v \piref(v\mid h_t)^\theta > 1$, inflating sequence mass exponentially with length $T$ and driving severe verbosity collapse during DPO or RL training. Second, computing entropy-optimal token distributions on frozen checkpoints without an external reward model requires extracting per-step value advantages directly from model logits at microsecond GPU latency. We resolve both obstacles by pairing a locally step-normalized tempered Markov prior—which cancels sequence partition functions and compiles into \emph{one standard model checkpoint}—with an implicit Bellman dual GPU solver.

\paragraph{Summary of Contributions.}
We formalize, implement, and validate provenance-aware post-training and decoding along the \emph{contextual entropy frontier}:
\begin{enumerate}[leftmargin=1.5em, itemsep=2.5pt, topsep=3pt]
\item \textbf{Variational Entropy-Frontier Theory, Dual Complexity, and Gap Profiler (Sections~\ref{sec:formulation}--\ref{sec:complexity}).} Across arbitrary context distributions, we prove that maximizing next-token Shannon entropy at expected reward $R$ within reference KL budget $B$ collapses by strong convex duality from $\sum_{x\in\X}|\V_x|$ variables to a smooth two-scalar program over tempered Gibbs policies $q_{\theta,\mu}(y\mid x)\propto p_x(y)^\theta e^{\mu r(x,y)}$. We establish its universal square-root initial surge $\Hs(R,B)-\Hb(q_R)=\Theta(\sqrt{B-\Bmin(R)})$, a sharp Fano action-multiplicity ceiling explaining why numeric steps remain sharp while phrasing expands, an exact split into outer \emph{policy} and inner \emph{coupling} gaps, linear-work $O(|\X|K)$ second-order dual convergence with an exact primal-dual KL/TV recovery certificate, and the tight $((2+\sqrt{3})/4)^M$ tournament contraction law explaining why deep couplings shift the bottleneck to $\Gpol$.
\item \textbf{Partition-Free Single-Checkpoint \emph{Frontier-DPO} and Online \emph{Frontier-RLVR} (Section~\ref{sec:production-lift}, Appendix~\ref{app:rlvr-lift}).} We introduce the locally normalized tempered Markov reference $\pitilde$, proving exact unit sequence normalization across variable-length trees and sequence-partition cancellation inside Bradley--Terry preference learning (\emph{Frontier-DPO}) as well as an unbiased nonnegative $k_3$ divergence penalty for online GRPO/RLVR. Because $\log\pitilde$ is precomputed offline and merged into a single standard checkpoint, inference runs at $92.6\%$--$99.6\%$ of unwatermarked native serving speed ($98.7\%$ at $7.6\text{B}$, $99.0\%$ at $32.8\text{B}$) with zero extra VRAM or reward models.
\item \textbf{Training-Free GPU \emph{Bellman-Frontier} Serving (Section~\ref{sec:production-lift}, Appendix~\ref{app:full-algorithms}).} For frozen checkpoints where retraining is unavailable, we extract implicit Bellman token advantages $\widehat A_t=\ell_{\mathrm{align},t}-\ell_{\mathrm{ref},t}$ from aligned and base logits and solve the two-scalar dual per step via a TorchScript-compiled GPU $2\times 2$ Cram\'er--Newton kernel executing in $3.61\,\mu\text{s}$/context ($738.5\times$ faster than CPU \texttt{SciPy}, zero external RM calls).
\item \textbf{Multi-Scale $0.5\text{B}$--$32.8\text{B}$ Fleet Audit and Production Evaluation (Section~\ref{sec:exp}, Appendices~\ref{app:expdetails}--\ref{app:results}).} Across nine open-weight pairs spanning four model families ($0.5\text{B}$--$32.8\text{B}$) and $14{,}000$ audited contexts, we show that alignment intensity drives entropy collapse down to $0.404$\,nats/tok and that outer policy gaps account for $70.6\%$--$81.7\%$ of $30$-layer \texttt{SynthID-Text} shortfall. Training-free \emph{Bellman-Frontier} boosts short-text detection across $1\text{B}$, $8\text{B}$, and $32.8\text{B}$ models without significant reward loss, while single-checkpoint \emph{Frontier-DPO} selectively places $78\%$--$84\%$ of its entropy gain on phrasing tokens—sustaining $84.0\%$ \texttt{GSM8K} at $7.6\text{B}$ and $95.0\%$ at $32.8\text{B}$ while more than doubling $16$--$32$ token watermark power.
\end{enumerate}

\paragraph{Organization.}
Section~\ref{sec:formulation} establishes notation, formalizes distortion-free watermark couplings, and unifies existing alignment and decoding rules within the two-scalar tempered Gibbs quotient. Section~\ref{sec:method} derives the contextual entropy frontier, lifts it to \emph{Frontier-DPO} and \emph{Bellman-Frontier}, and proves selective phrasing-over-digit preservation. Section~\ref{sec:exp} presents our $0.5\text{B}$--$32.8\text{B}$ fleet audits, GPU serving rooflines, and end-to-end evaluations, followed by information-theoretic boundaries and a practitioner deployment recipe in Section~\ref{sec:discussion}. Complete mechanism derivations, proofs, production pseudocode, multi-scale empirical matrices, extended related work, and six formalized open problems appear in Appendices~\ref{app:notation}--\ref{app:future-work}.

\section{Preliminaries, Entropy Ceiling, and Policy Quotient}
\label{sec:related}
\label{sec:formulation}

\paragraph{Notation.}
All logarithms are natural, so entropies and Kullback--Leibler (KL) divergences are measured in \emph{nats}. Let $\X$ denote a finite set of contexts (prompts or token prefixes) with distribution $d(x)>0$. For each context $x\in\X$, $\V_x$ denotes its finite candidate action set, $\simplex(\V_x)$ the probability simplex over $\V_x$, $p_x\in\simplex(\V_x)$ a full-support reference policy ($p_x(y)>0$), and $r(x,y)\in\R$ a bounded reward score with achievable expectation ceiling $\rmax:=\sum_{x\in\X}d(x)\max_{y\in\V_x}r(x,y)$. A contextual policy $q=(q_x)_{x\in\X}\in\simplex:=\prod_{x\in\X}\simplex(\V_x)$ specifies conditional distributions $q_x(y)=q(y\mid x)$, with per-context Shannon entropy $H(q_x):=-\sum_{y\in\V_x}q_x(y)\log q_x(y)$ and KL divergence $\KL{q_x}{p_x}:=\sum_{y\in\V_x}q_x(y)\log\frac{q_x(y)}{p_x(y)}$ (full symbol reference in Table~\ref{tab:notation}, Appendix~\ref{app:notation}).

\paragraph{Distortion-Free Watermarks and the Entropy Ceiling.}
Averaging over contexts $X\sim d$, every contextual policy $q\in\simplex$ is characterized by three operational coordinates (in nats):
\begin{equation}
\Rb(q):=\sum_{x\in\X} d(x)\,\E_{q_x}[r(x,Y)],\qquad \Bb(q):=\sum_{x\in\X} d(x)\,\KL{q_x}{p_x},\qquad \Hb(q):=\sum_{x\in\X} d(x)\,H(q_x).
\label{eq:coords}
\end{equation}
Here $\Rb(q)$ measures task or preference utility, $\Bb(q)$ measures divergence from the pretrained or SFT reference checkpoint, and $\Hb(q)$ measures average next-action uncertainty. Early green-list watermarks~\citep{kirchenbauer2023watermark,zhao2024provable} perturb token logits toward a pseudorandom subset, shifting key-averaged outputs away from $q_x$ and degrading downstream reasoning. Suppose instead we impose strict \emph{zero-degradation} serving: to any user without the secret key, every single generated token must follow the exact host distribution $q_x$. Once the marginal distribution $q_x$ is locked, the only remaining degree of freedom is to correlate token draws with a shared secret key $\Xi$ invisible to outsiders—leading directly to the notion of a distortion-free watermark coupling and its log-likelihood-ratio evidence against an unkeyed null:

\begin{definition}[Distortion-free watermark coupling and keyed detection evidence]
\label{def:watermark}
Let $\Xi\sim\nu$ be a secret watermark key drawn from key space $(\Omega_\Xi,\nu)$ independently of context $X\sim d$. A \emph{watermarking sampler} (or \emph{coupling kernel}) $\kappa$ specifies conditional distributions $\kappa(\cdot\mid x,\xi)\in\simplex(\V_x)$ for every $x\in\X$ and $\xi\in\Omega_\Xi$. Sampler $\kappa$ is \emph{single-draw distortion-free for policy $q\in\simplex$} if its key-averaged marginal matches $q_x$ identically across all contexts and actions:
\[
\E_{\Xi\sim\nu}\big[\kappa(y\mid x,\Xi)\big]=q_x(y)\qquad \forall\,x\in\X,\ y\in\V_x.
\]
Let $P_1:=d\otimes\nu\otimes\kappa$ denote the joint law of $(X,\Xi,Y)$ under watermarked generation ($Y\mid(X{=}x,\Xi{=}\xi)\sim\kappa(\cdot\mid x,\xi)$), and let $P_0:=d\otimes\nu\otimes q$ denote the unwatermarked null law ($Y\mid X{=}x\sim q_x$ independent of $\Xi$). The \emph{per-step keyed watermark evidence} is $W(\kappa):=\KL{P_1}{P_0}=I(\Xi;Y\mid X)$, where $I(\Xi;Y\mid X)$ denotes conditional mutual information under $P_1$.
\end{definition}

Operationally, $W(\kappa)$ is the expected log-likelihood ratio per step of the optimal Neyman--Pearson detector holding secret key $\Xi$: by Stein's lemma, across $n$ conditionally independent steps, false-negative error at fixed false-positive rate decays exponentially at rate $n\,W(\kappa)$ (and finite-sample minimax length obeys $n=\Omega(1/W(\kappa))$; Appendix~\ref{app:samplesize})~\citep{cover2006elements,huang2023optimal,fernandez2023three,li2025statistical,li2026forensics}. How large can $W(\kappa)$ possibly be when $\kappa$'s marginal is pinned to $q_x$? Because $I(\Xi;Y\mid X)=\Hb(q)-\E[H(\kappa(\cdot\mid X,\Xi))]$, a secret key cannot manufacture uncertainty beyond what $q_x$ already possesses—at best, fixing $(X,\Xi)$ determines $Y$ completely ($H(\kappa)=0$), yielding a hard Shannon ceiling:

\begin{lemma}[Distortion-free entropy ceiling; proof in Appendix~\ref{app:proof-ceiling}]
\label{lem:ceiling}
Every distortion-free sampler $\kappa$ for policy $q$---including continuous-key Gumbel-max, inverse-transform, and $M$-layer iterated tournament \texttt{SynthID-Text}---satisfies $W(\kappa)=\KL{P_1}{P_0}=I(\Xi;Y\mid X)\le\Hb(q)$, attaining equality if and only if $Y$ is almost surely a deterministic function of $(X,\Xi)$.
\end{lemma}

Lemma~\ref{lem:ceiling} clarifies the division of labor between the \emph{inner sampler} $\kappa$ and the \emph{outer policy} $q$. Recent low-entropy watermark constructions optimize $\kappa$ for a fixed generator $q$ to narrow the residual gap $\Hb(q)-W(\kappa)$~\citep{he2025theoretically,tsur2025heavywater}. However, once a deep production sampler such as $30$-layer \texttt{SynthID-Text} already converts $88\%$--$90\%$ of $\Hb(q)$ into keyed evidence $W(\kappa)$ (or $100\%$ under continuous-key Gumbel-max), no inner coupling modification can recover short-text detectability if post-training has collapsed $\Hb(q)$ itself.

\paragraph{Why Standard Post-Training Collapses Watermark Capacity.}
To understand why alignment collapses $\Hb(q)$, examine the variational structure of standard post-training. Given a target reward $R<\rmax$, KL-regularized RLHF, PPO/GRPO, DPO, and inference-time reward search (\texttt{ARGS})~\citep{stiennon2020learning,ouyang2022training,rafailov2023direct,khanov2024args} solve Csisz\'ar's minimum-KL information projection $\min_{q\in\simplex}\{\Bb(q):\Rb(q)\ge R\}$~\citep{csiszar1975idivergence}, yielding $q_R(y\mid x)\propto p_x(y)e^{\lambda_R r(x,y)}$ with multiplier $\lambda_R\in\R$ chosen so $\Rb(q_R)=R$. While the factor $e^{\lambda_R r(x,y)}$ suppresses low-reward continuations, keeping the unit exponent on $p_x(y)^1$ preserves $100\%$ of pretraining frequency skew $\frac{q_R(y_1\mid x)}{q_R(y_2\mid x)}=\frac{p_x(y_1)}{p_x(y_2)}$ between any two equally good phrasing choices ($r(x,y_1)=r(x,y_2)$)---compressing entropy severely as models scale~\citep{cui2025entropy,verma2026watermarking,bahri2026improving}. Post-hoc temperature scaling $q_R^{1/T}$ weakens reward margins $\lambda_R r/T$ alongside prior skew, whereas best-of-$k$ rejection sampling (\texttt{BoN}-$k$)~\citep{beirami2024bon} induces a non-Gibbs ordinal rank filter $F_x(y)^k-F_x(y^-)^k$ (with $F_x(y)$ and $F_x(y^-)$ the inclusive and strict reward-ordered reference CDFs) strictly below optimal entropy.

\begin{table}[t]
\caption{Unified policy-quotient taxonomy inside $q_{\theta,\mu}(y\mid x)=p_x(y)^{\theta}e^{\mu\,r(x,y)}/Z_{\theta,\mu}(x)$, decoupling prior tempering $\theta\in[0,1]$ from reward enforcement $\mu\ge 0$ ($F_x(y),F_x(y^-)$: reward-ordered reference CDFs; full derivations of all seven mechanisms in Appendix~\ref{app:table1-taxonomy}).}
\label{tab:quotient}
\centering
\scriptsize
\setlength{\tabcolsep}{2.1pt}
\renewcommand{\arraystretch}{1.12}
\begin{tabular}{l cc l l}
\toprule
Policy / Mechanism & $\theta$ & $\mu$ & Exact Degeneration / Functional Form & Watermark \& Serving Impact \\
\midrule
Reference / SFT Base & $1$ & $0$ & $q_{1,0}=p_x$ (unaligned prior) & High entropy, zero alignment gain \\
Standard DPO / RLHF / ARGS & $1$ & $\lambda_R$ & Alignment edge $q_R\propto p_x e^{\lambda_R r}$ & Preserves prior skew; short-text blind \\
Contrastive / Extrapolated & $1$ & $>\!\lambda_R$ & Extrapolated tilt $p_x e^{\mu r}/Z_{1,\mu}$ ($\mu>\lambda_R$) & Sharpens mode; lowers watermark TPR \\
Post-Hoc Temp.\ ($T>1$) & $1/T$ & $\lambda_R/T$ & Coupled ray $\mu/\theta\equiv\lambda_R$ ($q_R^{1/T}/Z$) & Erodes reward \& math; overspends KL \\
Best-of-$k$ (\texttt{BoN}-$k$) & -- & -- & Rank filter $F_x(y)^k-F_x(y^-)^k\notin\text{Gibbs}$ & Suboptimal ($0.13$--$0.91$ nats/tok gap) \\
Max-Ent Saturation ($\qme_R$) & $0$ & $\eta_R$ & Uniform-base tilt $q_{0,\eta_R}\propto e^{\eta_R r}$ & Max-entropy ceiling at reward $R$; drops $p_x$ \\
\rowcolor{blue!6}
\textbf{Frontier-DPO / Bellman} & $(0,1)$ & $\mu^\star\!\ge\!0$ & Tempered $p_x^{\theta^\star}e^{\mu^\star r}/Z_{\theta^\star,\mu^\star}$ (Sec.~\ref{sec:method}) & \textbf{Square-root gain; $93$--$99\%$ native speed} \\
\bottomrule
\end{tabular}
\end{table}

\paragraph{Unified Two-Scalar Policy Quotient.}
Inspecting $\log q_R(y\mid x)=1\cdot\log p_x(y)+\lambda_R r(x,y)-\log Z_{1,\lambda_R}(x)$ reveals why both standard alignment and post-hoc temperature scaling fail: standard alignment freezes the prior coefficient at $1$ while tuning only $\lambda_R$, whereas temperature scaling divides \emph{both} coefficients by $T$. The minimal surgical modification that decouples pretraining-skew attenuation from reward enforcement is to assign an independent exponent $\theta\in[0,1]$ to $p_x(y)$ and an independent scale $\mu\ge 0$ to $r(x,y)$:

\begin{definition}[Two-scalar tempered Gibbs policy quotient and boundary anchors]
\label{def:quotient}
For prior-tempering exponent $\theta\in[0,1]$ and reward-enforcement scale $\mu\in\R_{\ge 0}$, the \emph{two-scalar tempered Gibbs policy} $q_{\theta,\mu}\in\simplex$ is defined context-wise by
\begin{equation}
q_{\theta,\mu}(y\mid x):=\frac{p_x(y)^{\theta}e^{\mu\,r(x,y)}}{Z_{\theta,\mu}(x)},\qquad Z_{\theta,\mu}(x):=\sum_{y'\in\V_x}p_x(y')^{\theta}e^{\mu\,r(x,y')}.
\label{eq:tempered}
\end{equation}
For any achievable reward target $R<\rmax$, its two boundary anchors at expected reward $R$ are: (i) the $\theta=1$ \emph{alignment edge} $q_R:=q_{1,\lambda_R}$ at minimum reference KL $\Bmin(R):=\Bb(q_R)$, and (ii) the $\theta=0$ \emph{maximum-entropy saturation law} $\qme_R:=q_{0,\eta_R}$ at saturation KL $\Bsat(R):=\Bb(\qme_R)$, where $\lambda_R,\eta_R\in\R_{\ge 0}$ solve $\Rb(q_R)=\Rb(\qme_R)=R$ (with $\lambda_R=0$ if $R\le\Rb(p)$ and $\eta_R=0$ if $R\le\Rb(u)$ for uniform $u$).
\end{definition}

In log-probability coordinates, $\log q_{\theta,\mu}(y\mid x)=\theta\log p_x(y)+\mu\,r(x,y)-\log Z_{\theta,\mu}(x)$, so $\theta<1$ contracts arbitrary pretraining log-odds $\log\frac{p_x(y_1)}{p_x(y_2)}$ between tied optimal phrasings ($r(x,y_1)=r(x,y_2)$) toward parity while $\mu\ge 0$ independently maintains full suppression of low-reward tokens. Table~\ref{tab:quotient} (derived row-by-row in Appendix~\ref{app:table1-taxonomy}) shows how standard alignment ($\theta=1$), logit extrapolation ($\theta=1,\mu>\lambda_R$), post-hoc temperature ($\mu/\theta\equiv\lambda_R$), and uniform-base max-entropy ($\theta=0$) arise as degenerate one-dimensional slices of~\eqref{eq:tempered}. Unlike single-context or fixed-weight entropy-regularized RL objectives~\citep{ziebart2010modeling,abdolmaleki2015more,haarnoja2017reinforcement,tan2018connecting}, Section~\ref{sec:method} proves that~\eqref{eq:tempered} is the exact multi-context variational solution under fixed $(R,B)$ budgets and compiles it into native-speed training and GPU serving.

\section{Entropy Frontiers and Zero-RM Production Realizations}
\label{sec:method}

\begin{figure}[t]
\centering
\includegraphics[width=0.985\textwidth]{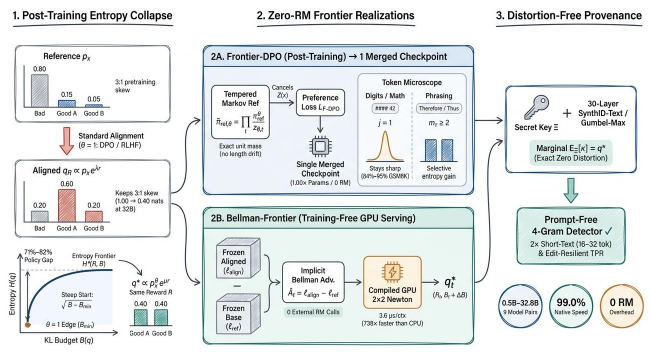}
\caption{\textbf{System overview on the entropy frontier.} \textbf{(1) Entropy Collapse:} Standard $\theta=1$ alignment preserves prior skew across indifferent continuations, compressing entropy to $0.40$\,nats/tok at $27\text{B}$--$32\text{B}$ ($71\%$--$82\%$ policy gap). \textbf{(2A) Frontier-DPO:} Step-normalized tempered reference $\pitilde$ (Eq.~\ref{eq:markov-ref}) cancels sequence partitions into one merged checkpoint ($93\%$--$99\%$ native speed), keeping unique-answer numeric steps sharp while expanding multi-choice phrasing. \textbf{(2B) Bellman-Frontier:} Pairs aligned-minus-base log-probability advantages $\widehat A_t=\ell_{\mathrm{align},t}-\ell_{\mathrm{ref},t}$ with a compiled GPU $2\times 2$ Newton solver ($3.6\,\mu$s/ctx, $0$ RM). \textbf{(3) Provenance:} Feeds prompt-free $30$-layer \texttt{SynthID-Text} and Gumbel-max detectors.}
\label{fig:arch-sketchnote}
\end{figure}

Figure~\ref{fig:arch-sketchnote} summarizes our end-to-end framework: rather than modifying the inner watermark coupling or querying an external reward model at decode time, we characterize the maximum Shannon entropy attainable across all contextual policies meeting an alignment reward floor $R<\rmax$ within a KL divergence budget $B$ from the reference model, and compile that variational optimum directly into single-checkpoint post-training and microsecond GPU serving. Full regularity conditions and proofs appear in Appendices~\ref{app:proofs}--\ref{app:additional}.

\subsection{Contextual Entropy Frontier and Gap Profiler}
\label{sec:frontier-theory}
\label{sec:design}
\label{sec:theory}

Consider a model provider deploying an aligned generator alongside a distortion-free sampler $\kappa$. To preserve task utility and linguistic fluency, the deployed policy $q\in\simplex$ must achieve expected reward at least $R$ while keeping expected KL divergence from the reference checkpoint $p$ at most $B\ge\Bmin(R)$. Because Lemma~\ref{lem:ceiling} bounds per-step watermark evidence by $\Hb(q)$, maximizing worst-case and average watermark detectability over all admissible generators reduces to maximizing $\Hb(q)$ over this feasible policy set—and measuring how much capacity any candidate pair $(q,\kappa)$ loses due to policy over-sharpening versus sampler suboptimality.

\begin{definition}[Contextual entropy frontier, policy gap, and coupling gap]
\label{def:frontier}
For any achievable reward target $R<\rmax$ and reference KL budget $B\ge\Bmin(R)$, let $\mathcal{F}(R,B):=\{q\in\simplex:\Rb(q)\ge R,\ \Bb(q)\le B\}$ denote the $(R,B)$-feasible policy set. The \emph{contextual entropy frontier} is the maximum context-averaged Shannon entropy achievable over $\mathcal{F}(R,B)$:
\begin{equation}
\Hs(R,B):=\max_{q\in\mathcal{F}(R,B)}\Hb(q)=\max_{q\in\simplex}\big\{\Hb(q):\ \Rb(q)\ge R,\ \Bb(q)\le B\big\}.
\label{eq:frontier}
\end{equation}
For any feasible policy $q\in\mathcal{F}(R,B)$ paired with a distortion-free sampler $\kappa$ for $q$, we define its \emph{outer policy gap} and \emph{inner coupling gap} (both in nats) by
\[
\Gpol(q):=\Hs(R,B)-\Hb(q)\ge 0,\qquad \Gcpl(\kappa):=\Hb(q)-W(\kappa)\ge 0.
\]
\end{definition}

At first sight, solving~\eqref{eq:frontier} appears to demand context-specific parameters:~\eqref{eq:frontier} optimizes jointly over $\sum_{x\in\X}|\V_x|$ action probabilities coupled across thousands of heterogeneous prompts—some deterministic arithmetic steps, others open-ended phrasing—where spending extra KL divergence on one context consumes budget shared with all others. Because both expected reward $\Rb(q)$ and reference KL $\Bb(q)$ integrate \emph{linearly} over $d(x)$, however, introducing one Lagrange multiplier $u\ge 0$ for the global reward floor and one multiplier $v\ge 0$ for the global KL ceiling decouples the Lagrangian into independent per-context Gibbs subproblems sharing the same $(u,v)$. Consequently, the entire high-dimensional frontier collapses onto the two-scalar quotient~\eqref{eq:tempered} of Definition~\ref{def:quotient}, while each context's local partition function $Z_{\theta^\star,\mu^\star}(x)$ automatically adapts entropy allocation to local near-optimal action multiplicity:

\begin{theorem}[Two-scalar entropy frontier and gap profiler; formal proof in Appendix~\ref{app:proof-frontier}]
\label{thm:frontier}
\label{prop:dual}
\label{cor:evidence}
For every achievable reward target $R<\rmax$ and KL budget $B\ge\Bmin(R)$, strong convex duality reduces~\eqref{eq:frontier} to the smooth two-variable convex program
\begin{equation}
\Hs(R,B)=\inf_{u,v\ge 0}\Psi(u,v),\qquad \Psi(u,v):=(1+v)\sum_{x\in\X}d(x)\log\sum_{y\in\V_x}p_x(y)^{\frac{v}{1+v}}e^{\frac{u\,r(x,y)}{1+v}}-uR+vB,
\label{eq:dual}
\end{equation}
recovering optimal parameters $(\theta^\star,\mu^\star)=(\frac{v^\star}{1+v^\star},\frac{u^\star}{1+v^\star})$. Moreover:
(i) \emph{Three regimes:} at $B=\Bmin(R)$, $\mathcal{F}(R,B)=\{q_R\}$; for $\Bmin(R)<B<\Bsat(R)$, the unique maximizer is the interior tempered Gibbs policy $\qs:=q_{\theta^\star,\mu^\star}$ with $0<\theta^\star<1$ and binding $\Bb(\qs)=B$; and for $B\ge\Bsat(R)$, $\qs=\qme_R$ with $\Hs(R,B)=\Hb(\qme_R)$;
(ii) \emph{Strict gain:} $\Hs(R,B)>\Hb(q_R)$ for all $B>\Bmin(R)$ whenever pretraining log-odds $\log p_x$ are not already affine in $r(x,\cdot)$ across contexts;
(iii) \emph{Square-root steep start:} $\Hs(R,B)$ departs the $\theta=1$ edge with infinite initial slope, $\Hs(R,B)-\Hb(q_R)=\Theta(\sqrt{B-\Bmin(R)})$; and
(iv) \emph{Exact evidence ceiling and gap profiler:} $\sup\{W(\kappa):q\in\mathcal{F}(R,B),\ \kappa\text{ distortion-free for }q\}=\Hs(R,B)$, and every feasible pair $(q,\kappa)$ obeys the exact shortfall decomposition
\begin{equation}
\Hs(R,B)-W(\kappa)=\underbrace{\Hs(R,B)-\Hb(q)}_{\Gpol(q)\ \ge\, 0\;\text{(policy gap)}}+\underbrace{\Hb(q)-W(\kappa)}_{\Gcpl(\kappa)\ \ge\, 0\;\text{(coupling gap)}}.
\label{eq:gaps}
\end{equation}
\end{theorem}

\begin{remark}[Geometric origin of the square-root surge and diagnostic use of $(\Gpol,\Gcpl)$]
\label{rem:frontier-ops}
Around the $\theta=1$ alignment edge $q_R$, KL divergence $\Bb(q)-\Bmin(R)=\sum_{x\in\X}d(x)\KL{q_x}{q_{R,x}}$ (for $\Rb(q)=R$) is locally \emph{quadratic} in reward-neutral policy perturbations $\delta_x$, whereas Shannon entropy $\Hb(q)$ rises \emph{linearly} whenever $\log p_x$ varies across equally rewarded tokens. Eliminating the perturbation amplitude between $\Delta\Hb=\Theta(\|\delta\|)$ and $\Delta B=\Theta(\|\delta\|^2)$ yields $\Delta\Hb=\Theta(\sqrt{\Delta B})$, with local shadow price $\partial_B\Hs(R,B)=v^\star=\frac{\theta^\star}{1-\theta^\star}\to +\infty$ as $\theta^\star\uparrow 1$. Operationally, spending just $+0.03$--$0.08$\,nats/tok of extra KL budget captures over $70\%$ of attainable phrasing entropy at identical expected reward, while~\eqref{eq:gaps} diagnoses on live model logits whether detection is bottlenecked by policy sharpening ($\Gpol\gg\Gcpl$, calling for outer policy intervention) or shallow tournament depth ($\Gcpl\gg\Gpol$, calling for deeper $M$).
\end{remark}

\subsection{Zero-RM Production Lift: Frontier-DPO and Bellman-Frontier}
\label{sec:production-lift}

Theorem~\ref{thm:frontier} characterizes single-draw or per-context distributions. Lifting $q_{\theta,\mu}\propto p_x^\theta e^{\mu r}$ to variable-length autoregressive generation $\piref(y_{1:T}\mid x)=\prod_{t=1}^{T}\piref(y_t\mid h_t)$ over token histories $h_t:=(x,y_{<t})$ and active supports $\V_t$ confronts two severe systems failures:
\begin{enumerate}[label=(\arabic*), leftmargin=1.5em, itemsep=2pt, topsep=3pt]
\item \emph{Exponential length-inflation bias of unnormalized sequence tempering:} Raising raw sequence probabilities to $\theta\in(0,1)$ yields $\piref(y_{1:T}\mid x)^\theta=\prod_{t=1}^T\piref(y_t\mid h_t)^\theta$. Because $u\mapsto u^\theta$ is strictly concave on $(0,1)$, every step with $|\V_t|\ge 2$ satisfies $z_{\theta,t}(h_t):=\sum_{v\in\V_t}\piref(v\mid h_t)^\theta > \sum_{v\in\V_t}\piref(v\mid h_t)=1$. Consequently, unnormalized sequence weights accumulate a multiplicative factor $\prod_{t=1}^T z_{\theta,t}(h_t)$ that grows \emph{exponentially} in sequence length $T$, rewarding degenerate verbose repetitions during preference training (verified in Table~\ref{tab:fdpo}, where omitting normalization collapses $1.5\text{B}$ \texttt{GSM8K} from $50.0\%$ to $14.7\%$).
\item \emph{External-RM serving latency and prefix misspecification:} Applying~\eqref{eq:dual} at decode time with an external sequence reward model requires $K$ RM forward passes per token ($7\times$--$11\times$ slowdown) and evaluates terminal rewards on incomplete prefixes $y_{\le t}$.
\end{enumerate}

We eliminate both failures simultaneously by introducing a locally normalized causal Markov reference for post-training and extracting implicit Bellman token advantages directly from frozen aligned/base logits for training-free serving (Figure~\ref{fig:arch-sketchnote}, Boxes 2A--2B):

\begin{definition}[Locally normalized tempered Markov reference and implicit Bellman advantage]
\label{def:markov-ref}
Given an autoregressive reference policy $\piref(y_{1:T}\mid x)=\prod_{t=1}^T\piref(y_t\mid h_t)$ over histories $h_t=(x,y_{<t})$ with support $\V_t$ and tempering exponent $\theta\in(0,1]$, the \emph{locally normalized tempered Markov reference} is
\begin{equation}
\pitilde(y_{1:T}\mid x):=\prod_{t=1}^{T}\frac{\piref(y_t\mid h_t)^{\theta}}{z_{\theta,t}(h_t)},\qquad z_{\theta,t}(h_t):=\sum_{v\in\V_t}\piref(v\mid h_t)^{\theta}.
\label{eq:markov-ref}
\end{equation}
When both a frozen reference checkpoint $\piref$ and a frozen aligned checkpoint $\pialn$ are available at step $t$ with log-probabilities $\ell_{\mathrm{ref},t}(v):=\log\piref(v\mid h_t)$ and $\ell_{\mathrm{align},t}(v):=\log\pialn(v\mid h_t)$, the \emph{implicit token-level Bellman advantage} on candidate support $\V_t$ is $\widehat A_t(v):=\ell_{\mathrm{align},t}(v)-\ell_{\mathrm{ref},t}(v)$.
\end{definition}

Dividing by $z_{\theta,t}(h_t)$ at every step converts the tempered conditionals into a valid causal Markov kernel that sums to unity at every prefix depth, while preserving the exact per-step tempered log-odds $\theta\log\frac{\piref(v_1\mid h_t)}{\piref(v_2\mid h_t)}$ across candidate tokens. Substituting $\pitilde$ into preference optimization or pairing $\widehat A_t$ with our compiled dual solver yields two zero-RM production mechanisms:

\begin{theorem}[Autoregressive production lift; formal proof in Appendix~\ref{app:proof-lift}]
\label{thm:lift}
For any autoregressive reference $\piref$ on a bounded-horizon EOS tree and $\theta\in(0,1]$:
(i) \emph{Exact length normalization:} $\sum_{y}\pitilde(y\mid x)=1$ identically across variable-length sequences, eliminating length-inflation bias;
(ii) \emph{Partition-free Frontier-DPO:} under Bradley--Terry preferences $P(y_w\succ y_l\mid x)=\sigma(r^\star(x,y_w)-r^\star(x,y_l))$ with $\sigma(u):=(1+e^{-u})^{-1}$ and latent reward $r^\star$, minimizing
\begin{equation}
\mathcal{L}_{\mathrm{F\text{-}DPO}}(\pi_\phi;\theta,\beta)=-\E_{(x,y_w,y_l)}\!\left[\log\sigma\!\left(\beta\log\frac{\pi_\phi(y_w\mid x)}{\pitilde(y_w\mid x)}-\beta\log\frac{\pi_\phi(y_l\mid x)}{\pitilde(y_l\mid x)}\right)\right]
\label{eq:fdpo}
\end{equation}
over policy $\pi_\phi$ ($\beta>0$) cancels the sequence partition function across $(y_w,y_l)$ and recovers the global optimum $\pi^\star(y\mid x)\propto\pitilde(y\mid x)e^{r^\star(x,y)/\beta}$ (supporting co-scaled $\beta_\theta=\beta_0/\theta$ on top-$K$ support $\V_t^{(K)}$ with chosen-token top-$K$ Shannon-entropy bonus $-\gamma_{\mathrm{ent}}\Hb_K(\pi_\phi)$; Appendix~\ref{app:full-algorithms}); and
(iii) \emph{Zero-RM Bellman-Frontier serving:} given frozen $\piref$ and soft-Bellman aligned policy $\pialn(\cdot\mid h_t)\propto\piref(\cdot\mid h_t)e^{A^\star(h_t,\cdot)/\beta}$ (optimal step advantage $A^\star$), $\widehat A_t=\ell_{\mathrm{align},t}-\ell_{\mathrm{ref},t}$ recovers $A^\star(h_t,\cdot)/\beta$ up to a history constant and yields exact per-step frontier logits $\mu\beta\,\ell_{\mathrm{align},t}-(\mu\beta-\theta)\ell_{\mathrm{ref},t}$ with zero external reward-model calls.
\end{theorem}

\begin{remark}[R\'enyi-entropy baseline, single-checkpoint compilation, and online RLVR lift]
\label{rem:lift-systems}
Why does local normalization eliminate verbosity collapse? Writing $H_\theta^{\mathrm{R\acute{e}nyi}}(p):=\frac{1}{1-\theta}\log\sum_{v}p(v)^\theta$ for order-$\theta$ R\'enyi entropy ($\theta\in(0,1)$), $\log z_{\theta,t}(h_t)=(1-\theta)H_\theta^{\mathrm{R\acute{e}nyi}}(\piref(\cdot\mid h_t))$, so expanding $-\KL{\pi}{\pitilde}$ at prompt $x$ yields
\[
-\KL{\pi}{\pitilde}=(1-\theta)\,\E_{\pi}\!\left[\sum_{t=1}^{|Y|}\Big(H\big(\pi(\cdot\mid h_t)\big)-H_\theta^{\mathrm{R\acute{e}nyi}}\big(\piref(\cdot\mid h_t)\big)\Big)\right]-\theta\,\KL{\pi}{\piref}.
\]
Unnormalized tempering ($z_{\theta,t}\equiv 1$) omits $H_\theta^{\mathrm{R\acute{e}nyi}}$ and awards a strictly positive bonus $+(1-\theta)H(\pi(\cdot\mid h_t))>0$ for every emitted token, paying the policy to extend sequence length indefinitely; subtracting the causal baseline $H_\theta^{\mathrm{R\acute{e}nyi}}(\piref)\ge H(\piref)$ makes vacuous length extension non-profitable ($-\KL{\piref}{\pitilde}\le 0$). Systems-wise, $\log\pitilde(y\mid x)$ is cached once offline, after which \emph{Frontier-DPO} merges into \emph{one standard checkpoint} ($1.00\times$ parameters/KV-cache, $92.6\%$--$99.6\%$ native speed across $1.5\text{B}$--$32.8\text{B}$; Algorithm~\ref{alg:audit}), while Proposition~\ref{prop:rlvr} (Appendix~\ref{app:rlvr-lift}) lifts $\pitilde$ to the nonnegative per-token $k_3$ penalty $\psi(\tilde\rho_t)=\tilde\rho_t-1-\log\tilde\rho_t\ge 0$ (with ratio $\tilde\rho_t:=\frac{\pitilde(y_t\mid h_t)}{\pi_\phi(y_t\mid h_t)}$) for online GRPO/RLVR.
\end{remark}

\begin{algorithm}[!t]
\caption{Unified Frontier Stack: GPU Dual Solver, \emph{Frontier-DPO}, and Zero-RM \emph{Bellman-Frontier} (expanded slice-wise \& detector specifications in Algorithms~\ref{alg:gpu-dual-full}--\ref{alg:bellman-synthid-full}, Appendix~\ref{app:full-algorithms})}
\label{alg:audit}
\footnotesize
\begin{algorithmic}[1]
\State \textbf{Procedure} $\textsc{DualSolve}\big(\ell_{\mathrm{ref}}\in\R^{|\X|\times K},\,r\in\R^{|\X|\times K},\,d\in\simplex(\X),\,R,\,B\big)$ \Comment{$O(|\X|K)$ work/step, $O(\log K)$ depth}
\State \hspace{1.1em}Stack $[\ell_{\mathrm{ref}};\,\mathbf{0}]\in\R^{2|\X|\times K}$ and run fused GPU bisection on $\Rb(q_{1,\lambda_R})=\Rb(q_{0,\eta_R})=R$ to obtain $(\lambda_R,\eta_R,\Bmin(R),\Bsat(R))$.
\State \hspace{1.1em}\textbf{if} $B\le\Bmin(R)$ \textbf{return} $q_{1,\lambda_R}$; \quad \textbf{if} $B\ge\Bsat(R)$ \textbf{return} $q_{0,\eta_R}$.
\State \hspace{1.1em}Initialize $(u,v)\leftarrow\big(\max\{0,\lambda_R+\eta_R\},\,1\big)$ and $\Psi(u,v)$ from~\eqref{eq:dual}.
\State \hspace{1.1em}\textbf{for} $j=0,1,\dots,J-1$ ($J=14$ compiled Cram\'er--Newton steps) \textbf{do}
\State \hspace{2.2em}Set $\theta\leftarrow\frac{v}{1+v}$, $\mu\leftarrow\frac{u}{1+v}$, $q_x\leftarrow\mathrm{softmax}(\theta\ell_{\mathrm{ref},x}+\mu r_x)$, and $w_x\leftarrow\ell_{\mathrm{ref},x}-u\,r_x$.
\State \hspace{2.2em}Compute gradient $(g_u,g_v)\leftarrow\big(\Rb(q)-R,\;B-\Bb(q)\big)$ and $2\times 2$ covariance Hessian ($\varepsilon_{\mathrm{reg}}=10^{-12}$):
\[
H_{uu}\leftarrow\tfrac{\sum_x d(x)\Var_{q_x}(r_x)}{1+v}+\varepsilon_{\mathrm{reg}},\ \ H_{uv}\leftarrow\tfrac{\sum_x d(x)\Cov_{q_x}(r_x,w_x)}{(1+v)^2},\ \ H_{vv}\leftarrow\tfrac{\sum_x d(x)\Var_{q_x}(w_x)}{(1+v)^3}+\varepsilon_{\mathrm{reg}}.
\]
\State \hspace{2.2em}Form $2\times 2$ Cram\'er step $(\Delta u,\Delta v)\leftarrow (H_{uu}H_{vv}-H_{uv}^2)^{-1}\big(H_{vv}g_u-H_{uv}g_v,\;-H_{uv}g_u+H_{uu}g_v\big)$.
\State \hspace{2.2em}Broadcast line search $\alpha^\star\leftarrow\arg\min_{\alpha\in\{1,0.5,0.25,0.1,0.02,0\}}\Psi\big(\max\{0,(u-\alpha\Delta u,v-\alpha\Delta v)\}\big)$; update $(u,v)$.
\State \hspace{1.1em}\textbf{end for}
\State \hspace{1.1em}\textbf{return} $\qs_x=\mathrm{softmax}\big(\frac{v}{1+v}\ell_{\mathrm{ref},x}+\frac{u}{1+v}r_x\big)$ and gaps $\big(\Gpol(q),\Gcpl(\kappa)\big)=\big(\Hb(\qs)-\Hb(q),\,\Hb(q)-W(\kappa)\big)$.
\vspace{3pt}
\State \textbf{Mode A — Single-Checkpoint \emph{Frontier-DPO} Post-Training} (preference pairs $\mathcal{D}=\{(x,y_w,y_l)\}$, $\theta\in(0,1)$, $\beta>0$):
\State \hspace{1.1em}\emph{1.\ Offline Markov caching:} In one teacher-forced pass of $\piref$, cache $\log\pitilde(y\mid x)=\sum_{t=1}^{|y|}\big[\theta\log\piref(y_t\mid h_t)-\log z_{\theta,t}(h_t)\big]$ via~\eqref{eq:markov-ref} for $y\in\{y_w,y_l\}$ \emph{(or apply per-token $k_3$ penalty $\psi(\tilde\rho_t)$ online in GRPO/RLVR; Proposition~\ref{prop:rlvr})}.
\State \hspace{1.1em}\emph{2.\ Partition-free optimization \& merge:} Minimize $\mathcal{L}_{\mathrm{F\text{-}DPO}}(\pi_\phi;\theta,\beta)$ in~\eqref{eq:fdpo} (optional co-scaled $\beta=\beta_0/\theta$, chosen top-$K$ bonus $-\gamma_{\mathrm{ent}}\Hb_K(\pi_\phi)$), merge adapters into one checkpoint $\pi_{\phi^\star}$, and serve natively with $4$-gram \texttt{SynthID-Text} / \texttt{Gumbel}.
\vspace{3pt}
\State \textbf{Mode B — Training-Free GPU \emph{Bellman-Frontier} Serving} (frozen $(\piref,\pialn)$, extra KL $\Delta B\ge 0$, key $\mathsf{sk}$, depth $M$):
\State \hspace{1.1em}\textbf{for} token step $t=1,2,\dots$ until EOS \textbf{do}
\State \hspace{2.2em}Obtain KV-cached logits $(\ell_{\mathrm{ref},t},\ell_{\mathrm{align},t})$, form active top-$K$ mask $\mathcal{M}_t$, and renormalize $(p_t,q_{\mathrm{align},t})$ on $\mathcal{M}_t$.
\State \hspace{2.2em}Compute implicit Bellman advantage $\widehat A_t\leftarrow\ell_{\mathrm{align},t}[\mathcal{M}_t]-\ell_{\mathrm{ref},t}[\mathcal{M}_t]$, $R_t\leftarrow\E_{q_{\mathrm{align},t}}[\widehat A_t]$, and $B_t\leftarrow\KL{q_{\mathrm{align},t}}{p_t}$.
\State \hspace{2.2em}Obtain $\qs_t\leftarrow\textsc{DualSolve}(\log p_t,\widehat A_t,1,R_t,B_t+\Delta B)$ ($3.61\,\mu\text{s}$/ctx) and sample $y_t$ via $4$-gram $M$-layer tournament or Gumbel-max keyed by $\mathrm{SplitMix64}(\mathsf{sk},y_{t-3:t-1})$.
\State \hspace{1.1em}\textbf{end for}
\end{algorithmic}
\end{algorithm}

\subsection{Why Reasoning Survives: Selective Phrasing-Over-Digit Entropy}
\label{sec:boundaries}

A central operational concern with any entropy-expanding intervention is multi-step symbolic fragility: on a $30$-step \texttt{GSM8K} arithmetic derivation, even a $1\%$ per-digit slip compounds into a $>25\%$ chain failure rate, which is precisely why uniform temperature scaling ($T>1$) degrades reasoning. Why do \emph{Frontier-DPO} and \emph{Bellman-Frontier} sustain $84.0\%$--$95.0\%$ \texttt{GSM8K} accuracy while more than doubling short-text watermark power? Answering this requires resolving two questions: (i)~how does entropy evolve along the standard $\theta=1$ alignment path $q_{1,\lambda}$ as reward pressure $\lambda$ increases from $0$ to $\infty$? Differentiating $\Hb(q_{1,\lambda})$ exposes the covariance between reward and log-probability, showing why alignment inevitably enters monotonic collapse; and (ii)~under any high-reward constraint $\E_{q_x}[r(x,Y)]\ge r^\star-s$, how much entropy \emph{can} any policy carry on a given token step? Partitioning $\V_x$ into the near-optimal set $A_\tau$ of multiplicity $m_\tau$ versus suboptimal actions and applying Markov's inequality with Fano's binary grouping identity yields a sharp local ceiling:

\begin{theorem}[Covariance phase law and selective multiplicity ceiling; proof in Appendix~\ref{app:proof-margin}]
\label{thm:margin}
\label{prop:covariance}
(i) \emph{Covariance phase law:} Along the $\theta=1$ alignment path $q_\lambda=q_{1,\lambda}$ ($\lambda\ge 0$), the entropy derivative $\dot\Hb_\lambda:=\frac{d}{d\lambda}\Hb(q_\lambda)$ obeys (with $\Cov_\lambda,\Var_\lambda$ taken under $q_{\lambda,X}$ for $X\sim d$)
\begin{equation}
\dot\Hb_\lambda=-\E_X\Cov_\lambda\big(r,\log p_X\big)-\lambda\,\E_X\Var_\lambda(r)=-\E_X\Cov_\lambda\big(r,\log q_{\lambda,X}\big),
\label{eq:covlaw}
\end{equation}
decreasing strictly monotonically once $\lambda$ passes the phase threshold $\E_X\Cov_\lambda(r,\log p_X)+\lambda\,\E_X\Var_\lambda(r)=0$.
(ii) \emph{Selective action-multiplicity ceiling:} At any single context ($N:=|\V_x|$, optimal reward $r^\star:=\max_{y\in\V_x}r(x,y)$) with $m_\tau:=|\{y\in\V_x:r(x,y)>r^\star-\tau\}|$ near-optimal choices at margin $\tau>0$ and reward shortfall $s\ge 0$ ($\E_q[r(x,Y)]\ge r^\star-s$), Fano binary-entropy grouping $F_{m,N}(\delta):=h(\delta)+(1-\delta)\log m+\delta\log(N-m)$ (where $h(\delta):=-\delta\log\delta-(1-\delta)\log(1-\delta)$) gives the tight upper bound
\begin{equation}
H(q)\le F_{m_\tau,N}\big(\min\{s/\tau,\,(N-m_\tau)/N\}\big)\;\xrightarrow{s\downarrow 0}\;\log j,
\label{eq:margin}
\end{equation}
for $j:=|\{y\in\V_x:r(x,y)=r^\star\}|$ exact optimal actions, collapsing to $H(q)\le\frac{s}{g}\big(\log\frac{(N-1)g}{s}+1\big)\to 0$ whenever the optimal token is unique ($j=1$) with positive reward gap $g:=r^\star-\max_{y\neq y^\star}r(x,y)>0$.
\end{theorem}

\begin{remark}[Automatic selectivity between numeric steps and natural-language connectives]
\label{rem:multiplicity-math}
Theorem~\ref{thm:margin} explains both phases of post-training and Figure~\ref{fig:arch-sketchnote}'s Token Microscope. In Part~(i), when pretraining favors generic boilerplate ($\Cov_0(r,\log p_X)<0$), mild alignment briefly increases entropy, but once $\lambda\,\E_X\Var_\lambda(r)$ dominates, $\dot\Hb_\lambda<0$ compresses $q_\lambda$ onto skewed pretraining modes. In Part~(ii), enforcing small reward shortfall ($s\ll g$) on unique-answer steps ($j=1$, large margin $g$, such as arithmetic digits \texttt{\#\#\#\# 42}, variable names, or JSON delimiters) forces $H(q)\le O(\frac{s}{g}\log\frac{g}{s})\approx 0$ \emph{regardless of $\theta<1$}. On discursive phrasing steps ($m_\tau\ge 2$, e.g., \emph{``Therefore''}, \emph{``Thus''}, \emph{``Hence''}), where multiple continuations share nearly identical high reward, tempering $\theta<1$ lifts $H(q)$ toward the $\log m_\tau$ ceiling—embedding high-SNR watermark evidence in natural-language connectives while leaving symbolic reasoning untouched.
\end{remark}

\subsection{Dual Optimization Complexity and Tournament Depth Crossover}
\label{sec:complexity}

Inspecting Algorithm~\ref{alg:audit} alongside the gap decomposition~\eqref{eq:gaps} raises two natural algorithmic questions:
\begin{enumerate}[label=(\arabic*), leftmargin=1.5em, itemsep=2pt, topsep=3pt]
\item \emph{Why does a $2\times 2$ Newton loop solve a high-dimensional multi-context entropy program reliably and accurately?} In primal coordinates, maximizing $\Hb(q)$ in~\eqref{eq:frontier} optimizes jointly over $D:=\sum_{x\in\X}|\V_x|$ coupled action probabilities (exceeding $1.3\times 10^5$ variables at $|\X|=4{,}096$, $K=32$), where generic exponential-cone interior-point methods incur superlinear $\tilde O(D^{3/2})$--$O(D^3)$ complexity. By contrast, $\textsc{DualSolve}$ inverts only a $2\times 2$ matrix per step. Could that $2\times 2$ Hessian degenerate on heterogeneous LLM logits, or could a tiny dual residual still hide large errors in the recovered token distributions?
\item \emph{Why does deepening a tournament watermark rapidly eliminate sampler loss yet hit a hard wall on post-trained models?} In Table~\ref{tab:audit}, increasing \texttt{SynthID-Text} depth from $M=4$ to $M=30$ flips the primary bottleneck from the inner coupling gap $\Gcpl$ to the outer policy gap $\Gpol$, after which further inner-sampler refinements yield negligible short-text detection gains. What exact mathematical rate governs this crossover?
\end{enumerate}

For the dual solver, write $q_{u,v,x}:=q_{\frac{v}{1+v},\frac{u}{1+v}}(\cdot\mid x)$ for the primal policy induced by multipliers $(u,v)\in\R_{\ge 0}^2$ on candidate support $|\V_x|\le K$, and measure per-context distributional accuracy via total-variation distance $\|p-q\|_{\mathrm{TV}}:=\frac{1}{2}\sum_{y\in\V_x}|p(y)-q(y)|$. Differentiating $\Psi(u,v)$ in~\eqref{eq:dual} twice exposes a direct geometric bridge: $\nabla^2\Psi(u,v)$ is a $2\times 2$ context-averaged covariance matrix between token reward $r(x,Y)$ and residual log-odds $\log p_x(Y)-u\,r(x,Y)$. By Cauchy--Schwarz, a $2\times 2$ covariance matrix becomes singular if and only if its two features are deterministically colinear across every context—the \emph{exact} degenerate case in Theorem~\ref{thm:frontier}(ii) where the alignment edge $q_R$ already maximizes entropy. Hence, whenever a positive frontier gain exists, the dual objective is automatically locally strongly convex and bounds primal policy error directly via dual suboptimality:

\begin{theorem}[Dual optimization complexity and primal recovery, concise version; formal version in Appendix~\ref{app:proof-complexity}]
\label{thm:dual-complexity}
Let $R<\rmax$ and $\Bmin(R)<B<\Bsat(R)$, with candidate support size $K:=\max_{x\in\X}|\V_x|$ and dual objective $\Psi(u,v)$ defined in~\eqref{eq:dual}. Then:
\begin{enumerate}[label=(\roman*), leftmargin=1.6em, itemsep=2pt, topsep=2.5pt]
\item \emph{Automatic local strong convexity:} Whenever reference log-probabilities $\log p_x$ are not affine in $r(x,\cdot)$ with a shared slope across all contexts $x\in\X$, the $2\times 2$ dual Hessian $\nabla^2\Psi(u,v)\succ 0$ is strictly positive definite everywhere on $\R_{\ge 0}^2$, making $\Psi$ smooth and strictly strongly convex on every compact dual region.
\item \emph{Linear-work quadratic convergence:} Each gradient-and-Hessian evaluation in $\textsc{DualSolve}$ requires $O(|\X|K)$ arithmetic operations ($O(\log K+\log|\X|)$ parallel reduction depth); for interior optima, damped Cram\'er--Newton enters the local quadratic basin in finitely many steps and reaches $\Psi(u^{(J)},v^{(J)})-\Hs(R,B)\le\varepsilon$ in $O(\log\log(1/\varepsilon))$ steps thereafter.
\item \emph{Primal policy recovery guarantee:} Every dual iterate $(u,v)\in\R_{\ge 0}^2$ bounds primal divergence to the optimal frontier policy $\qs$ by
\begin{equation}
(1+v)\sum_{x\in\X}d(x)\,\KL{\qs_x}{q_{u,v,x}}\;\le\;\Psi(u,v)-\Hs(R,B),
\label{eq:primal-cert}
\end{equation}
with exact equality when $\Rb(\qs)=R$, certifying expected total-variation error $\E_{X\sim d}\big[\|q_{u,v,X}-\qs_X\|_{\mathrm{TV}}\big]\le\sqrt{\frac{\Psi(u,v)-\Hs(R,B)}{2(1+v)}}$.
\end{enumerate}
\end{theorem}

Theorem~\ref{thm:dual-complexity} explains why $\textsc{DualSolve}$ maps cleanly onto GPU Tensor Cores and needs no primal post-processing. Collapsing $D=|\X|K$ constrained probabilities to two global scalars replaces high-dimensional matrix factorizations with streaming per-context reductions and an $O(1)$ closed-form $2\times 2$ Cram\'er inverse. Simultaneously,~\eqref{eq:primal-cert} serves as an exact runtime accuracy certificate: because KL divergence controls total variation quadratically via Pinsker's inequality, driving the scalar dual residual $\Psi(u,v)-\Hs(R,B)$ to double-precision machine epsilon ($\sim 10^{-16}$) in $J=14$ iterations automatically locks the $D$-dimensional token policy $q_{u,v}$ to within $\sim 10^{-8}$ total-variation error of $\qs$—matching the $\le 2.1\times 10^{-8}$ discrepancy measured across $|\X|=4{,}096$ contexts in Table~\ref{tab:roofline}.

We next turn to the inner watermark sampler. In production $M$-layer \texttt{SynthID-Text}~\citep{dathathri2024scalable}, generation at context $x$ initializes $q_x^{(0)}:=q_x$ on $\V_x$ ($|\V_x|\le K$) and applies $M$ rounds of keyed binary tournament reweighting. At each layer $m=1,\dots,M$, the secret key generates independent fair coin flips $g_m(y)\sim\mathrm{Bern}(\frac{1}{2})$ for each candidate $y\in\V_x$ and updates token weights via
\begin{equation}
q_x^{(m)}(y)\;=\;q_x^{(m-1)}(y)\Big(1+g_m(y)-\sum_{z\in\V_x}q_x^{(m-1)}(z)g_m(z)\Big),
\label{eq:tour-update}
\end{equation}
finally sampling $Y\sim q_x^{(M)}$. Intuitively, tokens winning layer $m$'s coin flip ($g_m(y)=1$) gain mass while losing tokens ($g_m(y)=0$) lose mass, and subtracting the layer mean $\sum_z q_x^{(m-1)}(z)g_m(z)$ keeps $q_x^{(m)}\in\simplex(\V_x)$ normalized while preserving the key-averaged expectation $\E[q_x^{(m)}(y)]=q_x(y)$ at every depth $M$. Because the residual uncertainty left unextracted by the key after $M$ layers is precisely the inner coupling gap $\Gcpl(\kappa_{\mathrm{SynthID},M})=\E[H(q_X^{(M)})]$, analyzing how fast repeated coin-flip tournaments concentrate $q_x^{(M)}$ onto a single winning token yields a sharp contraction and crossover law:

\begin{theorem}[Tournament coupling contraction and bottleneck crossover, concise version; formal version in Appendix~\ref{app:proof-complexity}]
\label{thm:tournament-rate}
For any contextual policy $q\in\simplex$ with candidate support size $K:=\max_{x\in\X}|\V_x|$ and $M$-layer \texttt{SynthID-Text} sampler $\kappa_{\mathrm{SynthID},M}$ defined by~\eqref{eq:tour-update}:
\begin{enumerate}[label=(\roman*), leftmargin=1.6em, itemsep=2pt, topsep=2.5pt]
\item \emph{Geometric coupling-gap contraction:} As $M\to\infty$, $q_x^{(M)}$ concentrates almost surely onto a single token drawn from $q_x$, and every tournament layer contracts residual coupling uncertainty at the tight universal rate $\rho_{\mathrm{tour}}:=\frac{2+\sqrt{3}}{4}\approx 0.9330$:
\begin{equation}
\Gcpl(\kappa_{\mathrm{SynthID},M})\;=\;\E\big[H(q_X^{(M)})\big]\;\le\;(K-1)\left(\frac{2+\sqrt{3}}{4}\right)^{\!M}.
\label{eq:tour-rate}
\end{equation}
\item \emph{Logarithmic depth complexity and policy-gap crossover:} Choosing $M=\Theta\big(\log\frac{K}{\varepsilon}\big)$ layers ($O(K\log\frac{K}{\varepsilon})$ arithmetic operations per generated token) drives $\Gcpl(\kappa_{\mathrm{SynthID},M})\le\varepsilon$. Conversely, whenever an aligned policy $q_R$ has positive outer policy gap $\Gpol(q_R)=\Hs(R,B)-\Hb(q_R)>0$ at budget $B>\Bmin(R)$, $\Gpol(q_R)$ is independent of $M$, guaranteeing a finite crossover depth $M^\star$ above which $\Gpol(q_R)>\Gcpl(\kappa_{\mathrm{SynthID},M})$ strictly.
\end{enumerate}
\end{theorem}

\begin{remark}[Physical origin of $\frac{2+\sqrt{3}}{4}\approx 0.9330$ and calibration to $1\text{B}$--$32.8\text{B}$ crossover data]
\label{rem:complexity-calibration}
Where does the universal contraction factor $\frac{2+\sqrt{3}}{4}$ come from? Consider a balanced two-token tie $q=(\frac{1}{2},\frac{1}{2})$ entering one tournament step~\eqref{eq:tour-update}, measured by geometric-mean overlap $\sqrt{q_1 q_2}=\frac{1}{2}$. With probability $\frac{1}{2}$, both tokens draw identical coins ($g_1=g_2$), leaving the tie unresolved at $(\frac{1}{2},\frac{1}{2})$ (overlap factor $1$). With probability $\frac{1}{2}$, they draw opposite coins ($g_1\neq g_2$), splitting mass asymmetrically to $(\frac{3}{4},\frac{1}{4})$ or $(\frac{1}{4},\frac{3}{4})$ and shrinking overlap by $\frac{\sqrt{3/16}}{1/2}=\frac{\sqrt{3}}{2}\approx 0.866$. Averaging the tied-coin and split-coin outcomes yields $\frac{1}{2}\cdot 1+\frac{1}{2}\cdot\frac{\sqrt{3}}{2}=\frac{2+\sqrt{3}}{4}\approx 0.9330$ per layer—which Appendix~\ref{app:proof-complexity} proves via concavity is the exact worst-case contraction rate across all $K$-token simplices. Numerically, shallow depth $M=4$ retains $\rho_{\mathrm{tour}}^4\approx 0.758$ of initial overlap (leaving $\Gcpl>\Gpol$), whereas Google's production depth $M=30$ contracts overlap to $\rho_{\mathrm{tour}}^{30}\approx 0.125$—matching the $87.8\%$--$89.8\%$ entropy extraction and $70.6\%$--$81.7\%$ outer policy-gap dominance measured across all seven $1\text{B}$--$32.8\text{B}$ models in Table~\ref{tab:audit}.
\end{remark}

\section{Multi-Scale $0.5\text{B}$--$32.8\text{B}$ Production and Empirical Evaluation}
\label{sec:exp}

\paragraph{Model Fleet and Post-Training Protocols.}
We evaluate the contextual entropy frontier across nine open-weight checkpoint pairs spanning $0.5\text{B}$ to $32.8\text{B}$ parameters across four independent model families:
\begin{itemize}[leftmargin=1.4em, itemsep=2pt, topsep=2.5pt]
\item \texttt{OLMo-2} ($1.0\text{B}$, $7.3\text{B}$, $32.2\text{B}$): \texttt{OLMo-2-0425-1B/1124-7B/0325-32B-SFT}$\to$\texttt{DPO} (pairs P1, P4, P9)~\citep{olmo2024olmo2};
\item \texttt{Qwen2.5} ($0.5\text{B}$, $1.5\text{B}$, $7.6\text{B}$, $32.8\text{B}$): \texttt{Qwen2.5-0.5B/1.5B/7B/32B}$\to$\texttt{Instruct} (pairs P2, P3, P5, P8)~\citep{qwen2024qwen25};
\item \texttt{Meta-Llama-3.1} ($8.03\text{B}$): \texttt{Meta-Llama-3.1-8B}$\to$\texttt{Instruct} (pair P6)~\citep{dubey2024llama3}; and
\item \texttt{Gemma-2} ($27.2\text{B}$): \texttt{Gemma-2-27B}$\to$\texttt{IT} (pair P7)~\citep{gemma2024gemma2}.
\end{itemize}
For end-to-end single-checkpoint post-training, P3 ($1.5\text{B}$), P5 ($7.6\text{B}$), and P8 ($32.8\text{B}$) are trained with \emph{Frontier-DPO} on \texttt{UltraFeedback} preference pairs~\citep{cui2023ultrafeedback}, supplemented by on-policy rejection-sampled preference pairs on $7.6\text{B}$ (Table~\ref{tab:onpolicy-7b}). Held-out generation quality on disjoint \texttt{HH-RLHF} test prompts~\citep{bai2022training} is audited by two independent reward models—\texttt{Skywork-Reward-V2-0.6B} (RM1)~\citep{liu2025skywork} and \texttt{DeBERTa-v3-large-v2} (RM2)~\citep{openassistant2023rm}—alongside zero-shot/few-shot chain-of-thought exact match on \texttt{GSM8K}~\citep{cobbe2021training}.

\paragraph{Prompt-Free Keyed Watermark Samplers and Exact Null Calibration.}
All serving runs evaluate two distortion-free production couplings—prompt-free $4$-gram SplitMix64 Gumbel-max~\citep{aaronson2022watermark} and $30$-layer iterated tournament \texttt{SynthID-Text}~\citep{dathathri2024scalable}—applied over shared top-$K$ decoding supports ($K\in\{24,32\}$, capturing $>99\%$ of probability mass; Appendix~\ref{app:masks}), compared against distortionary green-list logit bias ($\delta=2.0$)~\citep{kirchenbauer2023watermark}, post-hoc temperature scaling ($T\in[1.40,1.45]$), contrastive logit extrapolation, and prefix-RM search. To ensure strict false-positive validity without access to user prompts, detectors deduplicate over the $|\mathcal{U}_n|$ unique internal $4$-grams of each $n$-token completion and calibrate thresholds against exact $\mathrm{Gamma}(|\mathcal{U}_n|,1)$ and WeightedMean null laws at $1\%$ and $0.1\%$ FPR (achieving $0.010$--$0.013$ and $0.000$ empirical FPR on unwatermarked human responses; Appendices~\ref{app:expdetails}--\ref{app:results}).

\subsection{Cross-Scale $1\text{B}$--$32.8\text{B}$ Fleet Audit, Gap Profiler, and Serving Roofline}
\label{sec:exp-audit}
\label{sec:settings}
\label{sec:performance}

\begin{table}[t]
\caption{Left: Token-level \texttt{BoN}-$k$ policy gap $\Gpol=\Hs-\Hb(q^{(k)})$ (nats/tok, $1\text{B}$--$32.8\text{B}$). Right: Cross-scale Policy vs.\ Coupling Gap Profiler (Theorem~\ref{thm:frontier}(iv), $14{,}000$ contexts, $+\Delta B=0.06$\,nats/tok; $30$-layer \texttt{SynthID-Text} and $M\in\{4,1\}$).}
\label{tab:audit}
\centering
\scriptsize
\setlength{\tabcolsep}{1.28pt}
\begin{tabular}{c cccc @{\hspace{3pt}}|@{\hspace{3pt}} l ccccc}
\toprule
\multicolumn{5}{c|}{\textbf{Best-of-$k$ Policy Gap $\Gpol$ ($1\text{B}$--$32.8\text{B}$)}} & \multicolumn{6}{c}{\textbf{$1\text{B}$--$32.8\text{B}$ Policy vs.\ Coupling Gap Profiler ($2{,}000$ ctx/model)}} \\
$k$ & \texttt{O2-1B} & \texttt{O2-32B} & \texttt{G2-27B} & \texttt{Q2.5-32B} & Model \& Sampler & $\Hb(q)$ & $\Hs$ & $W(\kappa)$ & $\Gcpl$ & $\Gpol$ Share \\
\midrule
$2$  & $0.404$ & $0.218$ & $0.163$ & $0.146$ & \texttt{OLMo-2-1B-DPO} + \texttt{SynthID-30} & $1.000$ & $1.293$ & $0.879$ & $0.122$ & $\mathbf{70.6\%}$ \\
$4$  & $0.639$ & $0.349$ & $0.289$ & $0.218$ & \texttt{OLMo-2-32B-DPO} + \texttt{SynthID-30} & $0.824$ & $1.076$ & $0.732$ & $0.092$ & $\mathbf{73.2\%}$ \\
$8$  & $0.786$ & $0.425$ & $0.382$ & $0.261$ & \texttt{OLMo-2-7B-DPO} + \texttt{SynthID-30} & $0.665$ & $0.886$ & $0.595$ & $0.071$ & $\mathbf{75.8\%}$ \\
$16$ & $0.887$ & $0.479$ & $0.459$ & $0.294$ & \texttt{Qwen2.5-32B-Inst.} + \texttt{SynthID-30} & $0.579$ & $0.752$ & $0.517$ & $0.062$ & $\mathbf{73.6\%}$ \\
\cmidrule(lr){1-5}
\multicolumn{5}{l@{\hspace{3pt}}|@{\hspace{3pt}}}{\scriptsize \texttt{Q2.5-0.5B}: $0.43$--$0.91$; \texttt{L3.1-8B}: $0.15$--$0.25$} & \texttt{Qwen2.5-7B-Inst.} + \texttt{SynthID-30} & $0.528$ & $0.681$ & $0.470$ & $0.058$ & $\mathbf{72.5\%}$ \\
\multicolumn{5}{l@{\hspace{3pt}}|@{\hspace{3pt}}}{\scriptsize \texttt{O2-7B}: $0.17$--$0.35$; \texttt{Q2.5-7B}: $0.13$--$0.20$} & \texttt{Llama-3.1-8B-Inst.} + \texttt{SynthID-30} & $0.473$ & $0.603$ & $0.420$ & $0.053$ & $\mathbf{71.2\%}$ \\
\multicolumn{5}{l@{\hspace{3pt}}|@{\hspace{3pt}}}{\scriptsize $95\%$ CIs $\le\pm 0.023$ ($100\%$ prompts $>0$)} & \texttt{Gemma-2-27B-IT} + \texttt{SynthID-30} & $0.404$ & $0.589$ & $0.363$ & $0.041$ & $\mathbf{81.7\%}$ \\
\cmidrule(lr){6-11}
\multicolumn{5}{l@{\hspace{3pt}}|@{\hspace{3pt}}}{\scriptsize Uniform-base \texttt{BoN} verifies $\Hs=\Hb(q_R)$.} & \texttt{Gemma-2-27B-IT} + \texttt{SynthID-4 / 1} & $0.404$ & $0.589$ & $0.102\text{/}0.028$ & $0.303\text{/}0.376$ & $37.9\%\text{/}33.0\%$ \\
\bottomrule
\end{tabular}
\end{table}

\begin{figure}[t]
\centering
\includegraphics[width=0.96\textwidth]{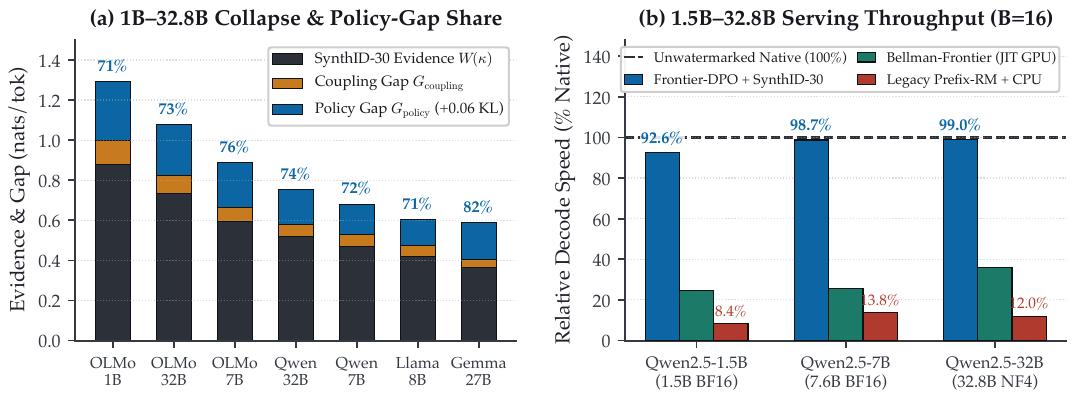}
\caption{\textbf{$1\text{B}$--$32.8\text{B}$ policy-gap dominance and native serving throughput.} (a) Across seven models from four labs ($2{,}000$ ctx each), post-training compresses entropy to $0.404$\,nats/tok while policy gaps $\Gpol$ ($+0.06$\,KL) explain $71\%$--$82\%$ of $30$-layer \texttt{SynthID-Text} shortfall. (b) On NVIDIA L4 (batch $16$), single-checkpoint \emph{Frontier-DPO} + $30$-layer \texttt{SynthID-Text} sustains $92.6\%$ ($1.5\text{B}$), $98.7\%$ ($7.6\text{B}$), and $99.0\%$ ($32.8\text{B}$) of unwatermarked native speed ($7.2\times$--$11.0\times$ faster than prefix-RM search).}
\label{fig:main}
\label{fig:parsimony}
\end{figure}

\paragraph{Post-Training Intensity—Not Parameter Count Alone—Drives Collapse and Policy-Gap Dominance.}
Across $14{,}000$ dialogue token contexts ($2{,}000$ contexts per model across seven $1\text{B}$--$32.8\text{B}$ models; Table~\ref{tab:audit}, Figure~\ref{fig:main}(a)), next-token Shannon entropy drops from $1.000$\,nats/tok on \texttt{OLMo-2-1B-DPO} down to $\mathbf{0.404}$\,nats/tok on \texttt{Gemma-2-27B-IT}, while non-Gibbs \texttt{BoN}-$k$ policies ($k\in\{2,4,8,16\}$) leave $0.13$--$0.91$\,nats/tok of feasible entropy unexploited on $100\%$ of prompts (halving P1 \texttt{BoN}-$4$ median watermark stopping length from $8$ to $4$ draws; Table~\ref{tab:bon-detect}). Comparing the three $27\text{B}$--$32.8\text{B}$ checkpoints cleanly disentangles parameter scale from post-training KL intensity: single-round \texttt{OLMo-2-32B-DPO} ($\Bb=0.136$\,nats/tok) retains $0.824$\,nats/tok, multi-stage \texttt{Qwen2.5-32B-Instruct} ($\Bb=0.269$) compresses to $0.579$\,nats/tok, and heavily post-trained \texttt{Gemma-2-27B-IT} ($\Bb=4.805$) collapses to $0.404$\,nats/tok while raising the outer policy-gap share to $\mathbf{81.7\%}$. Critically, Table~\ref{tab:audit} (bottom right) exposes a sharp crossover in tournament depth: under shallow $1$-layer or $4$-layer \texttt{SynthID-Text}, inner coupling loss $\Gcpl$ dominates ($62.1\%$--$67.0\%$ of shortfall), whereas production $30$-layer \texttt{SynthID-Text} converts $87.8\%$--$89.8\%$ of policy entropy at every scale—making outer policy sharpening ($\Gpol=70.6\%$--$81.7\%$) the decisive bottleneck across $1\text{B}$--$32.8\text{B}$ models.

\begin{table}[t]
\caption{NVIDIA L4 ($22$\,GB) KV-cached serving (batch $16$, $30$-layer \texttt{SynthID-Text}; pure \texttt{BF16} at $1.5\text{B}$/$7.6\text{B}$, \texttt{NF4-BF16} at $32.8\text{B}$) and compiled TorchScript GPU dual microbenchmarks ($K{=}16$, TV diff $\le 2.1\times 10^{-8}$).}
\label{tab:roofline}
\centering
\scriptsize
\setlength{\tabcolsep}{1.75pt}
\begin{tabular}{l ccc @{\hspace{5pt}}|@{\hspace{5pt}} r rrr}
\toprule
\multicolumn{4}{c|}{\textbf{KV-Cached Serving Speed (batch $16$, tok/s [\% Native])}} & \multicolumn{4}{c}{\textbf{Compiled GPU Dual Solver}} \\
Serving Pipeline & \texttt{1.5B BF16} & \texttt{7.6B BF16} & \texttt{32.8B NF4} & $|\X|$ & JIT (ms) & SciPy (ms) & Speedup \\
\midrule
Unwatermarked Native Baseline & $379.4$ {\tiny($100\%$)} & $214.7$ {\tiny($100\%$)} & $65.8$ {\tiny($100\%$)} & $16$ & $13.1$ & $51.1$ & $3.9\times$ \\
\rowcolor{blue!6}
\textbf{Frontier-DPO + SynthID ($M{=}30$)} & $\mathbf{351.4}$ {\tiny($\mathbf{92.6\%}$)} & $\mathbf{211.9}$ {\tiny($\mathbf{98.7\%}$)} & $\mathbf{65.1}$ {\tiny($\mathbf{99.0\%}$)} & $64$ & $13.4$ & $186.2$ & $13.9\times$ \\
Bellman-Frontier (LoRA + JIT Dual) & $93.1^\ddagger$ {\tiny($24.5\%$)} & $55.4$ {\tiny($25.8\%$)} & $23.7$ {\tiny($36.0\%$)} & $1{,}024$ & $14.1$ & $3{,}092.8$ & $219.0\times$ \\
Legacy $12\times$ Prefix-RM + CPU SciPy & $31.9$ {\tiny($8.4\%$)} & $29.6$ {\tiny($13.8\%$)} & $7.9$ {\tiny($12.0\%$)} & $4{,}096$ & $\mathbf{14.8}$ & $10{,}912.1$ & $\mathbf{738.5\times}$ \\
\bottomrule
\end{tabular}
\end{table}

\paragraph{Compiled GPU Dual Solver and $92.6\%$--$99.0\%$ Native Serving Speed.}
On NVIDIA L4 Tensor Core GPUs ($22$\,GB VRAM; Table~\ref{tab:roofline}, Figure~\ref{fig:main}(b)), fusing the $\lambda_R$ and $\eta_R$ bisections into a single $[2|\X|,K]$ tensor pass and broadcasting $6$-point backtracking line search across $[|\X|,6,K]$ inside TorchScript eliminates the $\approx 56$\,ms Python/CUDA host-dispatch floor of eager FP64 PyTorch ($^\ddagger 57.6\to 14.1$\,ms at $|\X|=1{,}024$), reaching $\mathbf{3.61\,\mu\text{s}}$/context at $|\X|=4{,}096$ ($\mathbf{738.5\times}$ faster than serial CPU \texttt{scipy.optimize}, with maximum total-variation discrepancy $\le 2.1\times 10^{-8}$). For single-checkpoint \emph{Frontier-DPO} paired with $30$-layer \texttt{SynthID-Text}, the fixed top-$K$ tournament epilogue amortizes to less than $1.3\%$ latency overhead once transformer matrix multiplications dominate at $7.6\text{B}$ and $32.8\text{B}$—delivering $92.6\%$ ($1.5\text{B}$), $\mathbf{98.7\%}$ ($7.6\text{B}$ pure \texttt{BF16}, $+0.07$\,GB VRAM), and $\mathbf{99.0\%}$ ($32.8\text{B}$, $99.3\%$ at batch $1$) of unwatermarked native decoding throughput ($7.2\times$--$11.0\times$ faster than legacy prefix-RM search).

\subsection{Training-Free Bellman-Frontier and $1.5\text{B}$--$32.8\text{B}$ Frontier-DPO}
\label{sec:exp-bellman}
\label{sec:exp-fdpo}
\label{sec:ablation}

\begin{table}[t]
\caption{Training-free serving across \texttt{OLMo-2-1B} (\texttt{SFT}$\to$\texttt{DPO}), \texttt{Meta-Llama-3.1-8B} (\texttt{Base}$\to$\texttt{Instruct}, $8.03\text{B}$), and \texttt{Qwen2.5-32B} ($32.8\text{B}$, \texttt{Ref}$\to$\texttt{DPO}): chat $\Hb$, $\Bb$, RM shifts ($\ast$: $95\%$ CI $<0$), \texttt{GSM8K}, TPR at $1\%$ FPR ($0.1\%$ in parens at $32$ tok), and $64$-tok edit survival ($20\%$ edits, $10\%$ on \texttt{L3.1-8B}; $^\dagger$Binomial).}
\label{tab:decode}
\label{tab:detect}
\centering
\scriptsize
\setlength{\tabcolsep}{1.35pt}
\begin{tabular}{l cc cc c ccc cc}
\toprule
 & & & & & & \multicolumn{3}{c}{\texttt{SynthID-Text} ($M{=}30$)} & \multicolumn{2}{c}{\texttt{Gumbel-Max}} \\
\cmidrule(lr){7-9}\cmidrule(lr){10-11}
Model \& Serving Rule & $\Hb$ & $\Bb$ & $\Delta$RM1 & $\Delta$RM2 & \texttt{GSM} & @16 & @32 {\tiny(0.1\%)} & Ed & @32 & Ed \\
\midrule
\texttt{O2-1B} Standard DPO ($\theta{=}1$) & $1.030$ & $0.124$ & $0.00$ & $0.00$ & -- & $0.410$ & $0.800$ {\tiny($0.590$)} & $0.410$ & $0.840$ & $0.545$ \\
\textcolor{gray!65!black}{\texttt{O2-1B} Naive Temp.\ ($T{=}1.45$)} & \textcolor{gray!65!black}{$1.548$} & \textcolor{gray!65!black}{$0.196$} & \textcolor{gray!65!black}{$-0.71^\ast$} & \textcolor{gray!65!black}{$-0.31$} & \textcolor{gray!65!black}{--} & \textcolor{gray!65!black}{$0.685$} & \textcolor{gray!65!black}{$0.965$ {\tiny($0.925$)}} & \textcolor{gray!65!black}{$0.750$} & \textcolor{gray!65!black}{$0.985$} & \textcolor{gray!65!black}{$0.840$} \\
\rowcolor{blue!6}
\textbf{\texttt{O2-1B} Bellman-Frontier (GPU)} & $\mathbf{1.345}$ & $\mathbf{0.181}$ & $\mathbf{-0.36}$ & $\mathbf{-0.30}$ & -- & $\mathbf{0.605}$ & $\mathbf{0.970}$ {\tiny($\mathbf{0.865}$)} & $\mathbf{0.630}$ & $\mathbf{0.970}$ & $\mathbf{0.715}$ \\
\midrule
\texttt{L3.1-8B} Standard Instruct ($\theta{=}1$) & $0.509$ & $0.749$ & $0.00$ & $0.00$ & $51.0\%$ & $0.113$ & $0.275$ {\tiny($0.138$)} & $0.338$ & $0.294$ & $0.400$ \\
\texttt{L3.1-8B} Contrastive Edge ($\mu{=}1.35$) & $0.410$ & $0.931$ & $+0.18$ & $+0.06$ & $48.0\%$ & $0.088$ & $0.200$ {\tiny($0.050$)} & $0.225$ & $0.200$ & $0.250$ \\
\textcolor{gray!65!black}{\texttt{L3.1-8B} Green-List ($\delta{=}2.0$, biased)} & \textcolor{gray!65!black}{$0.536$} & \textcolor{gray!65!black}{$0.782$} & \textcolor{gray!65!black}{$-0.29$} & \textcolor{gray!65!black}{$+0.13$} & \textcolor{gray!65!black}{$44.0\%$} & \textcolor{gray!65!black}{$0.013^\dagger$} & \textcolor{gray!65!black}{$0.075^\dagger$ {\tiny($0.019$)}} & \textcolor{gray!65!black}{$0.063^\dagger$} & \textcolor{gray!65!black}{--} & \textcolor{gray!65!black}{--} \\
\textcolor{gray!65!black}{\texttt{L3.1-8B} Naive Temp.\ ($T{=}1.40$)} & \textcolor{gray!65!black}{$0.885$} & \textcolor{gray!65!black}{$0.649$} & \textcolor{gray!65!black}{$-0.43^\ast$} & \textcolor{gray!65!black}{$-0.17$} & \textcolor{gray!65!black}{$33.0\%$} & \textcolor{gray!65!black}{$0.275$} & \textcolor{gray!65!black}{$0.563$ {\tiny($0.356$)}} & \textcolor{gray!65!black}{$0.606$} & \textcolor{gray!65!black}{$0.581$} & \textcolor{gray!65!black}{$0.650$} \\
\rowcolor{blue!6}
\textbf{\texttt{L3.1-8B} Bellman-Frontier (JIT)} & $\mathbf{0.708}$ & $\mathbf{0.798}$ & $\mathbf{-0.30}$ & $\mathbf{-0.07}$ & $\mathbf{38.0\%}$ & $\mathbf{0.194}$ & $\mathbf{0.475}$ {\tiny($\mathbf{0.275}$)} & $\mathbf{0.488}$ & $\mathbf{0.513}$ & $\mathbf{0.613}$ \\
\midrule
\texttt{Q2.5-32B} Standard DPO ($\theta{=}1$) & $0.513$ & $0.012$ & $0.00$ & $0.00$ & $93.3\%$ & $0.115$ & $0.260$ {\tiny($0.115$)} & $0.208$ & $0.323$ & $0.208$ \\
\rowcolor{blue!6}
\textbf{\texttt{Q2.5-32B} Bellman-Frontier (JIT)} & $\mathbf{0.654}$ & $\mathbf{0.061}$ & $\mathbf{-0.27}$ & $\mathbf{+0.11}$ & $\mathbf{91.7\%}$ & $\mathbf{0.146}$ & $\mathbf{0.375}$ {\tiny($\mathbf{0.188}$)} & $\mathbf{0.260}$ & $\mathbf{0.448}$ & $\mathbf{0.302}$ \\
\bottomrule
\end{tabular}
\end{table}

\begin{table}[!t]
\caption{Single-checkpoint post-training across \texttt{Qwen2.5-1.5B} ($351.4$\,tok/s), \texttt{7B} ($7.6\text{B}$, $211.9$\,tok/s, $98.7\%$ native), and \texttt{32B} ($32.8\text{B}$, $65.1$\,tok/s, $99.0\%$ native): chat $\Hb$, $\Bb$, paired RM shifts ($\ast$: $95\%$ CI $<0$), \texttt{GSM8K}, digit vs.\ phrasing entropy ($H_{\mathrm{dig}}/H_{\mathrm{phr}}$), and TPR at $1\%$ FPR ($^\dagger$Binomial green-list).}
\label{tab:fdpo}
\centering
\scriptsize
\setlength{\tabcolsep}{1.12pt}
\begin{tabular}{l cc cc cc ccc c}
\toprule
 & & & & & & & \multicolumn{3}{c}{\texttt{SynthID-Text} ($M{=}30$)} & \texttt{Gumbel} \\
\cmidrule(lr){8-10}\cmidrule(lr){11-11}
Checkpoint / Mechanism & $\Hb$ & $\Bb$ & $\Delta$RM1 & $\Delta$RM2 & \texttt{GSM8K} & $H_{\mathrm{dig}}/H_{\mathrm{phr}}$ & @16 & @32 & Ed20\% & @16 / @32 \\
\midrule
\texttt{1.5B} Standard DPO ($\theta{=}1.0$) & $0.960$ & $0.021$ & $0.00$ & $0.00$ & $46.0\%$ & -- & $0.405$ & $0.685$ & $0.430$ & $0.275\text{/}0.695$ \\
\textcolor{gray!65!black}{\texttt{1.5B} Std.\ DPO + Green-List ($\delta{=}2.0$)} & \textcolor{gray!65!black}{$0.946$} & \textcolor{gray!65!black}{$0.198$} & \textcolor{gray!65!black}{$-0.05$} & \textcolor{gray!65!black}{$-0.10$} & \textcolor{gray!65!black}{$34.0\%$} & \textcolor{gray!65!black}{--} & \textcolor{gray!65!black}{$0.030^\dagger$} & \textcolor{gray!65!black}{$0.230^\dagger$} & \textcolor{gray!65!black}{$0.110^\dagger$} & \textcolor{gray!65!black}{--} \\
\textcolor{gray!65!black}{\texttt{1.5B} Std.\ DPO + Naive Temp.\ ($T{=}1.40$)} & \textcolor{gray!65!black}{$1.559$} & \textcolor{gray!65!black}{$0.095$} & \textcolor{gray!65!black}{$-1.08^\ast$} & \textcolor{gray!65!black}{$-0.84^\ast$} & \textcolor{gray!65!black}{$30.0\%$} & \textcolor{gray!65!black}{--} & \textcolor{gray!65!black}{$0.635$} & \textcolor{gray!65!black}{$0.910$} & \textcolor{gray!65!black}{$0.690$} & \textcolor{gray!65!black}{$0.605\text{/}0.915$} \\
\textcolor{gray!65!black}{\texttt{1.5B} w/o Markov Norm.\ ($z_{\theta,t}{\equiv}1$)} & \textcolor{gray!65!black}{$1.288$} & \textcolor{gray!65!black}{$0.137$} & \textcolor{gray!65!black}{$-2.11^\ast$} & \textcolor{gray!65!black}{$-1.69^\ast$} & \textcolor{gray!65!black}{$14.7\%$} & \textcolor{gray!65!black}{--} & \textcolor{gray!65!black}{$0.500$} & \textcolor{gray!65!black}{$0.910$} & \textcolor{gray!65!black}{$0.590$} & \textcolor{gray!65!black}{$0.685\text{/}0.950$} \\
\rowcolor{blue!6}
\textbf{\texttt{1.5B} Frontier-DPO ($\theta{=}0.65$, Pure)} & $\mathbf{1.096}$ & $\mathbf{0.082}$ & $\mathbf{+0.28}$ & $\mathbf{+0.52}$ & $\mathbf{50.0\%}$ & -- & $\mathbf{0.440}$ & $\mathbf{0.785}$ & $\mathbf{0.460}$ & $\mathbf{0.405\text{/}0.790}$ \\
\rowcolor{blue!6}
\textbf{\texttt{1.5B} Co-Scaled F-DPO ($\theta{=}0.60$, Iso-KL)} & $\mathbf{1.501}$ & $\mathbf{0.096}$ & $\mathbf{-0.76}$ & $\mathbf{-0.36}$ & $\mathbf{38.0\%}$ & -- & $\mathbf{0.695}$ & $\mathbf{0.965}$ & $\mathbf{0.750}$ & $\mathbf{0.660\text{/}0.970}$ \\
\midrule
\texttt{7.6B} Standard DPO ($\theta{=}1.0$) & $0.594$ & $0.002$ & $0.00$ & $0.00$ & $85.0\%$ & $0.039\text{/}0.193$ & $0.106$ & $0.294$ & $0.231$ & $0.131\text{/}0.363$ \\
\textcolor{gray!65!black}{\texttt{7.6B} Std.\ DPO + Green-List ($\delta{=}2.0$)} & \textcolor{gray!65!black}{$0.576$} & \textcolor{gray!65!black}{$0.131$} & \textcolor{gray!65!black}{$-0.05$} & \textcolor{gray!65!black}{$-0.08$} & \textcolor{gray!65!black}{$82.0\%$} & \textcolor{gray!65!black}{$0.045\text{/}0.190$} & \textcolor{gray!65!black}{$0.038^\dagger$} & \textcolor{gray!65!black}{$0.094^\dagger$} & \textcolor{gray!65!black}{$0.056^\dagger$} & \textcolor{gray!65!black}{--} \\
\textcolor{gray!65!black}{\texttt{7.6B} Std.\ DPO + Naive Temp.\ ($T{=}1.40$)} & \textcolor{gray!65!black}{$0.910$} & \textcolor{gray!65!black}{$0.060$} & \textcolor{gray!65!black}{$-0.26$} & \textcolor{gray!65!black}{$-0.32$} & \textcolor{gray!65!black}{$80.0\%$} & \textcolor{gray!65!black}{$0.067\text{/}0.314$} & \textcolor{gray!65!black}{$0.275$} & \textcolor{gray!65!black}{$0.688$} & \textcolor{gray!65!black}{$0.425$} & \textcolor{gray!65!black}{$0.338\text{/}0.694$} \\
\textcolor{gray!65!black}{\texttt{7.6B} w/o Markov Norm.\ ($z_{\theta,t}{\equiv}1$)} & \textcolor{gray!65!black}{$0.911$} & \textcolor{gray!65!black}{$0.108$} & \textcolor{gray!65!black}{$-0.41^\ast$} & \textcolor{gray!65!black}{$-0.11$} & \textcolor{gray!65!black}{$83.0\%$} & \textcolor{gray!65!black}{$0.077\text{/}0.311$} & \textcolor{gray!65!black}{$0.313$} & \textcolor{gray!65!black}{$0.688$} & \textcolor{gray!65!black}{$0.369$} & \textcolor{gray!65!black}{$0.413\text{/}0.763$} \\
\rowcolor{blue!6}
\textbf{\texttt{7.6B} Frontier-DPO ($\theta{=}0.65$, Pure)} & $\mathbf{0.690}$ & $\mathbf{0.013}$ & $\mathbf{-0.13}$ & $\mathbf{-0.02}$ & $\mathbf{82.0\%}$ & $\mathbf{0.051\text{/}0.217}$ & $\mathbf{0.163}$ & $\mathbf{0.475}$ & $\mathbf{0.244}$ & $\mathbf{0.219\text{/}0.538}$ \\
\rowcolor{blue!6}
\textbf{\texttt{7.6B} Co-Scaled F-DPO ($\theta{=}0.55$, Iso-KL)} & $\mathbf{0.842}$ & $\mathbf{0.067}$ & $\mathbf{-0.36}$ & $\mathbf{-0.21}$ & $\mathbf{84.0\%}$ & $\mathbf{0.070\text{/}0.305}$ & $\mathbf{0.256}$ & $\mathbf{0.606}$ & $\mathbf{0.288}$ & $\mathbf{0.363\text{/}0.719}$ \\
\midrule
\texttt{32.8B} Standard DPO ($\theta{=}1.0$) & $0.513$ & $0.012$ & $0.00$ & $0.00$ & $93.3\%$ & $0.051\text{/}0.266$ & $0.115$ & $0.260$ & $0.208$ & $0.125\text{/}0.323$ \\
\textcolor{gray!65!black}{\texttt{32.8B} Std.\ DPO + Green-List ($\delta{=}2.0$)} & \textcolor{gray!65!black}{$0.532$} & \textcolor{gray!65!black}{$0.120$} & \textcolor{gray!65!black}{$+0.08$} & \textcolor{gray!65!black}{$+0.02$} & \textcolor{gray!65!black}{$96.7\%$} & \textcolor{gray!65!black}{$0.045\text{/}0.253$} & \textcolor{gray!65!black}{$0.000^\dagger$} & \textcolor{gray!65!black}{$0.010^\dagger$} & \textcolor{gray!65!black}{$0.083^\dagger$} & \textcolor{gray!65!black}{--} \\
\textcolor{gray!65!black}{\texttt{32.8B} Std.\ DPO + Naive Temp.\ ($T{=}1.40$)} & \textcolor{gray!65!black}{$0.795$} & \textcolor{gray!65!black}{$0.032$} & \textcolor{gray!65!black}{$-0.43^\ast$} & \textcolor{gray!65!black}{$-0.09$} & \textcolor{gray!65!black}{$93.3\%$} & \textcolor{gray!65!black}{$0.073\text{/}0.412$} & \textcolor{gray!65!black}{$0.313$} & \textcolor{gray!65!black}{$0.583$} & \textcolor{gray!65!black}{$0.365$} & \textcolor{gray!65!black}{$0.333\text{/}0.573$} \\
\textcolor{gray!65!black}{\texttt{32.8B} w/o Markov Norm.\ ($z_{\theta,t}{\equiv}1$)} & \textcolor{gray!65!black}{$0.704$} & \textcolor{gray!65!black}{$0.014$} & \textcolor{gray!65!black}{$-0.38$} & \textcolor{gray!65!black}{$+0.13$} & \textcolor{gray!65!black}{$93.3\%$} & \textcolor{gray!65!black}{$0.069\text{/}0.384$} & \textcolor{gray!65!black}{$0.229$} & \textcolor{gray!65!black}{$0.573$} & \textcolor{gray!65!black}{$0.271$} & \textcolor{gray!65!black}{$0.281\text{/}0.510$} \\
\rowcolor{blue!6}
\textbf{\texttt{32.8B} Frontier-DPO ($\theta{=}0.65$, Pure)} & $\mathbf{0.649}$ & $\mathbf{0.003}$ & $\mathbf{-0.08}$ & $\mathbf{-0.01}$ & $\mathbf{93.3\%}$ & $\mathbf{0.070\text{/}0.375}$ & $\mathbf{0.219}$ & $\mathbf{0.531}$ & $\mathbf{0.271}$ & $\mathbf{0.219\text{/}0.427}$ \\
\rowcolor{blue!6}
\textbf{\texttt{32.8B} Co-Scaled F-DPO ($\theta{=}0.55$, Iso-KL)} & $\mathbf{0.752}$ & $\mathbf{0.021}$ & $\mathbf{-0.13}$ & $\mathbf{+0.19}$ & $\mathbf{95.0\%}$ & $\mathbf{0.084\text{/}0.434}$ & $\mathbf{0.250}$ & $\mathbf{0.625}$ & $\mathbf{0.250}$ & $\mathbf{0.344\text{/}0.625}$ \\
\bottomrule
\end{tabular}
\end{table}

\begin{figure}[t]
\centering
\includegraphics[width=0.97\textwidth]{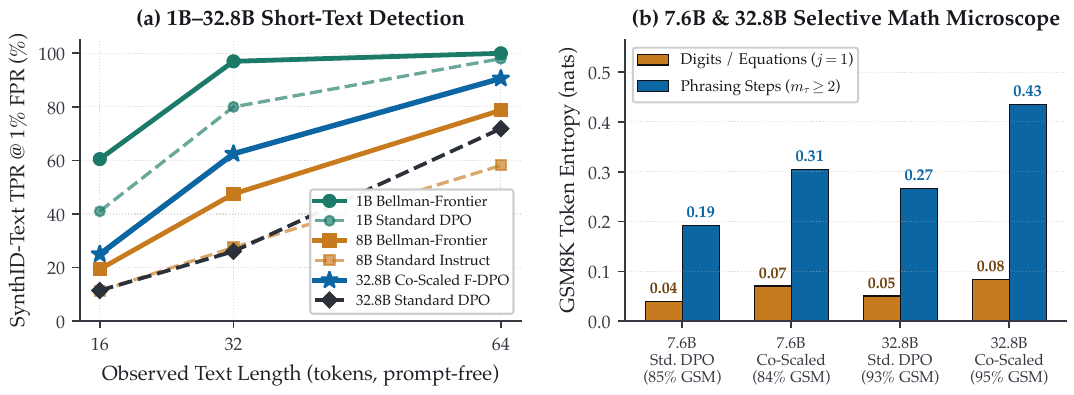}
\caption{\textbf{Short-text detection and selective reasoning microscopy up to $32.8\text{B}$.} (a) Prompt-free $30$-layer \texttt{SynthID-Text} TPR at $1\%$ FPR across $1\text{B}$, $8\text{B}$, and $32.8\text{B}$ models. (b) Selective reasoning microscope on $7.6\text{B}$ and $32.8\text{B}$ \texttt{GSM8K} traces (Theorem~\ref{thm:margin}(ii)): \emph{Co-Scaled Frontier-DPO} keeps digit/equation tokens ($j=1$) sharp ($0.04$--$0.08$\,nats, preserving $84\%$--$95\%$ \texttt{GSM8K}) while expanding phrasing steps ($m_\tau\ge 2$).}
\label{fig:robustness}
\end{figure}

\paragraph{Training-Free \emph{Bellman-Frontier} Decoding ($1\text{B}$--$32.8\text{B}$).}
Table~\ref{tab:decode} and Figure~\ref{fig:robustness}(a) quantify short-text blindness on frozen post-trained checkpoints: under $30$-layer \texttt{SynthID-Text} at $1\%$ FPR, \texttt{Meta-Llama-3.1-8B-Instruct} and \texttt{Qwen2.5-32B} Standard DPO detect only $11.3\%$--$11.5\%$ of $16$-token replies and $26.0\%$--$27.5\%$ of $32$-token replies. Distortionary green-list bias ($\delta=2.0$) fails even more severely as model confidence scales, dropping from $23.0\%$ TPR@32 at $1.5\text{B}$ to $9.4\%$ at $7.6\text{B}$ and $1.0\%$ ($0.0\%$ at $16$ tokens) at $32.8\text{B}$, while contrastive logit extrapolation ($\mu=1.35$) compresses entropy further ($0.509\to 0.410$) and lowers TPR@32 from $27.5\%$ to $20.0\%$ as predicted by Theorem~\ref{thm:margin}(i). Without updating a single weight or calling an external reward model, GPU \emph{Bellman-Frontier} lifts \texttt{OLMo-2-1B} TPR@16 from $41.0\%$ to $60.5\%$ ($97.0\%$ at $32$ tokens; $63.0\%$ survival under $20\%$ random token edits), raises \texttt{Llama-3.1-8B} TPR@32 from $27.5\%$ to $47.5\%$ (doubling $0.1\%$-FPR detection from $13.8\%$ to $27.5\%$ and lifting \texttt{GSM8K} trace detection from $54.0\%$ to $83.0\%$), and on $32.8\text{B}$ \texttt{Qwen2.5-32B} raises \texttt{SynthID-Text} / \texttt{Gumbel-Max} TPR@32 to $37.5\%$ / $44.8\%$ while sustaining $91.7\%$ \texttt{GSM8K} and $\Delta\text{RM2}=+0.11$ (whereas naive temperature scaling incurs statistically significant RM1 degradation across $1\text{B}$, $8\text{B}$, and $32.8\text{B}$).

\paragraph{Single-Checkpoint \emph{Frontier-DPO}, Selective Reasoning Microscopy, and Markov Normalization.}
Across $1.5\text{B}$, $7.6\text{B}$, and $32.8\text{B}$ post-training runs (Table~\ref{tab:fdpo}, Figures~\ref{fig:pipeline}(b) and~\ref{fig:robustness}(b)), three structural findings hold consistently across scale:
\begin{enumerate}[leftmargin=1.4em, itemsep=2.5pt, topsep=3pt]
\item \emph{Quality--detectability Pareto dominance:} Conservative pure \emph{Frontier-DPO} ($\theta=0.65$) strictly dominates Standard DPO at $1.5\text{B}$ ($+0.28$/$+0.52$ on RM1/RM2, $50.0\%$ vs.\ $46.0\%$ \texttt{GSM8K}) and at $32.8\text{B}$ more than doubles \texttt{SynthID-Text} TPR@32 ($26.0\%\to 53.1\%$, and $2.7\times$ watermark TPR on math traces) at near-zero extra KL ($\Bb=0.003$) with $93.3\%$ \texttt{GSM8K} and $\Delta\text{RM2}=-0.01$. Under matched or lower KL budgets, \emph{Co-Scaled Frontier-DPO} outperforms post-hoc temperature scaling ($T=1.40$) on \texttt{GSM8K} by $+8.0$ points at $1.5\text{B}$, $+4.0$ points at $7.6\text{B}$ ($84.0\%$ vs.\ $80.0\%$; on-policy $7.6\text{B}$ pairs further cut held-out RM2 drift by $6.3\times$ to $-0.043$, Table~\ref{tab:onpolicy-7b}), and at $32.8\text{B}$ ($\Bb=0.021$ vs.\ $0.032$) reaches $\mathbf{95.0\%}$ \texttt{GSM8K}, $+0.19$ \texttt{DeBERTa} RM2, and $\mathbf{62.5\%}$ \texttt{SynthID-Text} / \texttt{Gumbel-Max} TPR@32 (exceeding $T=1.40$'s $58.3\%$ / $57.3\%$, where $T=1.40$ suffers the only statistically significant $32.8\text{B}$ RM1 drop of $-0.43^\ast$).
\item \emph{Token-level selective reasoning microscope (verifying Theorem~\ref{thm:margin}(ii)):} Partitioning $7.6\text{B}$ and $32.8\text{B}$ \texttt{GSM8K} chain-of-thought traces into numeric/equation tokens ($j=1$) versus natural-language phrasing tokens ($m_\tau\ge 2$) reveals a $4.9\times$--$5.3\times$ baseline entropy separation ($H_{\mathrm{dig}}=0.039$--$0.051$\,nats vs.\ $H_{\mathrm{phr}}=0.193$--$0.266$\,nats). Under \emph{Co-Scaled Frontier-DPO}, $78\%$--$84\%$ of all recovered entropy lands selectively on phrasing tokens ($+0.168$\,nats on phrasing vs.\ $+0.033$\,nats on digits at $32.8\text{B}$), keeping arithmetic execution nearly deterministic.
\item \emph{Necessity of local Markov normalization (verifying Theorem~\ref{thm:lift}(i)):} Ablating $z_{\theta,t}(h_t)$ ($z_{\theta,t}\equiv 1$) triggers the predicted length-inflation pathology at every scale—saturating $100\%$ of $1.5\text{B}$ generation caps (collapsing \texttt{GSM8K} to $14.7\%$ and RM1 by $-2.11^\ast$), inflating $7.6\text{B}$ response length to $366.0$ tokens ($-0.41^\ast$ RM1), and driving $62.5\%$ cap saturation at $32.8\text{B}$ ($-0.38$ RM1).
\end{enumerate}

\section{Physical Boundaries, Deployment Recipe, and Limitations}
\label{sec:discussion}

\paragraph{Information-Theoretic Boundaries on Deterministic Tasks.}
By Theorem~\ref{thm:margin}(ii) and our finite-sample minimax lower bound (Proposition~\ref{prop:samplesize}, Appendix~\ref{app:samplesize}), achieving Type-I and Type-II verification error at most $\alpha<\frac{1}{2}$ requires sample length $n\ge (1-2\alpha)\log\frac{1-\alpha}{\alpha}/\Hb(q)$ tokens, while any unique-optimum step ($j=1$, reward margin $g>0$) obeys $H(q_x)\le\frac{s}{g}(\log\frac{(N-1)g}{s}+1)\to 0$ as tolerated reward shortfall $s\downarrow 0$. As confirmed on $7.6\text{B}$ and $32.8\text{B}$ \texttt{GSM8K} traces ($H_{\mathrm{dig}}=0.039$--$0.084$\,nats), \emph{no distortion-free watermark can reliably certify short, purely deterministic outputs}—such as bare numeric answers (\texttt{42}), fixed-schema JSON booleans, or canonical one-line API calls—unless accompanied by natural-language phrasing ($m_\tau\ge 2$) where equivalent surface realizations exist. Enlarging vocabulary size $|\V|$ or candidate support $K$ does not relax this boundary because low-reward tail actions remain exponentially suppressed up to $|\V|=50{,}257$ (Table~\ref{tab:timing}).

\paragraph{Finite-Key Pigeonhole Capacity, $4$-Gram Deduplication, and Rewrite Channels.}
Three operational boundaries govern detector validity and adversarial robustness. First, under a truly finite $b$-bit discrete secret key $K$ reused across unlimited traffic without computational pseudorandom function (PRF) assumptions, total lifetime mutual information across all emitted tokens $Y_{1:T}$ obeys the Shannon pigeonhole ceiling $I(K;Y_{1:T})\le H(K)\le b\log 2$\,nats regardless of policy entropy (Table~\ref{tab:regimes}, Proposition~\ref{prop:sequence}); production deployments therefore rely on cryptographic PRFs keyed by local context windows. Second, prompt-free $4$-gram deduplication discards repeated $n$-grams within a completion so boilerplate loops cannot inflate false positives, meaning effective sample size is governed by unique $4$-grams $|\mathcal{U}_n|\le n$. Third, while operating on the entropy frontier substantially raises survival under $10\%$--$30\%$ token substitutions, deletions, and insertions (Tables~\ref{tab:decode}--\ref{tab:fdpo}, Table~\ref{tab:edit-sweep-8b-32b}), full semantic rewriting by an independent unwatermarked LLM destroys local $4$-gram context seeds at any token entropy—a fundamental channel limit formalized as Open Problem~\ref{prob:paraphrase}.

\paragraph{Practitioner Deployment Playbook.}
Synthesizing our theoretical and $0.5\text{B}$--$32.8\text{B}$ systems results yields a direct three-step decision protocol for model providers:
\begin{enumerate}[leftmargin=1.5em, itemsep=2.5pt, topsep=3pt]
\item \textbf{Audit before intervening (GPU Gap Profiler):} Run Algorithm~\ref{alg:audit} (Step~1) on $1{,}000$--$2{,}000$ representative production token contexts at $+\Delta B=0.06$\,nats/tok. If $\Gcpl>\Gpol$ (typical only for shallow $M\le 4$ tournaments), increase inner coupling depth to $M=30$ first; once $\Gpol$ exceeds $70\%$ (universal across $1\text{B}$--$32.8\text{B}$ post-trained models under $30$-layer \texttt{SynthID-Text}), intervene on the outer policy.
\item \textbf{Default to single-checkpoint \emph{Frontier-DPO} (or online \emph{Frontier-RLVR}) when training is available:} Precompute $\log\pitilde$ once during reference caching and merge weights into one standard checkpoint ($98.7\%$--$99.0\%$ native serving throughput at $7.6\text{B}$--$32.8\text{B}$, compatible out of the box with vLLM/SGLang paged KV caches). Use conservative $\theta=0.65$ when near-zero KL drift ($\Bb\le 0.015$) is required, or co-scaled $\theta=0.55$ when maximizing $16$--$32$ token detection power while preserving reasoning ($84\%$--$95\%$ \texttt{GSM8K}); for live verifiable-reward pipelines, substitute the nonnegative $k_3$ penalty of Proposition~\ref{prop:rlvr}.
\item \textbf{Deploy GPU \emph{Bellman-Frontier} on frozen checkpoints with SFT-proximate bases:} When weights are frozen and an SFT or reference checkpoint is co-hosted (or loaded as a lightweight base+LoRA pair, as in \texttt{OLMo-2} and \texttt{Qwen2.5}), run TorchScript \emph{Bellman-Frontier} at $+\Delta B\in[0.04,0.08]$\,nats/tok ($3.61\,\mu\text{s}$/ctx dual overhead, zero RM calls). Avoid pairing a heavily post-trained instruct checkpoint directly against an unaligned raw pretraining base with large divergence ($\Bb>0.7$, e.g., raw \texttt{Llama-3.1-8B}), where fine-tuning via QLoRA \emph{Frontier-DPO} is strictly preferable.
\end{enumerate}

\section{Conclusion}
\label{sec:conclusion}

Distortion-free language-model watermarks are fundamentally bounded by next-token Shannon entropy, turning post-training entropy collapse into the primary bottleneck for short-text provenance verification at scale. By stripping post-training and inference-time alignment rules down to the two-scalar tempered Gibbs quotient $q_{\theta,\mu}(y\mid x)\propto p_x(y)^\theta e^{\mu r(x,y)}$, we showed that most post-training watermark capacity loss is not an unavoidable cost of high reward or accurate reasoning, but an artifact of $\theta=1$ KL regularization locking in pretraining frequency skew across equally good phrasing continuations. Strong convex duality collapses the multi-context entropy frontier to two global scalars, revealing an infinite-slope $\Theta(\sqrt{B-\Bmin(R)})$ initial capacity surge, an exact Fano action-multiplicity ceiling that keeps unique-answer arithmetic and syntax tokens sharp, and an additive diagnostic separating outer policy gaps from inner sampler coupling gaps.

Lifting this geometry to variable-length autoregressive generation via locally normalized Markov tempering ($\pitilde$) and implicit Bellman token advantages ($\widehat A_t$) yields two practical, zero-RM production mechanisms: single-checkpoint \emph{Frontier-DPO} (and online \emph{Frontier-RLVR}), which cancels sequence partition functions and serves at $98.7\%$--$99.0\%$ of unwatermarked native speed on $7.6\text{B}$--$32.8\text{B}$ models, and training-free GPU \emph{Bellman-Frontier} decoding ($3.61\,\mu\text{s}$/context, $738.5\times$ faster than CPU solvers). Across nine open-weight checkpoint pairs from $0.5\text{B}$ to $32.8\text{B}$ and $14{,}000$ audited contexts, outer policy sharpening accounts for $70.6\%$--$81.7\%$ of $30$-layer \texttt{SynthID-Text} loss, while operating on the contextual entropy frontier more than doubles $16$--$32$ token detection power and sustains $84.0\%$--$95.0\%$ \texttt{GSM8K} accuracy—demonstrating that high-utility post-training and native-speed statistical provenance can be achieved simultaneously within a single standard checkpoint.

\label{end-of-main}

\vspace{1.2em}
\bibliography{refs}

\clearpage
\appendix
\addtocontents{toc}{\protect\begin{appendixtocblock}}
\section*{Appendix}
The appendix is organized in reader-first order from foundational intuition and proofs to complete production GPU algorithms, multi-scale $0.5\text{B}$--$32.8\text{B}$ empirical matrices, extended related work, and formalized open problems. Table~\ref{tab:app-roadmap} provides a quick reader's guide across Appendices~\ref{app:notation}--\ref{app:future-work}, followed by our consolidated Reproducibility, Compute, and Governance Statement.

\begin{table}[!htbp]
\caption{Reader's guide to the appendix.}
\label{tab:app-roadmap}
\centering
\scriptsize
\renewcommand{\arraystretch}{1.04}
\setlength{\tabcolsep}{4.2pt}
\begin{tabular}{>{\raggedright\arraybackslash}p{1.75cm}>{\raggedright\arraybackslash}p{4.15cm}>{\raggedright\arraybackslash}p{7.3cm}}
\toprule
Section & Topic & Contents \\
\midrule
Appendix~\ref{app:notation} & Notation, Table~\ref{tab:quotient} Taxonomy \& Walkthrough & Symbol reference (Table~\ref{tab:notation}), proof-dependency DAG (Figure~\ref{fig:proof-dag}), prior-art comparison (Table~\ref{tab:novelty}), detailed derivation of all seven Table~\ref{tab:quotient} mechanisms (Section~\ref{app:table1-taxonomy}), verification regimes (Table~\ref{tab:regimes}), and three-action walkthrough (Section~\ref{app:example}). \\
Appendix~\ref{app:proofs} & Main Mathematical Proofs & Complete proofs in main-text order: Lemma~\ref{lem:ceiling}, Theorem~\ref{thm:frontier}(i)--(iv), Theorem~\ref{thm:lift} (incl.\ R\'enyi baseline), Theorem~\ref{thm:margin}(i)--(ii), and Theorems~\ref{thm:dual-complexity}--\ref{thm:tournament-rate} (dual complexity \& $((2+\sqrt{3})/4)^M$ contraction). \\
Appendix~\ref{app:additional} & Online RLVR Lift \& Extra Theory & Unbiased nonnegative RLVR/GRPO $k_3$ penalty (Proposition~\ref{prop:rlvr}), multi-context endogenous allocation, autoregressive chain rule, top-$K$ masks, sample-size bounds, and reward-error sandwiches. \\
Appendix~\ref{app:expdetails} & Production Algorithms \& Systems & Self-contained production Algorithms~\ref{alg:gpu-dual-full}--\ref{alg:bellman-synthid-full}, TorchScript GPU solver scaling \& edit survival (Figure~\ref{fig:app-solver-edits}, Table~\ref{tab:jit-vs-eager}), $0.5\text{B}$--$32.8\text{B}$ single-L4 VRAM engineering (Table~\ref{tab:scale-engineering}), and supporting baseline protocols. \\
Appendix~\ref{app:results} & Multi-Scale Empirical Matrices & $1\text{B}$--$32.8\text{B}$ entropy collapse \& sampler-depth crossover (Figure~\ref{fig:app-scale-crossover}, Table~\ref{tab:full-7model-profiler}), $7.6\text{B}$/$32.8\text{B}$ CIs (Table~\ref{tab:full-7b-32b-ci}), on-policy $7.6\text{B}$ \& $\theta$-operating-mode sweeps (Tables~\ref{tab:onpolicy-7b}--\ref{tab:theta-sensitivity-15b}), $0\%$--$30\%$ edits (Table~\ref{tab:edit-sweep-8b-32b}), numerical checks, and external-RM diagnostics. \\
Appendix~\ref{app:additional-related} & Additional Related Work & Algebraic comparison with $f$-DPO/IPO \& RLVR entropy collapse, low-entropy/forensic \& public-key couplings, proxy-tuning \& serving kernels, weight-distilled \& semantic defenses, and agentic trajectory \& cross-modal provenance (Table~\ref{tab:related-axes}). \\
Appendix~\ref{app:future-work} & Future Work \& Open Problems & Six formally posed open problems (Open Problems~\ref{prob:speculative}--\ref{prob:multimodal}): keyed speculative decoding, causal Bellman RLVR exploration, minimax paraphrase capacity, fixed-$n$ R\'enyi frontiers, multi-tenant radioactivity, and multimodal CVaR tempering. \\
\bottomrule
\end{tabular}
\end{table}

{\small\subsection*{Reproducibility, Compute Footprint, and Governance Statement}
\label{app:reproducibility}
\label{app:compute}
\label{app:ai-tools}

\textbf{Proofs and Code Reproducibility.} Complete formal statements and proofs of Lemma~\ref{lem:ceiling} and Theorems~\ref{thm:frontier}--\ref{thm:tournament-rate} appear in Appendices~\ref{app:proofs}--\ref{app:additional}, with double-precision numerical verification in Section~\ref{app:numaudit}. Self-contained production pseudocode for our compiled GPU dual solver, single-checkpoint \emph{Frontier-DPO}, and prompt-free $4$-gram \texttt{SynthID-Text} / \texttt{Gumbel-max} serving and verification appears in Section~\ref{app:full-algorithms} (Algorithms~\ref{alg:gpu-dual-full}--\ref{alg:bellman-synthid-full}). All nine public $0.5\text{B}$--$32.8\text{B}$ checkpoint pairs (\texttt{OLMo-2-1B/7B/32B}, \texttt{Qwen2.5-0.5B/1.5B/7B/32B}, \texttt{Meta-Llama-3.1-8B}, and \texttt{Gemma-2-27B}), frozen external judges (\texttt{Skywork-Reward-V2-Qwen3-0.6B} and \texttt{DeBERTa-v3-large-v2}), and public datasets (\texttt{HH-RLHF}, \texttt{UltraFeedback}, and \texttt{GSM8K}) are specified with exact seeds and tolerances in Appendix~\ref{app:expdetails}, with verification and GPU scripts included in the supplementary material.

\textbf{Compute Footprint.} Multi-scale $0.5\text{B}$--$32.8\text{B}$ fleet audits ($14{,}000$ visited contexts), TorchScript GPU solver microbenchmarks, KV-cached serving rooflines ($1.5\text{B}$--$32.8\text{B}$), \emph{Frontier-DPO} QLoRA post-training, and \texttt{GSM8K} / edit-attack evaluations ran on single NVIDIA L4 ($22.03$\,GiB VRAM) and T4 GPUs ($\approx 6.9$ GPU-hours total). Supporting candidate-set audits, matched-budget likelihood-ratio tests, and external-RM ablation baselines used $9.1$ V100/A100 GPU-hours and $12.8$ CPU-hours on $4$-core nodes.

\textbf{Use of AI-Assisted Tools.} AI-assisted research and coding tools were used for manuscript restructuring and prose polishing, formulating algorithmic and theoretical extensions, implementing GPU solver and multi-scale experimental pipelines, and drafting the conceptual whiteboard schematic in Figure~\ref{fig:arch-sketchnote} (with exact frontier geometry and all data plots generated and verified programmatically from exact formulas and execution logs). All mathematical proofs, code implementations, citations, and reported empirical results were audited and verified for correctness, and the authors take full responsibility for the contents of this work.
}

\clearpage
\renewcommand{\topfraction}{0.94}
\renewcommand{\bottomfraction}{0.88}
\renewcommand{\textfraction}{0.05}
\renewcommand{\floatpagefraction}{0.85}
\setcounter{topnumber}{4}
\setcounter{bottomnumber}{3}
\setcounter{totalnumber}{6}
\setlength{\floatsep}{9pt plus 2pt minus 2pt}
\setlength{\textfloatsep}{11pt plus 2pt minus 3pt}
\setlength{\intextsep}{9pt plus 2pt minus 2pt}

\section{Notation, Policy-Quotient Taxonomy, and Worked Walkthrough}
\label{app:notation}

\subsection[Notation Summary, Proof DAG, and Prior-Art Comparison]{Notation Summary, Proof-Dependency DAG, and Prior-Art Comparison}
\label{app:notation-tables}

Table~\ref{tab:notation} collects the master notation used across our contextual frontier theory, distortion-free couplings, and autoregressive production lifts. All logarithms are natural and all information quantities are measured in nats. Throughout the appendix, $\simplex=\prod_{x\in\X}\simplex(\V_x)$ denotes the product simplex of contextual policies, and for any policy $q$ and full-support base $b$ we write $\bar D(q\|b)=\sum_{x\in\X} d(x)\KL{q_x}{b_x}$, so that $\Bb(q)=\bar D(q\|p)$. Figure~\ref{fig:proof-dag} maps the complete logical dependency DAG across all definitions, preliminary variational lemmas, main theorems, supplementary propositions, and production GPU algorithms, and Table~\ref{tab:novelty} contrasts each theoretical and systems result against its closest prior counterpart.

\begin{figure}[!ht]
\centering
\vspace{-1pt}
\resizebox{\textwidth}{!}{%
\begin{tikzpicture}[
  x=1cm, y=1cm,
  >=Stealth,
  dagnode/.style={
    rounded corners=4.0pt,
    line width=0.70pt,
    inner xsep=5.2pt,
    inner ysep=3.8pt,
    align=left,
    font=\fontsize{7.8}{9.3}\selectfont
  },
  defbox/.style={dagnode, fill=ImpDefBg, draw=ImpIndigo!55},
  lembox/.style={dagnode, fill=ImpLemBg, draw=ImpTeal!55},
  thmbox/.style={dagnode, fill=ImpThmBg, draw=ImpPetrol!65},
  algbox/.style={dagnode, fill=ImpRemBg, draw=ImpAmber!60},
  dagedge/.style={->, line width=0.80pt, draw=ImpMuted!85, shorten >=1.5pt, shorten <=1.5pt},
  coreedge/.style={->, line width=1.08pt, draw=ImpPetrol, shorten >=1.5pt, shorten <=1.5pt},
  stagelbl/.style={font=\sffamily\fontsize{7.4}{8.8}\selectfont\bfseries, text=ImpMuted}
]

\filldraw[rounded corners=3.5pt, fill=ImpCoverBg, draw=ImpRule, line width=0.55pt] (0.08, 7.36) rectangle (17.12, 7.90);
\node[font=\sffamily\fontsize{7.4}{8.8}\selectfont\bfseries, text=ImpDisplay, anchor=west] at (0.30, 7.63) {Legend:};
\node[rounded corners=2.4pt, fill=ImpDefBg, draw=ImpIndigo!55, line width=0.55pt, inner xsep=4.8pt, inner ysep=1.7pt, font=\sffamily\fontsize{7.2}{8.6}\selectfont\bfseries, text=ImpIndigo] at (2.25, 7.63) {Definitions};
\node[rounded corners=2.4pt, fill=ImpLemBg, draw=ImpTeal!55, line width=0.55pt, inner xsep=4.8pt, inner ysep=1.7pt, font=\sffamily\fontsize{7.2}{8.6}\selectfont\bfseries, text=ImpTeal] at (4.65, 7.63) {Lemmas \& Props.};
\node[rounded corners=2.4pt, fill=ImpThmBg, draw=ImpPetrol!65, line width=0.55pt, inner xsep=4.8pt, inner ysep=1.7pt, font=\sffamily\fontsize{7.2}{8.6}\selectfont\bfseries, text=ImpPetrol] at (7.22, 7.63) {Main Theorems};
\node[rounded corners=2.4pt, fill=ImpRemBg, draw=ImpAmber!60, line width=0.55pt, inner xsep=4.8pt, inner ysep=1.7pt, font=\sffamily\fontsize{7.2}{8.6}\selectfont\bfseries, text=ImpAmber] at (9.98, 7.63) {Algorithms \& Limits};
\draw[coreedge] (11.72, 7.63) -- (12.35, 7.63);
\node[font=\sffamily\fontsize{7.1}{8.5}\selectfont\bfseries, text=ImpPetrol, anchor=west] at (12.38, 7.63) {Core Spine};
\draw[dagedge] (14.22, 7.63) -- (14.85, 7.63);
\node[font=\sffamily\fontsize{7.1}{8.5}\selectfont, text=ImpMuted, anchor=west] at (14.88, 7.63) {Supporting Proof};

\node[stagelbl] at (1.90, 7.00) {STAGE I: PRIMITIVES};
\node[stagelbl] at (6.35, 7.00) {STAGE II: FRONTIER CORE};
\node[stagelbl] at (10.85, 7.00) {STAGE III: RATES \& LIFT};
\node[stagelbl] at (15.30, 7.00) {STAGE IV: SYSTEMS \& LIMITS};

\node[defbox, text width=3.45cm] (defwm) at (1.90, 5.95) {%
  {\sffamily\bfseries\color{ImpIndigo}Def.~\ref{def:watermark}} {\color{ImpMuted}(Sec.~\ref{sec:formulation})}\\[1.5pt]
  Distortion-free coupling $\kappa$ \& keyed evidence $W(\kappa)$};

\node[defbox, text width=3.45cm] (defquot) at (1.90, 4.22) {%
  {\sffamily\bfseries\color{ImpIndigo}Defs.~\ref{def:quotient} \& \ref{def:frontier}}\\[1.5pt]
  Quotient $q_{\theta,\mu}\propto p_x^\theta e^{\mu r}$, frontier $\Hs$ \& gaps $(\Gpol,\Gcpl)$};

\node[lembox, text width=3.45cm] (lemprelim) at (1.90, 2.10) {%
  {\sffamily\bfseries\color{ImpTeal}Lems.~\ref{lem:gvp}--\ref{lem:iproj}} {\color{ImpMuted}(App.~\ref{app:prelim})}\\[1.5pt]
  Gibbs variational principle, tilt \& info-projection $(q_R,\qme_R)$};

\node[lembox, text width=3.55cm] (lemceil) at (6.35, 5.95) {%
  {\sffamily\bfseries\color{ImpTeal}Lemma~\ref{lem:ceiling}} {\color{ImpMuted}(App.~\ref{app:proof-ceiling})}\\[1.5pt]
  Ceiling $W(\kappa)\le\Hb(q)$ \& $M$-layer tournament unbiasedness};

\node[thmbox, text width=3.55cm, line width=1.0pt] (thmfront) at (6.35, 4.22) {%
  {\sffamily\bfseries\color{ImpPetrol}Theorem~\ref{thm:frontier} \& Cor.~\ref{cor:weighted}}\\[1.5pt]
  Two-scalar dual $\Psi(u,v)$, $\Theta(\sqrt{B-\Bmin})$ surge \& gap split};

\node[defbox, text width=3.55cm] (defmarkov) at (6.35, 2.50) {%
  {\sffamily\bfseries\color{ImpIndigo}Def.~\ref{def:markov-ref}} {\color{ImpMuted}(Sec.~\ref{sec:production-lift})}\\[1.5pt]
  Step-normalized Markov prior $\pitilde$ \& advantage $\widehat A_t$};

\node[thmbox, text width=3.55cm] (thmmargin) at (6.35, 0.84) {%
  {\sffamily\bfseries\color{ImpPetrol}Theorem~\ref{thm:margin}} {\color{ImpMuted}(App.~\ref{app:proof-margin})}\\[1.5pt]
  Covariance phase law $\dot\Hb_\lambda$ \& Fano ceiling $\log m_\tau$};

\node[thmbox, text width=3.62cm] (thmtour) at (10.85, 5.95) {%
  {\sffamily\bfseries\color{ImpPetrol}Theorem~\ref{thm:tournament-rate}} {\color{ImpMuted}(+\,Def.~\ref{def:app-tournament})}\\[1.5pt]
  Tight $((2+\sqrt{3})/4)^M$ coupling contraction \& crossover $M^\star$};

\node[thmbox, text width=3.62cm] (thmdual) at (10.85, 4.22) {%
  {\sffamily\bfseries\color{ImpPetrol}Theorem~\ref{thm:dual-complexity}} {\color{ImpMuted}(+\,Def.~\ref{def:app-dual-conditioning})}\\[1.5pt]
  $2\times 2$ Gram $\nabla^2\Psi\succ 0$, $O(|\X|K)$ Newton \& TV certificate};

\node[thmbox, text width=3.62cm] (thmlift) at (10.85, 2.50) {%
  {\sffamily\bfseries\color{ImpPetrol}Theorem~\ref{thm:lift}} {\color{ImpMuted}(App.~\ref{app:proof-lift})}\\[1.5pt]
  Unit tree mass $\sum_y\pitilde=1$, \emph{F-DPO} \& \emph{Bellman-Frontier}};

\node[lembox, text width=3.62cm] (propseq) at (10.85, 0.84) {%
  {\sffamily\bfseries\color{ImpTeal}Props.~\ref{prop:sequence} \& \ref{prop:samplesize}} {\color{ImpMuted}(App.~\ref{app:sequence}, \ref{app:samplesize})}\\[1.5pt]
  Chain rule, key capacity \& minimax length $n=\Omega(1/\Hb)$};

\node[algbox, text width=3.45cm] (alggpu) at (15.30, 5.95) {%
  {\sffamily\bfseries\color{ImpAmber}Algs.~\ref{alg:audit}, \ref{alg:gpu-dual-full} \& \ref{alg:bellman-synthid-full}}\\[1.5pt]
  Compiled GPU \textsc{DualSolve} ($3.6\,\mu$s), profiler \& \texttt{SynthID}};

\node[lembox, text width=3.45cm] (propsand) at (15.30, 4.22) {%
  {\sffamily\bfseries\color{ImpTeal}Prop.~\ref{prop:sandwich}} {\color{ImpMuted}(App.~\ref{app:sandwich})}\\[1.5pt]
  Proxy-reward sandwich \& certified gain radius $\epsilon_{\mathrm{cert}}>0$};

\node[algbox, text width=3.45cm] (algfdpo) at (15.30, 2.50) {%
  {\sffamily\bfseries\color{ImpAmber}Alg.~\ref{alg:fdpo-full}} \& {\sffamily\bfseries\color{ImpTeal}Prop.~\ref{prop:rlvr}}\\[1.5pt]
  Single-checkpoint \emph{Frontier-DPO} \& online RLVR $k_3$};

\node[algbox, text width=3.45cm] (secbounds) at (15.30, 0.84) {%
  {\sffamily\bfseries\color{ImpAmber}Sec.~\ref{sec:discussion} Boundaries}\\[1.5pt]
  Deterministic $j{=}1$ floor, $b$-bit limit \& deployment guide};

\draw[dagedge] (defwm.east) -- (lemceil.west);
\draw[coreedge] (defquot.east) -- (thmfront.west);
\draw[coreedge] ([yshift=5pt]lemprelim.east) -- ([yshift=-8pt]thmfront.west);
\draw[dagedge] ([yshift=-5pt]lemprelim.east) -- (thmmargin.west);

\draw[coreedge] (lemceil.south) -- (thmfront.north);

\draw[dagedge] (lemceil.east) -- (thmtour.west);
\draw[coreedge] ([yshift=8pt]thmfront.east) -- ([yshift=-8pt]thmtour.west);
\draw[coreedge] (thmfront.east) -- (thmdual.west);
\draw[coreedge] ([yshift=-8pt]thmfront.east) -- ([yshift=8pt]thmlift.west);
\draw[dagedge] (defmarkov.east) -- (thmlift.west);
\draw[dagedge] (thmmargin.east) -- (propseq.west);

\draw[dagedge] (thmtour.east) -- (alggpu.west);
\draw[coreedge] ([yshift=8pt]thmdual.east) -- ([yshift=-8pt]alggpu.west);
\draw[dagedge] (thmdual.east) -- (propsand.west);
\draw[coreedge] (thmlift.east) -- (algfdpo.west);
\draw[dagedge] (propseq.east) -- (secbounds.west);

\end{tikzpicture}%
}
\caption{\textbf{Logical dependency DAG of theoretical results and production realizations.} Directed edges trace proof and compilation dependencies across four left-to-right stages: foundational definitions and variational lemmas (Stage~I), the distortion-free ceiling and two-scalar entropy frontier (Stage~II), dual Newton complexity, $((2+\sqrt{3})/4)^M$ tournament contraction, and the step-normalized Markov lift (Stage~III), and compiled GPU algorithms, proxy-reward robustness, and physical boundaries (Stage~IV).}
\label{fig:proof-dag}
\end{figure}
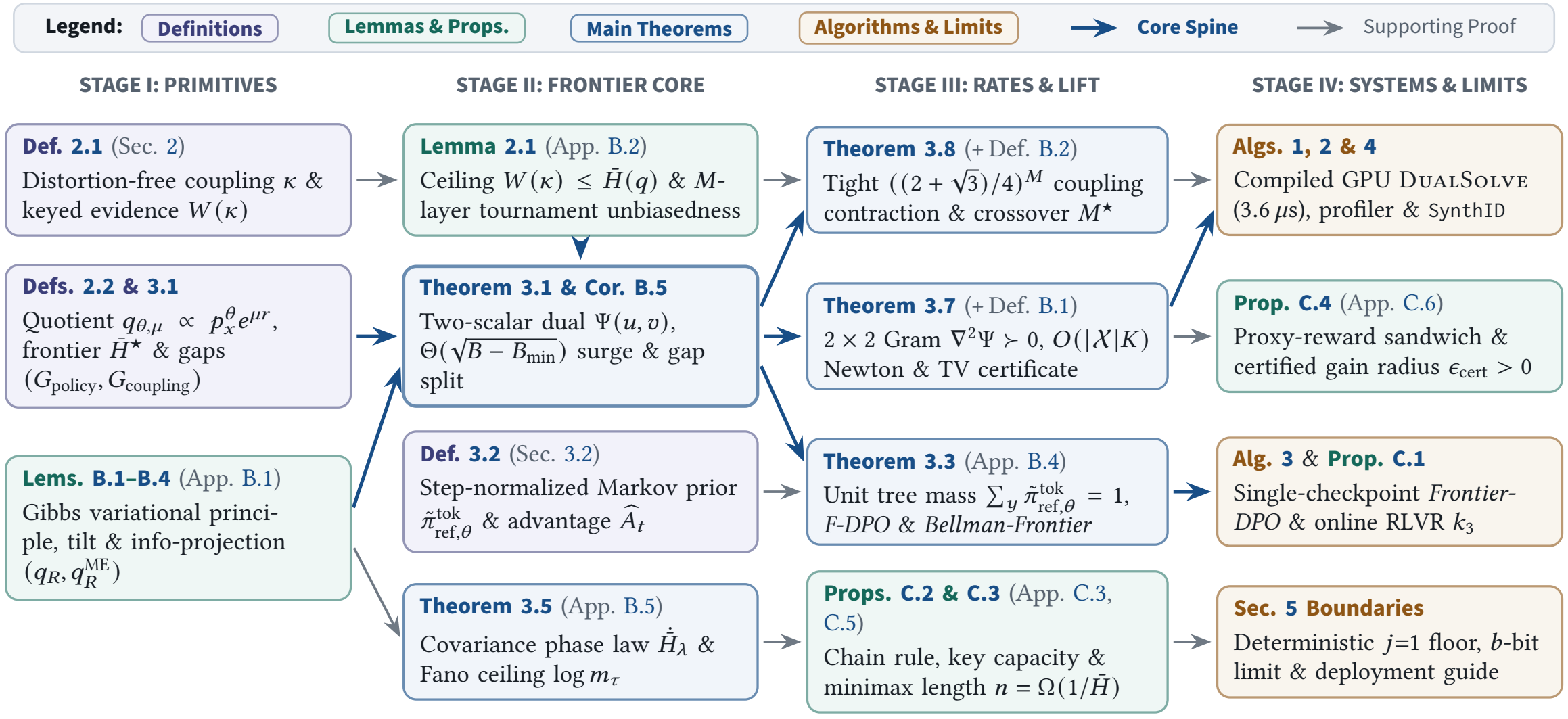

\vspace{-4pt}
\paragraph{Four-Stage Proof Architecture (Figure~\ref{fig:proof-dag}).}
All claims flow left-to-right without circular dependencies:
\begin{itemize}[leftmargin=1.1em, itemsep=1.0pt, topsep=2pt]
\item \textbf{Stage~I (Variational \& Coupling Primitives):} Definition~\ref{def:watermark} formalizes distortion-free kernels $\E_\Xi[\kappa]=q$ and evidence $W(\kappa)$, Definitions~\ref{def:quotient}--\ref{def:frontier} define $q_{\theta,\mu}$ and $(R,B,\Hs)$, and Lemmas~\ref{lem:gvp}--\ref{lem:iproj} prove the Gibbs KL identity and boundary projections $(q_R,\qme_R)$.
\item \textbf{Stage~II (Ceiling, Frontier Core \& Multiplicity Law):} Lemma~\ref{lem:ceiling} ($W(\kappa)\le\Hb(q)$ and $M$-layer tournament unbiasedness) feeds our central hub Theorem~\ref{thm:frontier} (two-scalar dual $\Psi(u,v)$, $\Theta(\sqrt{B-\Bmin(R)})$ surge, and gap split $\Gpol+\Gcpl$), while differentiating the $\theta{=}1$ path yields the covariance phase law and Fano ceiling $\log m_\tau$ (Theorem~\ref{thm:margin}).
\item \textbf{Stage~III (Contraction, Dual Complexity \& Markov Lift):} Theorem~\ref{thm:frontier} branches into tight $((2{+}\sqrt{3})/4)^M$ tournament contraction and crossover $M^\star$ (Theorem~\ref{thm:tournament-rate}), $2\times 2$ Gram convexity and $O(|\X|K)$ Cram\'er--Newton TV certificates (Theorem~\ref{thm:dual-complexity}), and the tree-normalized Markov lift $\pitilde$ (Definition~\ref{def:markov-ref}, Theorem~\ref{thm:lift}), paired with chain-rule and sample bounds (Propositions~\ref{prop:sequence}--\ref{prop:samplesize}).
\item \textbf{Stage~IV (GPU Stack, Proxy Robustness \& Boundaries):} Theorems~\ref{thm:dual-complexity}--\ref{thm:tournament-rate} compile into our $3.6\,\mu\text{s}$ GPU \textsc{DualSolve} kernel, profiler, $4$-gram \texttt{SynthID-Text} decoder (Algorithms~\ref{alg:audit}, \ref{alg:gpu-dual-full}, \ref{alg:bellman-synthid-full}), and certified proxy radius $\epsilon_{\mathrm{cert}}>0$ (Proposition~\ref{prop:sandwich}); Theorem~\ref{thm:lift} yields single-checkpoint \emph{Frontier-DPO} (Algorithm~\ref{alg:fdpo-full}) and online RLVR $k_3$ (Proposition~\ref{prop:rlvr}); and Section~\ref{sec:discussion} establishes the $j{=}1$ and $b$-bit limits.
\end{itemize}

\begin{table}[!htbp]
\caption{Master summary of notation across contextual frontier theory, couplings, and autoregressive production lifts.}
\label{tab:notation}
\centering
\scriptsize
\renewcommand{\arraystretch}{1.13}
\setlength{\tabcolsep}{4pt}
\begin{tabular}{>{\raggedright\arraybackslash}p{2.95cm}>{\raggedright\arraybackslash}p{8.45cm}>{\raggedleft\arraybackslash}p{2.00cm}}
\toprule
Symbol & Meaning & Where defined \\
\midrule
\rowcolor{ImpCoverBg}\multicolumn{3}{l}{{\sffamily\bfseries\color{ImpPetrol}I.\ Contextual Decision Space \& Information Coordinates}} \\
$\X,\ d(x)$ & Finite prompt/context set and strictly positive context weights ($\sum_{x\in\X}d(x)=1$) & Sec.~\ref{sec:formulation} \\
$\V_x,\ N_x,\ K$ & Candidate action set at context $x$ ($N_x=|\V_x|\ge 2$) and active top-$K$ decoding slice & Secs.~\ref{sec:formulation}, \ref{sec:production-lift} \\
$\simplex,\ p_x,\ q_x$ & Product policy simplex $\prod_{x\in\X}\simplex(\V_x)$, full-support base law $p_x$, and generation policy $q_x$ & Sec.~\ref{sec:formulation}, App.~\ref{app:notation} \\
$r(x,y),\ \rmax$ & Contextual reward or advantage score and achievable ceiling $\sum_{x\in\X}d(x)\max_{y\in\V_x}r(x,y)$ & Sec.~\ref{sec:formulation} \\
$\KL{q}{p},\ \|q-p\|_{\mathrm{TV}}$ & KL divergence $\sum_y q(y)\log(q(y)/p(y))$ (in nats) and total variation $\frac{1}{2}\sum_y|q(y)-p(y)|$ & Secs.~\ref{sec:formulation}, \ref{sec:complexity} \\
$\Rb(q),\ \Bb(q),\ \Hb(q)$ & Context-averaged expected reward, reference KL $\bar D(q\|p)$, and Shannon entropy & Eq.~\eqref{eq:coords} \\
\midrule
\rowcolor{ImpCoverBg}\multicolumn{3}{l}{{\sffamily\bfseries\color{ImpPetrol}II.\ Two-Scalar Quotient, Frontier Duality \& Action Multiplicity}} \\
$q_{\theta,\mu},\ Z_{\theta,\mu}(x)$ & Two-scalar tempered Gibbs quotient $\propto p_x^{\theta}e^{\mu r(x,\cdot)}$ and per-context partition function & Def.~\ref{def:quotient}, \eqref{eq:tempered} \\
$\mathcal{F}(R,B),\ \Hs(R,B)$ & $(R,B)$-feasible policy set and contextual entropy frontier $\sup_{q\in\mathcal{F}(R,B)}\Hb(q)$ & Def.~\ref{def:frontier}, \eqref{eq:frontier} \\
$q_\lambda,\ \lambda_R,\ q_R,\ \Bmin(R)$ & Standard $\theta{=}1$ path $q_{1,\lambda}$, edge multiplier, edge policy, and minimum feasible KL & Thm.~\ref{thm:frontier} \\
$\Hedge,\ \eta_R,\ \qme_R,\ \Bsat(R)$ & Edge entropy $\Hb(q_R)$, saturation multiplier, uniform-base max-entropy law $q_{0,\eta_R}$, and KL & Thm.~\ref{thm:frontier} \\
$(u,v),\ \Phi(u,v),\ \Psi(u,v)$ & Global reward/KL shadow prices, weighted log-partition, and two-scalar convex dual & Thm.~\ref{thm:frontier}, \eqref{eq:dual} \\
$w_{u,x},\ \mathcal{B}_0,\ \kappa_\Psi$ & Residual score $\log p_x-u\,r(x,\cdot)$, compact sublevel set, and condition ratio $L_{\mathcal{B}_0}/m_{\mathcal{B}_0}$ & Thm.~\ref{thm:dual-complexity}, Def.~\ref{def:app-dual-conditioning} \\
$j_x,\ g_x,\ s_x$ & Exact optimal-action multiplicity $|\arg\max r(x,\cdot)|$, reward gap $r^\star_x{-}r^{(2)}_x$, and shortfall & Thms.~\ref{thm:frontier}, \ref{thm:margin} \\
$A_{\tau,x},\ m_{\tau,x}$ & $\tau$-near-optimal action set $\{y\in\V_x:r(x,y)>r^\star_x-\tau\}$ and multiplicity $|A_{\tau,x}|$ & Thm.~\ref{thm:margin} \\
$h(\delta),\ F_{m,N}(\delta)$ & Binary Shannon entropy and Fano near-optimal grouping ceiling profile & Thm.~\ref{thm:margin} \\
$\hat r,\ \epsilon,\ \epsilon_{\mathrm{cert}}$ & Proxy reward, uniform error radius $\|r-\hat r\|_\infty\le\epsilon$, and certified entropy-gain radius & Prop.~\ref{prop:sandwich} \\
\midrule
\rowcolor{ImpCoverBg}\multicolumn{3}{l}{{\sffamily\bfseries\color{ImpPetrol}III.\ Distortion-Free Couplings, Iterated Tournaments \& Verification}} \\
$\Xi,\ \nu,\ \kappa$ & Watermark key space/draw, key law, and distortion-free coupling kernel ($\E_\Xi[\kappa]=q$) & Def.~\ref{def:watermark} \\
$P_1,\ P_0,\ W(\kappa)$ & Watermarked joint law, wrong-key null $\nu\otimes q$, and per-draw KL evidence $\KL{P_1}{P_0}$ & Def.~\ref{def:watermark}, Lem.~\ref{lem:ceiling} \\
$\Gpol(q),\ \Gcpl(\kappa)$ & Outer policy gap $\Hs(R,B)-\Hb(q)$ and inner coupling gap $\Hb(q)-W(\kappa)$ & Def.~\ref{def:frontier}, Thm.~\ref{thm:frontier} \\
$q_x^{(m)},\ g_m(y),\ e_y$ & $m$-layer tournament state $q^{(m-1)}(1{+}g_m{-}\langle q^{(m-1)},g_m\rangle)$, coin score, and basis vertex & Thm.~\ref{thm:tournament-rate}, \eqref{eq:tour-update} \\
$B_{\mathrm{pair}}(q),\ \rho_{\mathrm{tour}},\ M^\star$ & Pairwise Bhattacharyya impurity $\frac{1}{2}\sum_{y\ne z}\sqrt{q(y)q(z)}$, rate $\frac{2+\sqrt{3}}{4}$, and depth crossover & Thm.~\ref{thm:tournament-rate}, \eqref{eq:tour-rate} \\
$\mathsf{sk},\ \mathcal{U}_n,\ \alpha$ & Master secret PRF key, deduplicated $4$-gram window of length $n$, and Type-I FPR level & Sec.~\ref{sec:exp}, Alg.~\ref{alg:bellman-synthid-full} \\
$K,\ P_{\mathrm{ref}},\ \bar Q$ & Reusable discrete key $K$, unwatermarked reference law, and key-averaged sequence marginal & Tab.~\ref{tab:regimes}, Prop.~\ref{prop:sequence} \\
\midrule
\rowcolor{ImpCoverBg}\multicolumn{3}{l}{{\sffamily\bfseries\color{ImpPetrol}IV.\ Autoregressive Production Lift, Single-Checkpoint DPO \& Online RLVR}} \\
$\piref,\ \pialn,\ h_t$ & Frozen reference LM, post-trained aligned LM, and autoregressive prefix $h_t=(x,y_{<t})$ & Sec.~\ref{sec:production-lift} \\
$\pitilde,\ z_{\theta,t}(h_t)$ & Step-normalized tempered Markov prior $\piref(\cdot\mid h_t)^\theta/z_{\theta,t}(h_t)$ and local partition & Def.~\ref{def:markov-ref}, \eqref{eq:markov-ref} \\
$\beta,\ \mathcal{L}_{\mathrm{F\text{-}DPO}},\ \Hb_K$ & Preference KL scale, partition-canceling \emph{Frontier-DPO} objective, and top-$K$ slice entropy & Thm.~\ref{thm:lift}, \eqref{eq:fdpo} \\
$\ell_{\mathrm{ref},t},\ \ell_{\mathrm{align},t},\ \widehat A_t$ & Reference/aligned logits and implicit token Bellman advantage $\widehat A_t=\ell_{\mathrm{align},t}-\ell_{\mathrm{ref},t}$ & Sec.~\ref{sec:production-lift}, Alg.~\ref{alg:audit} \\
$H_\theta^{\mathrm{R\acute{e}nyi}},\ \varepsilon_{\mathrm{reg}}$ & Sequence R\'enyi-$1/\theta$ penalty baseline and $2\times 2$ Cram\'er--Newton diagonal damping & Thm.~\ref{thm:lift}, Alg.~\ref{alg:audit} \\
$\tilde\rho_t(v),\ \psi(\tilde\rho_t)$ & Tempered importance ratio $\pitilde/\pi_\phi$ and unbiased nonnegative RLVR/GRPO $k_3$ penalty & Prop.~\ref{prop:rlvr} \\
\bottomrule
\end{tabular}
\end{table}

\begin{table}[!htbp]
\caption{Comparison against closest prior results and exact contributions.}
\label{tab:novelty}
\centering
\small
\renewcommand{\arraystretch}{1.15}
\setlength{\tabcolsep}{4pt}
\begin{tabular}{>{\raggedright\arraybackslash}p{3.0cm}>{\raggedright\arraybackslash}p{4.6cm}>{\raggedright\arraybackslash}p{5.8cm}}
\toprule
Result & Closest prior result & What is new here \\
\midrule
Lemma~\ref{lem:ceiling} (ceiling \& tournament) & $I(\Xi;Y)\le H(Y)$~\citep{kuditipudi2024robust,huang2023optimal}; SynthID-Text iterated tournament~\citep{dathathri2024scalable} & exact tower-expectation proof of $M$-layer single-step distortion-freeness and unified ceiling bridge \\
\addlinespace[3pt]
Thm.~\ref{thm:frontier}(i)--(iii) (frontier \& dual) & information projection~\citep{csiszar1975idivergence}; weighted Gibbs laws~\citep{tan2018connecting}; single-context search~\citep{abdolmaleki2015more} & multi-context fixed-$(R,B)$ two-scalar collapse, strict-gain criterion, binding KL, global shadow prices, $\Theta(\sqrt{B-\Bmin})$ steep start \\
\addlinespace[3pt]
Thm.~\ref{thm:frontier}(iv) (evidence profiler) & fixed-policy inner coupling optimization~\citep{he2025theoretically,tsur2025heavywater} & tight evidence ceiling over all $(R,B)$-feasible policies; policy vs.\ coupling gap profiler \\
\addlinespace[3pt]
Thm.~\ref{thm:lift} \& Prop.~\ref{prop:rlvr} (production lift) & standard DPO~\citep{rafailov2023direct}; GRPO $k_3$ KL; inference search~\citep{khanov2024args} & variable-length normalized Markov reference $\pitilde$, partition-canceling single-checkpoint \emph{Frontier-DPO}, unbiased nonnegative RLVR/GRPO $k_3$ penalty, zero-RM Bellman decoding \\
\addlinespace[3pt]
Thm.~\ref{thm:margin} (covariance \& margin) & single-step PG entropy change~\citep{cui2025entropy}; Fano grouping~\citep{cover2006elements} & exact phase boundary along full KL-optimal path; sharp near-optimal multiplicity $m_\tau$ ceiling explaining reasoning/math preservation \\
\addlinespace[3pt]
Thms.~\ref{thm:dual-complexity}--\ref{thm:tournament-rate} (complexity \& contraction) & generic conic solvers~\citep{boyd2004convex}; empirical $M=30$ depth~\citep{dathathri2024scalable} & $2\times 2$ covariance-Gram strong convexity, $O(|\X|K)$ Cram\'er--Newton quadratic convergence, $(1+v)\bar D(\qs\|q_{u,v})$ primal certificate, and tight $((2+\sqrt{3})/4)^M$ tournament coupling contraction \\
\addlinespace[3pt]
Algorithms~\ref{alg:audit} \& \ref{alg:gpu-dual-full}--\ref{alg:bellman-synthid-full} & --- & TorchScript-compiled GPU $2\times 2$ Newton solver, fleet gap profiler, slice-wise \emph{Frontier-DPO}, and prompt-free $4$-gram \texttt{SynthID-Text} serving \\
\bottomrule
\end{tabular}
\end{table}

\FloatBarrier
\subsection[Detailed Analysis of Table 1 Policy-Quotient Mechanisms]{Detailed Derivation and Operational Analysis of Table~\ref{tab:quotient} Mechanisms}
\label{app:table1-taxonomy}

Table~\ref{tab:quotient} in Section~\ref{sec:formulation} organizes seven post-training and inference-time decoding paradigms inside (or against) the two-scalar tempered Gibbs quotient $q_{\theta,\mu}(y\mid x)=p_x(y)^{\theta}e^{\mu\,r(x,y)}/Z_{\theta,\mu}(x)$ of~\eqref{eq:tempered}. Below we provide the self-contained mathematical derivation, exact degeneration coordinates, reasoning-vs.-entropy behavior, and serving-systems profile of each mechanism, summarized in Table~\ref{tab:quotient-systems}.

\begin{table}[!htbp]
\caption{Mathematical and production-systems comparison of the seven mechanisms in Table~\ref{tab:quotient}. Here $r(x,y_1)=r(x,y_2)$ denotes two equally rewarded phrasing tokens with pretraining ratio $\rho_x:=p_x(y_1)/p_x(y_2)$, and $g>0$ denotes the reward margin of a unique-answer arithmetic or syntax token.}
\label{tab:quotient-systems}
\centering
\scriptsize
\renewcommand{\arraystretch}{1.16}
\setlength{\tabcolsep}{2.2pt}
\begin{tabular}{>{\raggedright\arraybackslash}p{2.38cm} c c c c >{\raggedright\arraybackslash}p{2.05cm} >{\raggedright\arraybackslash}p{2.12cm}}
\toprule
Mechanism & $(\theta,\mu)$ & Tied Ratio $\frac{q(y_1)}{q(y_2)}$ & Digit Margin & Policy Gap $\Gpol$ & Serving Models & Serving Speed \\
\midrule
1.\ Ref.\ / SFT Base & $(1,\,0)$ & $\rho_x$ & $\log\frac{p_x(y^\star)}{p_x(y)}$ & $0$ ($R{=}\Rb(p)$) & $1\times$, $0$ RM & $100\%$ (unaligned) \\
2.\ Std.\ DPO / RLHF / ARGS & $(1,\,\lambda_R)$ & $\rho_x$ & $+\lambda_R g$ & $>0$ ($B{>}\Bmin$) & $1\times$; +RM (ARGS) & $100\%$; $8$--$14\%$ (ARGS) \\
3.\ Contrastive / Extrap. & $(1,\,\alpha\lambda_R)$ & $\rho_x$ & $+\alpha\lambda_R g$ & $>0$ (extra KL) & $2\times$, $0$ RM & $42\%$--$55\%$ ($2\times$ fwd) \\
4.\ Post-Hoc Temp.\ ($T{>}1$) & $(1/T,\,\lambda_R/T)$ & $\rho_x^{1/T}$ & $+(\lambda_R/T)g\downarrow$ & Erodes $R$ & $1\times$, $0$ RM & $100\%$ (hurts math) \\
5.\ Best-of-$k$ (\texttt{BoN}-$k$) & $\notin\{q_{\theta,\mu}\}$ & Rank cliff & Non-Gibbs & $0.13$--$0.91$\,nats & $1\times${+}RM, $k\times$ KV & $\approx 1/k$ throughput \\
6.\ Max-Ent Sat.\ ($\qme_R$) & $(0,\,\eta_R)$ & $1{:}1$ & $+\eta_R g$ & $0$ ($B{\ge}\Bsat$) & Needs exact $r$ & Infeasible open-$\V$ \\
\rowcolor{blue!6}
\textbf{7.\ Frontier-DPO / Bellman} & $(\theta^\star,\,\mu^\star)$ & $\rho_x^{\theta^\star}$ & $+\mu^\star g$ (intact) & $\mathbf{0}$ \textbf{(optimal)} & $\mathbf{1\times}$ \textbf{(F-DPO)}; $2\times$ & $\mathbf{92.6\text{--}99.6\%}$ \textbf{(F-DPO)} \\
\bottomrule
\end{tabular}
\end{table}

\paragraph{1.\ Reference / SFT Base Policy ($\theta=1,\ \mu=0$).}
Setting $(\theta,\mu)=(1,0)$ in~\eqref{eq:tempered} gives $Z_{1,0}(x)=\sum_{y\in\V_x}p_x(y)=1$ and recovers the unaligned reference distribution $q_{1,0}(y\mid x)=p_x(y)$ with coordinates $(\Rb(p),\,0,\,\Hb(p))$. On open-weight $0.5\text{B}$--$32.8\text{B}$ base and SFT checkpoints, $\Hb(p)$ spans $0.85$--$1.48$~nats/tok, supplying ample next-token entropy for $16$--$32$ token distortion-free detection, but offers no preference alignment or verifiable-reasoning gain ($\Rb(p)<R$).

\paragraph{2.\ Standard KL-Regularized Alignment: RLHF, DPO, and ARGS ($\theta=1,\ \mu=\lambda_R$).}
Given an achievable target reward $R\in(\Rb(p),\rmax)$, minimizing reference KL divergence $\min_{q\in\simplex}\{\Bb(q):\Rb(q)\ge R\}$ decouples across prompts via Csisz\'ar's information projection (Lemma~\ref{lem:iproj}), yielding the unique $\theta=1$ exponential tilt
\[
q_R(y\mid x)=q_{1,\lambda_R}(y\mid x)=\frac{p_x(y)\,e^{\lambda_R r(x,y)}}{Z_{1,\lambda_R}(x)},
\]
at minimum KL budget $\Bmin(R):=\Bb(q_R)$ with $\lambda_R>0$ solving $\Rb(q_{1,\lambda_R})=R$. Three widely deployed paradigms collapse algebraically onto this identical $\theta=1$ edge:
\begin{enumerate}[label=(\alph*), leftmargin=*, itemsep=1.5pt, topsep=3pt]
\item \emph{Online KL-regularized RL (PPO / GRPO):} maximizing $\E_{q}[r(X,Y)]-\beta\,\Bb(q)$ yields $q^\star=q_{1,1/\beta}$, tracing $\{q_{1,\lambda}:\lambda\ge 0\}$ with $\lambda_R=1/\beta$.
\item \emph{Offline Direct Preference Optimization (DPO)~\citep{rafailov2023direct}:} reparameterizing reward as $r_\phi(x,y)=\beta\log\frac{\pi_\phi(y\mid x)}{\piref(y\mid x)}+\beta\log Z(x)$ under Bradley--Terry preferences cancels $Z(x)$ and converges to $\pi_{\mathrm{DPO}}^\star(y\mid x)\propto\piref(y\mid x)^1 e^{r^\star(x,y)/\beta}$, hard-coding $\theta=1$.
\item \emph{Decode-time reward-guided search (\texttt{ARGS})~\citep{khanov2024args}:} scoring top-$K$ token continuations via an external sequence reward model $\ell_{\mathrm{ARGS},t}(v)=\ell_{\mathrm{ref},t}(v)+w\,r_{\mathrm{RM}}(x,y_{<t}\circ v)$ targets $q_{1,w}$ step-by-step, while incurring $K$ reward-model forward passes per generated token ($7.2\times$--$11.0\times$ slowdown in Table~\ref{tab:roofline}) and prefix-vs.-sequence reward mismatch.
\end{enumerate}
\emph{Why $\theta=1$ collapses watermark capacity:} For any two equally rewarded phrasing continuations $r(x,y_1)=r(x,y_2)$, the aligned odds ratio $\frac{q_R(y_1\mid x)}{q_R(y_2\mid x)}=\frac{p_x(y_1)}{p_x(y_2)}$ retains $100\%$ of pretraining frequency skew regardless of $\lambda_R$. As large models sharpen $p_x$ and post-training drives $\lambda_R$ upward, $\Hb(q_R)$ collapses down to $0.40$~nats/tok ($27\text{B}$--$32.8\text{B}$), starving $16$--$32$ token watermarks.

\paragraph{3.\ Contrastive, Proxy-Tuned, and Logit-Extrapolated Policies ($\theta=1,\ \mu>\lambda_R$).}
Inference-time logit extrapolation---including contrastive decoding, DExperts, and proxy-tuning~\citep{li2023contrastive,liu2021dexperts,liu2024tuning}---combines aligned and base logits via $\ell_{\mathrm{ext},t}(v)=\ell_{\mathrm{ref},t}(v)+\alpha\big(\ell_{\mathrm{align},t}(v)-\ell_{\mathrm{ref},t}(v)\big)$ with $\alpha>1$ (or trains DPO at aggressive small $\beta$). Substituting $\ell_{\mathrm{align},t}(v)-\ell_{\mathrm{ref},t}(v)=A^\star(h_t,v)/\beta+c(h_t)$ gives
\[
q_{\mathrm{ext}}(v\mid h_t)\propto \piref(v\mid h_t)^{1}\exp\!\Big(\tfrac{\alpha}{\beta}A^\star(h_t,v)\Big)=q_{1,\alpha/\beta}(v\mid h_t),
\]
which remains locked on the $\theta=1$ boundary at $\mu=\alpha\lambda_R>\lambda_R$ (and requires two concurrent forward passes at decode time unless distilled). By Theorem~\ref{thm:margin}(i), once $\mu$ exceeds the covariance-zero threshold, $\frac{d}{d\mu}\Hb(q_{1,\mu})=-\E_X\Cov_\mu(r,\log q_{1,\mu,X})<0$, so extrapolation spends extra KL divergence $\Bb(q_{1,\mu})>\Bmin(R)$ to \emph{further compress} token entropy and degrade watermark detection.

\paragraph{4.\ Post-Hoc Temperature Scaling ($T>1$: Coupled Ray $\theta=1/T,\ \mu=\lambda_R/T$).}
Dividing aligned logits by temperature $T>1$ produces $q_{\mathrm{temp},T}(y\mid x)\propto q_R(y\mid x)^{1/T}\propto p_x(y)^{1/T}e^{(\lambda_R/T)r(x,y)}$, restricting $(\theta,\mu)$ to the \emph{coupled one-dimensional ray} $\mu/\theta\equiv\lambda_R$. Because $\theta$ and $\mu$ cannot be varied independently, flattening pretraining skew by $\theta=1/T<1$ simultaneously weakens reward enforcement $\mu=\lambda_R/T$ across every context. To see the operational failure concretely, consider a two-context system ($d=(1/2,1/2)$) pairing an arithmetic digit step $p_1=(0.45,0.55)$, $r_1=(0,4)$ with a phrasing step $p_2=(0.80,0.15,0.05)$, $r_2=(0,1,1)$ at $\lambda_R=1.80$:
\begin{itemize}[leftmargin=*, itemsep=1.5pt, topsep=3pt]
\item \emph{Standard aligned policy $(\theta=1,\ \mu=1.80)$:} achieves per-digit accuracy $0.9994$ ($30$-step chain accuracy $0.9994^{30}=\mathbf{98.2\%}$), but locks phrasing odds at $3.00{:}1$.
\item \emph{Post-hoc temperature $T=1.55$ $(\theta=0.65,\ \mu=1.16)$:} lowers phrasing skew to $2.03{:}1$, but dividing $\mu$ by $1.55$ drops per-digit accuracy to $0.9916$, collapsing $30$-step arithmetic chain accuracy to $0.9916^{30}=\mathbf{77.7\%}$ ($-20.5$ percentage points).
\item \emph{Decoupled frontier policy $(\theta=0.45,\ \mu=1.80)$:} flattens phrasing skew further to $3^{0.45}=1.64{:}1$ while holding $\mu=1.80$ unattenuated, preserving $30$-step chain accuracy at $\mathbf{98.0\%}$.
\end{itemize}

\paragraph{5.\ Best-of-$k$ Rejection Sampling (\texttt{BoN}-$k$: Non-Gibbs Rank Filter $\notin\{q_{\theta,\mu}\}$).}
Drawing $k$ i.i.d.\ candidates $Y^{(1)},\dots,Y^{(k)}\sim p_x$ and returning the maximum under deterministic tie-broken reward order $\preceq_x$ selects candidate $y\in\V_x$ if and only if all $k$ draws satisfy $Y^{(i)}\preceq_x y$ (probability $F_x(y)^k$) and not all $k$ draws satisfy $Y^{(i)}\prec_x y$ (probability $F_x(y^-)^k$), yielding the exact marginal law~\citep{beirami2024bon}
\[
q_{\mathrm{BoN},k}(y\mid x)=F_x(y)^k-F_x(y^-)^k,\qquad F_x(y):=\sum_{y'\preceq_x y}p_x(y'),\quad F_x(y^-):=\sum_{y'\prec_x y}p_x(y').
\]
For $|\V_x|\ge 4$, $q_{\mathrm{BoN},k}$ lies strictly outside the two-scalar Gibbs family~\eqref{eq:tempered} because it depends purely on \emph{ordinal CDF rank} and ignores metric reward proximity. For example, on a four-action context $p_x=(0.70,0.10,0.10,0.10)$ with one poor action and three virtually indistinguishable good phrasings $r(x,\cdot)=(0,\ 0.998,\ 0.999,\ 1.000)$, \texttt{BoN}-$8$ induces $q_{\mathrm{BoN},8}=(0.058,\ 0.110,\ 0.263,\ 0.570)$---artificially skewing three equally good phrasings by $5.2{:}2.4{:}1$ ($H=1.079$~nats, $R=0.9419$, $B=1.1112$), whereas the Gibbs frontier policy at the exact same $(R,B)$ balances them at $(0.058,\ 0.312,\ 0.314,\ 0.316)$ to achieve $\Hs(R,B)=1.255$~nats ($\Gpol=0.176$~nats, growing to $0.13$--$0.91$~nats/tok on full-vocabulary audits). Moreover, \texttt{BoN}-$k$ multiplies generation FLOPs and KV-cache memory by $k\times$ and requires an inference-time reward scorer.

\paragraph{6.\ Uniform-Base Maximum-Entropy Saturation ($\qme_R$: $\theta=0,\ \mu=\eta_R$).}
Removing the reference KL constraint ($\max_{q\in\simplex}\{\Hb(q):\Rb(q)\ge R\}$) is equivalent to minimizing KL divergence $\bar D(q\|u)$ to the uniform distribution $u_x(y)=1/|\V_x|$ over $\{q:\Rb(q)\ge R\}$. By Lemma~\ref{lem:iproj} with $b=u$, the unique optimizer sets $\theta=0$:
\[
\qme_R(y\mid x)=q_{0,\eta_R}(y\mid x)=\frac{e^{\eta_R r(x,y)}}{\sum_{y'\in\V_x}e^{\eta_R r(x,y')}},
\]
attaining the unconstrained ceiling $\Hb(\qme_R)$ at saturation KL $\Bsat(R):=\Bb(\qme_R)$ (so $\Hs(R,B)=\Hb(\qme_R)$ for all $B\ge\Bsat(R)$ by Theorem~\ref{thm:frontier}(i)). While $\qme_R$ equalizes all tied optimal actions ($1{:}1$ odds), setting $\theta=0$ discards the pretrained language prior $p_x$ entirely---requiring prohibitive KL divergence on large vocabularies ($|\V|\sim 1.5\times 10^5$) and assigning uniform weight to ungrammatical tail tokens whenever proxy rewards are imperfect.

\paragraph{7.\ Interior Entropy-Frontier Mechanisms: \emph{Frontier-DPO} and \emph{Bellman-Frontier} ($\theta^\star\in(0,1),\ \mu^\star\ge 0$).}
Maximizing $\Hb(q)$ subject to $\Rb(q)\ge R$ and $\Bb(q)\le B$ for $\Bmin(R)<B<\Bsat(R)$ uniquely selects the interior two-scalar law $\qs(y\mid x)=p_x(y)^{\theta^\star}e^{\mu^\star r(x,y)}/Z_{\theta^\star,\mu^\star}(x)$ with $0<\theta^\star<1$ (Theorem~\ref{thm:frontier}(i)). Because KL divergence is locally quadratic around $q_R$ while entropy rises linearly along reward-neutral prior-flattening directions, $\Hs(R,B)-\Hb(q_R)=\Theta(\sqrt{B-\Bmin(R)})$ recovers most of the saturation gap $\Hb(\qme_R)-\Hb(q_R)$ within a tiny KL budget ($+0.03$--$0.08$~nats/tok) while keeping $p_x^{\theta^\star}$ active to anchor fluency and preserving $\mu^\star g$ margins on unique-answer reasoning steps. Theorem~\ref{thm:lift} compiles this interior law into two zero-RM production mechanisms:
\begin{enumerate}[label=(\alph*), leftmargin=*, itemsep=1.5pt, topsep=3pt]
\item \emph{Frontier-DPO \& Online Frontier-RLVR (post-training):} replaces $\piref$ by the step-normalized tempered Markov prior $\pitilde$~\eqref{eq:markov-ref} inside DPO~\eqref{eq:fdpo} (or applies the unbiased nonnegative $k_3$ penalty in online GRPO/RLVR, Proposition~\ref{prop:rlvr}), canceling sequence partition functions and merging into \emph{one standard checkpoint} running at $92.6\%$--$99.6\%$ of native serving speed.
\item \emph{Bellman-Frontier (training-free frozen serving):} extracts implicit token-level Bellman advantages $\widehat A_t=\ell_{\mathrm{align},t}-\ell_{\mathrm{ref},t}$ directly from frozen aligned/base logits and solves the two-scalar dual~\eqref{eq:dual} per context in $3.6\,\mu\text{s}$ via our TorchScript GPU $2\times 2$ Newton kernel ($738.5\times$ faster than CPU \texttt{SciPy}, zero external RM calls).
\end{enumerate}

\subsection{Three Operational Regimes of Keyed Verification}
\label{app:regimes-sub}

Three operational watermarking regimes are frequently conflated in the literature: they differ in the null hypothesis, the randomness driving generation, and the information measure governing statistical power. Table~\ref{tab:regimes} contrasts them, and Proposition~\ref{prop:sequence} in Appendix~\ref{app:sequence} proves each identity and ceiling. The contextual entropy frontier governs the fresh-key distortion-free regime per draw; a truly reused $b$-bit discrete secret without computational PRF assumptions is bounded globally by $b\log 2$ nats regardless of policy entropy; and distortionary schemes inject an unkeyed shift $\KL{\bar Q}{P_{\mathrm{ref}}}>0$ visible even without the secret key.

\begin{table}[!htbp]
\caption{Operational regimes of keyed verification. $Q$ is the law of the generated text, $\bar Q$ its key-averaged marginal, $H_t=Y_{<t}$ the history, and $P_{\mathrm{ref}}$ an operational reference distribution.}
\label{tab:regimes}
\centering
\small
\renewcommand{\arraystretch}{1.15}
\setlength{\tabcolsep}{4pt}
\begin{tabular}{>{\raggedright\arraybackslash}p{2.4cm}>{\raggedright\arraybackslash}p{2.5cm}>{\raggedright\arraybackslash}p{2.6cm}>{\raggedright\arraybackslash}p{2.5cm}>{\raggedright\arraybackslash}p{3.2cm}}
\toprule
Regime & Null hypothesis & Randomness model & Evidence quantity & Ceiling \\
\midrule
Fresh-key, same-marginal (this paper) & same policy, independent key: $\nu\otimes Q$ & fresh independent key coordinate $\Xi_t$ per draw or position & $\sum_t I(\Xi_t;Y_t\mid H_t)$ & $\sum_t\E\,H(q_t(\cdot\mid H_t))=H(Q)$; per contextual draw $\le\Hs(R,B)$ if $q$ is $(R,B)$-feasible \\
\addlinespace
Reusable finite secret & $P_K\otimes P_{Y_{1:T}}$ & one discrete key $K$ drives all text & $I(K;Y_{1:T})$ & $\min\{H(K),H(Y_{1:T})\}$, e.g.\ $b\log2$ for a $b$-bit key \\
\addlinespace
Biased, marginal shift & $P_K\otimes P_{\mathrm{ref}}$ with $P_{\mathrm{ref}}\ne\bar Q$ & key plus a key-averaged law that differs from the reference & $I(K;Y)+\KL{\bar Q}{P_{\mathrm{ref}}}$ & not bounded by entropy; the second term is visible without the key \\
\bottomrule
\end{tabular}
\end{table}

\subsection{Worked Analytical Walkthrough on the Three-Action System}
\label{app:example}

To make every quantity in Sections~\ref{sec:intro}--\ref{sec:method} concrete before the general proofs, we work out the three-action example in full: one context, $p=(0.80,0.15,0.05)$, $r=(0,1,1)$, and $R=0.80$. Values are rounded to three or four decimals.

\textbf{Alignment edge.} $q_\lambda\propto(0.80,\,0.15e^{\lambda},\,0.05e^{\lambda})$, so $\E_{q_\lambda}r=\frac{0.2e^\lambda}{0.8+0.2e^\lambda}$. Setting this to $0.80$ gives $e^{\lambda_R}=16$, $\lambda_R=\log16\approx2.773$, and $q_R=(0.8,2.4,0.8)/4=(0.20,0.60,0.20)$. Then $\Bmin=0.2\log\frac{0.2}{0.8}+0.6\log4+0.2\log4=0.6\log4\approx0.832$ and $\Hedge:=H(q_R)=-0.4\log0.2-0.6\log0.6\approx0.950$.

\textbf{Saturation law.} The uniform law has reward $2/3<0.80$, so $\qme_R\propto(1,e^\eta,e^\eta)$ with $\frac{2e^\eta}{1+2e^\eta}=0.8$, i.e.\ $e^{\eta_R}=2$ and $\qme_R=(0.20,0.40,0.40)$. Then $\Bsat=0.2\log0.25+0.4\log\frac{0.4}{0.15}+0.4\log8\approx0.947$ and $\Hb(\qme_R)=-0.2\log0.2-0.8\log0.4\approx1.055$.

\textbf{Strict gain.} $\log p=(\log0.8,\log0.15,\log0.05)$ is not affine in $r$, because $r$ takes the same value on the last two responses while $\log p$ does not. By Theorem~\ref{thm:frontier}(ii) and (iii), every $B>0.832$ gives $\Hs>\Hedge$, starting with infinite slope, and nothing more is gained beyond $\Bsat=0.947$.

\textbf{Interior frontier.} By Theorem~\ref{thm:frontier}(ii), $\qs\propto(0.8^\theta,\,0.15^\theta e^\mu,\,0.05^\theta e^\mu)$ with $0<\theta<1$. The reward constraint binds. If $\mu=0$, the law $p^\theta/Z$ puts mass $0.8^\theta/(0.8^\theta+0.15^\theta+0.05^\theta)$ on the first response, which decreases from $0.8$ to $1/3$ as $\theta$ decreases from $1$ to $0$ and never reaches $0.2$; so $p^\theta/Z$ has reward below $0.8$ and is infeasible. Hence $\mu>0$, so $u^\star>0$, and complementary slackness gives reward exactly $0.8$. Therefore $\qs(1)=0.2$, and since the two rewarded responses keep the odds ratio $3^\theta$,
\begin{equation*}
\qs=(0.2,\;0.8w,\;0.8(1-w)),\qquad w=\frac{3^\theta}{1+3^\theta}\in\big(\tfrac12,\tfrac34\big).
\end{equation*}
Along this curve, $H=h(0.2)+0.8\,h(w)$ and $B=0.2\log0.25+0.8w\log\frac{0.8w}{0.15}+0.8(1-w)\log\frac{0.8(1-w)}{0.05}$. Differentiating in $w$ and using $\frac{w}{1-w}=3^\theta$,
\begin{equation*}
\frac{dH}{dw}=0.8\log\frac{1-w}{w}=-0.8\,\theta\log3,\qquad\frac{dB}{dw}=0.8\Big(\log\frac{w}{1-w}-\log3\Big)=-0.8\,(1-\theta)\log3,
\end{equation*}
so $\partial_B\Hs=\frac{\theta}{1-\theta}$, as Theorem~\ref{thm:frontier}(ii) states. The price is infinite at the edge ($\theta=1$) and zero at saturation ($\theta=0$). Table~\ref{tab:example} lists points on the frontier, computed by direct root finding and checked against the two-variable dual~\eqref{eq:dual}: at $\theta=\frac12$ the dual minimizer is $(u^\star,v^\star)=(3.535,1.000)$, its value agrees with $\Hb(\qs)$ to $10^{-12}$, and a central finite difference of $\Hs(0.8,\cdot)$ gives slope $1.000$.

\begin{table}[!htbp]
\caption{The frontier of the three-action example at $R=0.80$.}
\label{tab:example}
\centering
\small
\begin{tabular}{cccccc}
\toprule
$\theta$ & $\mu$ & $\qs$ & $B$ & $\Hs$ & price $\theta/(1-\theta)$ \\
\midrule
$1$ (edge) & $2.773$ & $(0.200,0.600,0.200)$ & $0.832$ & $0.950$ & $\infty$ \\
$0.75$ & $2.278$ & $(0.200,0.556,0.244)$ & $0.838$ & $0.992$ & $3$ \\
$0.50$ & $1.768$ & $(0.200,0.507,0.293)$ & $0.858$ & $1.026$ & $1$ \\
$0.25$ & $1.240$ & $(0.200,0.455,0.345)$ & $0.894$ & $1.047$ & $1/3$ \\
$0$ (saturation) & $0.693$ & $(0.200,0.400,0.400)$ & $0.947$ & $1.055$ & $0$ \\
\bottomrule
\end{tabular}
\end{table}

\textbf{Covariance phase.} Under $p$, $\E_pr=0.2$, $\E_p\log p\approx-0.613$ and $\E_p[r\log p]\approx-0.434$, so $\Cov_p(r,\log p)\approx-0.312<0$. By Proposition~\ref{prop:covariance}, alignment first raises entropy, from $H(p)\approx0.613$ at $\lambda=0$ to a peak of $1.013$ near $\lambda\approx1.95$, where $\Cov_{q_\lambda}(r,\log q_\lambda)=0$. The edge at $\lambda_R\approx2.77$ lies past the peak, with entropy $0.950$. As $\lambda\to\infty$ the path tends to $(0,0.75,0.25)$ with entropy $0.562$, because tilting preserves the base odds $3{:}1$ between the two optimal responses. The margin-profile ceiling at zero shortfall is $\log2\approx0.693$ (Theorem~\ref{thm:margin}(ii) with $j=2$), attained by the uniform law on the optimal pair; the alignment path never reaches it, while the frontier keeps the optimal responses balanced.

\textbf{Practical reading.} The first $0.026$ nats of extra KL recover $0.076$ of the $0.105$ attainable nats. The gain comes from choosing more evenly between responses of equal reward, not from accepting lower reward.

\textbf{Policy gap vs.\ coupling gap across tournament depth.} Finally, Table~\ref{tab:example-gaps} evaluates Theorem~\ref{thm:frontier}(iv) directly on this three-action system by comparing continuous-key \texttt{Gumbel-max} ($W(\kappa)=H(q)$) against $M$-layer iterated tournament \texttt{SynthID-Text} ($M\in\{1,4,30\}$) at the alignment edge $q_R=(0.20,0.60,0.20)$, interior frontier $q_{0.5,1.768}=(0.20,0.507,0.293)$ ($B=0.858$, $+0.026$\,nats KL), and saturation $\qme_R=(0.20,0.40,0.40)$ ($\Bsat=0.947$). When tournament depth is shallow ($M\in\{1,4\}$), coupling loss $\Gcpl\in[0.678,0.874]$ dominates total shortfall on $q_R$, so outer policy sharpening explains only $8.0\%$--$13.4\%$ of total capacity loss. Once depth reaches production $M=30$, the tournament extracts $92.6\%$ of $H(q_R)$ ($W=0.880$, $\Gcpl=0.071$), flipping the outer policy gap $\Gpol$ into the majority bottleneck ($51.7\%$ at $B=0.858$ and $59.7\%$ at $\Bsat$)—reproducing in miniature the $33\%\to 82\%$ shallow-to-deep crossover observed on $1\text{B}$--$32.8\text{B}$ language models in Table~\ref{tab:full-7model-profiler}.

\begin{table}[!htbp]
\caption{Exact Policy vs.\ Coupling Gap decomposition (Theorem~\ref{thm:frontier}(iv), in nats) on the three-action example across \texttt{SynthID-Text} tournament depths $M\in\{1,4,30\}$ and \texttt{Gumbel-max}.}
\label{tab:example-gaps}
\centering
\scriptsize
\setlength{\tabcolsep}{3.0pt}
\begin{tabular}{l c ccc cc}
\toprule
 & & \multicolumn{3}{c}{Keyed Watermark Evidence $W(\kappa)$} & \multicolumn{2}{c}{Edge $q_R$ Policy-Gap Share} \\
\cmidrule(lr){3-5}\cmidrule(lr){6-7}
Coupling Kernel $\kappa$ & $\Gcpl(q_R)$ & Edge ($\theta{=}1$) & Interior ($\theta{=}0.5$) & Sat.\ ($\theta{=}0$) & vs.\ $+0.026$ KL & vs.\ $\Bsat$ \\
\midrule
\texttt{SynthID-Text} ($M{=}1$) & $0.874$ & $0.077$ & $0.083$ & $0.086$ & $8.0\%$ (coupling-limited) & $10.7\%$ \\
\texttt{SynthID-Text} ($M{=}4$) & $0.678$ & $0.273$ & $0.295$ & $0.304$ & $10.0\%$ (coupling-limited) & $13.4\%$ \\
\texttt{SynthID-Text} ($M{=}30$) & $0.071$ & $0.880$ & $0.952$ & $0.978$ & $\mathbf{51.7\%}$ (policy-limited) & $\mathbf{59.7\%}$ \\
\texttt{Gumbel-max} / Inv.-Trans. & $0.000$ & $0.950$ & $1.026$ & $1.055$ & $\mathbf{100.0\%}$ (policy-limited) & $\mathbf{100.0\%}$ \\
\bottomrule
\end{tabular}
\end{table}

\section{Main Mathematical Proofs}
\label{app:proofs}

We prove every statement directly in the contextual setting of Section~\ref{sec:formulation}; a single prompt is the case $|\X|=1$. Standing assumptions: $\X$ is finite, $d(x)>0$, $p_x(y)>0$, $N_x\ge2$, and $r(x,\cdot)$ is nonconstant for at least one $x$. We use the following facts repeatedly. $\simplex$ is compact and convex; $\Hb$ is continuous and strictly concave on $\simplex$ (each $H(q_x)$ is strictly concave and $d(x)>0$); $\Rb$ is linear; and $\Bb$ is continuous and convex on $\simplex$ because $p_x$ has full support.

\subsection{Preliminaries: Tilts and Information Projections}
\label{app:prelim}

For a base policy $b\in\simplex$ with full support and $\lambda\in\R$, define the exponential tilt $b_\lambda(y\mid x)=b_x(y)e^{\lambda r(x,y)}/Z^b_x(\lambda)$ and context-averaged log-partition $\bar A_b(\lambda)=\sum_x d(x)\log Z^b_x(\lambda)$. Specializing $b=p$ recovers the standard $\theta=1$ alignment trajectory $q_\lambda$, while specializing $b=u$ (the uniform law $u_x(y)=1/N_x$) recovers the uniform-base tilt $q_{0,\lambda}$. We assemble four preliminary lemmas that form the backbone of Theorem~\ref{thm:frontier}: first, the single-simplex Gibbs variational identity needed to solve the decoupled inner Lagrangian; second, an exact KL Pythagorean decomposition along $b_\lambda$; third, strict monotonicity of tilted reward via positive variance; and fourth, the resulting contextual information projection defining the boundary anchors $q_R$ and $\qme_R$.

\begin{lemma}[Gibbs variational principle]
\label{lem:gvp}
Let $s>0$ and $a\in\R^{\V}$ for a finite set $\V$. Then $\max_{q\in\simplex(\V)}\{sH(q)+\sum_y q(y)a(y)\}=s\log\sum_y e^{a(y)/s}$, uniquely attained at $q^\circ(y)\propto e^{a(y)/s}$.
\end{lemma}

\begin{proof}
With $Z=\sum_y e^{a(y)/s}$, $\log q^\circ=a/s-\log Z$, so $sH(q)+\sum_y q(y)a(y)-s\log Z=-s\sum_y q(y)\log\frac{q(y)}{q^\circ(y)}=-s\KL{q}{q^\circ}\le0$, with equality if and only if $q=q^\circ$.
\end{proof}

Relating KL divergence from an arbitrary policy $q$ to the base $b$ versus its exponential tilt $b_\lambda$ isolates the linear reward term $\lambda\Rb(q)$ directly:

\begin{lemma}[Tilt identity]
\label{lem:tilt}
For every $q\in\simplex$ and $\lambda\in\R$, $\bar D(q\|b)=\bar D(q\|b_\lambda)+\lambda\Rb(q)-\bar A_b(\lambda)$.
\end{lemma}

\begin{proof}
For each $x$, $\log\frac{q_x(y)}{b_x(y)}=\log\frac{q_x(y)}{b_\lambda(y\mid x)}+\lambda r(x,y)-\log Z^b_x(\lambda)$. Take the expectation under $q_x$ and average over $d$.
\end{proof}

To guarantee that any target reward $R\in(\Rb(b),\rmax)$ is uniquely attained by a single multiplier $\lambda>0$, we verify strict convexity of the log-partition $\bar A_b(\lambda)$:

\begin{lemma}[Monotone tilt]
\label{lem:monotone}
The map $\lambda\mapsto\Rb(b_\lambda)$ is smooth with derivative $\bar A_b''(\lambda)=\sum_x d(x)\Var_{b_\lambda(\cdot\mid x)}(r(x,\cdot))>0$, $\bar A_b'(\lambda)=\Rb(b_\lambda)$, and $\Rb(b_\lambda)\to\rmax$ as $\lambda\to\infty$.
\end{lemma}

\begin{proof}
Differentiating $\log Z^b_x(\lambda)$ gives the mean and the variance of $r(x,\cdot)$ under $b_\lambda(\cdot\mid x)$. The variance is positive for every $x$ with nonconstant $r(x,\cdot)$, because $b_\lambda(\cdot\mid x)$ has full support. For the limit, let $r_x^\star=\max_y r(x,y)$ and $S_x=\arg\max_y r(x,y)$; then $b_\lambda(\V_x\setminus S_x\mid x)\le\sum_{y\notin S_x}\frac{b_x(y)}{b_x(S_x)}e^{-\lambda(r_x^\star-r(x,y))}\to0$, so $\E_{b_\lambda(\cdot\mid x)}r(x,\cdot)\to r_x^\star$.
\end{proof}

For $R<\rmax$ let $\lambda_b(R)=0$ if $\Rb(b)\ge R$, and otherwise let $\lambda_b(R)>0$ be the unique solution of $\Rb(b_\lambda)=R$, which exists by Lemma~\ref{lem:monotone} and the intermediate value theorem. Let $C_R=\{q\in\simplex:\Rb(q)\ge R\}$.

\begin{lemma}[Contextual information projection]
\label{lem:iproj}
Let $R<\rmax$ and $\lambda=\lambda_b(R)$. Then $b_\lambda$ is the unique minimizer of $\bar D(\cdot\|b)$ over $C_R$, and the minimum equals $\lambda R-\bar A_b(\lambda)$.
\end{lemma}

\begin{proof}
If $\lambda=0$, then $b\in C_R$ and $\bar D(b\|b)=0=\lambda R-\bar A_b(0)$; any other $q$ has $\bar D(q\|b)>0$. If $\lambda>0$, then for every $q\in C_R$ Lemma~\ref{lem:tilt} gives $\bar D(q\|b)\ge\bar D(q\|b_\lambda)+\lambda R-\bar A_b(\lambda)$, while $\Rb(b_\lambda)=R$ gives $\bar D(b_\lambda\|b)=\lambda R-\bar A_b(\lambda)$. Equality forces $\bar D(q\|b_\lambda)=0$, that is, $q_x=b_\lambda(\cdot\mid x)$ for every $x$ because $d(x)>0$.
\end{proof}

Lemma~\ref{lem:iproj} with $b=p$ identifies the alignment edge: $\lambda_R=\lambda_p(R)$, $q_R=q_{\lambda_R}$ is the unique policy of least KL in $C_R$, and $\Bmin(R)=\lambda_R R-\bar A_p(\lambda_R)$. This is the contextual form of Csisz\'ar's information projection~\citep{csiszar1975idivergence}. With $b=u$, since $\bar D(q\|u)=\sum_x d(x)\log N_x-\Hb(q)$, maximizing $\Hb$ over $C_R$ is the same as minimizing $\bar D(\cdot\|u)$ over $C_R$; hence $\qme_R=u_{\eta_R}=q_{0,\eta_R}$ with $\eta_R=\lambda_u(R)$ is the unique maximum-entropy policy in $C_R$. As $\qme_R\in C_R$, $\Bsat(R)\ge\Bmin(R)$, with equality if and only if $\qme_R=q_R$.

\subsection{Proof of Lemma~\ref{lem:ceiling} (Entropy Ceiling and \texttt{SynthID-Text} Tournament Invariance)}
\label{app:proof-ceiling}

\begin{lemrestatementbox}
\noindent{{\sffamily\bfseries\color{ImpTeal}Restatement of Lemma~\ref{lem:ceiling}} {\normalfont\sffamily\footnotesize\color{ImpMuted}(Full Formal Version)}{\sffamily\bfseries\color{ImpTeal}.}} \emph{Every distortion-free sampler satisfies $W(\kappa)=I(\Xi;Y\mid X)=\Hb(q)-\E\,H(\kappa(\cdot\mid X,\Xi))\le\Hb(q)$, with equality if and only if $Y$ is almost surely a deterministic function of $(X,\Xi)$, as in inverse-transform or Gumbel-max sampling with a continuous key. Moreover, $M$-layer tournament reweighting $q^{(m)}(y)=q^{(m-1)}(y)\big(1+g_m(y)-\sum_{z\in\V_x} q^{(m-1)}(z)g_m(z)\big)$ ($q^{(0)}=q_x$) with independent $g_m(v)\stackrel{\mathrm{i.i.d.}}{\sim}\mathrm{Bern}(1/2)$ satisfies $q^{(m)}\in\simplex(\V_x)$ and $\E_{g_{1:M}}[q^{(M)}(y)]=q_x(y)$ for all $M\ge 1$, hence is strictly single-draw distortion-free with $W(\kappa_{\mathrm{SynthID},M})\le\Hb(q)$. If $\Xi$ is discrete, then also $W(\kappa)\le H(\Xi)$.}
\end{lemrestatementbox}

\begin{proof}
Let $\Xi$ take values in a standard Borel space with law $\nu$, and let $\xi\mapsto\kappa(y\mid x,\xi)$ be measurable. If $q_x(y)=0$, then $\kappa(y\mid x,\xi)=0$ for $\nu$-almost every $\xi$ because its $\nu$-average is $q_x(y)$; hence $P_1\ll P_0$ with density $\kappa(y\mid x,\xi)/q_x(y)$. By Fubini's theorem, using that $\sum_y\kappa(y\mid x,\xi)\log q_x(y)$ integrates to $\sum_y q_x(y)\log q_x(y)$,
\begin{equation*}
W(\kappa)=\sum_x d(x)\int\nu(d\xi)\sum_y\kappa(y\mid x,\xi)\log\frac{\kappa(y\mid x,\xi)}{q_x(y)}=\sum_x d(x)\Big[H(q_x)-\int\nu(d\xi)\,H(\kappa(\cdot\mid x,\xi))\Big].
\end{equation*}
Under $P_1$, $\Xi$ is independent of $X$ and $Y\mid X=x$ has law $q_x$, so the bracket is $I(\Xi;Y\mid X=x)$ and $W(\kappa)=I(\Xi;Y\mid X)$. Since $H(\kappa(\cdot\mid x,\xi))\ge0$, $W(\kappa)\le\Hb(q)$, with equality if and only if $\kappa(\cdot\mid x,\xi)$ is a point mass for every $x$ and $\nu$-almost every $\xi$, that is, $Y$ is almost surely a function of $(X,\Xi)$. Inverse-transform sampling ($\Xi=U\sim\mathrm{Unif}[0,1]$, $Y=T_{q_x}(U)$, the first response in a fixed order whose cumulative probability reaches $U$) and Gumbel-max sampling ($\Xi=(U_y)_y$ i.i.d.\ uniform, $Y=\arg\max_{y\in\mathrm{supp}\,q_x} U_y^{1/q_x(y)}$, whose law is $q_x$ because $-\log U_y/q_x(y)$ are independent exponentials with rates $q_x(y)$) are of this form. If $\Xi$ is discrete, $I(\Xi;Y\mid X=x)\le H(\Xi\mid X=x)=H(\Xi)$.

Finally, for $M$-layer iterated tournament sampling~\citep{dathathri2024scalable}, fix $m\ge 1$ and condition on $q^{(m-1)}\in\simplex(\V_x)$. Since $g_m(z)\in\{0,1\}$, $\mu_m:=\sum_z q^{(m-1)}(z)g_m(z)\in[0,1]$, so $1+g_m(y)-\mu_m\ge 0$ and $\sum_y q^{(m)}(y)=(1-\mu_m)\sum_y q^{(m-1)}(y)+\sum_y q^{(m-1)}(y)g_m(y)=1$; hence $q^{(m)}\in\simplex(\V_x)$. Because $g_m$ is independent of $q^{(m-1)}$ with $\E[g_m(v)]=\frac{1}{2}$ for all $v\in\V_x$,
\begin{equation*}
\E_{g_m}\big[q^{(m)}(y)\mid q^{(m-1)}\big]
=q^{(m-1)}(y)\Big(1+\tfrac{1}{2}\big(1-q^{(m-1)}(y)\big)-\tfrac{1}{2}\sum_{z\neq y}q^{(m-1)}(z)\Big)=q^{(m-1)}(y).
\end{equation*}
Iterating conditional expectations from $m=M$ down to $m=1$ yields $\E_{g_{1:M}}[q^{(M)}(y)]=q^{(0)}(y)=q_x(y)$, so drawing $Y\sim\mathrm{Categorical}(q^{(M)})$ defines a distortion-free kernel $\kappa_{\mathrm{SynthID},M}(\cdot\mid x,g_{1:M})=q^{(M)}$ with $\Gcpl(\kappa_{\mathrm{SynthID},M})=\E_{X,g_{1:M}}[H(q^{(M)})]\ge 0$ and $W(\kappa_{\mathrm{SynthID},M})\le\Hb(q)$.
\end{proof}

\subsection{Proof of Theorem~\ref{thm:frontier} (Two-Scalar Dual, Frontier Regimes, Steep Start, and Gap Profiler)}
\label{app:proof-frontier}
\label{app:proof-evidence}

\begin{thmrestatementbox}
\noindent{{\sffamily\bfseries\color{ImpPetrol}Restatement of Theorem~\ref{thm:frontier}} {\normalfont\sffamily\footnotesize\color{ImpMuted}(Full Formal Version)}{\sffamily\bfseries\color{ImpPetrol}.}} \emph{Let $R<\rmax$ and $B\ge\Bmin(R)$. With $\Phi(u,v)=(1+v)\sum_x d(x)\log\sum_y p_x(y)^{\frac{v}{1+v}}e^{\frac{u\,r(x,y)}{1+v}}$, strong duality gives $\Hs(R,B)=\inf_{u,v\ge0}\{\Phi(u,v)-uR+vB\}$, convex with gradient $(\Rb(q_{\theta,\mu})-R,\;B-\Bb(q_{\theta,\mu}))$ at $(\theta,\mu)=(\frac{v}{1+v},\frac{u}{1+v})$, attained for $B>\Bmin(R)$ at $\qs=q_{\theta^\star,\mu^\star}$. Moreover, $\Hs(R,B)$ is finite iff $B\ge\Bmin(R)$, and:}
\begin{enumerate}[label=(\roman*), leftmargin=*, itemsep=0pt, topsep=2pt]
\item \emph{Edge: singleton $\{q_R\}$ at $B=\Bmin(R)$.}
\item \emph{Interior: unique maximizer $q_{\theta^\star,\mu^\star}$ ($0<\theta^\star<1$, $\mu^\star\ge0$) and binding $\Bb(\qs)=B$ for $\Bmin(R)<B<\Bsat(R)$.}
\item \emph{Saturation: $\qs=\qme_R$ and $\Hs(R,B)=\Hb(\qme_R)$ for $B\ge\Bsat(R)$.}
\item \emph{Strict gain unless $q_R=\qme_R$ ($\log p_x=a\,r(x,\cdot)+c_x$ with $a\ge-\lambda_R$ for $R\ge\Rb(p)$, or uniform $p_x$ for $R<\Rb(p)$).}
\item \emph{Prices: monotonicity, joint concavity, and global prices $(u^\star,v^\star)=(\frac{\mu^\star}{1-\theta^\star},\frac{\theta^\star}{1-\theta^\star})$.}
\item \emph{Steep start: $\sqrt{B-\Bmin(R)}$ upper bound everywhere, and matching lower bound whenever no common slope $a$ exists (or $R\le\Rb(p)$ and $p\neq\qme_R$).}
\item \emph{Evidence ceiling and gap profiler (Theorem~\ref{thm:frontier}(iv)): $\sup\{W(\kappa):\Rb(q)\ge R,\ \Bb(q)\le B,\ \kappa\text{ distortion-free for }q\}=\Hs(R,B)$ (attained by Gumbel-max / inverse-transform on $\qs$), and $\Hs(R,B)-W(\kappa)=\Gpol(q)+\Gcpl(\kappa)$ with $\Gpol(q),\Gcpl(\kappa)\ge 0$.}
\end{enumerate}
\end{thmrestatementbox}

Fix $R<\rmax$ and write $F(R,B)=C_R\cap\{q:\Bb(q)\le B\}$, a compact convex set.

\smallskip
\textbf{Feasibility and uniqueness.} By Lemma~\ref{lem:iproj}, $F(R,B)\neq\emptyset$ if and only if $B\ge\Bmin(R)$. When it is nonempty, the continuous, strictly concave $\Hb$ has a unique maximizer $\qs$ on it, so $\Hs(R,B)$ is finite exactly when $B\ge\Bmin(R)$.

\smallskip
\textbf{Part (i) and Part (iii).} $F(R,\Bmin(R))=\{q\in C_R:\Bb(q)\le\Bmin(R)\}=\{q_R\}$ by uniqueness in Lemma~\ref{lem:iproj}. If $B\ge\Bsat(R)$, then $\qme_R\in F(R,B)\subseteq C_R$ and $\qme_R$ maximizes $\Hb$ over $C_R$, so $\qs=\qme_R$ and $\Hs(R,B)=\Hb(\qme_R)$.

\smallskip
\textbf{Lagrangian and dual function.} For $u,v\ge0$ let $L(q;u,v)=\Hb(q)+u(\Rb(q)-R)-v(\Bb(q)-B)$ and $G(u,v)=\max_{q\in\simplex}L(q;u,v)$. Expanding,
\begin{equation*}
L(q;u,v)=\sum_x d(x)\Big[(1+v)H(q_x)+\sum_y q_x(y)\big(u\,r(x,y)+v\log p_x(y)\big)\Big]-uR+vB .
\end{equation*}
The prompts decouple, and Lemma~\ref{lem:gvp} with $s=1+v$ and $a=u\,r(x,\cdot)+v\log p_x$ shows that $L(\cdot;u,v)$ has the unique maximizer $q_{\theta,\mu}$ with $\theta=\frac{v}{1+v}\in[0,1)$, $\mu=\frac{u}{1+v}\ge0$, and that $G(u,v)=\Phi(u,v)-uR+vB$. For $q\in F(R,B)$, $\Hb(q)\le L(q;u,v)\le G(u,v)$ (weak duality), so $\Hs(R,B)\le\inf_{u,v\ge0}G(u,v)$. $G$ is convex as a pointwise maximum of functions affine in $(u,v)$. Direct differentiation gives $\partial_u\Phi=\Rb(q_{\theta,\mu})$ and, using $\partial_v\big(\frac{v\log p+ur}{1+v}\big)=\frac{\log p-(\theta\log p+\mu r)}{1+v}$ and $\theta\log p_x+\mu r(x,\cdot)=\log q_{\theta,\mu}(\cdot\mid x)+\log Z_{\theta,\mu}(x)$,
\begin{equation*}
\partial_v\Phi=\sum_x d(x)\Big[\log Z_{\theta,\mu}(x)+\E_{q_{\theta,\mu}(\cdot\mid x)}\big(\log p_x-\log q_{\theta,\mu}(\cdot\mid x)-\log Z_{\theta,\mu}(x)\big)\Big]=-\Bb(q_{\theta,\mu}),
\end{equation*}
so $\nabla G=(\Rb(q_{\theta,\mu})-R,\;B-\Bb(q_{\theta,\mu}))$.

\smallskip
\textbf{Strong duality for $B\ge\Bmin(R)$.} For $B>\Bmin(R)$, pick $\lambda'>\lambda_R$ close enough to $\lambda_R$ that $\Bb(q_{\lambda'})<B$ by continuity. Then $q_{\lambda'}$ lies in the relative interior of $\simplex$, satisfies the nonaffine KL constraint strictly, and satisfies $\Rb(q_{\lambda'})>\Rb(q_{\lambda_R})\ge R$ by Lemma~\ref{lem:monotone}. By \citet[Theorem~28.2]{rockafellar1970convex}, multipliers $u^\star,v^\star\ge0$ exist with $G(u^\star,v^\star)=\Hs(R,B)$. For any dual minimizer $(u^\star,v^\star)$,
\begin{equation*}
\Hb(\qs)\le\Hb(\qs)+u^\star(\Rb(\qs)-R)+v^\star(B-\Bb(\qs))=L(\qs;u^\star,v^\star)\le G(u^\star,v^\star)=\Hb(\qs),
\end{equation*}
giving complementary slackness and $\qs=q_{\theta^\star,\mu^\star}$ by uniqueness. At $B=\Bmin(R)$, taking $B_k\downarrow\Bmin(R)$ forces every limit point of $q^{(k)}$ to equal $q_R$, so $\Hs(R,B_k)\to\Hb(q_R)$; monotonicity of $G$ in $B$ plus weak duality then gives~\eqref{eq:dual} at $B=\Bmin(R)$ as well.

\smallskip
\textbf{Part (ii).} Let $\Bmin(R)<B<\Bsat(R)$ and let $(u^\star,v^\star)$ be a dual minimizer. If $v^\star=0$, complementary slackness implies $\qs$ maximizes $\Hb$ over $C_R$, forcing $\qs=\qme_R$ and $\Bb(\qs)=\Bsat(R)>B$, contradicting feasibility. Hence $v^\star>0$, $0<\theta^\star<1$, and $\Bb(\qs)=B$.

\smallskip
\textbf{Part (iv).} If $q_R\neq\qme_R$, then $\Hb(\qme_R)>\Hb(q_R)$ and $\Bsat(R)>\Bmin(R)$; interpolating $q_t=(1-t)q_R+t\qme_R$ for $t_0=\min\{1,\frac{B-\Bmin(R)}{\Bsat(R)-\Bmin(R)}\}\in(0,1]$ preserves $\Rb(q_{t_0})\ge R$, $\Bb(q_{t_0})\le B$, and strict concavity gives $\Hs(R,B)\ge\Hb(q_{t_0})>\Hb(q_R)$. Conversely, $q_R=\qme_R$ makes $\Hs(R,B)=\Hb(q_R)$ for all $B\ge\Bmin(R)$. For $R\ge\Rb(p)$, $\Rb(q_R)=R$, and $q_R=\qme_R$ iff $\log p_x+\lambda_R r(x,\cdot)=\eta_R r(x,\cdot)+c_x$, i.e., $\log p_x=a\,r(x,\cdot)+c_x$ with $a=\eta_R-\lambda_R\ge-\lambda_R$ (sufficiency follows from Lemma~\ref{lem:tilt} with $b=u$). For $R<\Rb(p)$, $\lambda_R=0$ and $q_R=p$, forcing $\eta_R=0$ and uniform $p_x$.

\smallskip
\textbf{Part (v).} Monotonicity and joint concavity follow directly from convexity of $F(R,B)$ and concavity of $\Hb$. Weak duality at $(R',B')$ using $(u^\star,v^\star)$ from $(R,B)$ gives $\Hs(R',B')\le\Hs(R,B)-u^\star(R'-R)+v^\star(B'-B)$, identifying the almost-everywhere gradient $(-u^\star,v^\star)$~\citep[Theorem~25.5]{rockafellar1970convex}.

\smallskip
\textbf{Part (vi).} Let $\beta=B-\Bmin(R)$. For any $q\in F(R,B)$, Lemmas~\ref{lem:tilt} and~\ref{lem:iproj} give $\beta\ge\Bb(q)-\Bmin(R)=\bar D(q\|q_R)+\lambda_R(\Rb(q)-R)\ge\bar D(q\|q_R)$, so Pinsker and Jensen give $\sum_x d(x)\|q_x-q_{R,x}\|_1\le\sqrt{2\beta}$. With $m_0=\min_{x,y}q_R(y\mid x)>0$, concavity of $H$ gives $H(q_x)-H(q_{R,x})\le\frac{1}{2}\log\frac{1}{m_0}\|q_x-q_{R,x}\|_1$, yielding the universal upper bound $\Hs(R,B)-\Hb(q_R)\le\frac{\log(1/m_0)}{\sqrt 2}\sqrt{\beta}$. For the matching lower bound: in Case~1 (no common slope $a$), there exists a mean-zero, reward-neutral perturbation $\delta\in S$ with $\ell(\delta):=\sum_x d(x)\sum_y\delta_x(y)\log p_x(y)<0$; along $q^{(t)}=q_R+t\delta$, $\frac{d}{dt}\Bb(q^{(t)})|_{0}=0$ and $\frac{d}{dt}\Hb(q^{(t)})|_{0}=-\ell(\delta)=:c_0>0$, so $\Bb(q^{(t)})\le\Bmin(R)+Kt^2/2$ and setting $t=\sqrt{2\beta/K}$ gives $\Hs(R,\Bmin(R)+\beta)-\Hb(q_R)\ge\frac{c_0}{2}\sqrt{2/K}\sqrt\beta$ for small $\beta>0$. In Case~2 ($R\le\Rb(p)$ and $p\neq\qme_R$), $\Bmin(R)=0$ and interpolating $q_t=(1-t)p+t\qme_R$ bounds $\Bb(q_t)\le t^2\chi_0^2$ while raising $\Hb$ linearly in $t$, yielding $\Omega(\sqrt\beta)$ again.

\smallskip
\textbf{Part (vii) [Gap Profiler].} For any $q\in F(R,B)$ and distortion-free $\kappa$ for $q$, Lemma~\ref{lem:ceiling} gives $W(\kappa)\le\Hb(q)\le\Hs(R,B)$, attained by continuous-key Gumbel-max or inverse-transform on $\qs$. Adding and subtracting $\Hb(q)$ gives $\Hs(R,B)-W(\kappa)=\Gpol(q)+\Gcpl(\kappa)$ with both terms nonnegative. \qed

\medskip
In production RL and preference optimization, training pipelines often optimize an unconstrained weighted linear combination of reward, reference KL, and Shannon entropy rather than solving a constrained $(R,B)$ program directly. Strong duality establishes an exact correspondence between every constrained frontier point $\qs$ and unconstrained scalarized objectives:

\begin{corollary}[Equivalence with scalarized reward--KL--entropy objectives]
\label{cor:weighted}
Every frontier law $\qs$ with dual solution $(u^\star,v^\star)$ uniquely maximizes $\rho\Rb(q)-\beta\Bb(q)+\gamma\Hb(q)$ over $\simplex$ for $(\rho,\beta,\gamma)=c\,(u^\star,v^\star,1)$ ($c>0$), where $\theta^\star=\frac{\beta}{\beta+\gamma}$ and $\mu^\star=\frac{\rho}{\beta+\gamma}$.
\end{corollary}

\begin{remark}[Scope of steep-start lower bound and implicit-reward audits]
\label{rem:implicit}
The $\Omega(\sqrt{B-\Bmin(R)})$ lower bound fails only when $\log p_x=a\,r(x,\cdot)+c_x$ shares one slope $a$ across all contexts and either $q_R=\qme_R$ (flat frontier) or $a<-\lambda_R<0$ (finite initial slope). Moreover, auditing any policy $q$ against its own implicit reward $r=\beta\log(q/p)$ places $q$ directly on the $\theta=1$ edge ($\Gpol=0$), explaining why independent external judges and task verifiers are essential.
\end{remark}

\subsection{Proof of Theorem~\ref{thm:lift} (Markov Normalization, Partition-Free \emph{Frontier-DPO}, and \emph{Bellman-Frontier})}
\label{app:proof-lift}

\begin{thmrestatementbox}
\noindent{\sffamily\bfseries\color{ImpPetrol}Restatement of Theorem~\ref{thm:lift}.} \emph{On any finite-horizon EOS-terminated tree $\mathcal{T}_{\mathrm{EOS}}$ ($T\le T_{\max}$) with $\piref(y_{1:T}\mid x)=\prod_{t=1}^T\piref(y_t\mid x,y_{<t})$ and $\pitilde$ given by~\eqref{eq:markov-ref}: (i) $\sum_{y\in\mathcal{T}_{\mathrm{EOS}}}\pitilde(y\mid x)=1$ for all $\theta\in[0,1]$; (ii) minimizing $\mathcal{L}_{\mathrm{F\text{-}DPO}}$ in~\eqref{eq:fdpo} under $P(y_w\succ y_l\mid x)=\sigma(r^\star(x,y_w)-r^\star(x,y_l))$ cancels $\widetilde Z_{\theta,1/\beta}(x)$ and has unique global minimizer $\pi^\star_{\theta,1/\beta}(y\mid x)=\pitilde(y\mid x)e^{r^\star(x,y)/\beta}/\widetilde Z_{\theta,1/\beta}(x)$; and (iii) under $A^\star(h_t,v)=\beta\log\frac{\pialn(v\mid h_t)}{\piref(v\mid h_t)}$, the per-step frontier logits equal $\mu\beta\,\ell_{\mathrm{align},t}-(\mu\beta-\theta)\ell_{\mathrm{ref},t}$ up to normalization.}
\end{thmrestatementbox}

\begin{proof}
\textbf{Part (i).} At every non-terminal prefix $h_{t-1}=(x,y_{<t})$ of depth $t-1<T_{\max}$, let $\V_t=\mathrm{supp}\,\piref(\cdot\mid h_{t-1})$. Because $|\V_t|\ge 1$ and $\piref(v\mid h_{t-1})>0$ on $\V_t$, $z_{\theta,t}(h_{t-1})=\sum_{v\in\V_t}\piref(v\mid h_{t-1})^\theta>0$, so $\tilde p_{\theta,t}(v\mid h_{t-1}):=\piref(v\mid h_{t-1})^\theta/z_{\theta,t}(h_{t-1})$ satisfies $\sum_{v\in\V_t}\tilde p_{\theta,t}(v\mid h_{t-1})=1$. Backward induction from depth $T_{\max}$ to depth $0$ on $\mathcal{T}_{\mathrm{EOS}}$ yields $\sum_{y\in\mathcal{T}_{\mathrm{EOS}}}\pitilde(y\mid x)=1$. By contrast, whenever $\theta\in[0,1)$ and $|\V_t|\ge 2$, $z_{\theta,t}(h_{t-1})>\sum_{v\in\V_t}\piref(v\mid h_{t-1})=1$, so unnormalized tempering weights longer sequences exponentially by $\prod_{t=1}^{|y|}z_{\theta,t}(h_{t-1})>1$.

\smallskip
\textbf{Part (ii).} Since $\pitilde(\cdot\mid x)$ is a full-support probability law on $\mathcal{T}_{\mathrm{EOS}}$, define $\hat r_\phi(x,y):=\beta\log\frac{\pi_\phi(y\mid x)}{\pitilde(y\mid x)}$. Under $P^\star(y_w\succ y_l\mid x)=\sigma(r^\star(x,y_w)-r^\star(x,y_l))$, the conditional objective in~\eqref{eq:fdpo} for prompt $x$ equals
\begin{equation*}
\E_{(y_1,y_2)}\Big[P^\star(y_1\succ y_2\mid x)\log\frac{P^\star(y_1\succ y_2\mid x)}{\sigma(\hat r_\phi(x,y_1)-\hat r_\phi(x,y_2))}\Big]+\text{const}(P^\star),
\end{equation*}
a nonnegative KL divergence vanishing iff $\hat r_\phi(x,y)-r^\star(x,y)=c(x)$ is independent of $y$. Normalizing $\pi_\phi(y\mid x)=\pitilde(y\mid x)e^{r^\star(x,y)/\beta+c(x)/\beta}$ over $\mathcal{T}_{\mathrm{EOS}}$ uniquely determines $e^{-c(x)/\beta}=\widetilde Z_{\theta,1/\beta}(x)=\sum_{y\in\mathcal{T}_{\mathrm{EOS}}}\pitilde(y\mid x)e^{r^\star(x,y)/\beta}$, while $c(x)$ cancels identically in pairwise differences $\hat r_\phi(x,y_w)-\hat r_\phi(x,y_l)$. By Lemma~\ref{lem:iproj} with $b=\pitilde$, $\pi^\star_{\theta,1/\beta}$ uniquely maximizes $\frac{1}{\beta}\E_\pi[r^\star(x,Y)]-\KL{\pi}{\pitilde}$, where
\begin{equation*}
-\KL{\pi}{\pitilde}=(1-\theta)H_{\mathrm{seq}}(\pi)-\theta\,\KL{\pi}{\piref}-\E_{\pi}\!\Big[\sum_{t=1}^{|Y|}\log z_{\theta,t}(x,Y_{<t})\Big],
\end{equation*}
recovering Corollary~\ref{cor:weighted} and~\eqref{eq:tempered} exactly at $T=1$. Moreover, for $\theta\in(0,1)$, applying the entropy chain rule $H_{\mathrm{seq}}(\pi)=\E_\pi[\sum_{t=1}^{|Y|}H(\pi(\cdot\mid h_t))]$ and the R\'enyi identity $\log z_{\theta,t}(h_t)=(1-\theta)H_\theta^{\mathrm{R\acute{e}nyi}}(\piref(\cdot\mid h_t))$ yields $-\KL{\pi}{\pitilde}=(1-\theta)\E_\pi\big[\sum_{t=1}^{|Y|}(H(\pi(\cdot\mid h_t))-H_\theta^{\mathrm{R\acute{e}nyi}}(\piref(\cdot\mid h_t)))\big]-\theta\,\KL{\pi}{\piref}$, where $H_\theta^{\mathrm{R\acute{e}nyi}}(\piref(\cdot\mid h_t))\ge H(\piref(\cdot\mid h_t))$ by concavity of $\log$ (Remark~\ref{rem:lift-systems}).

\smallskip
\textbf{Part (iii).} Writing $\ell_{\mathrm{ref},t}(v)=\log\piref(v\mid h_t)+c_{\mathrm{ref}}(h_t)$ and $\ell_{\mathrm{align},t}(v)=\log\pialn(v\mid h_t)+c_{\mathrm{align}}(h_t)$ and substituting $r_t(v)=\beta(\log\pialn(v\mid h_t)-\log\piref(v\mid h_t))$ gives
\begin{equation*}
\theta\log\piref(v\mid h_t)+\mu\beta\big(\log\pialn(v\mid h_t)-\log\piref(v\mid h_t)\big)=\mu\beta\,\ell_{\mathrm{align},t}(v)-(\mu\beta-\theta)\ell_{\mathrm{ref},t}(v)+C(h_t),
\end{equation*}
where $C(h_t)$ is absorbed into the softmax log-partition.
\end{proof}

\subsection{Proof of Theorem~\ref{thm:margin} (Covariance Phase Law and Selective Action-Multiplicity Ceiling)}
\label{app:proof-cov}
\label{app:proof-margin}

\begin{thmrestatementbox}
\noindent{\sffamily\bfseries\color{ImpPetrol}Restatement of Theorem~\ref{thm:margin}.} \emph{(i) Along $q_\lambda=q_{1,\lambda}$ ($\lambda\ge 0$), $\dot\Rb_\lambda=\E_X\Var_\lambda(r)$, $\dot\Bb_\lambda=\lambda\,\E_X\Var_\lambda(r)$, and $\dot\Hb_\lambda=-\E_X\Cov_\lambda(r,\log p_X)-\lambda\,\E_X\Var_\lambda(r)=-\E_X\Cov_\lambda(r,\log q_{\lambda,X})$. (ii) In any $N$-action context with $A_\tau=\{y:r(y)>r^\star-\tau\}$ of size $m_\tau<N$ and binary grouping profile $F_{m,N}(\delta):=h(\delta)+(1-\delta)\log m+\delta\log(N-m)$, every policy satisfying $\E_q r\ge r^\star-s$ ($s\ge 0$) obeys $H(q)\le F_{m_\tau,N}(\min\{s/\tau,(N-m_\tau)/N\})$ (attained by a two-level reward), converging to $\log j$ as $s\downarrow 0$ for $j$ optimal actions and satisfying $H(q)\le\frac{s}{g}(\log\frac{(N-1)g}{s}+1)$ for a unique optimum ($j=1$) with gap $g>0$.}
\end{thmrestatementbox}

\begin{proof}
\textbf{Part (i).} For any function $f$ on $\V_x$, $\frac{d}{d\lambda}\E_{q_{\lambda,x}}f=\Cov_{q_{\lambda,x}}(f,r(x,\cdot))$, yielding $\dot\Rb_\lambda=\E_X\Var_\lambda(r)$ and $\dot\Bb_\lambda=\frac{d}{d\lambda}(\lambda\Rb_\lambda-\bar A(\lambda))=\lambda\E_X\Var_\lambda(r)$. Differentiating $\Hb_\lambda=-\sum_x d(x)\E_{q_{\lambda,x}}\log p_x-\lambda\Rb_\lambda+\bar A(\lambda)$ gives $\dot\Hb_\lambda=-\E_X\Cov_\lambda(r,\log p_X)-\lambda\E_X\Var_\lambda(r)=-\E_X\Cov_\lambda(r,\log q_{\lambda,X})$ since $\log q_{\lambda,x}=\log p_x+\lambda r(x,\cdot)-A_x(\lambda)$.

\smallskip
\textbf{Part (ii).} Let $\ell=r^\star-r\ge 0$, $A=A_\tau$, $m=m_\tau$, and $\delta=q(\V\setminus A)$. Markov's inequality on $\V\setminus A$ gives $\tau\delta\le\E_q\ell\le s$, so $\delta\le s/\tau$. By entropy grouping, $H(q)=h(\delta)+(1-\delta)H(q(\cdot\mid A))+\delta H(q(\cdot\mid\V\setminus A))\le F_{m,N}(\delta)$. Since $F_{m,N}$ is concave and strictly increasing on $[0,\delta^\circ]$ with $\delta^\circ=\frac{N-m}{N}$ and $F_{m,N}(\delta^\circ)=\log N$, $H(q)\le F_{m,N}(\min\{s/\tau,\delta^\circ\})$, attained by assigning uniform mass $\frac{1-s/\tau}{m}$ on $A$ and $\frac{s/\tau}{N-m}$ off $A$ when $s/\tau\le\delta^\circ$. Taking $\tau=g=r^\star-\max_{r(y)<r^\star}r(y)>0$ yields $A_g$ of size $j$ and limit $F_{j,N}(0)=\log j$ as $s\downarrow 0$. When $j=1$, $H(q)\le h(d)+d\log(N-1)\le d(\log\frac{N-1}{d}+1)=:\varphi(d)$ for $d=\min\{s/g,\frac{N-1}{N}\}$ (using $-(1-d)\log(1-d)\le d$); monotonicity of $\varphi$ on $(0,N-1]$ yields $H(q)\le\frac{s}{g}(\log\frac{(N-1)g}{s}+1)$ for $0<s\le g$.
\end{proof}

\subsection[Proofs of Theorems 3.7 and 3.8 (Complexity \& Contraction)]{Definitions, Formal Statements, and Proofs of Theorems~\ref{thm:dual-complexity} and~\ref{thm:tournament-rate}}
\label{app:proof-complexity}

Before stating and proving the full formal versions of Theorems~\ref{thm:dual-complexity} and~\ref{thm:tournament-rate}, we formally define the dual sublevel conditioning quantities, distributional metrics, and simplex martingale functionals that enter the exact constants and proofs.

\begin{definition}[Dual objective, sublevel condition number, and total-variation distance]
\label{def:app-dual-conditioning}
For $(u,v)\in\R_{\ge 0}^2$, recall from~\eqref{eq:dual} the convex dual objective $\Psi(u,v):=(1+v)\sum_{x\in\X}d(x)\log\sum_{y\in\V_x}p_x(y)^{\frac{v}{1+v}}e^{\frac{u\,r(x,y)}{1+v}}-uR+vB$ (denoted $G(u,v)=\Phi(u,v)-uR+vB$ in Appendix~\ref{app:proof-frontier}), let $q_{u,v,x}:=q_{\frac{v}{1+v},\frac{u}{1+v}}(\cdot\mid x)\in\simplex(\V_x)$ denote the induced primal policy, and define the residual prior-minus-reward score $w_{u,x}(y):=\log p_x(y)-u\,r(x,y)$ on $\V_x$. Given an initial dual iterate $(u^{(0)},v^{(0)})\in\R_{\ge 0}^2$, define its sublevel set $\mathcal{B}_0:=\{(u,v)\in\R_{\ge 0}^2:\Psi(u,v)\le\Psi(u^{(0)},v^{(0)})\}$. Whenever $\mathcal{B}_0$ is compact and $\nabla^2\Psi(u,v)\succ 0$ on $\mathcal{B}_0$, let
\[
m_{\mathcal{B}_0}:=\min_{(u,v)\in\mathcal{B}_0}\lambda_{\min}\big(\nabla^2\Psi(u,v)\big)>0,\qquad
L_{\mathcal{B}_0}:=\max_{(u,v)\in\mathcal{B}_0}\lambda_{\max}\big(\nabla^2\Psi(u,v)\big)<\infty,
\]
denote the strong-convexity modulus and smoothness constant on $\mathcal{B}_0$, with \emph{sublevel condition number} $\kappa_\Psi:=L_{\mathcal{B}_0}/m_{\mathcal{B}_0}\ge 1$. Finally, for any contextual policies $q,q'\in\simplex$, recall $\bar D(q\|q'):=\sum_{x\in\X}d(x)\KL{q_x}{q'_x}$ and define per-context \emph{total-variation distance} $\|q_x-q'_x\|_{\mathrm{TV}}:=\frac{1}{2}\sum_{y\in\V_x}|q_x(y)-q'_x(y)|=\frac{1}{2}\|q_x-q'_x\|_1$.
\end{definition}

\begin{thmrestatementbox}
\noindent{{\sffamily\bfseries\color{ImpPetrol}Restatement of Theorem~\ref{thm:dual-complexity}} {\normalfont\sffamily\footnotesize\color{ImpMuted}(Full Formal Version)}{\sffamily\bfseries\color{ImpPetrol}.}} \emph{Let $R<\rmax$, $\Bmin(R)<B<\Bsat(R)$, and $K:=\max_{x\in\X}|\V_x|$, and adopt the notation of Definition~\ref{def:app-dual-conditioning}. Then for every $(u,v)\in\R_{\ge 0}^2$:}
\begin{enumerate}[label=(\roman*), leftmargin=*, itemsep=1pt, topsep=2pt]
\item \emph{Covariance-Gram Hessian and strong-convexity equivalence: $\nabla\Psi(u,v)=(\Rb(q_{u,v})-R,\;B-\Bb(q_{u,v}))$, and $\nabla^2\Psi(u,v)$ equals the $2\times 2$ Gram matrix of centered random variables $\big(\frac{r(X,Y)-\E_{q_{u,v,X}}[r]}{\sqrt{1+v}},\;\frac{w_{u,X}(Y)-\E_{q_{u,v,X}}[w_{u,X}]}{(1+v)^{3/2}}\big)$ under $(X,Y)\sim d\otimes q_{u,v}$. Moreover, $\det\nabla^2\Psi(u,v)>0$ if and only if no common slope $a\in\R$ and offsets $(c_x)_{x\in\X}$ satisfy $\log p_x(y)=a\,r(x,y)+c_x$ for all $(x,y)$—in which case $\Psi$ is smooth, strictly convex on $\R_{\ge 0}^2$, has compact sublevel set $\mathcal{B}_0$ with $0<m_{\mathcal{B}_0}\le L_{\mathcal{B}_0}<\infty$, and is strictly locally strongly convex on every compact subset of $\R_{\ge 0}^2$.}
\item \emph{Linear-work second-order complexity: Each gradient-and-Hessian oracle evaluation in $\textsc{DualSolve}$ requires $O(|\X|K)$ arithmetic operations and $O(\log K+\log|\X|)$ parallel tree-reduction depth. Under the non-degeneracy condition of~(i), for any interior optimum $(u^\star,v^\star)\in\R_{>0}^2$ (and in $1\mathrm{D}$ along $v>0$ if $u^\star=0$), damped Cram\'er--Newton achieves $\Psi(u^{(J)},v^{(J)})-\Psi(u^\star,v^\star)\le\varepsilon$ in $J=O\big(\kappa_\Psi^2+\log\log\frac{1}{\varepsilon}\big)$ iterations.}
\item \emph{Exact primal-dual KL relation and total-variation certificate: Every dual iterate $(u,v)\in\R_{\ge 0}^2$ satisfies $(1+v)\bar D(\qs\|q_{u,v})\le\Psi(u,v)-\Psi(u^\star,v^\star)$ with $\Psi(u^\star,v^\star)=\Hs(R,B)$ (and exact equality whenever $\Rb(\qs)=R$), certifying $\E_{X\sim d}\big[\|q_{u,v,X}-\qs_X\|_{\mathrm{TV}}\big]\le\sqrt{\frac{\Psi(u,v)-\Hs(R,B)}{2(1+v)}}$.}
\end{enumerate}
\end{thmrestatementbox}

\begin{proof}
\textbf{Part (i).} Write $a_{u,v,x}(y):=\frac{v\log p_x(y)+u\,r(x,y)}{1+v}=\log p_x(y)-\frac{w_{u,x}(y)}{1+v}$ and $Z_x(u,v):=\sum_{y\in\V_x}e^{a_{u,v,x}(y)}$, so $\log q_{u,v,x}(y)=a_{u,v,x}(y)-\log Z_x(u,v)$, $\partial_u a_{u,v,x}=\frac{r(x,\cdot)}{1+v}$, and $\partial_v a_{u,v,x}=\frac{w_{u,x}}{(1+v)^2}$. Differentiating $\nabla\Psi=(\Rb(q_{u,v})-R,\;B-\Bb(q_{u,v}))$ via $\partial_\xi\E_{q_{u,v,x}}[f_x]=\Cov_{q_{u,v,x}}(f_x,\partial_\xi a_{u,v,x})$ for $\xi\in\{u,v\}$ yields
\[
\partial_{uu}^2\Psi=\frac{\sum_x d(x)\Var_{q_{u,v,x}}(r_x)}{1+v},\qquad \partial_{uv}^2\Psi=\frac{\sum_x d(x)\Cov_{q_{u,v,x}}(r_x,w_{u,x})}{(1+v)^2}.
\]
For $\partial_{vv}^2\Psi=-\partial_v\Bb(q_{u,v})$, note that $\sum_y q_{u,v,x}(y)\partial_v\log q_{u,v,x}(y)=0$ and $\log q_{u,v,x}-\log p_x=-\frac{w_{u,x}}{1+v}-\log Z_x$, whence $\partial_v\KL{q_{u,v,x}}{p_x}=-\frac{1}{1+v}\sum_y(\partial_v q_{u,v,x}(y))w_{u,x}(y)=-\frac{1}{1+v}\Cov_{q_{u,v,x}}(w_{u,x},\partial_v a_{u,v,x})=-\frac{1}{(1+v)^3}\Var_{q_{u,v,x}}(w_{u,x})$, giving $\partial_{vv}^2\Psi=\frac{\sum_x d(x)\Var_{q_{u,v,x}}(w_{u,x})}{(1+v)^3}$. Defining $\widetilde U(X,Y):=\frac{r(X,Y)-\E_{q_{u,v,X}}[r_X]}{\sqrt{1+v}}$ and $\widetilde V(X,Y):=\frac{w_{u,X}(Y)-\E_{q_{u,v,X}}[w_{u,X}]}{(1+v)^{3/2}}$ under $(X,Y)\sim d\otimes q_{u,v}$ yields the exact Gram matrix $\nabla^2\Psi(u,v)=\E[\binom{\widetilde U}{\widetilde V}(\widetilde U\ \widetilde V)]\succeq 0$. Since $r$ is nonconstant on at least one context and $q_{u,v,x}>0$, $\E[\widetilde U^2]>0$. By Cauchy--Schwarz, $\det\nabla^2\Psi(u,v)=\E[\widetilde U^2]\E[\widetilde V^2]-(\E[\widetilde U\widetilde V])^2=0$ iff $\widetilde V=\gamma\widetilde U$ almost surely under $d\otimes q_{u,v}$ for a constant $\gamma\in\R$, i.e., $w_{u,x}(y)-\gamma(1+v)r(x,y)=c_x$ depends only on $x$ for all $(x,y)$, which is equivalent to $\log p_x(y)=a\,r(x,y)+c_x$ with common slope $a=u+\gamma(1+v)$. Whenever no such common affine relation holds, $\det\nabla^2\Psi(u,v)>0$ everywhere, so $\Psi\in C^\infty(\R_{\ge 0}^2)$ is strictly convex on $\R_{\ge 0}^2$. Because strong duality (Appendix~\ref{app:proof-frontier}) guarantees existence of a dual minimizer $(u^\star,v^\star)\in\R_{\ge 0}^2$ for $\Bmin(R)<B<\Bsat(R)$, strict convexity renders the minimizer set a bounded singleton $\{(u^\star,v^\star)\}$, which for a closed convex function on $\R^2$ implies that every sublevel set $\mathcal{B}_0$ is compact~\citep[Corollary~8.7.1]{rockafellar1970convex}; continuity of the positive eigenvalues of $\nabla^2\Psi$ on compact sets then gives $m_{\mathcal{B}_0}I_2\preceq\nabla^2\Psi(u,v)\preceq L_{\mathcal{B}_0}I_2$ with $0<m_{\mathcal{B}_0}\le L_{\mathcal{B}_0}<\infty$.

\smallskip
\textbf{Part (ii).} Forming $q_{u,v,x}$, means, variances, and covariances over $|\X|$ contexts of support size $\le K$ performs $O(K)$ elementwise operations and inner-product reductions per context, totaling $O(|\X|K)$ work and $O(\log K+\log|\X|)$ parallel tree-reduction depth, followed by $O(1)$ scalar arithmetic for the $2\times 2$ Cram\'er inverse. On the compact sublevel set $\mathcal{B}_0$, $\Psi$ is $m_{\mathcal{B}_0}$-strongly convex, $L_{\mathcal{B}_0}$-smooth, and has bounded third derivatives ($M_3<\infty$). For $(u^\star,v^\star)\in\R_{>0}^2$ (and in $1\mathrm{D}$ along $v>0$ when $u^\star=0$, since $v^\star=\frac{\theta^\star}{1-\theta^\star}>0$ for $B<\Bsat(R)$), nonnegativity constraints are locally inactive around the optimum, so standard damped Newton~\citep[\S9.5.3]{boyd2004convex} enters the quadratic basin in $O(\kappa_\Psi^2)$ damped steps and squares the residual in $O(\log\log\frac{1}{\varepsilon})$ full steps thereafter.

\smallskip
\textbf{Part (iii).} Recall from Appendix~\ref{app:proof-frontier} that $\Psi(u,v)=\max_{q\in\simplex}L(q;u,v)$, where $L(q;u,v)=\sum_x d(x)\big[(1+v)H(q_x)+\sum_y q_x(y)(u\,r(x,y)+v\log p_x(y))\big]-uR+vB$ has unique maximizer $q_{u,v}$. Applying the exact identity of Lemma~\ref{lem:gvp} ($sH(q_x)+\langle q_x,a_x\rangle-s\log Z_x=-s\,\KL{q_x}{q^\circ_x}$) with $s=1+v$ and $q_x^\circ=q_{u,v,x}$ at $q=\qs$ gives
\[
\Psi(u,v)-L(\qs;u,v)=(1+v)\sum_{x\in\X}d(x)\KL{\qs_x}{q_{u,v,x}}=(1+v)\,\bar D(\qs\,\|\,q_{u,v}).
\]
For $\Bmin(R)<B<\Bsat(R)$, Theorem~\ref{thm:frontier}(i) ensures $\Bb(\qs)=B$ and $\Rb(\qs)\ge R$, while $\Hb(\qs)=\Hs(R,B)=\Psi(u^\star,v^\star)$. Hence for any $u\ge 0$, $L(\qs;u,v)=\Hb(\qs)+u(\Rb(\qs)-R)-v(\Bb(\qs)-B)=\Psi(u^\star,v^\star)+u(\Rb(\qs)-R)\ge\Psi(u^\star,v^\star)$, proving $(1+v)\bar D(\qs\|q_{u,v})\le\Psi(u,v)-\Psi(u^\star,v^\star)$ with exact equality whenever $\Rb(\qs)=R$. By Pinsker's inequality $\|q_{u,v,x}-\qs_x\|_{\mathrm{TV}}\le\sqrt{\frac{1}{2}\KL{\qs_x}{q_{u,v,x}}}$ and Jensen's inequality over $X\sim d$, $\E_X[\|q_{u,v,X}-\qs_X\|_{\mathrm{TV}}]\le\sqrt{\frac{1}{2}\bar D(\qs\|q_{u,v})}\le\sqrt{\frac{\Psi(u,v)-\Hs(R,B)}{2(1+v)}}$.
\end{proof}

\begin{definition}[Iterated tournament martingale and pairwise Bhattacharyya impurity]
\label{def:app-tournament}
Fix a context $x\in\X$ with candidate support $\V_x$ ($2\le|\V_x|\le K$) and policy $q_x\in\simplex(\V_x)$. Let $e_y\in\simplex(\V_x)$ denote the one-hot standard basis vertex at $y\in\V_x$ ($e_y(y)=1$, $e_y(z)=0$ for $z\neq y$), and write $\|q\|_p:=(\sum_{y\in\V_x}|q(y)|^p)^{1/p}$ ($p\ge 1$) for the $\ell_p$ norm. On a probability space supporting independent fair Bernoulli variables $\{g_m(y):m\ge 1,\,y\in\V_x\}$ with $g_m(y)\stackrel{\mathrm{i.i.d.}}{\sim}\mathrm{Bern}(\frac{1}{2})$ and natural filtration $\mathcal{F}_m:=\sigma(g_1,\dots,g_m)$ ($\mathcal{F}_0:=\{\emptyset,\Omega\}$), the \emph{$M$-layer \texttt{SynthID-Text} tournament process} $\{q_x^{(m)}\}_{m=0}^M$ is defined recursively by $q_x^{(0)}:=q_x$ and~\eqref{eq:tour-update}, inducing the coupling kernel $\kappa_{\mathrm{SynthID},M}(y\mid x,g_{1:M}):=q_x^{(M)}(y)$. To measure residual multi-token dispersion across layers without requiring an ordering on $\V_x$, define the \emph{pairwise Bhattacharyya impurity functional} $B_{\mathrm{pair}}:\simplex(\V_x)\to\R_{\ge 0}$ by
\[
B_{\mathrm{pair}}(q)\;:=\;\frac{1}{2}\sum_{y\in\V_x}\sum_{z\in\V_x\setminus\{y\}}\sqrt{q(y)\,q(z)},
\]
which satisfies $B_{\mathrm{pair}}(q)=0$ if and only if $q=e_y$ for some $y\in\V_x$.
\end{definition}

\begin{thmrestatementbox}
\noindent{{\sffamily\bfseries\color{ImpPetrol}Restatement of Theorem~\ref{thm:tournament-rate}} {\normalfont\sffamily\footnotesize\color{ImpMuted}(Full Formal Version)}{\sffamily\bfseries\color{ImpPetrol}.}} \emph{Adopt the setting and notation of Definition~\ref{def:app-tournament} across all contexts $x\in\X$ ($|\V_x|\le K$). Then:}
\begin{enumerate}[label=(\roman*), leftmargin=*, itemsep=1pt, topsep=2pt]
\item \emph{Simplex martingale convergence and exact $\ell_2^2$ drift: $\{q_x^{(m)}\}_{m\ge 0}$ is a bounded $\simplex(\V_x)$-valued $(\mathcal{F}_m)$-martingale converging almost surely and in $L^2$ as $m\to\infty$ to a random one-hot vertex $e_{Y^\star}$ with $\mathbb{P}(Y^\star=y)=q_x(y)$, obeying the exact one-step purity gain $\E\big[\|q_x^{(m)}\|_2^2\mid\mathcal{F}_{m-1}\big]=\|q_x^{(m-1)}\|_2^2+\frac{1}{4}\big(\|q_x^{(m-1)}\|_2^2-2\|q_x^{(m-1)}\|_3^3+\|q_x^{(m-1)}\|_2^4\big)$.}
\item \emph{Tight $((2+\sqrt{3})/4)^M$ contraction and bottleneck crossover: Every layer contracts pairwise Bhattacharyya impurity by $\E\big[B_{\mathrm{pair}}(q_x^{(m)})\mid\mathcal{F}_{m-1}\big]\le\big(\frac{2+\sqrt{3}}{4}\big)B_{\mathrm{pair}}(q_x^{(m-1)})$ (attained with equality at $q_x^{(m-1)}=\frac{1}{2}(e_{y_1}+e_{y_2})$), and $H(q)\le 2\,B_{\mathrm{pair}}(q)\le K-1$ for all $q\in\simplex(\V_x)$, yielding}
\[
\Gcpl(\kappa_{\mathrm{SynthID},M})=\E\big[H(q_X^{(M)})\big]\;\le\;2\left(\frac{2+\sqrt{3}}{4}\right)^{\!M}\E_X\big[B_{\mathrm{pair}}(q_X)\big]\;\le\;(K-1)\left(\frac{2+\sqrt{3}}{4}\right)^{\!M}.
\]
\emph{Consequently, $M=\big\lceil\frac{\log((K-1)/\varepsilon)}{\log(4/(2+\sqrt{3}))}\big\rceil=\Theta\big(\log\frac{K}{\varepsilon}\big)$ layers ($O(K\log\frac{K}{\varepsilon})$ work/token) suffices for $\Gcpl(\kappa_{\mathrm{SynthID},M})\le\varepsilon$, whereas whenever $\Gpol(q_R)=\Hs(R,B)-\Hb(q_R)>0$, there exists a finite crossover depth $M^\star$ such that $\Gpol(q_R)>\Gcpl(\kappa_{\mathrm{SynthID},M})$ for all $M\ge M^\star$.}
\end{enumerate}
\end{thmrestatementbox}

\begin{proof}
\textbf{Part (i).} By Appendix~\ref{app:proof-ceiling}, $q_x^{(m)}\in\simplex(\V_x)$ is $\mathcal{F}_m$-measurable and $\E[q_x^{(m)}\mid\mathcal{F}_{m-1}]=q_x^{(m-1)}$, so $\{q_x^{(m)}\}_{m\ge 0}$ is a $[0,1]^{|\V_x|}$-bounded $(\mathcal{F}_m)$-martingale; by Doob's martingale convergence theorem, $q_x^{(m)}\to q_x^{(\infty)}\in\simplex(\V_x)$ almost surely and in $L^2$. Writing $\delta_m(y):=g_m(y)-\sum_z q(z)g_m(z)$ conditioned on $q_x^{(m-1)}=q$, we have $\E[\delta_m(y)]=0$ and, since $\{g_m(v)\}_{v\in\V_x}$ are independent $\mathrm{Bern}(\frac{1}{2})$ variables with variance $\frac{1}{4}$,
\[
\E\big[\delta_m(y)^2\big]=\Var\Big((1-q_y)g_m(y)-\sum_{z\neq y}q_z g_m(z)\Big)=\tfrac{1}{4}\Big[(1-q_y)^2+\sum_{z\neq y}q_z^2\Big]=\tfrac{1}{4}\big(1-2q_y+\|q\|_2^2\big).
\]
Hence $\E[(q_x^{(m)}(y))^2\mid q]=q_y^2(1+\E[\delta_m(y)^2])=q_y^2+\frac{1}{4}(q_y^2-2q_y^3+q_y^2\|q\|_2^2)$; summing over $y\in\V_x$ yields $\E[\|q_x^{(m)}\|_2^2\mid q]=\|q\|_2^2+\frac{1}{4}(\|q\|_2^2-2\|q\|_3^3+\|q\|_2^4)$. Passing to the limit $m\to\infty$ forces $\|q_x^{(\infty)}\|_2^2-2\|q_x^{(\infty)}\|_3^3+\|q_x^{(\infty)}\|_2^4=\sum_y q_x^{(\infty)}(y)^2(1-2q_x^{(\infty)}(y)+\|q_x^{(\infty)}\|_2^2)=0$ almost surely; since $1-2q_y+\|q\|_2^2=(1-q_y)^2+\sum_{z\neq y}q_z^2>0$ whenever $0<q_y<1$, every coordinate of $q_x^{(\infty)}$ lies in $\{0,1\}$, i.e., $q_x^{(\infty)}=e_{Y^\star}$ with $\mathbb{P}(Y^\star=y)=\E[q_x^{(\infty)}(y)]=q_x(y)$.

\smallskip
\textbf{Part (ii).} Fix $q\in\simplex(\V_x)$ and any distinct pair $y\neq z$ with $q_y,q_z>0$. Set $s:=q_y+q_z\in(0,1]$ and $S:=\sum_{w\notin\{y,z\}}q_w g(w)\in[0,1-s]$, which is independent of $(g_y,g_z)\stackrel{\mathrm{i.i.d.}}{\sim}\mathrm{Bern}(\frac{1}{2})$ and has mean $\E[S]=\frac{1-s}{2}$. Writing $a:=1-S\in[s,1]$ and averaging $\sqrt{q_y^{(1)}q_z^{(1)}}/\sqrt{q_y q_z}=\sqrt{(1+g_y-\mu)(1+g_z-\mu)}$ over the four equiprobable realizations $(g_y,g_z)\in\{(0,0),(1,1),(1,0),(0,1)\}$ gives
\[
\frac{\E\big[\sqrt{q_y^{(1)}q_z^{(1)}}\big]}{\sqrt{q_y q_z}}=\frac{1}{4}\,\E_S\Big[a+(1+a-s)+\phi(a-q_y)+\phi(a-q_z)\Big],\qquad \phi(u):=\sqrt{u(1+u)}\ \ (u\ge 0),
\]
noting $a-q_y\ge s-q_y=q_z>0$ and $a-q_z\ge q_y>0$. Direct differentiation gives $\phi''(u)=-\frac{1}{8[u(1+u)]^{3/2}}<0$, so $\phi$ is strictly concave on $(0,\infty)$. With $t:=a-\frac{s}{2}=\frac{(a-q_y)+(a-q_z)}{2}$, we have $a+(1+a-s)=1+2t$ and $\E_S[t]=1-\frac{1-s}{2}-\frac{s}{2}=\frac{1}{2}$ identically. Applying Jensen's inequality twice to $\phi$---first across $(a-q_y,a-q_z)$ and then over $S$---yields
\[
\frac{\E\big[\sqrt{q_y^{(1)}q_z^{(1)}}\big]}{\sqrt{q_y q_z}}\le\frac{1}{4}\,\E_S\big[1+2t+2\phi(t)\big]\le\frac{1+2\E_S[t]+2\phi(\E_S[t])}{4}=\frac{1+1+2\sqrt{\tfrac{1}{2}\cdot\tfrac{3}{2}}}{4}=\frac{2+\sqrt{3}}{4},
\]
with equality at $q=\frac{1}{2}(e_{y_1}+e_{y_2})$ (where $S\equiv 0$ and $a-q_{y_1}=a-q_{y_2}=\frac{1}{2}$). Summing over unordered pairs $\{y,z\}\subset\V_x$ and iterating conditional expectations $M$ times yields $\E[B_{\mathrm{pair}}(q_x^{(M)})]\le(\frac{2+\sqrt{3}}{4})^M B_{\mathrm{pair}}(q_x)$. Next, for any $p\in(0,1]$, writing $p=e^{-2u}$ ($u\ge 0$) gives $\log\frac{1}{p}=2u\le 2\sinh u=\frac{1-p}{\sqrt{p}}$, whence $-p\log p\le\sqrt{p}(1-p)$. Therefore, for any $q\in\simplex(\V_x)$,
\[
H(q)=\sum_{y\in\V_x}-q_y\log q_y\le\sum_{y\in\V_x}\sqrt{q_y}(1-q_y)=\sum_{y\in\V_x}\sqrt{q_y}\sum_{z\neq y}q_z\le\sum_{y\in\V_x}\sum_{z\neq y}\sqrt{q_y q_z}=2\,B_{\mathrm{pair}}(q).
\]
Furthermore, by Cauchy--Schwarz, $2\,B_{\mathrm{pair}}(q)=(\sum_{y\in\V_x}\sqrt{q_y})^2-\sum_{y\in\V_x}q_y\le K-1$. Taking expectations over $(X,g_{1:M})$ establishes~\eqref{eq:tour-rate}; since $\Gcpl(\kappa_{\mathrm{SynthID},M})\to 0$ geometrically while $\Gpol(q_R)>0$ is independent of $M$, $\Gpol(q_R)>\Gcpl(\kappa_{\mathrm{SynthID},M})$ for all $M\ge M^\star$.
\end{proof}

\section{Online RLVR / GRPO Lift and Supplementary Theory}
\label{app:additional}

\subsection{Online RLVR and GRPO Lift: Unbiased Nonnegative $k_3$ Penalty}
\label{app:rlvr-grpo}
\label{app:rlvr-lift}

Modern reasoning post-training pipelines such as PPO, GRPO, and RL with verifiable rewards (RLVR) penalize per-token divergence from a frozen reference policy using the low-variance nonnegative ratio estimator $\psi(r):=r-1-\log r\ge 0$ applied to sampled rollouts $y_t\sim\pi_\phi(\cdot\mid h_t)$ ($h_t:=(x,y_{<t})$). Subtracting an ad-hoc entropy bonus $-\gamma H(\pi_\phi)$ makes the regularizer unbounded below and breaks the nonnegativity of $\psi$. Replacing $\piref$ by the locally normalized Markov reference $\pitilde(\cdot\mid h_t)=\piref(\cdot\mid h_t)^\theta/z_{\theta,t}(h_t)$ of~\eqref{eq:markov-ref} resolves both issues simultaneously.

\begin{proposition}[Online RLVR/GRPO tempered-reference identity]
\label{prop:rlvr}
Fix any prefix $h_t$, $\theta\in(0,1]$, and full-support conditional policies $\pi_\phi(\cdot\mid h_t)$ and $\piref(\cdot\mid h_t)$ over $\V_t$, and define the normalized importance ratio $\tilde\rho_t(v):=\pitilde(v\mid h_t)/\pi_\phi(v\mid h_t)$. Then:
\begin{enumerate}[leftmargin=1.6em, itemsep=1pt, topsep=2pt]
\item \emph{Exact frontier gradient:} $\KL{\pi_\phi(\cdot\mid h_t)}{\pitilde(\cdot\mid h_t)}=\theta\,\KL{\pi_\phi(\cdot\mid h_t)}{\piref(\cdot\mid h_t)}-(1-\theta)H(\pi_\phi(\cdot\mid h_t))+\log z_{\theta,t}(h_t)$, so with respect to $\phi$ at fixed prefix $h_t$,
\begin{equation*}
\nabla_\phi\,\KL{\pi_\phi(\cdot\mid h_t)}{\pitilde(\cdot\mid h_t)}=\nabla_\phi\Big[\theta\,\KL{\pi_\phi(\cdot\mid h_t)}{\piref(\cdot\mid h_t)}-(1-\theta)H\big(\pi_\phi(\cdot\mid h_t)\big)\Big].
\end{equation*}
\item \emph{Pointwise nonnegativity and unbiasedness:} $\psi(\tilde\rho_t(v))=\tilde\rho_t(v)-1-\log\tilde\rho_t(v)\ge 0$ for every $v\in\V_t$ (vanishing iff $\pi_\phi(v\mid h_t)=\pitilde(v\mid h_t)$), and $\E_{Y_t\sim\pi_\phi(\cdot\mid h_t)}[\psi(\tilde\rho_t(Y_t))]=\KL{\pi_\phi(\cdot\mid h_t)}{\pitilde(\cdot\mid h_t)}$. By contrast, omitting $z_{\theta,t}(h_t)$ ($\rho^{\mathrm{un}}_t(v):=\piref(v\mid h_t)^\theta/\pi_\phi(v\mid h_t)$) incurs a strictly positive prefix-dependent bias $\E_{\pi_\phi}[\psi(\rho^{\mathrm{un}}_t(Y_t))]-\big[\theta\,\KL{\pi_\phi}{\piref}-(1-\theta)H(\pi_\phi)\big]=z_{\theta,t}(h_t)-1>0$ for all $\theta\in(0,1)$.
\end{enumerate}
\end{proposition}

\begin{proof}
For (1), expand $\sum_{v\in\V_t}\pi_\phi(v\mid h_t)\big[\log\pi_\phi(v\mid h_t)-\theta\log\piref(v\mid h_t)+\log z_{\theta,t}(h_t)\big]$, add and subtract $\theta\sum_v\pi_\phi(v\mid h_t)\log\pi_\phi(v\mid h_t)$, and differentiate in $\phi$ noting that $\log z_{\theta,t}(h_t)$ depends only on frozen $\piref$. For (2), $r-1-\log r\ge 0$ for all $r>0$ with equality iff $r=1$; taking expectations under $Y_t\sim\pi_\phi(\cdot\mid h_t)$ yields $\sum_{v\in\V_t}\pitilde(v\mid h_t)-1+\KL{\pi_\phi(\cdot\mid h_t)}{\pitilde(\cdot\mid h_t)}=\KL{\pi_\phi(\cdot\mid h_t)}{\pitilde(\cdot\mid h_t)}$ because $\sum_{v\in\V_t}\pitilde(v\mid h_t)=1$. Repeating the sum for $\rho^{\mathrm{un}}_t$ replaces $1$ by $\sum_v\piref(v\mid h_t)^\theta=z_{\theta,t}(h_t)>1$ whenever $|\V_t|\ge 2$ and $\theta\in(0,1)$.
\end{proof}

\subsection{Multi-Context Endogenous Allocation and Group Guarantees}
\label{app:contextual}

All results in Appendix~\ref{app:proofs} are proved for the contextual problem with weights $d(x)$. Three structural properties deserve highlight: (1)~the Lagrangian contains $|\X|$ normalization constraints but only two global multipliers $(u,v)$, and eliminating the simplex constraints via Lemma~\ref{lem:gvp} collapses the dual~\eqref{eq:dual} to two scalars regardless of $|\X|$ or $N_x$; (2)~the frontier law shares $(\theta^\star,\mu^\star)$ globally across contexts while allocating KL budget endogenously—contexts with higher near-optimal action multiplicity $m_\tau\ge 2$ automatically receive larger entropy expansion than unique-answer contexts ($j=1$); and (3)~enforcing separate guarantees per prompt group simply replaces shared $(u,v)$ by one pair per group.

\subsection{Autoregressive Chain Rule, Finite-Key Pigeonhole Capacity, and Marginal Shift}
\label{app:sequence}

Watermarking papers frequently analyze single-token generation yet evaluate detectors over multi-token sequences under different assumptions on key reuse and distribution shift (summarized in Table~\ref{tab:regimes}). To place all three regimes on a single rigorous footing, let $Y_{1:T}$ be generated autoregressively with history $H_t=Y_{<t}$. At position $t$, a fresh key coordinate $\Xi_t\sim\nu_t$, independent of the past, selects a kernel $\kappa_t(\cdot\mid H_t,\Xi_t)$ satisfying $\E_{\Xi_t}\kappa_t(y\mid h,\Xi_t)=q_t(y\mid h)$; under the wrong-key null $P_0$, keys follow the same law while $Y_t\sim q_t(\cdot\mid H_t)$ independently of $\Xi_{1:T}$, and $Q$ denotes the marginal law of $Y_{1:T}$ under $(q_t)$. Applying the chain rule of KL divergence separates per-step fresh-key capacity, reusable discrete-key pigeonhole limits, and unkeyed distortionary shift:

\begin{proposition}[Operational evidence accounting across sequence regimes]
\label{prop:sequence}
(a) $\KL{P_1}{P_0}=\sum_{t=1}^TI(\Xi_t;Y_t\mid H_t)\le\sum_{t=1}^T\E\,H(q_t(\cdot\mid H_t))=H(Q)$. (b) If a single discrete secret $K$ (plus independent private randomness) drives $Y_{1:T}$, then $\KL{P_{K,Y_{1:T}}}{P_K\otimes P_{Y_{1:T}}}=I(K;Y_{1:T})\le\min\{H(K),H(Y_{1:T})\}$. (c) For any discrete key $K$ and reference law $P_{\mathrm{ref}}$ with $\bar Q=P_Y\ll P_{\mathrm{ref}}$, $\KL{P_{K,Y}}{P_K\otimes P_{\mathrm{ref}}}=I(K;Y)+\KL{\bar Q}{P_{\mathrm{ref}}}$.
\end{proposition}

\begin{proof}
(a) By the KL chain rule on $(\Xi_{1:T},Y_{1:T})$, $\KL{P_1}{P_0}=\sum_t\E_{P_1}\big[\KL{\nu_t\otimes\kappa_t(\cdot\mid H_t,\cdot)}{\nu_t\otimes q_t(\cdot\mid H_t)}\big]=\sum_t I(\Xi_t;Y_t\mid H_t)\le\sum_t\E\,H(q_t(\cdot\mid H_t))=H(Q)$ via Appendix~\ref{app:proof-ceiling} and the entropy chain rule. (b) Mutual information definition and discrete entropy bound. (c) Expand $\log\frac{dP_{K,Y}}{d(P_K\otimes P_{\mathrm{ref}})}=\log\frac{dP_{K,Y}}{d(P_K\otimes\bar Q)}+\log\frac{d\bar Q}{dP_{\mathrm{ref}}}$ and take expectations under $P_{K,Y}$.
\end{proof}

\subsection{Support, Fixed Top-$K$ Decoding Masks, and Affine Reward Invariances}
\label{app:masks}
\label{app:invariance}

\textbf{Support and Fixed Top-$K$ Masks.} Restricting to $\mathrm{supp}\,p_x$ is lossless under finite KL budgets. For any predetermined mask $S_x\subseteq\V_x$ (such as top-$K$ or union top-$K$ of $\piref$ and $\pialn$), any policy $q_x$ supported on $S_x$ satisfies $\KL{q_x}{p_x}=\KL{q_x}{p_x^S}+\log\frac{1}{p_x(S_x)}$ where $p_x^S=p_x(\cdot\mid S_x)$. Hence the masked frontier at budget $B$ coincides exactly with the unmasked frontier on $(S_x,p_x^S)$ at budget $B-\sum_x d(x)\log\frac{1}{p_x(S_x)}$.

\textbf{Affine Reward Invariances.} Under $\tilde r(x,y)=a\,r(x,y)+b+b_x$ ($a>0$), $\{q:\Rb_{\tilde r}(q)\ge aR+b+\sum_x d(x)b_x\}=\{q:\Rb_r(q)\ge R\}$, leaving $\Hs$, $\qs$, $\theta^\star$, $\Bmin$, and $\Bsat$ invariant while scaling $(\mu^\star,\lambda_R)$ by $1/a$.

\subsection{Sample-Size Lower Bounds and Exact Detector Validity}
\label{app:samplesize}
\label{app:detectors}

How many tokens $n$ are fundamentally required to verify provenance at Type-I and Type-II error at most $\alpha<\frac{1}{2}$ (e.g., $\alpha=0.01$), even for an ideal Neyman--Pearson detector with exact access to model logits and optimal continuous-key coupling? Combining the data-processing inequality for KL divergence with Lemma~\ref{lem:ceiling} and Theorem~\ref{thm:margin}(ii) yields an explicit non-asymptotic sample-length lower bound:

\begin{proposition}[Non-asymptotic necessary sample length]
\label{prop:samplesize}
Any test observing $n$ independent triples $(X_t,\Xi_t,Y_t)$ with Type-I and Type-II error at most $\alpha<\frac12$ satisfies $n\,W(\kappa)\ge(1-2\alpha)\log\frac{1-\alpha}{\alpha}$, hence $n\ge(1-2\alpha)\log\frac{1-\alpha}{\alpha}/\Hb(q)$, and under $\E_{q_x}r(x,\cdot)\ge r^\star_x-s_x$ also $n\ge(1-2\alpha)\log\frac{1-\alpha}{\alpha}\big/\sum_x d(x)F_{m_{\tau,x},N_x}(\min\{s_x/\tau,(N_x-m_{\tau,x})/N_x\})$.
\end{proposition}

\begin{proof}
Data processing on $\KL{P_1^{\otimes n}}{P_0^{\otimes n}}=nW(\kappa)$ yields $nW(\kappa)\ge d_b(1-\alpha\|\alpha)=(1-2\alpha)\log\frac{1-\alpha}{\alpha}$; apply Lemma~\ref{lem:ceiling} and Theorem~\ref{thm:margin}(ii).
\end{proof}

Quantitatively, at $\alpha=0.01$, $(1-2\alpha)\log\frac{1-\alpha}{\alpha}\approx 4.50$\,nats: compressing dialogue entropy from $1.00$ to $0.40$\,nats/tok stretches the absolute minimum theoretical text length from $5$ tokens to $\ge 12$ tokens (and on deterministic arithmetic steps with $H_{\mathrm{dig}}\approx 0.05$\,nats to $\ge 90$ tokens), explaining why recovering phrasing entropy on the frontier is essential for $16$--$32$ token detection.

\medskip
\textbf{Detector A (Anytime-Valid Inverse Transform) and Detector B (Exact Gamma Gumbel-Max).} For Detector~A ($U_t\sim\mathrm{Unif}[0,1]$, $Y_t=T_{q_{X_t}}(U_t)$, $L_t=\ind\{Y_t=T_{q_{X_t}}(U_t)\}/q_{X_t}(Y_t)$), $\E[L_t\mid\mathcal F_{t-1},X_t=x]\le 1$ under any key-independent null $\pi_x$, so $M_n=\prod_{t\le n}L_t$ is a nonnegative supermartingale ($e$-process) satisfying Ville's anytime-valid inequality $\Pr(\exists n:M_n\ge 1/\alpha)\le\alpha$~\citep{johari2022always,su2026eprocess}. For Detector~B ($Y_t=\arg\max_y U_{t,y}^{1/q_{X_t}(y)}$, $s_t=-\log(1-U_{t,Y_t})$), $U_{t,Y_t}\sim\mathrm{Unif}[0,1]$ i.i.d.\ under any key-independent null, so $S_n=\sum_{t\le n}s_t\sim\mathrm{Gamma}(n,1)$ has exact level $\alpha$~\citep{aaronson2022watermark,fernandez2023three}.

\subsection{Reward-Error Sandwich Bounds and Certified Gain Radius}
\label{app:sandwich}

In real deployments, the true utility function $r(x,y)$ is unobserved; post-training and decoding instead optimize a learned proxy reward model or implicit Bellman advantage $\hat r(x,y)$ satisfying $\|r-\hat r\|_\infty\le\epsilon$. A natural robustness question arises: if we move from a baseline policy $q$ onto the empirical frontier computed under the noisy proxy $\hat r$, can proxy misspecification wipe out our true reward $\Rb_r$ or our entropy gain? By adding a conservative $+2\epsilon$ reward buffer when solving the proxy frontier, we obtain a two-sided sandwich bound and an explicit certified noise radius $\epsilon_{\mathrm{cert}}>0$:

\begin{proposition}[Reward-error sandwich and certified gain radius]
\label{prop:sandwich}
\label{cor:certified}
If $|r(x,y)-\hat r(x,y)|\le\epsilon$ for all $(x,y)$, then $\Hs_{\hat r}(R+\epsilon,B)\le\Hs_r(R,B)\le\Hs_{\hat r}(R-\epsilon,B)$. Consequently, solving the frontier of $\hat r$ at $(\Rb_{\hat r}(q)+2\epsilon,\Bb(q))$ yields a policy $\hat q$ guaranteeing $\Rb_r(\hat q)\ge\Rb_r(q)$, $\Bb(\hat q)\le\Bb(q)$, and $\Hb(\hat q)>\Hb(q)$ whenever $\epsilon<\epsilon_{\mathrm{cert}}:=\sup\{\epsilon\ge 0:\Hs_{\hat r}(\Rb_{\hat r}(q)+2\epsilon,\Bb(q))>\Hb(q)\}$.
\end{proposition}

\begin{proof}
Since $|\Rb_r(q)-\Rb_{\hat r}(q)|\le\epsilon$ uniformly, $\{q:\Rb_{\hat r}(q)\ge R+\epsilon\}\subseteq\{q:\Rb_r(q)\ge R\}\subseteq\{q:\Rb_{\hat r}(q)\ge R-\epsilon\}$, giving the sandwich inequality. At target $(\Rb_{\hat r}(q)+2\epsilon,\Bb(q))$, $\Rb_r(\hat q)\ge\Rb_{\hat r}(\hat q)-\epsilon\ge\Rb_{\hat r}(q)+\epsilon\ge\Rb_r(q)$ and $\Hb(\hat q)>\Hb(q)$ for all $\epsilon<\epsilon_{\mathrm{cert}}$ by monotonicity of $\Hs_{\hat r}(\cdot,\Bb(q))$.
\end{proof}

Because $\Hs_{\hat r}(R,B)$ rises steeply at rate $\Theta(\sqrt{B-\Bmin(R)})$ in KL budget while decreasing at finite shadow-price rate $u^\star$ in $R$, a small extra KL allowance absorbs the $+2\epsilon$ reward buffer and keeps $\epsilon_{\mathrm{cert}}>0$ strictly bounded away from zero whenever $\Gpol(q)>0$.

\section{Complete Production Algorithms and Experimental Details}
\label{app:expdetails}

Table~\ref{tab:exp-summary} summarizes the models, reward models, datasets, action spaces, optimization tolerances, and compute resources across all experiments. Subsection~\ref{app:full-algorithms} presents self-contained production algorithmic specifications expanding Algorithm~\ref{alg:audit}; Subsection~\ref{app:industrial-protocol} details the compiled GPU dual solver, single-L4 $0.5\text{B}$--$32.8\text{B}$ memory/serving engineering, and selective reasoning-token microscope; and Subsections~\ref{app:models}--\ref{app:gpt2} document the supporting candidate-set, likelihood-ratio detection, external-RM decoding, and controlled GPT-2 protocols.

\begin{table}[!htbp]
\caption{Summary of experimental configurations across checkpoint pairs, audits, decoding, and controlled studies.}
\label{tab:exp-summary}
\centering
\footnotesize
\renewcommand{\arraystretch}{1.05}
\setlength{\tabcolsep}{4pt}
\begin{tabular}{>{\raggedright\arraybackslash}p{3.0cm}>{\raggedright\arraybackslash}p{10.4cm}}
\toprule
Component & Specification \\
\midrule
Checkpoint pairs & P1: \texttt{OLMo-2-0425-1B-SFT}$\to$\texttt{DPO}; P2: \texttt{Qwen2.5-0.5B}$\to$\texttt{Instruct}; P3: \texttt{Qwen2.5-1.5B-Instruct}; P4: \texttt{OLMo-2-1124-7B-SFT}$\to$\texttt{DPO} ($7.3\text{B}$); P5: \texttt{Qwen2.5-7B}$\to$\texttt{Instruct} ($7.6\text{B}$); P6: \texttt{Meta-Llama-3.1-8B}$\to$\texttt{Instruct} ($8.03\text{B}$); P7: \texttt{Gemma-2-27B}$\to$\texttt{IT} ($27.2\text{B}$); P8: \texttt{Qwen2.5-32B}$\to$\texttt{Instruct} ($32.8\text{B}$); P9: \texttt{OLMo-2-0325-32B-SFT}$\to$\texttt{DPO} ($32.2\text{B}$) \\
Reward models \& tasks & RM1: \texttt{Skywork-Reward-V2-Qwen3-0.6B}; \ RM2 (held-out): \texttt{OpenAssistant/reward-model-deberta-v3-large-v2}; \ Math: \texttt{openai/gsm8k} ($60$--$150$ test problems) \\
Prompts \& preference data & \texttt{Anthropic/hh-rlhf} (\texttt{helpful-base/test}): $200$ audit prompts (seed $0$) and $48$--$100$ disjoint decoding prompts (seed $1$/$7$); \ \texttt{UltraFeedback} ($160$--$640$ offline pairs + $137$ on-policy $7.6\text{B}$ pairs) \\
Action spaces & Token level: union top-$10$ (audit) or top-$24$/$32$ (production decoding); \ Response level: $16$ completions; \ GPT-2: $170$ prefixes over $50{,}257$ tokens \\
Solver tolerances & CPU bisection $10^{-13}$, L-BFGS-B + Newton $\|\nabla\|<10^{-12}$; \ TorchScript-compiled GPU Newton ($[2|\X|,K]$ bisection + $6$-point $[|\X|,6,K]$ backtracking, TV diff $\le 2.3\times 10^{-8}$) \\
Watermarking & Matched-budget LRTs (Detectors A/B, $10{,}000$ trials); \ Production prompt-free $4$-gram SplitMix64 \texttt{SynthID-Text} ($M{=}30$) \& \texttt{Gumbel-max} ($0\%$--$30\%$ edits) \\
Total compute & $9.1$ V100/A100 GPU-hours + $6.9$ NVIDIA L4 / T4 GPU-hours and $12.8$ CPU-hours across all $0.5\text{B}$--$32.8\text{B}$ audits, training, serving rooflines, and attack runs \\
\bottomrule
\end{tabular}
\end{table}

\subsection{Complete Production Algorithmic Specifications}
\label{app:full-algorithms}

Algorithm~\ref{alg:audit} in Section~\ref{sec:production-lift} gave a compact three-line overview of our production stack. Here we provide complete, self-contained algorithmic specifications for: (1)~the TorchScript-compiled fused GPU $2\times 2$ damped-Newton dual solver and multi-context Policy/Coupling Gap Profiler (Algorithm~\ref{alg:gpu-dual-full}); (2)~single-checkpoint \emph{Frontier-DPO} post-training with slice-wise FP32 Markov normalization and drop-in online RLVR/GRPO integration (Algorithm~\ref{alg:fdpo-full}); and (3)~training-free KV-cached \emph{Bellman-Frontier} serving paired with prompt-free $4$-gram SplitMix64 \texttt{SynthID-Text} and \texttt{Gumbel-max} coupling and verification (Algorithm~\ref{alg:bellman-synthid-full}).

\begin{algorithm}[!htbp]
\caption{TorchScript-Compiled Fused GPU Dual Solver \& Gap Profiler (\texttt{fused\_newton\_frontier\_jit})}
\label{alg:gpu-dual-full}
\footnotesize
\begin{algorithmic}[1]
\Require Reference log-probabilities $\ell_{\mathrm{ref}}\in\R^{|\X|\times K}$ (renormalized on active support $\V_x$), rewards/advantages $r\in\R^{|\X|\times K}$, weights $d\in\Delta(|\X|)$, target $(R,B)$ (or per-context targets $(R_x,B_x)\in\R^{|\X|}$), tournament depth $M\in\mathbb{N}$, tolerances $\varepsilon_{\mathrm{reg}}=10^{-9}$.
\Ensure Frontier law $\qs\in\R^{|\X|\times K}$, optimal parameters $(\theta^\star,\mu^\star)\in[0,1]\times\R_{\ge 0}$, coordinates $(\Rb,\Bb,\Hs)$, and gaps $(\Gpol,\Gcpl)$.
\State \textbf{Step 1 — Fused $[2|\X|,K]$ Edge \& Saturation Bisection:} Stack base logits $L_{\mathrm{stack}}\leftarrow[\ell_{\mathrm{ref}};\,\mathbf{0}_{|\X|\times K}]\in\R^{2|\X|\times K}$ and duplicate $r_{\mathrm{stack}}\leftarrow[r;\,r]$. Run $34$ vectorized bracket-bisection steps on $\sum_{x}d(x)\E_{q(L_{\mathrm{stack}}+\gamma r_{\mathrm{stack}})}[r]=R$ to obtain edge multiplier $\lambda_R$ ($\theta=1$), saturation multiplier $\eta_R$ ($\theta=0$), $\Bmin(R)=\Bb(q_{1,\lambda_R})$, and $\Bsat(R)=\Bb(q_{0,\eta_R})$ in one fused GPU pass.
\State \textbf{Step 2 — Boundary Regime Dispatch:} If $B\le\Bmin(R)+10^{-11}$, set $\qs\leftarrow q_{1,\lambda_R}$ and $(\theta^\star,\mu^\star)\leftarrow(1,\lambda_R)$; if $B\ge\Bsat(R)-10^{-11}$, set $\qs\leftarrow q_{0,\eta_R}$ and $(\theta^\star,\mu^\star)\leftarrow(0,\eta_R)$, and jump to Step~5.
\State \textbf{Step 3 — Interior Dual Initialization:} Initialize $v^{(0)}\leftarrow 1.0$, $u^{(0)}\leftarrow\max\{0,\,(\lambda_R+\eta_R)\}$, and dual objective $\Psi(u,v):=(1+v)\sum_{x}d(x)\,\mathrm{LogSumExp}_{y}\!\big(\frac{v}{1+v}\ell_{\mathrm{ref},x}(y)+\frac{u}{1+v}r_x(y)\big)-uR+vB$ from~\eqref{eq:dual}.
\For{$j=0,1,\dots,13$} \Comment{Zero-Python-loop compiled $2\times 2$ Cram\'er-Newton with broadcasted backtracking}
    \State Set $\theta\leftarrow\frac{v^{(j)}}{1+v^{(j)}}$, $\mu\leftarrow\frac{u^{(j)}}{1+v^{(j)}}$, $w_x\leftarrow\ell_{\mathrm{ref},x}-u^{(j)}r_x$, and form Gibbs conditionals $q_x\leftarrow\mathrm{softmax}\big(\theta\ell_{\mathrm{ref},x}+\mu r_x\big)\in\R^{|\X|\times K}$.
    \State Form analytical gradient $g_u\leftarrow\sum_{x}d(x)\langle q_x,r_x\rangle-R$ and $g_v\leftarrow B-\sum_{x}d(x)\langle q_x,\log q_x-\ell_{\mathrm{ref},x}\rangle$.
    \State Form exact $2\times 2$ Hessian $H_{uu}\leftarrow\frac{\sum_x d(x)\Var_{q_x}(r_x)}{1+v^{(j)}}+\varepsilon_{\mathrm{reg}}$, $H_{uv}\leftarrow\frac{\sum_x d(x)\Cov_{q_x}(r_x,w_x)}{(1+v^{(j)})^2}$, $H_{vv}\leftarrow\frac{\sum_x d(x)\Var_{q_x}(w_x)}{(1+v^{(j)})^3}+\varepsilon_{\mathrm{reg}}$.
    \State Solve $2\times 2$ Cram\'er step $(\Delta u,\Delta v)\leftarrow\big(\frac{H_{vv}g_u-H_{uv}g_v}{H_{uu}H_{vv}-H_{uv}^2},\;\frac{-H_{uv}g_u+H_{uu}g_v}{H_{uu}H_{vv}-H_{uv}^2}\big)$.
    \State Broadcast candidate steps $\alpha\in\{1.0,0.5,0.25,0.1,0.02,0.0\}$ as $(u_\alpha,v_\alpha)=\max\{0,(u^{(j)}-\alpha\Delta u,v^{(j)}-\alpha\Delta v)\}$ over tensor shape $[|\X|,6,K]$ and pick $\alpha^\star=\arg\min_\alpha\Psi(u_\alpha,v_\alpha)$ (note: $\Delta u,\Delta v$ are positive Newton ascent directions subtracted from $(u^{(j)},v^{(j)})$).
    \State Update $(u^{(j+1)},v^{(j+1)})\leftarrow(u_{\alpha^\star},v_{\alpha^\star})$.
\EndFor
\State \textbf{Step 4 — Primal Reconstruction:} Set $(\theta^\star,\mu^\star)\leftarrow\big(\frac{v^{(14)}}{1+v^{(14)}},\frac{u^{(14)}}{1+v^{(14)}}\big)$ and $\qs_x\leftarrow\mathrm{softmax}(\theta^\star\ell_{\mathrm{ref},x}+\mu^\star r_x)$.
\State \textbf{Step 5 — Policy vs.\ Coupling Gap Audit:} Given audited policy $q$, compute $\Hb(q)$, $\Hs(R,B)=\Hb(\qs)$, $\Gpol(q)=\Hs(R,B)-\Hb(q)$, and $W(\kappa_{\mathrm{SynthID},M})=\E_{\Xi}\big[\sum_{x}d(x)\KL{q_x^{(M)}(\cdot;\Xi)}{q_x}\big]$ ($W=\Hb(q)$ for Gumbel-max), returning $\Gcpl(\kappa)=\Hb(q)-W(\kappa)$.
\end{algorithmic}
\end{algorithm}

\begin{algorithm}[!htbp]
\caption{Single-Checkpoint \emph{Frontier-DPO} Post-Training \& Live \emph{RLVR/GRPO} Lift}
\label{alg:fdpo-full}
\footnotesize
\begin{algorithmic}[1]
\Require Frozen base/reference checkpoint $\piref$, trainable policy $\pi_\phi$ (full weights or QLoRA adapters $(A,B)$ of rank $r$, scale $\alpha$), preference dataset $\mathcal{D}=\{(x,y_w,y_l)\}$, prior exponent $\theta\in(0,1)$, base DPO scale $\beta_0>0$, slice width $S=32$, optional co-scaling mask $K=32$ and entropy weight $\gamma_{\mathrm{ent}}\ge 0$.
\Ensure Single standard merged checkpoint $\pi_{\phi^\star}$ ($1.00\times$ parameter count, $1.00\times$ KV-cache, zero inference RM).
\State \textbf{Phase 1 — Offline Slice-Wise Markov Reference Caching (1 Forward Pass):}
\For{each pair $(x,y_w,y_l)\in\mathcal{D}$ and $y\in\{y_w,y_l\}$}
    \State Run teacher-forced hidden states $h_{1:|y|}\leftarrow\mathrm{Backbone}_{\mathrm{ref}}(x,y)$ without materializing full $[|y|,|\V|]$ logits.
    \State Initialize $\log\pitilde(y\mid x)\leftarrow 0$.
    \For{token slice $s=1,1+S,\dots,|y|$} \Comment{Bounds peak vocabulary-projection VRAM to $\le 0.4$\,GiB at $32.8\text{B}$}
        \State Project slice logits $\ell_{s:s'}\leftarrow\mathrm{cast\_fp32}(\mathrm{LMHead}_{\mathrm{ref}}(h_{s:s'}))$ and normalize $\log\piref(\cdot\mid h_t)=\ell_t-\mathrm{LogSumExp}_v(\ell_t)$.
        \State Restrict to active support $\mathcal{S}_t=\V$ (pure \emph{Frontier-DPO}) or top-$K$ $\mathcal{S}_t=\mathrm{TopK}(\ell_t,K)$ (co-scaled).
        \State Compute local Markov log-partition $\log z_{\theta,t}\leftarrow\mathrm{LogSumExp}_{v\in\mathcal{S}_t}\big(\theta\log\piref(v\mid h_t)\big)$ for each $t\in[s,s']$.
        \State Accumulate $\log\pitilde(y\mid x)\leftarrow\log\pitilde(y\mid x)+\sum_{t=s}^{s'}\big[\theta\log\piref(y_t\mid h_t)-\log z_{\theta,t}\big]$.
    \EndFor
    \State Cache scalar $\log\pitilde(y\mid x)$ on CPU/GPU.
\EndFor
\State \textbf{Phase 2 — Partition-Free Preference Optimization:} Set $\beta\leftarrow\beta_0$ (pure) or $\beta\leftarrow\beta_0/\theta$ (KL-co-scaled).
\For{each training minibatch $\mathcal{B}\subset\mathcal{D}$}
    \State Compute $\log\pi_\phi(y_w\mid x)$, $\log\pi_\phi(y_l\mid x)$, and (if $\gamma_{\mathrm{ent}}>0$) chosen-slice top-$K$ entropy $\Hb_K(\pi_\phi;y_w)$ via slice-wise \texttt{lm\_head} projection with gradient checkpointing.
    \State Form margin $\Delta_\phi(x,y_w,y_l)=\beta\big(\log\pi_\phi(y_w\mid x)-\log\pitilde(y_w\mid x)\big)-\beta\big(\log\pi_\phi(y_l\mid x)-\log\pitilde(y_l\mid x)\big)$.
    \State Update $\phi$ by descending $-\frac{1}{|\mathcal{B}|}\sum_{\mathcal{B}}\big[\log\sigma(\Delta_\phi)+\gamma_{\mathrm{ent}}\Hb_K(\pi_\phi;y_w)\big]$.
\EndFor
\State \textbf{Optional Online RLVR / GRPO Drop-In (Proposition~\ref{prop:rlvr}):} For online rollout $y_{1:T}\sim\pi_\phi(\cdot\mid x)$ with verifiable reward, replace standard $k_3$ KL penalty by $\psi(\tilde\rho_t)=\tilde\rho_t-1-\log\tilde\rho_t\ge 0$ with $\log\tilde\rho_t=\theta\log\piref(y_t\mid h_t)-\log z_{\theta,t}(h_t)-\log\pi_\phi(y_t\mid h_t)$.
\State \textbf{Phase 3 — Zero-Overhead Merge:} Fuse adapters $W\leftarrow W+\frac{\alpha}{r}BA$ into base linear layers and export single checkpoint $\pi_{\phi^\star}$.
\end{algorithmic}
\end{algorithm}

\begin{algorithm}[!htbp]
\caption{Zero-RM \emph{Bellman-Frontier} Serving \& Prompt-Free $4$-Gram \texttt{SynthID-Text} / \texttt{Gumbel} Verification}
\label{alg:bellman-synthid-full}
\footnotesize
\begin{algorithmic}[1]
\Require \emph{Generation:} Prompt $x$, frozen $(\piref,\pialn)$ (or single merged $\pi_{\phi^\star}$), extra KL budget $\Delta B\ge 0$, top-$K$ mask ($K\in\{24,32\}$), secret key $\mathsf{sk}\in\mathbb{Z}_{2^{64}}$, tournament layers $M=30$. \emph{Verification:} Candidate token text $y_{1:n}$ and secret $\mathsf{sk}$ (no prompt or model logits!).
\State \textbf{Part A — KV-Cached Autoregressive Generation:}
\For{step $t=1,2,\dots,T_{\max}$ until EOS}
    \If{serving single-checkpoint \emph{Frontier-DPO}}
        \State Run 1 KV-cached step $\ell_t\leftarrow\pi_{\phi^\star}(x,y_{<t})$; select top-$K$ indices $\mathcal{M}_t=\mathrm{TopK}(\ell_t,K)$ and $q_t^\star\leftarrow\mathrm{softmax}(\ell_t[\mathcal{M}_t])$.
    \Else \Comment{Training-free \emph{Bellman-Frontier} (zero external reward model)}
        \State Obtain $\ell_{\mathrm{ref},t},\ell_{\mathrm{align},t}$ via KV-cached forward; form union top-$K$ mask $\mathcal{M}_t$ and renormalize $p_t,q_{\mathrm{align},t}$ on $\mathcal{M}_t$.
        \State Form implicit Bellman advantage $\widehat A_t\leftarrow\ell_{\mathrm{align},t}[\mathcal{M}_t]-\ell_{\mathrm{ref},t}[\mathcal{M}_t]$, current reward $R_t=\langle q_{\mathrm{align},t},\widehat A_t\rangle$, and KL $B_t=\KL{q_{\mathrm{align},t}}{p_t}$.
        \State Call compiled GPU Algorithm~\ref{alg:gpu-dual-full} on $(\log p_t,\widehat A_t)$ at target $(R_t,B_t+\Delta B)$ ($3.6\,\mu$s/ctx) to obtain $q_t^\star$ on $\mathcal{M}_t$.
    \EndIf
    \If{$t\ge 4$ ($3$-gram prefix $c_t=(y_{t-3},y_{t-2},y_{t-1})$ available)}
        \State \emph{$M$-Layer \texttt{SynthID-Text} Coupling:} Initialize $q^{(0)}\leftarrow q_t^\star$. For $m=1,\dots,M$, generate bits $g_{t,m}(v)=\ind\{\mathrm{SplitMix64}(\mathsf{sk},c_t,v,m)\ge \frac{1}{2}\}$ for $v\in\mathcal{M}_t$ and update $q^{(m)}(v)\leftarrow q^{(m-1)}(v)\big(1+g_{t,m}(v)-\sum_{z\in\mathcal{M}_t}q^{(m-1)}(z)g_{t,m}(z)\big)$; sample $y_t\sim q^{(M)}$. \emph{(For \texttt{Gumbel-max}, set $u_t(v)=\mathrm{SplitMix64}(\mathsf{sk},c_t,v,0)$ and pick $y_t=\arg\max_{v\in\mathcal{M}_t}u_t(v)^{1/q_t^\star(v)}$.)}
    \Else
        \State Sample $y_t\sim q_t^\star$ unkeyed.
    \EndIf
\EndFor
\State \textbf{Part B — Prompt-Free Black-Box Verification (Text $y_{1:n}$ + Secret $\mathsf{sk}$ Only):}
\State Deduplicate internal $4$-grams: scan $t=4,\dots,n$, retaining index $t\in\mathcal{U}_n$ iff $(y_{t-3},y_{t-2},y_{t-1},y_t)$ has not appeared earlier.
\State \emph{\texttt{SynthID-Text} Exact WeightedMean Test:} Compute $S_{\mathrm{raw}}=\sum_{t\in\mathcal{U}_n}\sum_{m=1}^{M}(M+1-m)\,g_{t,m}(y_t)$ using $g_{t,m}(y_t)=\ind\{\mathrm{SplitMix64}(\mathsf{sk},y_{t-3:t-1},y_t,m)\ge\frac{1}{2}\}$ and return exact discrete survival $p$-value $P_0(S_{\mathrm{raw}}\ge s_{\mathrm{obs}})$ via $n_{\mathrm{u}}$-fold convolution of $\sum_{m=1}^M(M+1-m)\mathrm{Bern}(\frac{1}{2})$ ($n_{\mathrm{u}}:=|\mathcal{U}_n|$).
\State \emph{\texttt{Gumbel-Max} Exact Gamma Test:} Compute $S_{\mathrm{G}}=\sum_{t\in\mathcal{U}_n}-\log\big(1-\mathrm{SplitMix64}(\mathsf{sk},y_{t-3:t-1},y_t,0)\big)$ and return exact $p$-value $1-F_{\mathrm{Gamma}(n_{\mathrm{u}},1)}(S_{\mathrm{G}})$.
\end{algorithmic}
\end{algorithm}
\subsection{Production GPU Systems, $7\text{B}$--$32.8\text{B}$ Scale Protocols, and Selective Microscope}
\label{app:industrial-protocol}

\textbf{Compiled TorchScript GPU Newton Solver and $1.5\text{B}$--$32.8\text{B}$ L4 Serving Roofline.} Production serving rooflines, \emph{Bellman-Frontier}, and \emph{Frontier-DPO} evaluations ran on NVIDIA L4 GPUs ($22.03$\,GiB VRAM, PyTorch $2.14.1+\text{cu130}$, native \texttt{BF16} Tensor Cores; $\sim\!6.9$ L4/T4 GPU-hours total across $0.5\text{B}$--$32.8\text{B}$). To remove the $\sim\!55$\,ms host-dispatch floor of eager FP64 PyTorch (\texttt{batched\_gpu\_newton\_frontier}: $55.7$--$62.2$\,ms across $|\X|\in\{16,\dots,1024\}$), \texttt{fused\_newton\_frontier\_jit} stacks $(\ell_{\mathrm{ref}},\mathbf{0})\in\R^{2|\X|\times K}$ to compute $(\lambda_R,\eta_R)$ in a single $34$-step bisection pass and broadcasts $6$-point backtracking ($\alpha\in\{0,1,0.5,0.25,0.1,0.02\}$) across $[|\X|,6,K]$ inside $14$ TorchScript-compiled $2\times 2$ Cram\'er-Newton steps (Figure~\ref{fig:app-solver-edits}, left). Steady-state L4 latency drops to $10.2$\,ms ($|\X|=1$), $13.1$\,ms ($|\X|=16$, $3.9\times$ vs.\ $51.1$\,ms serial CPU SciPy), $13.4$\,ms ($|\X|=64$, $13.9\times$), $14.1$\,ms ($|\X|=1{,}024$, $13.8\,\mu$s/ctx, $219.0\times$ vs.\ $3{,}092.8$\,ms), and $14.8$\,ms ($|\X|=4{,}096$, $3.61\,\mu$s/ctx, $738.5\times$ vs.\ $10{,}912.1$\,ms; max TV diff $\le 2.1\times 10^{-8}$). KV-cached decoding on L4 sustains $24.6$ vs.\ $24.7$\,tok/s ($B=1$) and $351.4$ vs.\ $379.4$\,tok/s ($B=16$, $92.6\%$ native) in pure \texttt{BF16} on \texttt{Qwen2.5-1.5B}, $211.9$ vs.\ $214.7$\,tok/s ($B=16$, $98.7\%$ native, $14.77$ vs.\ $14.70$\,GB) in pure \texttt{BF16} on \texttt{Qwen2.5-7B-Instruct} ($7.6\text{B}$), and $7.6$ vs.\ $7.6$\,tok/s ($B=1$, $99.3\%$ native, $18.49$\,GiB) and $65.1$ vs.\ $65.8$\,tok/s ($B=16$, $99.0\%$ native, $19.67$\,GiB; vs.\ $23.7$\,tok/s for LoRA+JIT \emph{Bellman-Frontier} and $7.9$\,tok/s for $12\times$ prefix-RM + CPU SciPy) in \texttt{NF4-BF16} on \texttt{Qwen2.5-32B-Instruct} ($32.8\text{B}$).

\textbf{Prompt-Free $4$-Gram SplitMix64 PRF, $1\text{B}$--$32.8\text{B}$ Audits, and Bellman-Frontier.} Both Gumbel-max and $M=30$ iterated tournament \texttt{SynthID-Text}~\citep{dathathri2024scalable} are keyed by a deterministic 64-bit SplitMix64 PRF of $(\text{secret},\,y_{t-3},\,y_{t-2},\,y_{t-1},\,v,\,m)$ over active top-$K$ masks ($K=24$ for \emph{Bellman-Frontier}, $K=32$ for \emph{Frontier-DPO}). Across $7\text{B}$--$32.8\text{B}$ fleet audits (P4: \texttt{OLMo-2-1124-7B-SFT}$\to$\texttt{DPO}; P5: \texttt{Qwen2.5-7B}$\to$\texttt{Instruct}; P6: \texttt{Meta-Llama-3.1-8B}$\to$\texttt{Instruct}; P7: \texttt{Gemma-2-27B}$\to$\texttt{IT}; P8: \texttt{Qwen2.5-32B}$\to$\texttt{Instruct}; P9: \texttt{OLMo-2-0325-32B-SFT}$\to$\texttt{DPO}), we extract $2{,}000$ visited dialogue contexts per pair ($75$ \texttt{HH-RLHF} test prompts), respecting \texttt{Gemma-2}'s $\tanh(\ell/30)\cdot 30$ final-logit softcapping in teacher-forced reference passes. On \texttt{OLMo-2-1B} ($+\Delta B=0.06$), \texttt{Meta-Llama-3.1-8B} ($+\Delta B=0.08$, $80\times 2$ chat + $100$ \texttt{GSM8K}), and \texttt{Qwen2.5-32B} ($+\Delta B=0.06$ over shared \texttt{Ref}$\to$\texttt{Std.\ DPO} adapters in $19.13$\,GiB peak VRAM, $48\times 2$ chat + $60$ \texttt{GSM8K}), detection scans unique internal $4$-grams $\mathcal{U}_n$ against exact $\mathrm{Gamma}(|\mathcal{U}_n|,1)$ and discrete WeightedMean survival functions, with adversarial robustness tested at $\eta\in\{0\%,10\%,20\%,30\%\}$ per-token edits (Figure~\ref{fig:app-solver-edits}, right).

\textbf{Frontier-DPO ($1.5\text{B}$, $7.6\text{B}$, \& $32.8\text{B}$) and Selective Reasoning-Token Microscope.} On \texttt{Qwen2.5-1.5B-Instruct} ($640$ \texttt{UltraFeedback} pairs, $\text{lr}=4\times 10^{-5}$, merged \texttt{BF16}), \texttt{Qwen2.5-7B-Instruct} ($320$ pairs, QLoRA $r=16,\alpha=32$, $\text{lr}=3.5\times 10^{-5}$, pure-\texttt{BF16} evaluation), and \texttt{Qwen2.5-32B-Instruct} ($160$ pairs $\le 224$ tok, QLoRA $r=16,\alpha=32$, 8-bit paged AdamW $\text{lr}=4.2\times 10^{-5}$, gradient-checkpointed $32$-token slice-wise \texttt{lm\_head} projection keeping $32.8\text{B}$ training peak VRAM at $20.02$\,GiB and single-\texttt{BF16}-adapter evaluation at $19.19$\,GiB on a single $22.03$\,GiB L4), we evaluate: (i)~\emph{Standard DPO} ($\theta=1.0,\beta=0.10,\gamma_{\mathrm{ent}}=0$); (ii)~\emph{Pure Frontier-DPO} ($\theta\in\{0.65,0.50\},\beta=0.10$, full-vocabulary $z_{\theta,t}$, $\gamma_{\mathrm{ent}}=0$); (iii)~\emph{Ablation w/o Markov Norm.} ($z_{\theta,t}\equiv 1$); and (iv)~\emph{Co-Scaled Frontier-DPO} ($\beta_\theta=0.10/\theta$, active top-$32$ $z_{\theta,t}^{(32)}$, and online chosen-trajectory top-$32$ entropy regularization
\begin{equation*}
\mathcal{L}_{\mathrm{Co\text{-}Scaled}}(\pi_\phi)=\mathcal{L}_{\mathrm{F\text{-}DPO}}^{(K=32)}(\pi_\phi;\theta,\beta_0/\theta)-\gamma_{\mathrm{ent}}\,\E_{(x,y_w)}\!\left[\frac{1}{|y_w|}\sum_{t=1}^{|y_w|}H\big(\pi_{\phi,32}(\cdot\mid x,y_{w,<t})\big)\right]
\end{equation*}
with $(\theta,\gamma_{\mathrm{ent}})\in\{(0.60,0.12),(0.50,0.20)\}$ on $1.5\text{B}$ and $(\theta,\gamma_{\mathrm{ent}})=(0.55,0.14)$ on both $7.6\text{B}$ and $32.8\text{B}$). On \texttt{GSM8K} ($150$ problems on $1.5\text{B}$; $100$ problems at $320$-token CoT on $7.6\text{B}$; $60$ problems at $256$-token CoT on $32.8\text{B}$), our selective reasoning-token microscope classifies generated tokens into deterministic digit/operator tokens ($0$--$9$, $+,-,\ast,/,\mathord{=},\text{\texttt{\#\#\#\#}}$) versus alphabetic phrasing tokens, recording $H_{\mathrm{dig}}$ and $H_{\mathrm{phr}}$ separately. Figure~\ref{fig:app-solver-edits} and Tables~\ref{tab:jit-vs-eager}--\ref{tab:scale-engineering} report the compiled GPU solver benchmarks, multi-scale edit-survival trajectories, and $0.5\text{B}$--$32.8\text{B}$ memory/serving configurations.

\begin{figure}[!htbp]
\centering
\includegraphics[width=0.97\textwidth]{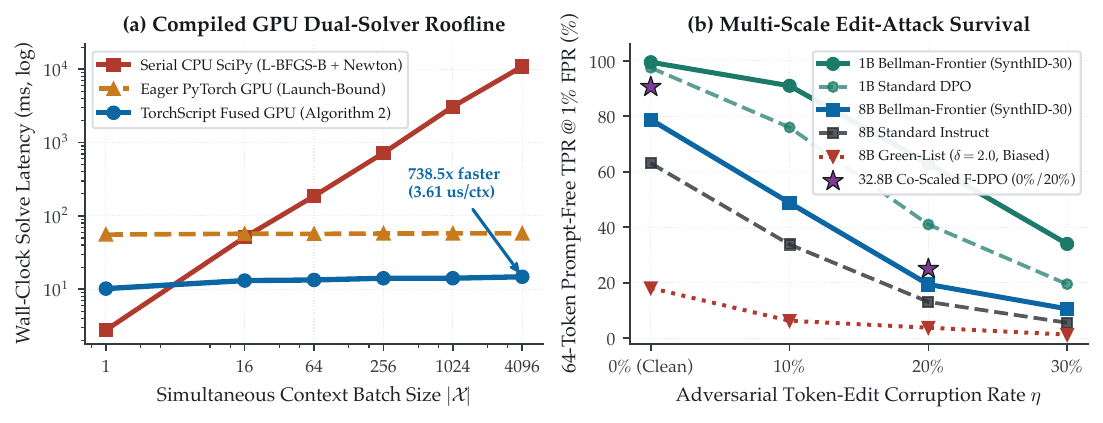}
\caption{\textbf{Compiled GPU dual-solver latency scaling and multi-scale adversarial token-edit survival.} \emph{Left:} Steady-state wall-clock latency across batch sizes $|\X|\in\{1,\dots,4{,}096\}$ ($K{=}16$ candidates, NVIDIA L4 GPU); TorchScript kernel fusion removes the $\approx 55$--$58$\,ms Python/CUDA dispatch floor of eager FP64 PyTorch and reaches $3.61\,\mu$s/context ($738.5\times$ over serial CPU \texttt{scipy.optimize}, max TV diff $\le 2.1\times 10^{-8}$). \emph{Right:} Prompt-free $64$-token watermark survival at $1\%$ FPR under $\eta\in\{0\%,10\%,20\%,30\%\}$ random token substitutions, deletions, and insertions across $1\text{B}$, $8.03\text{B}$, and $32.8\text{B}$.}
\label{fig:app-solver-edits}
\end{figure}

\begin{table}[!htbp]
\caption{Complete GPU dual-solver compilation microbenchmark across batch sizes $|\X|\in\{1,\dots,4{,}096\}$ ($K=16$ candidates, NVIDIA L4 GPU vs.\ eager FP64 PyTorch and serial CPU \texttt{scipy.optimize}). TorchScript kernel fusion removes the $\approx 55$--$58$\,ms Python/CUDA launch floor while preserving double-precision accuracy.}
\label{tab:jit-vs-eager}
\centering
\scriptsize
\setlength{\tabcolsep}{3.0pt}
\begin{tabular}{r rrr rr c}
\toprule
$|\X|$ & JIT GPU (ms) & Per-Ctx ($\mu$s) & Eager GPU (ms) & CPU SciPy (ms) & JIT vs.\ Eager & JIT vs.\ SciPy (Max TV Diff) \\
\midrule
$1$ & $10.19$ & $10{,}185.0$ & $55.57$ & $2.77$ & $5.46\times$ & $0.27\times$ ($1.7\times 10^{-10}$) \\
$16$ & $13.12$ & $819.8$ & $57.11$ & $51.10$ & $4.35\times$ & $3.90\times$ ($1.4\times 10^{-9}$) \\
$64$ & $13.36$ & $208.7$ & $56.82$ & $186.24$ & $4.25\times$ & $13.94\times$ ($7.0\times 10^{-9}$) \\
$256$ & $14.11$ & $55.1$ & $57.52$ & $722.61$ & $4.08\times$ & $51.21\times$ ($2.1\times 10^{-8}$) \\
$1{,}024$ & $14.12$ & $13.8$ & $57.64$ & $3{,}092.76$ & $4.08\times$ & $219.02\times$ ($9.2\times 10^{-9}$) \\
$4{,}096$ & $\mathbf{14.78}$ & $\mathbf{3.61}$ & $57.62$ & $10{,}912.09$ & $\mathbf{3.90\times}$ & $\mathbf{738.50\times}$ ($4.1\times 10^{-9}$) \\
\bottomrule
\end{tabular}
\end{table}

\begin{table}[!htbp]
\caption{Multi-scale $0.5\text{B}$--$32.8\text{B}$ checkpoint specifications, VRAM engineering on single $22.03$\,GiB NVIDIA L4 GPUs, and $B{=}1$ vs.\ $B{=}16$ KV-cached serving metrics.}
\label{tab:scale-engineering}
\centering
\scriptsize
\setlength{\tabcolsep}{2.2pt}
\renewcommand{\arraystretch}{1.12}
\begin{tabular}{>{\raggedright\arraybackslash}p{1.95cm} >{\raggedright\arraybackslash}p{3.55cm} c >{\raggedright\arraybackslash}p{3.45cm} >{\raggedright\arraybackslash}p{3.75cm}}
\toprule
Pair & HuggingFace Checkpoints & Size & Precision \& VRAM Engineering & L4 Throughput / Peak VRAM \\
\midrule
P1 (\texttt{OLMo-1B}) & \texttt{OLMo-2-0425-1B-SFT}$\to$\texttt{DPO} & $1.0\text{B}$ & Pure \texttt{BF16}; shared chat template & $2{,}000$ ctx + Bellman ($+\Delta B{=}0.06$) \\
P2 (\texttt{Qwen-0.5B}) & \texttt{Qwen2.5-0.5B}$\to$\texttt{Instruct} & $0.5\text{B}$ & Pure \texttt{BF16}; plain$\to$ChatML join & Response/token audit ($6{,}243$ ctx) \\
P3 (\texttt{Qwen-1.5B}) & \texttt{Qwen2.5-1.5B-Instruct} & $1.54\text{B}$ & Pure \texttt{BF16} merged ($640$ pairs, lr $4\text{e-}5$) & $B{=}1$: $24.6\text{/}24.7$\,tok/s ($99.6\%$, $3.1$\,GB); $B{=}16$: $351.4\text{/}379.4$ ($92.6\%$, $3.2$\,GB) \\
P4 (\texttt{OLMo-7B}) & \texttt{OLMo-2-1124-7B-SFT}$\to$\texttt{DPO} & $7.30\text{B}$ & \texttt{NF4-BF16} audit ($2{,}000$ ctx) & $\Hb{=}0.665$, $\Gpol$ share $75.8\%$ \\
P5 (\texttt{Qwen-7B}) & \texttt{Qwen2.5-7B}$\to$\texttt{Instruct} & $7.62\text{B}$ & QLoRA $r{=}16,\alpha{=}32$ ($320{+}137$ pairs); merged pure-\texttt{BF16} eval & $B{=}16$: $211.9\text{/}214.7$\,tok/s ($\mathbf{98.7\%}$, $14.77$\,GB); Bellman: $55.4$\,tok/s \\
P6 (\texttt{Llama-8B}) & \texttt{Meta-Llama-3.1-8B}$\to$\texttt{Inst.} & $8.03\text{B}$ & \texttt{NF4-BF16} dual KV ($+\Delta B{=}0.08$) & $80{\times}2$ chat + $100$ \texttt{GSM8K} ($83\%$ TPR) \\
P7 (\texttt{Gemma-27B}) & \texttt{gemma-2-27b}$\to$\texttt{27b-it} & $27.2\text{B}$ & \texttt{NF4-BF16}; $\tanh(\ell/30)\!\cdot\!30$ softcap & $\Hb{=}0.404$, $\Bb{=}4.805$, $\Gpol$ $\mathbf{81.7\%}$ \\
P8 (\texttt{Qwen-32B}) & \texttt{Qwen2.5-32B}$\to$\texttt{Instruct} & $32.8\text{B}$ & Isolated QLoRA ($S{=}32$ slice \texttt{lm\_head}, \texttt{logits\_to\_keep=1}) & Train: $20.02$\,GiB; $B{=}1$: $99.3\%$; $B{=}16$: $65.1\text{/}65.8$\,tok/s ($\mathbf{99.0\%}$, $19.67$\,GiB) \\
P9 (\texttt{OLMo-32B}) & \texttt{OLMo-2-0325-32B-SFT}$\to$\texttt{DPO} & $32.2\text{B}$ & \texttt{NF4-BF16} official SFT$\to$DPO audit & $\Hb{=}0.824$, $\Bb{=}0.136$, $\Gpol$ $73.2\%$ \\
\bottomrule
\end{tabular}
\end{table}
\subsection{Supporting Candidate-Set Models, Prompts, and Response Candidates}
\label{app:models}

\textbf{Checkpoint pairs.} P1: \texttt{allenai/OLMo-2-0425-1B-SFT} $\to$ \texttt{allenai/OLMo-2-0425-1B-DPO}, both with the OLMo-2 chat template. P2: \texttt{Qwen/Qwen2.5-0.5B} with the plain format ``\texttt{Human: \{prompt\}\textbackslash n\textbackslash nAssistant:}'' $\to$ \texttt{Qwen/Qwen2.5-0.5B-Instruct} with its chat template. For the base model, the completion is cut at the first occurrence of ``\texttt{Human:}''. Each model scores the completion in its own format; the joiner between prompt and completion is a single space for the plain format and empty for chat templates. A response-level scale check P3 (\texttt{Qwen/Qwen2.5-1.5B} $\to$ \texttt{Qwen/Qwen2.5-1.5B-Instruct}) was also run under this protocol (Appendix~\ref{app:p3}).

\textbf{Reward models.} RM1: \texttt{Skywork/Skywork-Reward-V2-Qwen3-0.6B}, applied to the chat-formatted (prompt, completion) pair; the score is the scalar logit. RM2: \texttt{OpenAssistant/reward-model-deberta-v3-large-v2}, applied as \texttt{tokenizer(question, answer)}. The model card of RM2 lists HH-RLHF training data among its sources; we use prompts from the HH-RLHF test split only. Each reward model is standardized by one global z-score over all scored items of a pair and audit level (Appendix~\ref{app:invariance}).

\textbf{Prompts.} We take the first human turn of each dialogue in \texttt{Anthropic/hh-rlhf}, file \texttt{helpful-base/test.jsonl.gz}, count tokens with the GPT-2 tokenizer so that all pairs share one prompt list, keep prompts with $8$--$200$ tokens, and remove duplicates. Of $2{,}354$ test dialogues, $1{,}883$ are eligible; we shuffle them with seed $0$ and take the first $200$ for the audits. Frontier decoding uses $100$ further prompts drawn with seed $1$ by the same filter, disjoint from the $200$.

\textbf{Response-level candidates.} For each prompt we draw $16$ completions from each model by ancestral sampling (temperature $1$, top-$p=1$, top-$k=0$, at most $48$ new tokens, empty strings resampled). Seeds are \texttt{torch.manual\_seed}$(s\cdot100003+101\,i+\text{round})$ with $s=1000,2000,3000$ for the reference models of P1, P2, P3 and $s+500$ for the post-trained models, $i$ the index of the first prompt of each 4-prompt batch, and round the resampling round. The main candidate set is the first $8$ reference and the first $8$ post-trained samples. Every candidate is scored by teacher forcing under both models, summing completion-token log-probabilities without the end-of-sequence token; per-token log-probabilities are stored for the length ablations. Then $p_x$ and $q_x$ are softmaxes of the reference and post-trained sequence log-likelihoods over the candidates, and $d$ is uniform.

\subsection{Supporting Token-Level Candidate-Mask Audit Protocol}
\label{app:token}

For each of the $200$ prompts, we take the first post-trained sample and form contexts from the prompt plus its prefix of length $t=0,\dots,\min(31,\mathrm{len}-1)$, giving $6{,}387$ (P1) and $6{,}243$ (P2) contexts. The action set $\V_x$ is the union of the top-10 next tokens under the reference and under the post-trained model, a fixed mask covered by Appendix~\ref{app:masks}. Both laws are renormalized on $\V_x$. Mean $|\V_x|$ is $11.70$ (P1) and $11.92$ (P2); the original mass inside $\V_x$ is $0.945/0.953$ (reference/post-trained, mean; medians $0.988/0.991$) for P1 and $0.909/0.925$ (medians $0.969/0.978$) for P2. The reward of $v\in\V_x$ is the reward-model score of the prompt with the partial response extended by $v$. These partial-response scores vary within a context: the mean within-context standard deviation of RM1 is $0.320$ (P1) and $0.344$ (P2) times the global standard deviation. Bootstrap intervals resample prompts with all their contexts ($2{,}000$ resamples, seeds $0$--$3$).

\subsection{CPU Reference Dual and Conic Verification Solver}
\label{app:solver}

All reference verification frontier computations use float64 and log-domain normalizations. Bisections for $\lambda_R$ and $\eta_R$ use relative tolerance $10^{-13}$ ($10^{-14}$ for $\theta$ in the control search). The dual~\eqref{eq:dual} is minimized by L-BFGS-B (gradient tolerance $10^{-12}$) with the analytic gradient of Proposition~\ref{prop:dual}, followed by a Newton polish to $\|\nabla\|<10^{-12}$. Every reported coordinate is recomputed from $\qs$. An independent primal solver (CVXPY with Clarabel, using \texttt{entr} and \texttt{kl\_div}) verifies the dual on all candidate-set problems and on GPT-2 restricted to the top-$64$ support per context. One response-level audit with $2{,}000$ bootstrap resamples takes $37$\,s on one CPU core (P1).

\subsection{Matched-Budget Likelihood-Ratio Detection Protocol}
\label{app:control}

\textbf{Budget pairs.} With $R_0=\Rb(p)$ and $\rmax$ as in Section~\ref{sec:formulation}, the three pre-specified pairs are $R_j=R_0+\rho_j(\rmax-R_0)$ for $\rho_j\in\{0.25,0.5,0.75\}$ and $B_j=\Bmin(R_j)+\tfrac12(\Bsat(R_j)-\Bmin(R_j))$. The fourth pair is the deployed policy's realized $(\Rb,\Bb)$. No pair was tuned.

\textbf{Policies.} (i) The frontier law. (ii) The alignment edge $q_{R_j}$. (iii) A control with the same reward and KL as the frontier law. We first search the sharpened branch $q_{\theta,\mu}$ with $\theta>1$ by nested one-dimensional searches. This branch reaches the frontier's KL at the realized budgets. At the $\rho$ budgets it cannot, because sharpening has bounded KL, and we use the mixture $q_c=(1-t)q_{\lambda'}+t\,\delta_{\arg\max r}$ with $\lambda'\in\R$ and $t\in[0,1]$ solved so that reward and KL match to within $10^{-11}$. This mixture was used at all three $\rho$ budgets in every setting (for example $(t,\lambda')=(0.567,-2.82)$ at $\rho=0.5$ for the response-level P1 audit). By Theorem~\ref{thm:frontier}(ii), any such control has entropy at most that of the frontier law. (iv) Temperature baselines $q_x^{1/T}$ renormalized on $\V_x$, with $T_H$ solved so that $\Hb$ equals the frontier's entropy and $T_R$ so that $\Rb$ equals its reward; when no temperature attains the reward, we report the closest ($T=0.02$ for the token-level P1 $\rho$ budgets).

\textbf{Protocol.} Each draw samples a context from $d$ and an action with a fresh key, as in Appendix~\ref{app:detectors}. We run $10{,}000$ watermarked trials per policy and budget, horizons $n\in\{4,8,16,32\}$ (response level, first protocol) or $\{8,16,32,64\}$, and $10{,}000$ wrong-key trials. Three further key-independent nulls draw actions from $p_x$, uniformly from $\V_x$, or as the argmax of $q_x$. The anytime test of detector A is capped at $256$ draws, and its FPR is the fraction of null trials whose running product ever reaches $1/\alpha$. Policies share random numbers (detection seed $12345$); intervals are Wilson $95\%$ intervals.

\subsection{External-RM1 Position-Keyed Frontier Decoding Protocol (Appendix~\ref{app:r3-extra})}
\label{app:decode}

\emph{Note:} Subsections~\ref{app:decode} and~\ref{app:bon-online} document the supporting external-RM1 position-keyed decoding studies reported in Appendix~\ref{app:r3-extra} (Tables~\ref{tab:e2e-full}--\ref{tab:decode-p2}), which empirically expose prefix reward drift under myopic external-RM scoring and motivate our zero-RM \emph{Bellman-Frontier} and single-checkpoint \emph{Frontier-DPO} methods (Subsection~\ref{app:industrial-protocol}).

\textbf{Calibration.} The shared parameters are the dual solution at the deployed policy's realized token-level budget on the audit contexts with RM1: $(\theta,\mu)=(0.617,0.140)$ for P1 and $(0.585,0.163)$ for P2. The edge parameter at the same reward is $\lambda=0$ for both pairs, so the reward-guided rule $p\,e^{\lambda r}$ is reference sampling on the mask. The entropy-matched temperature is $T_H=1.726$ (P1) and $1.824$ (P2).

\textbf{Decoding.} Each rule decodes $64$ new tokens on the per-step mask $\V_x$ (top-10 of both models), renormalized, with stopping at the end-of-sequence token allowed. Frontier decoding scores every candidate token with RM1 at every step. The watermark is Gumbel-max sampling $y_t=\arg\max_vU_{t,v}^{1/q(v)}$ with keys $U_{t,v}$ from a keyed pseudorandom function of (secret, prompt id, position, token id). The score is $S_n=\sum_{t\le n}-\log(1-U_{t,y_t})$ with p-value from $\mathrm{Gamma}(n,1)$; we report TPR at $1\%$ FPR at $n=16,32,64$ tokens (or all tokens if shorter; mean length $55$--$64$). FPR is measured on the same texts with a wrong secret and on human HH-RLHF ``chosen'' replies (first $64$ tokens, mean length $39$) with the true secrets. We use secrets $1$, $2$ and $3$. Sanity checks on a real context confirm that the keyed sampler reproduces $\qs$ (total variation $0.0011$ over $200{,}000$ draws) and that wrong-key scores are $\mathrm{Exp}(1)$ (Kolmogorov--Smirnov $p=0.33$).

\subsection{Best-of-\texorpdfstring{$k$}{k} Policies and Online External-RM Frontier Decoding}
\label{app:bon-online}

\textbf{Best-of-$k$ law.} At a context $x$, order $\V_x$ by RM1 reward, breaking ties by token id, and let $F_x$ be the cumulative reference law in this order. Drawing $k$ actions independently from $p_x$ and keeping the one with the highest reward gives exactly $q^{(k)}_x(v)=F_x(v)^k-F_x(v^-)^k$. The token-level audit uses $k\in\{2,4,8,16\}$ on the token-level contexts with the reference law on $\V_x$ as base. The response-level audit uses $k\in\{2,4,8\}$ over the $16$ reference samples of each prompt with a uniform base. In decoding, BoN-4 samples from $q^{(4)}_x$ through the same keyed Gumbel-max sampler as every other rule. The exact law matches Monte-Carlo selection to total variation $0.0028$ (200{,}000 selections, three contexts, $k\in\{2,4,16\}$, with and without ties). BoN-$k$ raises the RM1 reward on every checked context, and its per-context KL never exceeds $\log k-(k-1)/k$.

\textbf{Online frontier decoding.} At each step, the decoder computes the policy being replaced, $q_x$ (DPO, or BoN-4), on the mask $\V_x$ and its coordinates $(R_x,B_x,H_x)=(\E_{q_x}r,\KL{q_x}{p_x},H(q_x))$. It then solves the single-context frontier at $(R_x,B_x)$ with the solver of Appendix~\ref{app:solver}; the saturated branch returns $\qme$. The result is accepted only if $\E_{\qs_x}r\ge R_x$, $\KL{\qs_x}{p_x}\le B_x$ and $H(\qs_x)\ge H_x$ hold within $10^{-9}$. Otherwise, and whenever the reward is constant on $\V_x$ or the target already attains the maximum reward ($R_x\ge\max r-10^{-12}$, the degenerate case), the step samples $q_x$ itself, so the constraints hold at every step. The online edge solves $\E_{q_\lambda}r=R_x$ for the Gibbs law instead. Mean solve time is $14.3$\,ms (P1) and $14.7$\,ms (P2) per context on one CPU core for the DPO-matched rule, and $14.2$--$15.5$\,ms over all online rules (the online edge takes $5.2$\,ms); contexts of a batch of $50$ are solved serially. Against the rules that run no per-step solver (P1: DPO, edge, $T_H$, BoN-4 at $82.5$--$84.7$\,ms per token; P2: edge, $T_H$, BoN-4 at $78.5$--$79.6$\,ms), online decoding ($98.5$ and $92.4$\,ms) adds $16$--$19\%$ per token. The P2 DPO jobs include one unusually fast run ($58.5$\,ms), so we do not compare against their mean. On $400$ random token-level contexts, the online frontier matched to DPO satisfied all three constraints with no fallback; matched to BoN-4 it had $6$ fallbacks, all degenerate. The keyed sampler reproduces BoN-4 and the online frontier law to total variation $0.0008$ and $0.0025$ ($200{,}000$ draws).

\textbf{Reward-safe variant.} For P1 we also raise the per-step reward target to $R_x+0.1\,\mathrm{sd}_x(r)$ with the same $B_x$. This target is feasible on $78.3\%$ of steps; on the others the matched online law is used.

\textbf{Shared protocol.} All decoding rules share the $100$ held-out prompts, the three secrets, the per-step masks, the keyed pseudorandom function and the $64$-token horizon, so paired differences are per prompt and averaged over secrets.

\subsection{Controlled Full-Vocabulary GPT-2 Phase Study Protocol}
\label{app:gpt2}

\textbf{Contexts.} We use \texttt{openai-community/gpt2} (124M)~\citep{radford2019language}. The contexts are all proper prefixes of at least $3$ tokens of $16$ fixed neutral English sentences, giving $|\X|=170$ next-token distributions over the full vocabulary of $50{,}257$ tokens, computed in float64.

\textbf{Rewards.} The rewards are context-independent and explicit. Let $m(y)=\frac{1}{|\X|}\sum_{x\in\X}\log p_x(y)$. The mode-seeking reward is the z-score of $m$ over the vocabulary,
\begin{equation*}
r_{\mathrm{mode}}(y)=\frac{m(y)-\bar m}{\sigma_m},\qquad\bar m=\frac{1}{|\V|}\sum_{y\in\V}m(y),\qquad\sigma_m^2=\frac{1}{|\V|}\sum_{y\in\V}(m(y)-\bar m)^2,
\end{equation*}
and the surprise-seeking reward is $r_{\mathrm{surp}}=-r_{\mathrm{mode}}$, designed to realize both signs of the covariance in Proposition~\ref{prop:covariance} on the same base distributions.

\section{Additional Empirical Results and Diagnostics}
\label{app:results}

This section organizes our extended empirical matrices in reader-first order: Subsection~\ref{app:scale-32b-extended} presents the complete $1\text{B}$--$32.8\text{B}$ cross-depth sampler audits, $7.6\text{B}$/$32.8\text{B}$ confidence intervals, on-policy $7.6\text{B}$ \emph{Frontier-DPO}, $\theta$-operating-mode sweeps, and $0\%$--$30\%$ edit-robustness matrices; Subsection~\ref{app:numaudit} reports double-precision theorem/duality checks, CPU parsimony solver timings, and the full-vocabulary GPT-2 covariance phase study; Subsection~\ref{app:deployed} details deployed-coordinate candidate-set audits and endogenous context reallocation; Subsection~\ref{app:detect-full} provides complete matched-budget likelihood-ratio detection curves; and Subsection~\ref{app:r3-extra} documents supporting external-RM prefix-decoding diagnostics.

\subsection{Flagship Multi-Scale $1\text{B}$--$32.8\text{B}$ Audits, Operating Modes, and Edit Robustness}
\label{app:scale-32b-extended}

This subsection provides the complete empirical matrices, operating-mode sweeps, and diagnostic figures underlying our $1\text{B}$--$32.8\text{B}$ production evaluations in Section~\ref{sec:exp}.

\textbf{Full 7-Model Cross-Depth Sampler and \texttt{BoN}-$k$ Audit ($14{,}000$ Contexts).} Figure~\ref{fig:app-scale-crossover} and Table~\ref{tab:full-7model-profiler} expand Table~\ref{tab:audit} across all seven audited open-weight models ($2{,}000$ visited \texttt{HH-RLHF} dialogue contexts each) and four coupling regimes: continuous-key \texttt{Gumbel-max} / inverse-transform ($\Gcpl=0$), production $30$-layer \texttt{SynthID-Text} ($M=30$), shallow $4$-layer tournament ($M=4$), and single-layer tournament ($M=1$), together with $95\%$ bootstrap confidence intervals for \texttt{BoN}-$k$ ($k\in\{2,4,8,16\}$). As Figure~\ref{fig:app-scale-crossover} (left) shows, deployed alignment KL intensity $\Bb$ drives monotonic entropy collapse from $1.000$\,nats/tok (\texttt{OLMo-2-1B}, $\Bb=0.124$) down to $0.404$\,nats/tok (\texttt{Gemma-2-27B}, $\Bb=4.805$), and solving~\eqref{eq:frontier} recovers $+28\%$ to $+46\%$ entropy across all four open-weight ecosystems. Figure~\ref{fig:app-scale-crossover} (right) demonstrates the sampler-depth bottleneck crossover: shallow couplings ($M\le 4$) leave $62\%$--$77\%$ of total capacity loss inside $\Gcpl$, whereas production $M=30$ captures $87.8\%$--$89.8\%$ of $\Hb(q)$ at every parameter scale—shifting $70.6\%$--$81.7\%$ of total shortfall into $\Gpol$.

\begin{figure}[!htbp]
\centering
\includegraphics[width=0.97\textwidth]{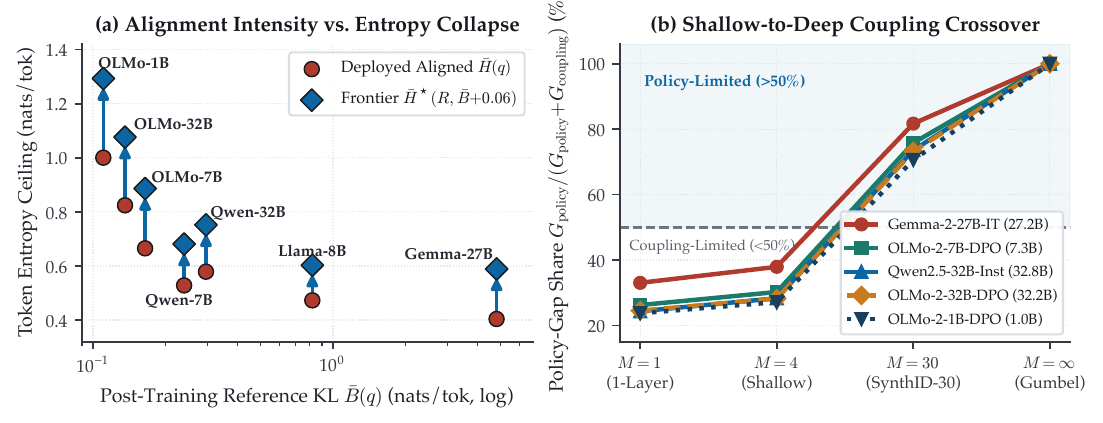}
\caption{\textbf{Cross-scale alignment entropy collapse and sampler-depth bottleneck crossover ($14{,}000$ dialogue contexts across $1\text{B}$--$32.8\text{B}$).} \emph{Left:} Deployed entropy $\Hb(q)$ collapses monotonically with post-training KL intensity $\Bb$ across four model ecosystems (\texttt{OLMo-2}, \texttt{Qwen2.5}, \texttt{Llama-3.1}, \texttt{Gemma-2}); vertical green segments mark exact frontier capacity recovery $\Hs(\Rb,\Bb{+}0.06)$. \emph{Right:} Policy-gap bottleneck share $\Gpol/(\Gpol+\Gcpl)$ across tournament depths $M\in\{1,4,30,\infty\}$, showing the universal transition from coupling-limited ($M\le 4$) to policy-limited ($70.6\%$--$81.7\%$ at $M=30$).}
\label{fig:app-scale-crossover}
\end{figure}

\begin{table}[!htbp]
\caption{Complete cross-scale Policy vs.\ Coupling Gap Profiler ($+\Delta B=0.06$\,nats/tok, $2{,}000$ dialogue contexts per model, $14{,}000$ contexts total) across tournament depths $M\in\{\infty\text{ (Gumbel)},30,4,1\}$ and token-level \texttt{BoN}-$k$ policy gaps $\Gpol$ with $95\%$ bootstrap half-widths.}
\label{tab:full-7model-profiler}
\centering
\scriptsize
\setlength{\tabcolsep}{1.5pt}
\renewcommand{\arraystretch}{1.1}
\begin{tabular}{l r ccc ccc cc cccc}
\toprule
 & & & & & \multicolumn{3}{c}{$M{=}30$ \texttt{SynthID}} & \multicolumn{2}{c}{Shallow $\Gpol$} & \multicolumn{4}{c}{\texttt{BoN}-$k$ $\Gpol$ ($\pm$95\% CI)} \\
\cmidrule(lr){6-8}\cmidrule(lr){9-10}\cmidrule(lr){11-14}
Model Pair & Size & $\Bb$ & $\Hb$ & $\Hs$ & $W(q)$ & $W(\qs)$ & $\Gpol\%$ & $M{=}4$ & $M{=}1$ & $k{=}2$ & $k{=}4$ & $k{=}8$ & $k{=}16$ \\
\midrule
\texttt{OLMo-2-1B} (P1) & $1.0\text{B}$ & $0.124$ & $1.000$ & $1.293$ & $0.879$ & $1.120$ & $\mathbf{70.6\%}$ & $27.1\%$ & $23.7\%$ & $.404${\tiny$\pm.012$} & $.639${\tiny$\pm.017$} & $.786${\tiny$\pm.021$} & $.887${\tiny$\pm.023$} \\
\texttt{OLMo-2-32B} (P9) & $32.2\text{B}$ & $0.136$ & $0.824$ & $1.076$ & $0.732$ & $0.943$ & $\mathbf{73.2\%}$ & $28.2\%$ & $24.5\%$ & $.218${\tiny$\pm.010$} & $.349${\tiny$\pm.017$} & $.425${\tiny$\pm.020$} & $.479${\tiny$\pm.023$} \\
\texttt{OLMo-2-7B} (P4) & $7.3\text{B}$ & $0.147$ & $0.665$ & $0.886$ & $0.595$ & $0.778$ & $\mathbf{75.8\%}$ & $30.2\%$ & $26.2\%$ & $.166${\tiny$\pm.008$} & $.260${\tiny$\pm.015$} & $.315${\tiny$\pm.019$} & $.348${\tiny$\pm.021$} \\
\texttt{Qwen2.5-32B} (P8) & $32.8\text{B}$ & $0.269$ & $0.579$ & $0.752$ & $0.517$ & $0.666$ & $\mathbf{73.6\%}$ & $28.3\%$ & $24.3\%$ & $.146${\tiny$\pm.009$} & $.218${\tiny$\pm.013$} & $.261${\tiny$\pm.017$} & $.294${\tiny$\pm.020$} \\
\texttt{Qwen2.5-7B} (P5) & $7.6\text{B}$ & $0.263$ & $0.528$ & $0.681$ & $0.470$ & $0.601$ & $\mathbf{72.5\%}$ & $27.6\%$ & $23.6\%$ & $.132${\tiny$\pm.008$} & $.180${\tiny$\pm.012$} & $.196${\tiny$\pm.015$} & $.198${\tiny$\pm.016$} \\
\texttt{Llama-3.1-8B} (P6) & $8.0\text{B}$ & $0.820$ & $0.473$ & $0.603$ & $0.420$ & $0.531$ & $\mathbf{71.2\%}$ & $26.9\%$ & $23.0\%$ & $.151${\tiny$\pm.008$} & $.211${\tiny$\pm.013$} & $.240${\tiny$\pm.015$} & $.253${\tiny$\pm.017$} \\
\texttt{Gemma-2-27B} (P7) & $27.2\text{B}$ & $4.805$ & $\mathbf{0.404}$ & $0.589$ & $0.363$ & $0.522$ & $\mathbf{81.7\%}$ & $37.9\%$ & $33.0\%$ & $.163${\tiny$\pm.008$} & $.289${\tiny$\pm.014$} & $.382${\tiny$\pm.018$} & $.459${\tiny$\pm.022$} \\
\bottomrule
\end{tabular}
\end{table}

\textbf{Full $7.6\text{B}$ and $32.8\text{B}$ Confidence Intervals, $0.1\%$-FPR Horizons, Verbosity Diagnostics, and Math-Trace Provenance.} Table~\ref{tab:full-7b-32b-ci} reports the complete statistical breakdown of Table~\ref{tab:fdpo} across \texttt{Qwen2.5-7B} ($7.6\text{B}$) and \texttt{Qwen2.5-32B} ($32.8\text{B}$), including paired $95\%$ bootstrap confidence intervals on external reward shifts, unrestricted completion lengths and $380$-token cap saturation rates, detection power at $64$ tokens under both $1\%$ and $0.1\%$ FPR, exact reasoning-token sample sizes ($N_{\mathrm{dig}},N_{\mathrm{phr}}$), and prompt-free $30$-layer \texttt{SynthID-Text} detection power directly on \texttt{GSM8K} chain-of-thought solutions. At $32.8\text{B}$, \emph{Co-Scaled Frontier-DPO} ($\theta=0.55$) more than doubles $0.1\%$-FPR $64$-token \texttt{SynthID-Text} power ($38.5\%\to\mathbf{80.2\%}$) and increases $64$-token \texttt{GSM8K} math-trace watermark detection by $3.5\times$ ($6.7\%\to\mathbf{23.3\%}$, vs.\ $1.7\%$ for green-list) while reaching $95.0\%$ \texttt{GSM8K} accuracy.

\begin{table}[!htbp]
\caption{Extended $7.6\text{B}$ (\texttt{Qwen2.5-7B}) and $32.8\text{B}$ (\texttt{Qwen2.5-32B}) evaluation: paired $95\%$ bootstrap RM intervals ($\ast$: CI excludes $0$), unrestricted chat length \& $380$-tok cap saturation, $32$/$64$-tok TPR at $1\%$ and $0.1\%$ FPR, \texttt{GSM8K} token counts ($N_{\mathrm{dig}}/N_{\mathrm{phr}}$), and \texttt{GSM8K} trace \texttt{SynthID} TPR@64.}
\label{tab:full-7b-32b-ci}
\centering
\scriptsize
\setlength{\tabcolsep}{1.15pt}
\renewcommand{\arraystretch}{1.12}
\begin{tabular}{l ll cc cc cc cc}
\toprule
 & \multicolumn{2}{c}{Paired $95\%$ Bootstrap CI} & \multicolumn{2}{c}{Verbosity} & \multicolumn{2}{c}{\texttt{Syn} ($0.1\%$)} & \multicolumn{2}{c}{$64$-Tok ($1\%$)} & \multicolumn{2}{c}{\texttt{GSM8K} Trace} \\
\cmidrule(lr){2-3}\cmidrule(lr){4-5}\cmidrule(lr){6-7}\cmidrule(lr){8-9}\cmidrule(lr){10-11}
Mechanism & $\Delta$RM1 [CI] & $\Delta$RM2 [CI] & Len & Sat & @32 & @64 & \texttt{Syn} & \texttt{Gum} & $N_{\mathrm{dig}}/N_{\mathrm{phr}}$ & TPR@64 \\
\midrule
\texttt{7.6B} Std.\ DPO & $0.00$ & $0.00$ & $353$ & $63\%$ & $.144$ & $.481$ & $.763$ & $.763$ & $4165\text{/}2258$ & $.030$ \\
\textcolor{gray!65!black}{\texttt{7.6B} Green-List} & \textcolor{gray!65!black}{$-.05$ [$-.42,+.28$]} & \textcolor{gray!65!black}{$-.07$ [$-.39,+.22$]} & \textcolor{gray!65!black}{$353$} & \textcolor{gray!65!black}{$67\%$} & \textcolor{gray!65!black}{$.019^\dagger$} & \textcolor{gray!65!black}{$.106^\dagger$} & \textcolor{gray!65!black}{$.331^\dagger$} & \textcolor{gray!65!black}{--} & \textcolor{gray!65!black}{$3991\text{/}2068$} & \textcolor{gray!65!black}{$.010^\dagger$} \\
\textcolor{gray!65!black}{\texttt{7.6B} Temp.\ $1.40$} & \textcolor{gray!65!black}{$-.26$ [$-.65,+.10$]} & \textcolor{gray!65!black}{$-.32^\ast$ [$-.62,-.01$]} & \textcolor{gray!65!black}{$349$} & \textcolor{gray!65!black}{$71\%$} & \textcolor{gray!65!black}{$.406$} & \textcolor{gray!65!black}{$.881$} & \textcolor{gray!65!black}{$.981$} & \textcolor{gray!65!black}{$.963$} & \textcolor{gray!65!black}{$4194\text{/}2255$} & \textcolor{gray!65!black}{$.050$} \\
\textcolor{gray!65!black}{\texttt{7.6B} w/o Norm.} & \textcolor{gray!65!black}{$-.41^\ast$ [$-.74,-.10$]} & \textcolor{gray!65!black}{$-.11$ [$-.42,+.20$]} & \textcolor{gray!65!black}{$366$} & \textcolor{gray!65!black}{$75\%$} & \textcolor{gray!65!black}{$.456$} & \textcolor{gray!65!black}{$.806$} & \textcolor{gray!65!black}{$.938$} & \textcolor{gray!65!black}{$.969$} & \textcolor{gray!65!black}{$3964\text{/}1986$} & \textcolor{gray!65!black}{$.070$} \\
\rowcolor{blue!6}
\textbf{\texttt{7.6B} F-DPO ($.65$)} & $\mathbf{-.13}$ [$-.49,+.22$] & $\mathbf{-.02}$ [$-.28,+.22$] & $\mathbf{348}$ & $\mathbf{63\%}$ & $\mathbf{.194}$ & $\mathbf{.656}$ & $\mathbf{.825}$ & $\mathbf{.869}$ & $4139\text{/}2126$ & $\mathbf{.040}$ \\
\rowcolor{blue!6}
\textbf{\texttt{7.6B} Co-Sc.\ ($.55$)} & $\mathbf{-.36}$ [$-.73,+.00$] & $\mathbf{-.21}$ [$-.52,+.07$] & $\mathbf{357}$ & $\mathbf{63\%}$ & $\mathbf{.356}$ & $\mathbf{.794}$ & $\mathbf{.913}$ & $\mathbf{.956}$ & $4183\text{/}2155$ & $\mathbf{.080}$ \\
\midrule
\texttt{32.8B} Std.\ DPO & $0.00$ & $0.00$ & $338$ & $56\%$ & $.115$ & $.385$ & $.719$ & $.719$ & $2459\text{/}2072$ & $.067$ \\
\textcolor{gray!65!black}{\texttt{32.8B} Green-List} & \textcolor{gray!65!black}{$+.08$ [$-.42,+.53$]} & \textcolor{gray!65!black}{$+.02$ [$-.32,+.36$]} & \textcolor{gray!65!black}{$327$} & \textcolor{gray!65!black}{$44\%$} & \textcolor{gray!65!black}{$.000^\dagger$} & \textcolor{gray!65!black}{$.073^\dagger$} & \textcolor{gray!65!black}{$.281^\dagger$} & \textcolor{gray!65!black}{--} & \textcolor{gray!65!black}{$2445\text{/}1987$} & \textcolor{gray!65!black}{$.017^\dagger$} \\
\textcolor{gray!65!black}{\texttt{32.8B} Temp.\ $1.40$} & \textcolor{gray!65!black}{$-.43^\ast$ [$-.87,-.01$]} & \textcolor{gray!65!black}{$-.09$ [$-.40,+.29$]} & \textcolor{gray!65!black}{$343$} & \textcolor{gray!65!black}{$56\%$} & \textcolor{gray!65!black}{$.344$} & \textcolor{gray!65!black}{$.740$} & \textcolor{gray!65!black}{$.927$} & \textcolor{gray!65!black}{$.938$} & \textcolor{gray!65!black}{$2475\text{/}2156$} & \textcolor{gray!65!black}{$.200$} \\
\textcolor{gray!65!black}{\texttt{32.8B} w/o Norm.} & \textcolor{gray!65!black}{$-.38$ [$-.78,+.01$]} & \textcolor{gray!65!black}{$+.13$ [$-.19,+.50$]} & \textcolor{gray!65!black}{$342$} & \textcolor{gray!65!black}{$63\%$} & \textcolor{gray!65!black}{$.198$} & \textcolor{gray!65!black}{$.688$} & \textcolor{gray!65!black}{$.813$} & \textcolor{gray!65!black}{$.927$} & \textcolor{gray!65!black}{$2504\text{/}2388$} & \textcolor{gray!65!black}{$.183$} \\
\rowcolor{blue!6}
\textbf{\texttt{32.8B} Bellman} & $\mathbf{-.27}$ [$-.71,+.16$] & $\mathbf{+.11}$ [$-.21,+.47$] & $\mathbf{240}$ & $\mathbf{0\%}$ & $\mathbf{.188}$ & $\mathbf{.635}$ & $\mathbf{.833}$ & $\mathbf{.906}$ & $2392\text{/}2100$ & $\mathbf{.117}$ \\
\rowcolor{blue!6}
\textbf{\texttt{32.8B} F-DPO ($.65$)} & $\mathbf{-.08}$ [$-.48,+.31$] & $\mathbf{-.01}$ [$-.30,+.33$] & $\mathbf{340}$ & $\mathbf{38\%}$ & $\mathbf{.229}$ & $\mathbf{.646}$ & $\mathbf{.781}$ & $\mathbf{.844}$ & $2494\text{/}2166$ & $\mathbf{.183}$ \\
\rowcolor{blue!6}
\textbf{\texttt{32.8B} Co-Sc.\ ($.55$)} & $\mathbf{-.13}$ [$-.57,+.30$] & $\mathbf{+.19}$ [$-.18,+.57$] & $\mathbf{331}$ & $\mathbf{44\%}$ & $\mathbf{.313}$ & $\mathbf{.802}$ & $\mathbf{.906}$ & $\mathbf{.906}$ & $2481\text{/}2330$ & $\mathbf{.233}$ \\
\bottomrule
\end{tabular}
\end{table}

\phantomsection\label{app:p3}
\textbf{On-Policy Rejection-Sampled $7.6\text{B}$ Frontier-DPO and P3 Scale Check.} To verify that minor off-policy reward shifts on \texttt{Qwen2.5-7B-Instruct} stem from 2023 \texttt{UltraFeedback} completions rather than reference tempering, Table~\ref{tab:onpolicy-7b} evaluates \emph{on-policy rejection-sampled} post-training ($4$ completions/prompt drawn directly from \texttt{Qwen2.5-7B-Instruct} at $T=1.15$ and ranked by RM1 to form $137$ high-margin pairs with mean RM1 spread $2.14$, raising preference margin accuracy from $61\%$--$66\%$ to $90.6\%$--$95.3\%$). On-policy \emph{Frontier-DPO} raises \texttt{GSM8K} ($80.0\%\to 81.0\%$--$82.0\%$), lifts \texttt{Gumbel} TPR@32 from $33.8\%$ to $41.9\%$, and cuts held-out \texttt{DeBERTa} RM2 drift by $6.3\times$ ($-0.043$ vs.\ $-0.269$) and \texttt{Skywork} RM1 drift by $3.4\times$ ($-0.170$ vs.\ $-0.571$) relative to naive temperature scaling. (Under the candidate-set response-level protocol of Appendix~\ref{app:models}, P3 \texttt{Qwen2.5-1.5B}$\to$\texttt{Instruct} similarly yields $(\Rb,\Bb,\Hb)=(0.252,1.942,0.229)$, $\Hedge=0.260$, $\Hs=1.244$, and $\Delta=1.015$ $[0.862,1.171]$ with $99\%$ positive prompts.)

\begin{table}[!htbp]
\caption{On-policy rejection-sampled post-training on \texttt{Qwen2.5-7B-Instruct} ($7.6\text{B}$, $137$ self-sampled RM1-ranked pairs, $24$ QLoRA steps, pure-\texttt{BF16} evaluation across $80\times 2$ chat prompts and $100$ \texttt{GSM8K} problems).}
\label{tab:onpolicy-7b}
\centering
\scriptsize
\setlength{\tabcolsep}{2.3pt}
\begin{tabular}{l cc cc cc cc cc}
\toprule
On-Policy $7.6\text{B}$ Variant & $\Hb$ & $\Bb$ & $\Delta$RM1 & $\Delta$RM2 & \texttt{GSM8K} & $H_{\mathrm{dig}}/H_{\mathrm{phr}}$ & \texttt{Syn}@32 & \texttt{Ed20\%} & \texttt{Gum}@16 & \texttt{Gum}@32 \\
\midrule
On-Policy Standard DPO ($\theta{=}1.0$) & $0.550$ & $0.007$ & $0.00$ & $0.00$ & $80.0\%$ & $0.043\text{/}0.183$ & $0.269$ & $0.200$ & $0.113$ & $0.338$ \\
\textcolor{gray!65!black}{On-Policy Std.\ DPO + Temp.\ ($T{=}1.40$)} & \textcolor{gray!65!black}{$0.874$} & \textcolor{gray!65!black}{$0.048$} & \textcolor{gray!65!black}{$-0.57$} & \textcolor{gray!65!black}{$-0.27$} & \textcolor{gray!65!black}{$82.0\%$} & \textcolor{gray!65!black}{$0.064\text{/}0.285$} & \textcolor{gray!65!black}{$0.588$} & \textcolor{gray!65!black}{$0.319$} & \textcolor{gray!65!black}{$0.331$} & \textcolor{gray!65!black}{$0.656$} \\
\rowcolor{blue!6}
\textbf{On-Policy F-DPO ($\theta{=}0.65$, Pure)} & $\mathbf{0.588}$ & $\mathbf{0.005}$ & $\mathbf{-0.13}$ & $\mathbf{-0.06}$ & $\mathbf{82.0\%}$ & $\mathbf{0.044\text{/}0.197}$ & $\mathbf{0.269}$ & $\mathbf{0.206}$ & $\mathbf{0.131}$ & $\mathbf{0.344}$ \\
\rowcolor{blue!6}
\textbf{On-Policy Co-Scaled F-DPO ($\theta{=}0.50$)} & $\mathbf{0.633}$ & $\mathbf{0.007}$ & $\mathbf{-0.17}$ & $\mathbf{-0.04}$ & $\mathbf{81.0\%}$ & $\mathbf{0.046\text{/}0.209}$ & $\mathbf{0.306}$ & $\mathbf{0.231}$ & $\mathbf{0.144}$ & $\mathbf{0.419}$ \\
\bottomrule
\end{tabular}
\end{table}

\textbf{Pure $\beta_0$ vs.\ KL-Co-Scaled $\beta_0/\theta$ Operating Modes and $\theta$-Sensitivity ($\theta\in\{1.0,0.65,0.60,0.50\}$).} Under Theorem~\ref{thm:lift}, the stationary Gibbs exponent of \emph{Frontier-DPO} with regularization scale $\beta$ and prior exponent $\theta$ is $\pi^\star(y\mid x)\propto\piref(y\mid x)^\theta\exp(r(x,y)/\beta)$, whose effective reward-to-prior slope is $\mu/\theta=1/(\beta\theta)$. Table~\ref{tab:theta-sensitivity-15b} sweeps all eight evaluated \texttt{Qwen2.5-1.5B} configurations across $200$ chat completions and $150$ \texttt{GSM8K} problems, exposing two distinct operating modes for practitioners:
\begin{enumerate}[leftmargin=1.5em,itemsep=1.5pt,topsep=2pt]
\item \emph{Pure Reference Tempering ($\beta=\beta_0$ fixed, $\gamma_{\mathrm{ent}}=0$): Capability-Climbing Mode.} Holding $\beta_0=0.10$ fixed while lowering $\theta$ ($1.0\to 0.65\to 0.50$) increases the reward-to-prior ratio $1/(\beta_0\theta)$ from $10.0$ to $15.4$ and $20.0$. At $\theta=0.65$, it expands entropy ($\Hb:0.960\to 1.096$), lifts \texttt{SynthID-Text} TPR@32 ($68.5\%\to 78.5\%$) and \texttt{Gumbel} TPR@16 ($27.5\%\to 40.5\%$), and raises \texttt{GSM8K} ($46.0\%\to\mathbf{50.0\%}$) and held-out \texttt{DeBERTa} RM2 ($\Delta\text{RM2}=+0.52^\ast$). Lowering $\theta$ further to $0.50$ at fixed $\beta_0=0.10$ reinvests the loosened prior constraint directly into steeper reward climbing ($\Bb=0.389$, $\Delta\text{RM1}=\mathbf{+1.39^\ast}$, $\Delta\text{RM2}=\mathbf{+1.53^\ast}$, \texttt{GSM8K} $\mathbf{59.3\%}$, $+13.3$\,pts over Standard DPO) while lifting \texttt{Gumbel} TPR@16/@32 to $40.0\%/76.0\%$.
\item \emph{KL-Co-Scaled Reference Tempering ($\beta_\theta=\beta_0/\theta$, $\gamma_{\mathrm{ent}}>0$): Short-Text High-Detectability Mode.} Scaling $\beta_\theta=\beta_0/\theta$ holds the reward-to-prior ratio $(1/\beta_\theta)/\theta=1/\beta_0$ invariant ($\pi^\star\propto(\piref\,e^{r/\beta_0})^\theta$), so decreasing $\theta$ moves purely along the interior entropy frontier. At $(\theta=0.60,\gamma_{\mathrm{ent}}=0.12)$, it matches $T=1.40$'s KL ($\Bb=0.096$ vs.\ $0.095$) while lifting \texttt{SynthID-Text} TPR@16/@32 to $69.5\%/96.5\%$ ($89.0\%$ at $0.1\%$ FPR@32) and outperforming $T=1.40$ by $+8.0$\,pts on \texttt{GSM8K} ($38.0\%$ vs.\ $30.0\%$) and $+0.48$ z-units on RM2. At $(\theta=0.50,\gamma_{\mathrm{ent}}=0.20)$, entropy reaches $\Hb=\mathbf{1.652}$\,nats/tok, lifting $16$-token TPR to $\mathbf{79.0\%}$ (\texttt{SynthID-Text}, $56.0\%$ at $0.1\%$ FPR) and $\mathbf{80.5\%}$ (\texttt{Gumbel}, $\mathbf{91.5\%}$ under $20\%$ adversarial edits), whereas omitting local Markov normalization ($z_{\theta,t}\equiv 1$ at $\theta=0.50$) induces $100\%$ length-cap saturation ($220.0$\,tok) and collapses \texttt{GSM8K} to $14.7\%$.
\end{enumerate}

\begin{table}[!htbp]
\caption{Operating-mode and $\theta$-sensitivity sweep on \texttt{Qwen2.5-1.5B} ($640$ \texttt{UltraFeedback} pairs, merged pure \texttt{BF16}, $200$ chat completions + $150$ \texttt{GSM8K} test problems; $\ast$: paired $95\%$ bootstrap CI excludes $0$).}
\label{tab:theta-sensitivity-15b}
\centering
\scriptsize
\setlength{\tabcolsep}{1.55pt}
\renewcommand{\arraystretch}{1.12}
\begin{tabular}{l c cc cc cc ccc cc}
\toprule
 & & & & \multicolumn{2}{c}{Chat Quality} & \multicolumn{2}{c}{\texttt{GSM8K}} & \multicolumn{3}{c}{\texttt{SynthID} ($M{=}30$)} & \multicolumn{2}{c}{\texttt{Gumbel}} \\
\cmidrule(lr){5-6}\cmidrule(lr){7-8}\cmidrule(lr){9-11}\cmidrule(lr){12-13}
\texttt{Qwen2.5-1.5B} Configuration & $(\theta,\beta,\gamma_{\mathrm{ent}})$ & $\Hb$ & $\Bb$ & $\Delta$RM1 & $\Delta$RM2 & Acc & \texttt{Syn}@64 & @16 & @32 & @32{\tiny(.1\%)} & @16 & \texttt{Ed20\%} \\
\midrule
Standard DPO & $(1.00, .10, 0)$ & $0.960$ & $.021$ & $0.00$ & $0.00$ & $46.0\%$ & $.447$ & $.405$ & $.685$ & $.515$ & $.275$ & $.485$ \\
\textcolor{gray!65!black}{Green-List ($\delta{=}2.0$)$^\dagger$} & \textcolor{gray!65!black}{$(1.00, .10, 0)$} & \textcolor{gray!65!black}{$0.946$} & \textcolor{gray!65!black}{$.198$} & \textcolor{gray!65!black}{$-0.05$} & \textcolor{gray!65!black}{$-0.10$} & \textcolor{gray!65!black}{$34.0\%$} & \textcolor{gray!65!black}{$.187^\dagger$} & \textcolor{gray!65!black}{$.030^\dagger$} & \textcolor{gray!65!black}{$.230^\dagger$} & \textcolor{gray!65!black}{$.045^\dagger$} & \textcolor{gray!65!black}{--} & \textcolor{gray!65!black}{$.110^\dagger$} \\
\textcolor{gray!65!black}{Naive Temp.\ ($T{=}1.40$)} & \textcolor{gray!65!black}{$(1.00, .10, 0)$} & \textcolor{gray!65!black}{$1.559$} & \textcolor{gray!65!black}{$.095$} & \textcolor{gray!65!black}{$-1.08^\ast$} & \textcolor{gray!65!black}{$-0.84^\ast$} & \textcolor{gray!65!black}{$30.0\%$} & \textcolor{gray!65!black}{$.867$} & \textcolor{gray!65!black}{$.635$} & \textcolor{gray!65!black}{$.910$} & \textcolor{gray!65!black}{$.810$} & \textcolor{gray!65!black}{$.605$} & \textcolor{gray!65!black}{$.780$} \\
\textcolor{gray!65!black}{Ablation w/o Norm.\ ($z_{\theta,t}{\equiv}1$)} & \textcolor{gray!65!black}{$(0.50, .10, 0)$} & \textcolor{gray!65!black}{$1.288$} & \textcolor{gray!65!black}{$.137$} & \textcolor{gray!65!black}{$-2.11^\ast$} & \textcolor{gray!65!black}{$-1.69^\ast$} & \textcolor{gray!65!black}{$14.7\%$} & \textcolor{gray!65!black}{$.773$} & \textcolor{gray!65!black}{$.500$} & \textcolor{gray!65!black}{$.910$} & \textcolor{gray!65!black}{$.755$} & \textcolor{gray!65!black}{$.685$} & \textcolor{gray!65!black}{$.715$} \\
\rowcolor{blue!6}
\textbf{Pure F-DPO ($\theta{=}0.65$)} & $(0.65, .10, 0)$ & $\mathbf{1.096}$ & $.082$ & $\mathbf{+0.28}$ & $\mathbf{+0.52^\ast}$ & $\mathbf{50.0\%}$ & $.487$ & $\mathbf{.440}$ & $\mathbf{.785}$ & $\mathbf{.610}$ & $\mathbf{.405}$ & $\mathbf{.605}$ \\
\rowcolor{blue!6}
\textbf{Pure F-DPO ($\theta{=}0.50$, Climb)} & $(0.50, .10, 0)$ & $0.958$ & $.389$ & $\mathbf{+1.39^\ast}$ & $\mathbf{+1.53^\ast}$ & $\mathbf{59.3\%}$ & $.280$ & $.330$ & $.690$ & $.475$ & $\mathbf{.400}$ & $.455$ \\
\rowcolor{blue!6}
\textbf{Co-Scaled F-DPO ($\theta{=}0.60$)} & $(0.60, .17, .12)$ & $\mathbf{1.501}$ & $.096$ & $-0.76^\ast$ & $-0.36^\ast$ & $\mathbf{38.0\%}$ & $\mathbf{.840}$ & $\mathbf{.695}$ & $\mathbf{.965}$ & $\mathbf{.890}$ & $\mathbf{.660}$ & $\mathbf{.795}$ \\
\rowcolor{blue!6}
\textbf{Co-Scaled F-DPO ($\theta{=}0.50$)} & $(0.50, .20, .20)$ & $\mathbf{1.652}$ & $.157$ & $-0.95^\ast$ & $\mathbf{-0.31}$ & $33.3\%$ & $\mathbf{.947}$ & $\mathbf{.790}$ & $\mathbf{.960}$ & $\mathbf{.935}$ & $\mathbf{.805}$ & $\mathbf{.915}$ \\
\bottomrule
\end{tabular}
\end{table}

\textbf{Adversarial Token-Edit Robustness ($0\%$--$30\%$) and Human-Text Null Calibration.} Table~\ref{tab:edit-sweep-8b-32b} reports $64$-token prompt-free watermark survival across $\eta\in\{0\%,10\%,20\%,30\%\}$ random token-edit corruptions (substitutions, deletions, and insertions, each disrupting up to four overlapping $4$-grams; plotted in Figure~\ref{fig:app-solver-edits}, right) alongside empirical false-positive rates on unwatermarked human \texttt{HH-RLHF} test completions. Across every scale, exact $4$-gram deduplication holds empirical human-text FPR at $0.010$--$0.0125$ (nominal $1\%$) and $0.000$ (nominal $0.1\%$).

\begin{table}[!htbp]
\caption{Prompt-free $64$-token watermark TPR at $1\%$ FPR under $\eta\in\{0\%,10\%,20\%,30\%\}$ adversarial token-edit corruption across $1\text{B}$, $8.03\text{B}$, and $32.8\text{B}$, plus empirical human-text null FPR.}
\label{tab:edit-sweep-8b-32b}
\centering
\scriptsize
\setlength{\tabcolsep}{2.2pt}
\begin{tabular}{l cccc cccc cc}
\toprule
 & \multicolumn{4}{c}{\texttt{SynthID-Text} ($M{=}30$) Edit $\eta$} & \multicolumn{4}{c}{\texttt{Gumbel-Max} Edit $\eta$} & \multicolumn{2}{c}{Human FPR} \\
\cmidrule(lr){2-5}\cmidrule(lr){6-9}\cmidrule(lr){10-11}
Model \& Rule & $0\%$ & $10\%$ & $20\%$ & $30\%$ & $0\%$ & $10\%$ & $20\%$ & $30\%$ & @1\% & @0.1\% \\
\midrule
\texttt{O2-1B} Standard DPO & $0.975$ & $0.760$ & $0.410$ & $0.195$ & $0.990$ & $0.855$ & $0.545$ & $0.275$ & $.0100$ & $.0000$ \\
\rowcolor{blue!6}
\textbf{\texttt{O2-1B} Bellman-Frontier} & $\mathbf{0.995}$ & $\mathbf{0.910}$ & $\mathbf{0.630}$ & $\mathbf{0.340}$ & $\mathbf{1.000}$ & $\mathbf{0.935}$ & $\mathbf{0.715}$ & $\mathbf{0.440}$ & $.0100$ & $.0000$ \\
\midrule
\texttt{L3.1-8B} Standard Instruct & $0.631$ & $0.338$ & $0.131$ & $0.056$ & $0.625$ & $0.400$ & $0.156$ & $0.069$ & $.0125$ & $.0000$ \\
\textcolor{gray!65!black}{\texttt{L3.1-8B} Green-List ($\delta{=}2$)$^\dagger$} & \textcolor{gray!65!black}{$0.181$} & \textcolor{gray!65!black}{$0.063$} & \textcolor{gray!65!black}{$0.038$} & \textcolor{gray!65!black}{$0.013$} & \textcolor{gray!65!black}{--} & \textcolor{gray!65!black}{--} & \textcolor{gray!65!black}{--} & \textcolor{gray!65!black}{--} & \textcolor{gray!65!black}{$.0125$} & \textcolor{gray!65!black}{$.0000$} \\
\rowcolor{blue!6}
\textbf{\texttt{L3.1-8B} Bellman-Frontier} & $\mathbf{0.788}$ & $\mathbf{0.488}$ & $\mathbf{0.194}$ & $\mathbf{0.106}$ & $\mathbf{0.831}$ & $\mathbf{0.613}$ & $\mathbf{0.250}$ & $\mathbf{0.144}$ & $.0125$ & $.0000$ \\
\midrule
\texttt{Q2.5-32B} Standard DPO & $0.719$ & -- & $0.208$ & -- & $0.719$ & -- & $0.208$ & -- & $.0104$ & $.0000$ \\
\rowcolor{blue!6}
\textbf{\texttt{Q2.5-32B} Bellman-Frontier} & $\mathbf{0.833}$ & -- & $\mathbf{0.260}$ & -- & $\mathbf{0.906}$ & -- & $\mathbf{0.302}$ & -- & $.0104$ & $.0000$ \\
\rowcolor{blue!6}
\textbf{\texttt{Q2.5-32B} F-DPO ($.65\text{/}.55$)} & $\mathbf{0.781\text{/}0.906}$ & -- & $\mathbf{0.271\text{/}0.250}$ & -- & $\mathbf{0.844\text{/}0.906}$ & -- & $\mathbf{0.313\text{/}0.313}$ & -- & $.0104$ & $.0000$ \\
\bottomrule
\end{tabular}
\end{table}

\subsection{Numerical Theorem Verification, Parsimony Solver Scaling, and Controlled GPT-2 Phase Study}
\label{app:numaudit}

\textbf{Double-precision numerical theorem verification.} Table~\ref{tab:numaudit} reports numerical checks for the response-level and full-vocabulary GPT-2 problems. Slope residuals compare~\eqref{eq:covlaw} with central finite differences ($h=10^{-5}$) on a grid of $\lambda$; relative residuals peak where the slope is near zero. Primal violations are $\max(0,R-\Rb(\qs))$ and $\max(0,\Bb(\qs)-B)$; the duality gap is $\Phi(u^\star,v^\star)-u^\star R+v^\star B-\Hb(\qs)$; the conic check compares the dual frontier with CVXPY/Clarabel (top-$64$ support for GPT-2, $10{,}880$ variables). Envelope errors compare finite-difference slopes of $\Hs$ with $\theta/(1-\theta)$ and $-\mu/(1-\theta)$ (relative). Margin violations count random feasible policies ($10^4$ per family, Dirichlet and reward-tilted) that exceed~\eqref{eq:margin}; the extremal construction attains the bound to $10^{-14}$.

\begin{table}[!htbp]
\caption{Numerical theorem audit (response-level candidate sets and full-vocabulary GPT-2). Maximum residual across all evaluated points of each problem family.}
\label{tab:numaudit}
\centering
\footnotesize
\setlength{\tabcolsep}{3.5pt}
\begin{tabular}{lccccccc}
\toprule
Problem & slope abs. & slope rel. & primal viol. & duality gap & $|\Hb_{\mathrm{cvx}}-\Hb_{\mathrm{dual}}|$ & envelope err. & margin viol. \\
\midrule
GPT-2, $r_{\mathrm{mode}}$ & 7.2e-11 & 1.9e-10 & 9.6e-14 & 9.6e-10 & 1.4e-08 & 6.0e-05 & 0 \\
GPT-2, $r_{\mathrm{surp}}$ & 1.8e-10 & 1.1e-09 & 1.3e-11 & 1.7e-12 & 6.2e-09 & 6.1e-08 & 0 \\
P1$\times$RM1 & 1.0e-11 & 3.5e-07 & 8.1e-10 & 5.7e-11 & 3.3e-10 & 2.7e-05 & 0 \\
P1$\times$RM2 & 1.6e-11 & 5.7e-09 & 8.9e-10 & 4.7e-10 & 9.2e-10 & 6.3e-06 & 0 \\
P2$\times$RM1 & 1.2e-11 & 2.1e-08 & 1.2e-10 & 9.3e-11 & 3.0e-10 & 1.4e-05 & 0 \\
P2$\times$RM2 & 1.9e-11 & 1.1e-08 & 3.3e-10 & 3.0e-11 & 3.0e-10 & 9.6e-06 & 0 \\
\bottomrule
\end{tabular}
\end{table}

\phantomsection\label{app:ablations}
\textbf{Response-level candidate ablations and single-core parsimony timing.} Table~\ref{tab:ablation} collects the response-level candidate-set ablations complementing Subsection~\ref{app:deployed} (P1$\times$RM1; every bootstrap interval excludes $0$), plotted in Figure~\ref{fig:ablation-resp}. Table~\ref{tab:timing} reports single-core CPU wall time of the two-variable dual against a direct conic solver (complementing the compiled GPU benchmarks in Table~\ref{tab:jit-vs-eager}). The token rows resample contexts from the P1 token-level laws ($|\V_x|\le20$); the vocabulary rows restrict the $170$ GPT-2 contexts to their top-$|\V|$ tokens. The dual's cost grows linearly in $|\X|\cdot|\V|$ with two optimization variables throughout.

\begin{table}[!htbp]
\caption{Response-level ablations, P1$\times$RM1: candidate number (half reference, half post-trained samples), completion length, candidate source and likelihood normalization. Main setting: $n=16$, $L=48$.}
\label{tab:ablation}
\centering
\small
\setlength{\tabcolsep}{4.5pt}
\begin{tabular}{l cccc ccc cc}
\toprule
 & \multicolumn{4}{c}{Candidates $n$} & \multicolumn{3}{c}{Length $L$} & post-only & length-norm. \\
\cmidrule(lr){2-5}\cmidrule(lr){6-8}\cmidrule(lr){9-10}
 & 4 & 8 & 16 & 32 & 16 & 32 & 48 & & \\
\midrule
$\Delta$ (nats) & 0.573 & 0.844 & 1.153 & 1.226 & 0.967 & 1.094 & 1.153 & 0.680 & 0.058 \\
Frac.\ $\Delta_x>0$ & 0.965 & 0.975 & 1.000 & 0.995 & 0.995 & 0.995 & 1.000 & 0.955 & -- \\
\bottomrule
\end{tabular}
\end{table}

\begin{figure}[!htbp]
\centering
\includegraphics[width=0.94\textwidth]{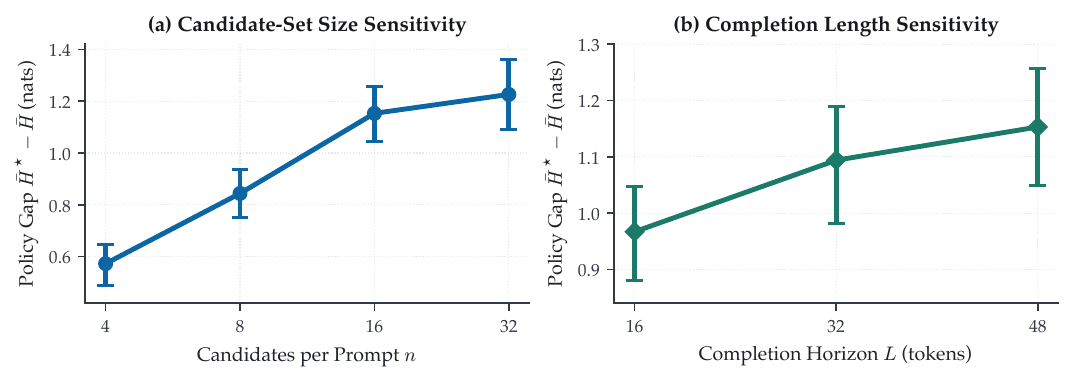}
\caption{\textbf{Candidate-set size and completion-horizon sensitivity (P1$\times$RM1).} Response-level policy gap $\Delta=\Hs-\Hb$ versus candidate pool size $n\in\{4,8,16,32\}$ (\emph{left}) and completion horizon $L\in\{16,32,48\}$ (\emph{right}), with $95\%$ bootstrap confidence intervals.}
\label{fig:ablation-resp}
\end{figure}

\begin{table}[!htbp]
\caption{Single-core CPU parsimony timing: two-variable dual versus direct conic solver (CVXPY with Clarabel, not attempted above $2\times10^5$ primal variables; see Table~\ref{tab:jit-vs-eager} for compiled GPU timings).}
\label{tab:timing}
\centering
\scriptsize
\setlength{\tabcolsep}{4pt}
\begin{tabular}{lcccc}
\toprule
Problem & size & dual (s) & direct (s) & $|\Hb_{\mathrm{dual}}-\Hb_{\mathrm{direct}}|$ \\
\midrule
P1 token laws & $|\X|=10$ & 0.018 & 0.03 & 7.8e-10 \\
P1 token laws & $|\X|=100$ & 0.030 & 0.3 & 1.2e-09 \\
P1 token laws & $|\X|=1{,}000$ & 0.140 & 3.0 & 1.4e-09 \\
P1 token laws & $|\X|=10{,}000$ & 1.541 & 80.4 & 1.0e-09 \\
GPT-2, 170 contexts & $|\V|=16$ & 0.039 & 0.3 & 1.9e-09 \\
GPT-2, 170 contexts & $|\V|=256$ & 0.137 & 16.9 & 2.6e-09 \\
GPT-2, 170 contexts & $|\V|=4{,}096$ & 3.823 & -- & -- \\
GPT-2, 170 contexts & $|\V|=50{,}257$ & 96.272 & -- & -- \\
\bottomrule
\end{tabular}
\end{table}

\phantomsection\label{app:margin-real}
\phantomsection\label{app:gpt2-results}
\textbf{Reward diagnostics, covariance phase, and controlled full-vocabulary GPT-2 study.} On the P1/P2 candidate sets, the post-trained law's mean RM1 reward is not above the reference law's ($0.377$ vs.\ $0.379$ for P1, $0.441$ vs.\ $0.481$ for P2), whereas sampled completions gain RM1 reward ($+0.257$ $[0.202,0.315]$ on P1; $+0.030$ $[-0.018,0.082]$ on P2); the argmax candidate agrees between $p$ and $q$ on $52.5\%$ (P1) and $70.5\%$ (P2) of prompts. The initial aggregate slope $\dot\Hb_0$ of~\eqref{eq:covlaw} has mixed sign on real rewards ($+0.0086$ on P1, $-0.0078$ on P2 at response level; $-0.0195$ on P1 token level, with $\Cov_{p_x}(r,\log p_x)<0$ on $39\%$ of token contexts), and the margin ceiling~\eqref{eq:margin} holds without violation across all contexts. On the $170$ full-vocabulary GPT-2 contexts ($|\V|=50{,}257$, $\Hb(p)=3.903$\,nats), the mode-seeking path loses entropy monotonically from $\lambda=0$ ($\dot\Hb_0=-1.072$), whereas the surprise-seeking path initially expands over base-unlikely tokens ($\dot\Hb_0=+1.072$) and peaks at $7.243$\,nats at $\lambda=3.638$, right where $\E_X\Cov_\lambda(r,\log p_X)+\lambda\E_X\Var_\lambda(r)=0$ is crossed (Figure~\ref{fig:gpt2}, left). At $R=3.352$, the alignment edge sits at $(\Bmin,\Hedge)=(0.598,2.426)$ and the saturation ceiling reaches $(\Bsat,\Hb)=(3.357,4.807)$, with the interior frontier rising steeply between them (Figure~\ref{fig:gpt2}, right).

\begin{figure}[!htbp]
\centering
\includegraphics[width=0.98\textwidth]{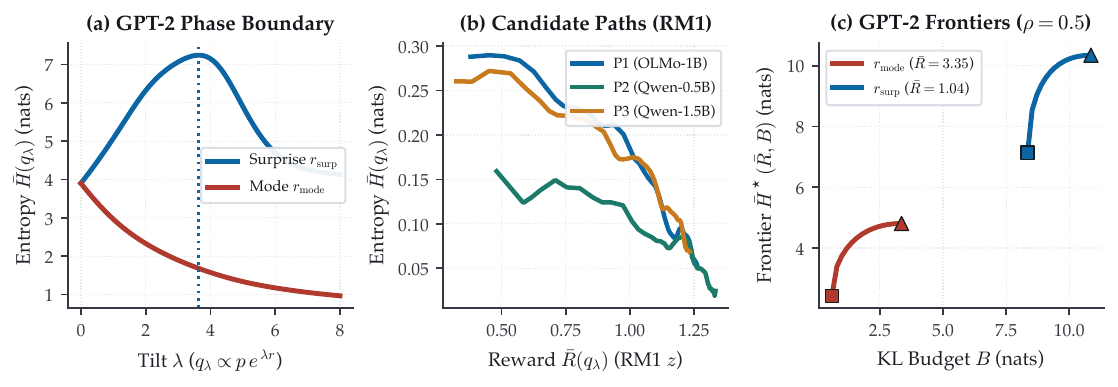}
\caption{\textbf{Covariance phase transition and fixed-reward entropy frontier on full-vocabulary GPT-2 ($|\V|=50{,}257$).} \emph{Left \& Center:} Entropy along the tilted alignment path $q_\lambda(y\mid x)\propto p_x(y)e^{\lambda r(y)}$ for mode-seeking ($r_{\mathrm{mode}}$) and surprise-seeking ($r_{\mathrm{surp}}$, analytic turning boundary marked by vertical dotted line) rewards on GPT-2 and RM1 on P1/P2 candidate sets. \emph{Right:} Exact fixed-reward entropy frontier $\Hs(R,B)$ at $R=3.352$ between $(\Bmin,\Hedge)$ and $(\Bsat,\Hb(\qme))$.}
\label{fig:gpt2}
\end{figure}
\subsection{Deployed-Coordinate Candidate Audits and Context Reallocation}
\label{app:deployed}

\textbf{Audits at deployed coordinates.} Table~\ref{tab:audit-dpo} audits the deployed post-trained laws P1 (\texttt{OLMo-2-1B}) and P2 (\texttt{Qwen2.5-0.5B}) at their own reward and KL under RM1, at both the token level and the response level (a candidate-conditioned audit over $16$ sampled completions per prompt, $8$ from each model, with $p_x$ and $q_x$ given by the softmaxes of sequence log-likelihoods; see Section~\ref{app:scale-32b-extended} for the P3 $1.5\text{B}$ scale check and full $7\text{B}$--$32.8\text{B}$ token-level fleet audits). Token-level gaps are precise and positive on every prompt. Because the frozen reward models score the post-trained laws no higher than the reference, the edge equals the reference and the reward constraint is nearly slack; the gap measures KL that the deployed policy does not spend on RM-measured reward. At the response level the candidate laws are nearly one-hot, and the gap magnitude depends strongly on likelihood normalization ($1.153$ summed against $0.058$ length-normalized for P1); only its sign is robust. Table~\ref{tab:detect-dpo} reports token-level likelihood-ratio detection at the deployed budget and at a pre-specified interior budget ($\rho=0.5$); one-shot frontier decoding calibrated at these coordinates corresponds to the ``one-shot frontier'' row of Table~\ref{tab:e2e-full}.

\begin{table}[!htbp]
\caption{Frontier audit at the deployed policy's own reward and KL, RM1 (nats per token or per response; rewards in z-units). $\Delta=\Hs-\Hb$ with $95\%$ bootstrap interval; last column: share of prompts with positive gain. The frozen reward models score the post-trained laws no higher than the reference (token level: $\Rb(q)-\Rb(p)=-0.004$), so $\Delta$ is KL that buys entropy instead of RM-measured reward.}
\label{tab:audit-dpo}
\centering
\small
\setlength{\tabcolsep}{4.5pt}
\begin{tabular}{llccccccc}
\toprule
Pair & Level & $\Rb$ & $\Bb$ & $\Hb(q)$ & $\Hedge$ & $\Hs(\Rb,\Bb)$ & $\Delta$ [95\% CI] & gain \\
\midrule
P1 & token & 0.126 & 0.136 & 0.896 & 0.957 & 1.428 & 0.532 [0.512, 0.552] & 100\% \\
P1 & response$^\dagger$ & 0.377 & 2.676 & 0.274 & 0.288 & 1.427 & 1.153 [1.043, 1.255] & 100\% \\
P2 & token & 0.140 & 0.172 & 1.033 & 1.100 & 1.634 & 0.601 [0.569, 0.635] & 100\% \\
P2 & response$^\dagger$ & 0.441 & 2.290 & 0.210 & 0.159 & 1.032 & 0.822 [0.662, 0.975] & 98\% \\
\bottomrule
\multicolumn{9}{p{0.96\textwidth}}{\footnotesize $^\dagger$Candidate laws are nearly one-hot: mean top-candidate mass $0.89$ (P1) and $0.90$ (P2); $H(q_x)<0.1$ on $54\%$ and $62\%$ of prompts. With length-normalized likelihoods the gap is $0.058$ $[0.054,0.062]$ (P1) and $0.096$ $[0.086,0.106]$ (P2).}
\end{tabular}
\end{table}

\begin{table}[!htbp]
\caption{Token-level detection under the same reward guarantee and KL budget, P1. At the realized budget the edge is the reference law ($\lambda_R=0$); it always uses less KL; the control has the frontier's realized reward and KL. Power of detector A at $8$ draws and of detector B at $16$ draws ($\alpha=0.01$); stopping time of the anytime test A, median [10\%, 90\%]. Gray: the policy violates the reward or KL budget. Power at all horizons: Figure~\ref{fig:detect-curves}.}
\label{tab:detect-dpo}
\centering
\small
\setlength{\tabcolsep}{4.2pt}
\begin{tabular}{llcccccc}
\toprule
Budget & Policy & $\Rb$ & $\Bb$ & $\Hb$ & A @8 & B @16 & Stop A \\
\midrule
\multirow{5}{*}{\shortstack[l]{realized\\ $(0.126,0.136)$}} & Frontier $\qs$ & 0.126 & 0.136 & 1.428 & \textbf{0.984} & \textbf{0.910} & 4 [2, 6] \\
 & Edge $q_R$ & 0.131 & 0.000 & 0.957 & 0.806 & 0.603 & 6 [3, 10] \\
 & Control ($\theta>1$) & 0.126 & 0.136 & 0.445 & 0.276 & 0.171 & 12 [5, 21] \\
 & \textcolor{gray!65!black}{Temp.\ $T_H=1.73$} & \textcolor{gray!65!black}{0.112} & \textcolor{gray!65!black}{0.264} & \textcolor{gray!65!black}{1.428} & \textcolor{gray!65!black}{0.985} & \textcolor{gray!65!black}{0.908} & \textcolor{gray!65!black}{4 [2, 6]} \\
 & Temp.\ $T_R=1$ ($=q$) & 0.126 & 0.136 & 0.896 & 0.760 & 0.548 & 6 [3, 11] \\
\midrule
\multirow{5}{*}{\shortstack[l]{$\rho=0.5$\\ $(0.349,1.788)$}} & Frontier $\qs$ & 0.349 & 1.788 & 1.819 & \textbf{1.000} & \textbf{0.991} & 3 [2, 4] \\
 & Edge $q_R$ & 0.349 & 0.553 & 0.773 & 0.659 & 0.425 & 7 [3, 12] \\
 & Control (mixture) & 0.349 & 1.788 & 1.024 & 0.936 & 0.634 & 5 [3, 8] \\
 & \textcolor{gray!65!black}{Temp.\ $T_H=2.57$} & \textcolor{gray!65!black}{0.093} & \textcolor{gray!65!black}{0.631} & \textcolor{gray!65!black}{1.819} & \textcolor{gray!65!black}{1.000} & \textcolor{gray!65!black}{0.989} & \textcolor{gray!65!black}{3 [2, 5]} \\
 & \textcolor{gray!65!black}{Temp.\ $T_R$ (closest)} & \textcolor{gray!65!black}{0.135} & \textcolor{gray!65!black}{0.579} & \textcolor{gray!65!black}{0.013} & \textcolor{gray!65!black}{0.000} & \textcolor{gray!65!black}{0.013} & \textcolor{gray!65!black}{257 [160, 257]} \\
\bottomrule
\end{tabular}
\end{table}

\phantomsection\label{app:tails}
\textbf{Context tails and endogenous KL reallocation.} At the token level, per-context gains have quantiles $0.133$, $0.499$ and $0.957$ (P1) at the 10th, 50th and 90th percentiles, and the decile of contexts with the lowest deployed entropy gains $0.150$ on average ($0.345$ for P2); per-prompt quantiles are $0.502$, $0.595$ and $0.723$ for P2, with bottom-decile mean $0.739$. Table~\ref{tab:tails} reports the response level: the fraction of prompts with $\Delta_x>0$, the quantiles of $\Delta_x$, the mean gain in the bottom decile of $H(q_x)$, and the interquartile range of the per-prompt KL change $\KL{\qs_x}{p_x}-\KL{q_x}{p_x}$, whose average is zero when the KL budget binds. Figure~\ref{fig:tails-combo} shows the response-level gain by quintile of the deployed entropy (largest in the middle quintiles: $1.007$, $1.396$, $1.466$, $1.156$, $0.741$ for P1) alongside the empirical cumulative distributions of per-prompt gains.

\begin{table}[!htbp]
\caption{Response-level per-prompt recovery $\Delta_x=H(\qs_x)-H(q_x)$ (nats).}
\label{tab:tails}
\centering
\small
\setlength{\tabcolsep}{3.5pt}
\begin{tabular}{lcccccccc}
\toprule
Pair, RM & frac.\ $>0$ & q10 & q25 & q50 & q75 & q90 & low-decile mean & IQR $\Delta\mathrm{KL}_x$ \\
\midrule
P1, RM1 & 1.000 & 0.309 & 0.820 & 1.203 & 1.578 & 1.763 & 0.581 & 4.045 \\
P1, RM2 & 0.995 & 0.311 & 0.817 & 1.203 & 1.575 & 1.756 & 0.579 & 4.059 \\
P2, RM1 & 0.980 & 0.065 & 0.457 & 0.839 & 1.217 & 1.543 & 0.216 & 2.986 \\
P2, RM2 & 0.980 & 0.064 & 0.462 & 0.835 & 1.214 & 1.558 & 0.217 & 3.029 \\
\bottomrule
\end{tabular}
\end{table}

\begin{figure}[!htbp]
\centering
\includegraphics[width=0.96\textwidth]{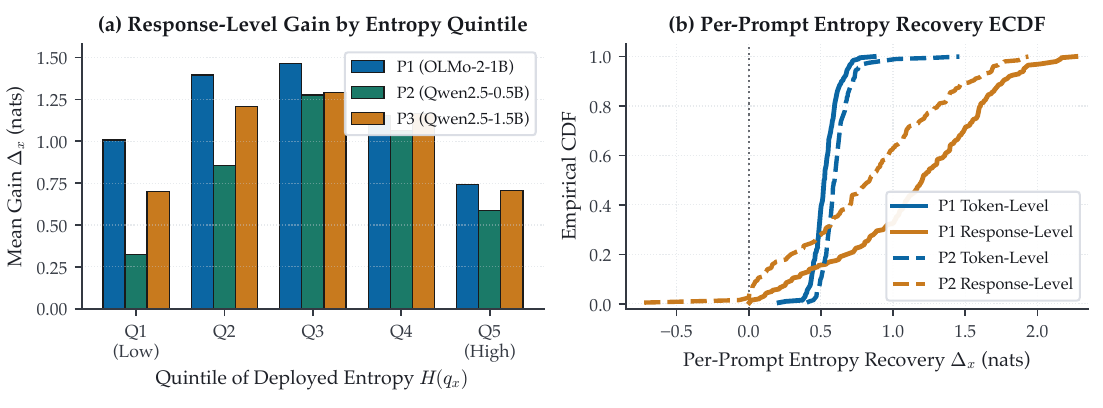}
\caption{\textbf{Endogenous context reallocation and per-prompt entropy gains.} \emph{Left:} Response-level entropy gain $\Delta_x=H(\qs_x)-H(q_x)$ across quintiles of deployed entropy $H(q_x)$ under RM1 ($95\%$ bootstrap error bars). \emph{Right:} Empirical cumulative distribution functions of per-prompt gains $\Delta_x$ at deployed coordinates across token and response levels for P1 (solid) and P2 (dashed).}
\label{fig:tails-combo}
\end{figure}

\subsection{Matched-Budget Likelihood-Ratio Detection Benchmarks}
\label{app:detect-full}

This subsection completes the matched-budget likelihood-ratio detection results of Subsection~\ref{app:deployed}. Table~\ref{tab:detect-tok-more} extends Table~\ref{tab:detect-dpo} to the remaining token-level budgets for P1 and all budgets for P2. At the $\rho$ budgets no temperature attains the reward target; the closest temperature ($T=0.02$ for P1, $0.033$ for P2) is nearly greedy and has power near zero. Table~\ref{tab:detect-resp} reports the response level for P1, where the edge is far weaker because the candidate laws are nearly one-hot, and Table~\ref{tab:detect-full} lists response-level powers under the first protocol across all horizons. Figure~\ref{fig:detect-curves} displays the full power curves. On GPT-2 with $r_{\mathrm{mode}}$, the frontier is again the most powerful feasible policy at every $\rho$ (median stopping time $1$--$2$ draws against $2$--$4$ for the edge), whereas the mixture control is not consistently stronger than the edge despite higher entropy: small-horizon power depends on the full distribution of $-\log q(y)$ rather than its mean alone.

\begin{table}[!htbp]
\caption{Token-level detection, remaining budgets. Columns as in Table~\ref{tab:detect-dpo}; gray rows violate the reward or KL budget.}
\label{tab:detect-tok-more}
\centering
\footnotesize
\setlength{\tabcolsep}{3.6pt}
\begin{tabular}{lll cccccc}
\toprule
Pair & Budget & Policy & $\Rb$ & $\Bb$ & $\Hb$ & A @8 & B @16 & Stop A \\
\midrule
P1 & $\rho=0.25$ & Frontier & 0.240 & 1.507 & 2.071 & 1.000 & 0.999 & 3 [2, 4] \\
 & & Edge & 0.240 & 0.130 & 0.888 & 0.763 & 0.538 & 6 [3, 11] \\
 & & Control (mixture) & 0.240 & 1.507 & 1.153 & 0.991 & 0.744 & 5 [3, 7] \\
 & & \textcolor{gray!65!black}{$T_H=3.51$} & \textcolor{gray!65!black}{0.075} & \textcolor{gray!65!black}{1.064} & \textcolor{gray!65!black}{2.071} & \textcolor{gray!65!black}{1.000} & \textcolor{gray!65!black}{0.999} & \textcolor{gray!65!black}{3 [2, 4]} \\
P1 & $\rho=0.75$ & Frontier & 0.459 & 2.379 & 1.390 & 0.992 & 0.897 & 4 [2, 6] \\
 & & Edge & 0.459 & 1.413 & 0.592 & 0.451 & 0.255 & 9 [4, 15] \\
 & & Control (mixture) & 0.459 & 2.379 & 0.787 & 0.692 & 0.407 & 7 [3, 11] \\
 & & \textcolor{gray!65!black}{$T_H=1.66$} & \textcolor{gray!65!black}{0.113} & \textcolor{gray!65!black}{0.243} & \textcolor{gray!65!black}{1.390} & \textcolor{gray!65!black}{0.980} & \textcolor{gray!65!black}{0.894} & \textcolor{gray!65!black}{4 [2, 7]} \\
\midrule
P2 & realized & Frontier & 0.140 & 0.172 & 1.634 & 0.997 & 0.968 & 3 [2, 5] \\
 & & Edge & 0.145 & 0.000 & 1.100 & 0.895 & 0.710 & 5 [3, 9] \\
 & & Control ($\theta>1$) & 0.140 & 0.172 & 0.493 & 0.337 & 0.193 & 11 [5, 19] \\
 & & \textcolor{gray!65!black}{$T_H=1.82$} & \textcolor{gray!65!black}{0.120} & \textcolor{gray!65!black}{0.340} & \textcolor{gray!65!black}{1.634} & \textcolor{gray!65!black}{0.997} & \textcolor{gray!65!black}{0.968} & \textcolor{gray!65!black}{3 [2, 5]} \\
 & & $T_R=1$ ($=q$) & 0.140 & 0.172 & 1.033 & 0.863 & 0.663 & 5 [3, 9] \\
P2 & $\rho=0.25$ & Frontier & 0.266 & 1.276 & 2.121 & 1.000 & 1.000 & 3 [2, 4] \\
 & & Edge & 0.266 & 0.123 & 1.027 & 0.867 & 0.653 & 5 [3, 9] \\
 & & Control (mixture) & 0.266 & 1.276 & 1.247 & 0.997 & 0.803 & 4 [3, 7] \\
 & & \textcolor{gray!65!black}{$T_H=3.27$} & \textcolor{gray!65!black}{0.087} & \textcolor{gray!65!black}{0.926} & \textcolor{gray!65!black}{2.121} & \textcolor{gray!65!black}{1.000} & \textcolor{gray!65!black}{1.000} & \textcolor{gray!65!black}{3 [2, 4]} \\
P2 & $\rho=0.5$ & Frontier & 0.388 & 1.557 & 1.863 & 1.000 & 0.996 & 3 [2, 4] \\
 & & Edge & 0.388 & 0.519 & 0.895 & 0.777 & 0.541 & 6 [3, 10] \\
 & & Control (mixture) & 0.388 & 1.557 & 1.107 & 0.963 & 0.705 & 5 [3, 8] \\
 & & \textcolor{gray!65!black}{$T_H=2.33$} & \textcolor{gray!65!black}{0.107} & \textcolor{gray!65!black}{0.544} & \textcolor{gray!65!black}{1.863} & \textcolor{gray!65!black}{1.000} & \textcolor{gray!65!black}{0.995} & \textcolor{gray!65!black}{3 [2, 4]} \\
P2 & $\rho=0.75$ & Frontier & 0.509 & 2.144 & 1.419 & 0.993 & 0.909 & 4 [2, 6] \\
 & & Edge & 0.509 & 1.327 & 0.676 & 0.552 & 0.326 & 8 [4, 14] \\
 & & Control (mixture) & 0.509 & 2.144 & 0.849 & 0.754 & 0.476 & 7 [3, 10] \\
 & & \textcolor{gray!65!black}{$T_H=1.47$} & \textcolor{gray!65!black}{0.129} & \textcolor{gray!65!black}{0.228} & \textcolor{gray!65!black}{1.419} & \textcolor{gray!65!black}{0.983} & \textcolor{gray!65!black}{0.904} & \textcolor{gray!65!black}{4 [2, 6]} \\
\bottomrule
\end{tabular}
\end{table}

\begin{table}[!htbp]
\caption{Response-level detection, P1$\times$RM1. Columns as in Table~\ref{tab:detect-dpo}; gray rows violate the reward or KL budget.}
\label{tab:detect-resp}
\centering
\footnotesize
\setlength{\tabcolsep}{3.6pt}
\begin{tabular}{ll cccccc}
\toprule
Budget & Policy & $\Rb$ & $\Bb$ & $\Hb$ & A @8 & B @16 & Stop A \\
\midrule
realized & Frontier & 0.377 & 2.676 & 1.427 & 0.995 & 0.902 & 4 [2, 6] \\
 & Edge ($=p$) & 0.379 & 0.000 & 0.288 & 0.106 & 0.076 & 18 [8, 31] \\
 & Control (mixture) & 0.377 & 2.676 & 0.582 & 0.458 & 0.243 & 9 [5, 15] \\
 & \textcolor{gray!65!black}{$T_H=6.12$} & \textcolor{gray!65!black}{0.361} & \textcolor{gray!65!black}{4.865} & \textcolor{gray!65!black}{1.427} & \textcolor{gray!65!black}{0.997} & \textcolor{gray!65!black}{0.907} & \textcolor{gray!65!black}{4 [2, 6]} \\
 & $T_R=1$ ($=q$) & 0.377 & 2.676 & 0.274 & 0.088 & 0.068 & 19 [9, 32] \\
$\rho=0.5$ & Frontier & 0.845 & 11.762 & 1.891 & 1.000 & 0.995 & 3 [2, 4] \\
 & Edge & 0.845 & 2.362 & 0.224 & 0.067 & 0.052 & 23 [10, 40] \\
 & Control (mixture) & 0.845 & 11.762 & 0.739 & 0.863 & 0.335 & 7 [5, 9] \\
 & \textcolor{gray!65!black}{$T_H=9.84$} & \textcolor{gray!65!black}{0.341} & \textcolor{gray!65!black}{7.598} & \textcolor{gray!65!black}{1.891} & \textcolor{gray!65!black}{1.000} & \textcolor{gray!65!black}{0.995} & \textcolor{gray!65!black}{3 [2, 4]} \\
\bottomrule
\end{tabular}
\end{table}

\begin{table}[!htbp]
\caption{Response-level detection, first protocol, P1$\times$RM1: power at $n$ draws ($\alpha=0.01$) and wrong-key FPR. The FPR of detector B is policy-independent under common random numbers.}
\label{tab:detect-full}
\centering
\footnotesize
\setlength{\tabcolsep}{3.2pt}
\begin{tabular}{llcccccccccc}
\toprule
 & & \multicolumn{4}{c}{Detector A} & \multicolumn{4}{c}{Detector B} & \multicolumn{2}{c}{FPR} \\
$\rho$ & Policy & 4 & 8 & 16 & 32 & 4 & 8 & 16 & 32 & A & B \\
\midrule
0.25 & Frontier & 0.997 & 1.000 & 1.000 & 1.000 & 0.660 & 0.959 & 1.000 & 1.000 & 0.0033 & 0.0111 \\
 & Edge & 0.019 & 0.095 & 0.401 & 0.910 & 0.031 & 0.041 & 0.067 & 0.118 & 0.0063 & 0.0111 \\
 & Control & 0.063 & 0.992 & 1.000 & 1.000 & 0.076 & 0.161 & 0.360 & 0.720 & 0.0072 & 0.0111 \\
0.50 & Frontier & 0.935 & 1.000 & 1.000 & 1.000 & 0.509 & 0.861 & 0.995 & 1.000 & 0.0037 & 0.0111 \\
 & Edge & 0.015 & 0.067 & 0.282 & 0.779 & 0.028 & 0.036 & 0.050 & 0.086 & 0.0054 & 0.0111 \\
 & Control & 0.065 & 0.863 & 1.000 & 1.000 & 0.072 & 0.146 & 0.318 & 0.650 & 0.0068 & 0.0111 \\
0.75 & Frontier & 0.615 & 0.991 & 1.000 & 1.000 & 0.289 & 0.562 & 0.881 & 0.995 & 0.0041 & 0.0111 \\
 & Edge & 0.009 & 0.028 & 0.120 & 0.464 & 0.021 & 0.023 & 0.031 & 0.048 & 0.0058 & 0.0111 \\
 & Control & 0.046 & 0.507 & 0.998 & 1.000 & 0.059 & 0.109 & 0.227 & 0.475 & 0.0068 & 0.0111 \\
\bottomrule
\end{tabular}
\end{table}

\begin{figure}[!htbp]
\centering
\includegraphics[width=0.96\textwidth]{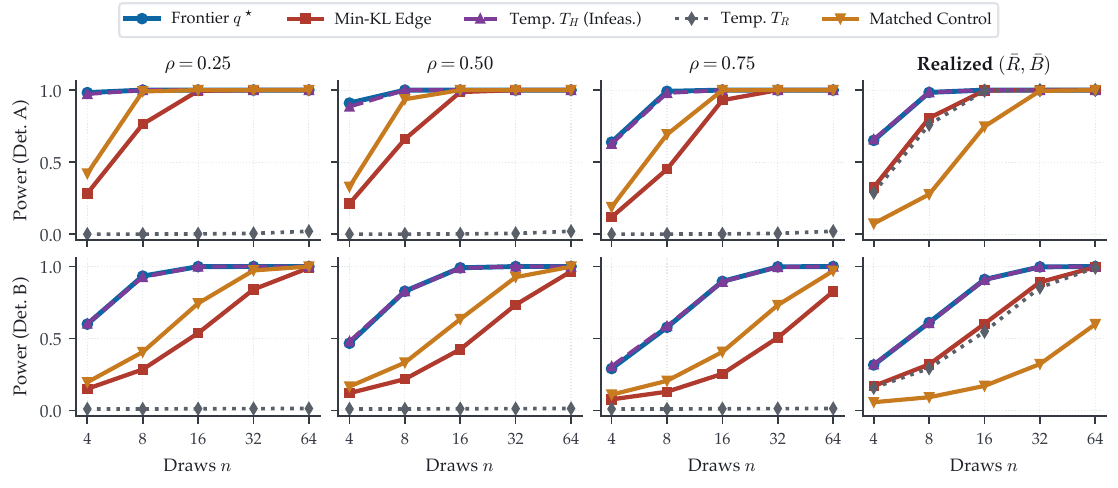}\\[3pt]
{\small (a) Token level, P1$\times$RM1 across four budgets (entropy-matched temperature $T_H$, dashed, overlaps the frontier by violating reward/KL).}\\[8pt]
\includegraphics[width=0.96\textwidth]{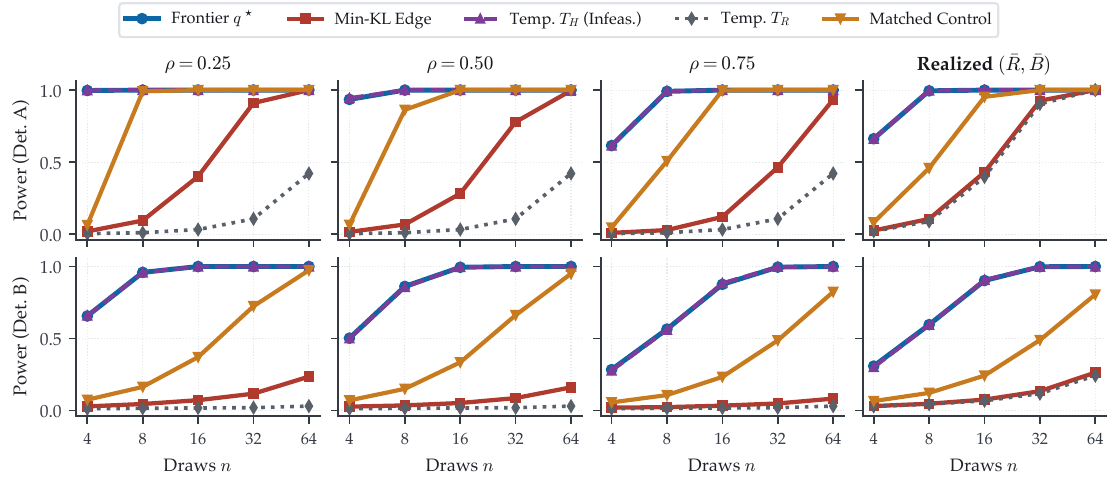}\\[3pt]
{\small (b) Response level, P1$\times$RM1 with temperature baselines.}
\caption{\textbf{Matched-budget likelihood-ratio detection power curves ($\alpha=0.01$).} Power versus number of draws across Detector A (top rows) and Detector B (bottom rows).}
\label{fig:detect-curves}
\end{figure}
\subsection{Supporting External-RM Prefix-Decoding Diagnostics}
\label{app:r3-extra}

\emph{Framing note:} This final subsection reports supporting token-level \texttt{BoN}-$k$ audits and external-RM1 prefix-scored decoding baselines on P1 (\texttt{OLMo-2-1B}) and P2 (\texttt{Qwen2.5-0.5B}). Empirically, scoring incomplete prefixes at every token with a frozen external reward model incurs both an $O(K)$ forward-pass throughput penalty and sequence-level prefix drift (Figure~\ref{fig:trajectories})—directly motivating our zero-RM implicit Bellman advantage formulation (\emph{Bellman-Frontier}) and single-checkpoint post-training objective (\emph{Frontier-DPO}) evaluated in Section~\ref{sec:exp} and Subsection~\ref{app:scale-32b-extended}.

\textbf{Token-level best-of-$k$.} Table~\ref{tab:bon-tok-full} complements Table~\ref{tab:full-7model-profiler} with RM1-scored \texttt{BoN}-$k$ decompositions on P1 and P2. The frontier law's held-out RM2 reward is slightly below that of BoN-$k$ at every $k$ (all intervals below zero), and the certified reward-error radius is small ($0.014$--$0.035$ reward standard deviations). Every prompt gains for every $k$, and per-prompt gains are tightly concentrated: for P1 at $k=4$ the 10th, 50th and 90th percentiles are $0.544$, $0.642$ and $0.734$ nats.

\begin{table}[!htbp]
\caption{Token-level BoN-$k$ audit, further results (RM1 optimized; nats per token; rewards in z-units; $\theta^\star$ decreases from $0.728$ (P1) and $0.725$ (P2) at $k=2$ to $0.415$ and $0.387$ at $k=16$). Gap columns: frontier part $\Hs-\Hedge$ and edge part $\Delta$ minus the frontier part ($\approx\Hedge-\Hb$); held-out: RM2 reward of the frontier law minus that of BoN-$k$.}
\label{tab:bon-tok-full}
\centering
\footnotesize
\setlength{\tabcolsep}{3pt}
\begin{tabular}{ll cccccc}
\toprule
Pair & $k$ & $\Delta\Rb$ [95\% CI] & $\mu^\star$ [95\% CI] & edge part & frontier part & held-out [95\% CI] & $\epsilon_{\mathrm{cert}}$ \\
\midrule
P1 & 2 & 0.070 [0.068, 0.073] & 1.320 [1.275, 1.364] & 0.112 & 0.292 & $-0.0062$ [$-0.008$, $-0.005$] & 0.014 \\
 & 4 & 0.127 [0.122, 0.131] & 2.145 [2.075, 2.218] & 0.161 & 0.478 & $-0.0112$ [$-0.014$, $-0.009$] & 0.023 \\
 & 8 & 0.175 [0.169, 0.181] & 2.800 [2.695, 2.902] & 0.180 & 0.606 & $-0.0143$ [$-0.018$, $-0.011$] & 0.028 \\
 & 16 & 0.218 [0.210, 0.226] & 3.407 [3.282, 3.529] & 0.192 & 0.695 & $-0.0151$ [$-0.019$, $-0.011$] & 0.031 \\
\midrule
P2 & 2 & 0.085 [0.082, 0.088] & 1.249 [1.206, 1.292] & 0.120 & 0.308 & $-0.0036$ [$-0.005$, $-0.002$] & 0.016 \\
 & 4 & 0.154 [0.148, 0.160] & 2.040 [1.969, 2.119] & 0.174 & 0.499 & $-0.0061$ [$-0.008$, $-0.004$] & 0.026 \\
 & 8 & 0.213 [0.205, 0.221] & 2.713 [2.612, 2.819] & 0.195 & 0.622 & $-0.0071$ [$-0.010$, $-0.004$] & 0.032 \\
 & 16 & 0.265 [0.256, 0.275] & 3.383 [3.251, 3.533] & 0.208 & 0.700 & $-0.0070$ [$-0.011$, $-0.003$] & 0.035 \\
\bottomrule
\end{tabular}
\end{table}

\textbf{Response-level best-of-$k$ (no-gain instance).} Table~\ref{tab:bon-resp} reports BoN-$k$ over the $16$ reference samples of each prompt with a uniform base. BoN-$k$ raises RM1 strongly, but because $\log p$ is constant the edge is the maximum-entropy law, $\Hs=\Hedge$ and $\theta^\star=0$ (saturated branch), matching Theorem~\ref{thm:frontier}(ii). Under shared prices, the per-prompt gain is negative on about $27\%$ of prompts. The held-out RM2 change is not significant for P1 and positive for P2.

\begin{table}[!htbp]
\caption{Response-level BoN-$k$ audit with a uniform base over $16$ reference samples (nats per response). For every row $\Hs=\Hedge$ and $\theta^\star=0$. Gain: share of prompts with $\Delta_x>0$; held-out: RM2 reward of the frontier law minus that of BoN-$k$.}
\label{tab:bon-resp}
\centering
\footnotesize
\setlength{\tabcolsep}{2.6pt}
\begin{tabular}{ll ccccccccc}
\toprule
Pair & $k$ & $\Delta\Rb$ & $\Bb$ & $\Bmin$ & $\Hb(q^{(k)})$ & $\Hs=\Hedge$ & $\Delta$ [95\% CI] & $\mu^\star$ & gain & held-out [95\% CI] \\
\midrule
P1 & 2 & 0.471 & 0.191 & 0.155 & 2.581 & 2.618 & 0.036 [0.033, 0.039] & 0.712 & 74\% & $-0.0014$ [$-0.009$, 0.006] \\
 & 4 & 0.813 & 0.633 & 0.529 & 2.139 & 2.244 & 0.104 [0.095, 0.113] & 1.551 & 71\% & $-0.0101$ [$-0.027$, 0.005] \\
 & 8 & 1.057 & 1.194 & 1.026 & 1.579 & 1.747 & 0.168 [0.151, 0.185] & 2.641 & 72\% & $-0.0127$ [$-0.036$, 0.010] \\
P2 & 2 & 0.462 & 0.191 & 0.156 & 2.581 & 2.617 & 0.036 [0.033, 0.039] & 0.707 & 72\% & $+0.0135$ [0.004, 0.023] \\
 & 4 & 0.811 & 0.633 & 0.525 & 2.139 & 2.248 & 0.109 [0.097, 0.121] & 1.462 & 73\% & $+0.0234$ [0.006, 0.040] \\
 & 8 & 1.067 & 1.194 & 1.006 & 1.579 & 1.767 & 0.188 [0.167, 0.209] & 2.398 & 71\% & $+0.0284$ [0.006, 0.051] \\
\bottomrule
\end{tabular}
\end{table}
\textbf{Detection at best-of-$k$ coordinates.} Table~\ref{tab:bon-detect} gives both detectors at all settings. The control is the genuine sharpened law at BoN-4 and the mixture at BoN-16. The entropy-matched temperature misses the reward target and overspends KL in every setting: $(\Rb,\Bb)=(0.250,0.564)$ against $(0.258,0.332)$ at P1 BoN-4, and $(0.318,1.610)$ against $(0.349,0.965)$ at P1 BoN-16. False-positive rates, including the key-independent nulls, are at most $0.0093$ (A) and $0.0125$ (B).

\begin{table}[!htbp]
\caption{Token-level detection at BoN-$k$ coordinates ($10{,}000$ watermarked and $10{,}000$ null trials, $\alpha=0.01$). Columns: entropy, detector A power at $8$ draws, detector B power at $8$, $16$ and $64$ draws, median stopping time of test A [10\%, 90\%]. Gray: violates the budget.}
\label{tab:bon-detect}
\centering
\footnotesize
\setlength{\tabcolsep}{3.2pt}
\begin{tabular}{ll cccccc}
\toprule
Setting & Policy & $\Hb$ & A @8 & B @8 & B @16 & B @64 & Stop A \\
\midrule
P1, BoN-4 & Frontier & 1.351 & 0.975 & 0.556 & 0.877 & 1.000 & 4 [2, 7] \\
$(0.258, 0.332)$ & BoN-4 & 0.712 & 0.600 & 0.186 & 0.368 & 0.940 & 8 [4, 13] \\
 & Edge & 0.873 & 0.753 & 0.277 & 0.519 & 0.989 & 6 [3, 11] \\
 & Control ($\theta>1$) & 0.346 & 0.170 & 0.064 & 0.109 & 0.390 & 15 [7, 27] \\
 & \textcolor{gray!65!black}{$T_H$} & \textcolor{gray!65!black}{1.351} & \textcolor{gray!65!black}{0.984} & \textcolor{gray!65!black}{0.555} & \textcolor{gray!65!black}{0.883} & \textcolor{gray!65!black}{1.000} & \textcolor{gray!65!black}{4 [2, 6]} \\
\midrule
P1, BoN-16 & Frontier & 1.469 & 0.993 & 0.624 & 0.921 & 1.000 & 4 [2, 6] \\
$(0.349, 0.965)$ & BoN-16 & 0.582 & 0.453 & 0.120 & 0.239 & 0.814 & 9 [4, 15] \\
 & Edge & 0.774 & 0.662 & 0.219 & 0.425 & 0.967 & 7 [3, 12] \\
 & Control (mixture) & 0.998 & 0.906 & 0.320 & 0.613 & 0.999 & 5 [3, 8] \\
 & \textcolor{gray!65!black}{$T_H$} & \textcolor{gray!65!black}{1.469} & \textcolor{gray!65!black}{0.998} & \textcolor{gray!65!black}{0.632} & \textcolor{gray!65!black}{0.943} & \textcolor{gray!65!black}{1.000} & \textcolor{gray!65!black}{4 [3, 5]} \\
\midrule
P2, BoN-4 & Frontier & 1.497 & 0.992 & 0.647 & 0.934 & 1.000 & 4 [2, 6] \\
$(0.299, 0.366)$ & BoN-4 & 0.824 & 0.729 & 0.245 & 0.464 & 0.982 & 6 [3, 11] \\
 & Edge & 0.998 & 0.846 & 0.347 & 0.630 & 0.998 & 5 [3, 9] \\
 & Control ($\theta>1$) & 0.427 & 0.255 & 0.089 & 0.145 & 0.555 & 13 [5, 22] \\
 & \textcolor{gray!65!black}{$T_H$} & \textcolor{gray!65!black}{1.497} & \textcolor{gray!65!black}{0.996} & \textcolor{gray!65!black}{0.657} & \textcolor{gray!65!black}{0.945} & \textcolor{gray!65!black}{1.000} & \textcolor{gray!65!black}{4 [2, 6]} \\
\midrule
P2, BoN-16 & Frontier & 1.562 & 0.999 & 0.691 & 0.957 & 1.000 & 4 [2, 5] \\
$(0.410, 1.070)$ & BoN-16 & 0.654 & 0.553 & 0.158 & 0.301 & 0.899 & 8 [4, 13] \\
 & Edge & 0.863 & 0.745 & 0.269 & 0.504 & 0.989 & 6 [3, 11] \\
 & Control (mixture) & 1.075 & 0.948 & 0.367 & 0.679 & 1.000 & 5 [3, 8] \\
 & \textcolor{gray!65!black}{$T_H$} & \textcolor{gray!65!black}{1.562} & \textcolor{gray!65!black}{1.000} & \textcolor{gray!65!black}{0.699} & \textcolor{gray!65!black}{0.966} & \textcolor{gray!65!black}{1.000} & \textcolor{gray!65!black}{3 [2, 5]} \\
\bottomrule
\end{tabular}
\end{table}
\textbf{End-to-end external-RM decoding (P1 and P2).} Table~\ref{tab:e2e-full} lists every P1 rule and the online and BoN-4 rules for P2 with raw final reward-model scores, per-token realized reward, KL and entropy at visited contexts, fallbacks and runtime. For every online rule the sampled law satisfies its per-step constraints on all steps (tolerance $10^{-9}$). Matched to DPO, the online frontier needs no fallback for P1 and one for P2 (a solver exception). Matched to BoN-4, fallbacks occur on $1.4$--$1.7\%$ of steps, almost all degenerate (the target is already at the maximum reward of $\V_x$); there are $15$ solver exceptions and one tolerance violation over about $34{,}000$ steps, and each fallback samples the target law itself. Compared with BoN-4, the online frontier also loses held-out RM2 ($-0.444$ $[-0.676,-0.218]$ for P1, $-0.577$ $[-0.885,-0.287]$ for P2). For P2, the online frontier matched to DPO loses RM2 as well ($-0.254$ $[-0.499,-0.019]$) and beats temperature scaling by $+1.125$ $[0.841,1.395]$ (RM1) and $+0.678$ $[0.473,0.888]$ (RM2). Figure~\ref{fig:trajectories} shows why the per-step external-RM guarantee does not compose across incomplete prefixes: along the decoded sequence, the external-RM online frontier keeps a higher entropy than DPO and visits prefixes where partial-sentence RM1 scores grow more slowly—a failure mode resolved when replacing external partial-prefix RM calls with implicit Bellman advantages $\log\pialn-\log\piref$ (\emph{Bellman-Frontier}) or sequence-level preference training (\emph{Frontier-DPO}).

\phantomsection\label{app:decode-p2}
Table~\ref{tab:decode-p2} complements Table~\ref{tab:e2e-full} with the external-RM1 one-shot rules on P2. One-shot frontier decoding raises TPR at $16$ tokens from $0.537$ to $0.953$, while lowering reward relative to the post-trained policy (RM1 $-1.458$ $[-1.776,-1.152]$, RM2 $-0.714$ $[-0.977,-0.462]$). At equal detectability it beats temperature scaling on RM2 by $0.218$ $[0.006,0.447]$ with roughly half its KL. Human-text FPR is $0.003$, $0.010$ and $0.010$ at $16$, $32$ and $64$ tokens.

\begin{table}[!htbp]
\caption{End-to-end external-RM1 decoding, all P1 rules and the P2 online and BoN-4 rules (100 held-out prompts, at most 64 tokens, secrets 1--3; texts end before 64 tokens in $1\%$ (DPO) to $31\%$ (BoN-4) of cases, and final scores are on the truncated text). TPR at $1\%$ FPR (mean $\pm$ std over secrets); final RM1 and RM2 scores in raw units; per-token realized reward (RM1, z), KL and entropy at visited contexts; online fallbacks (degenerate) over steps; wall time per token.}
\label{tab:e2e-full}
\centering
\scriptsize
\setlength{\tabcolsep}{1.9pt}
\begin{tabular}{ll ccccccccc}
\toprule
Pair & Rule & TPR@16 & TPR@32 & TPR@64 & RM1 & RM2 & $R$/tok. & KL/tok. & $H$/tok. & fallbacks / steps, ms/tok. \\
\midrule
P1 & DPO & 0.500$\pm$.026 & 0.800$\pm$.046 & 0.983$\pm$.006 & $-2.586$ & 0.287 & 0.662 & 0.121 & 0.934 & --, 82 \\
 & Edge (reference) & 0.587$\pm$.055 & 0.870$\pm$.040 & 0.990$\pm$.010 & $-2.644$ & 1.052 & 0.494 & 0.000 & 1.006 & --, 83 \\
 & $T_H$ & 0.873$\pm$.015 & 0.987$\pm$.012 & 0.997$\pm$.006 & $-3.634$ & $-0.191$ & 0.335 & 0.243 & 1.513 & --, 83 \\
 & One-shot frontier & 0.893$\pm$.006 & 0.987$\pm$.006 & 0.993$\pm$.006 & $-3.501$ & 0.163 & 0.244 & 0.135 & 1.583 & --, 84 \\
 & Online frontier & 0.847$\pm$.045 & 0.970$\pm$.017 & 0.997$\pm$.006 & $-3.043$ & 0.338 & 0.447 & 0.145 & 1.389 & 0 (0) / 18{,}732, 99 \\
 & Online, $+0.1$ sd & 0.843$\pm$.035 & 0.970$\pm$.017 & 0.997$\pm$.006 & $-2.852$ & 0.413 & 0.475 & 0.143 & 1.384 & 0 (0) / 18{,}557, 109 \\
 & BoN-4 & 0.447$\pm$.015 & 0.727$\pm$.032 & 0.893$\pm$.031 & $-1.134$ & 1.705 & 0.909 & 0.361 & 0.791 & --, 85 \\
 & Online frontier@BoN-4 & 0.717$\pm$.035 & 0.913$\pm$.006 & 0.977$\pm$.015 & $-1.449$ & 1.262 & 0.776 & 0.375 & 1.158 & 239 (234) / 17{,}474, 99 \\
 & Online edge@BoN-4 & 0.493$\pm$.032 & 0.800$\pm$.000 & 0.937$\pm$.021 & $-1.191$ & 1.661 & 0.893 & 0.283 & 0.891 & 288 (288) / 17{,}545, 89 \\
\midrule
P2 & Instruct & 0.537$\pm$.023 & 0.877$\pm$.040 & 0.980$\pm$.010 & $-3.604$ & $-0.382$ & 0.754 & 0.136 & 1.018 & --, 71 \\
 & Online frontier & 0.883$\pm$.042 & 0.973$\pm$.021 & 0.997$\pm$.006 & $-4.091$ & $-0.636$ & 0.579 & 0.120 & 1.447 & 1 (0) / 18{,}629, 92 \\
 & BoN-4 & 0.400$\pm$.044 & 0.717$\pm$.031 & 0.907$\pm$.049 & $-2.416$ & 0.493 & 1.198 & 0.361 & 0.814 & --, 78 \\
 & Online frontier@BoN-4 & 0.693$\pm$.021 & 0.890$\pm$.010 & 0.947$\pm$.025 & $-2.685$ & $-0.084$ & 1.066 & 0.370 & 1.158 & 258 (247) / 16{,}599, 93 \\
 & Online edge@BoN-4 & 0.487$\pm$.035 & 0.733$\pm$.040 & 0.863$\pm$.015 & $-2.392$ & 0.461 & 1.183 & 0.282 & 0.903 & 287 (287) / 16{,}700, 84 \\
\bottomrule
\end{tabular}
\end{table}

\begin{table}[!htbp]
\caption{One-shot end-to-end external-RM1 decoding with a Gumbel-max watermark, P2. TPR at $1\%$ FPR (mean $\pm$ std over 3 secrets); final reward-model scores (raw units); per-token KL to the reference and entropy at visited contexts.}
\label{tab:decode-p2}
\centering
\small
\setlength{\tabcolsep}{4pt}
\begin{tabular}{lccccccc}
\toprule
Decoding rule & TPR@16 & TPR@32 & TPR@64 & RM1 & RM2 & KL/tok. & $H$/tok. \\
\midrule
Post-trained (Instruct) & 0.537$\pm$.023 & 0.877$\pm$.040 & 0.980$\pm$.010 & $-3.60$ & $-0.38$ & 0.136 & 1.018 \\
Frontier $p^\theta e^{\mu r}$ & 0.953$\pm$.015 & 0.993$\pm$.006 & 0.997$\pm$.006 & $-5.06$ & $-1.10$ & 0.162 & 1.767 \\
Edge $p\,e^{\lambda r}$ ($\lambda=0$) & 0.643$\pm$.059 & 0.903$\pm$.055 & 0.980$\pm$.010 & $-3.70$ & 0.00 & 0.000 & 1.086 \\
Temperature $T_H$ & 0.953$\pm$.015 & 1.000$\pm$.000 & 1.000$\pm$.000 & $-5.22$ & $-1.31$ & 0.289 & 1.765 \\
\bottomrule
\end{tabular}
\end{table}

\begin{figure}[!htbp]
\centering
\includegraphics[width=0.95\textwidth]{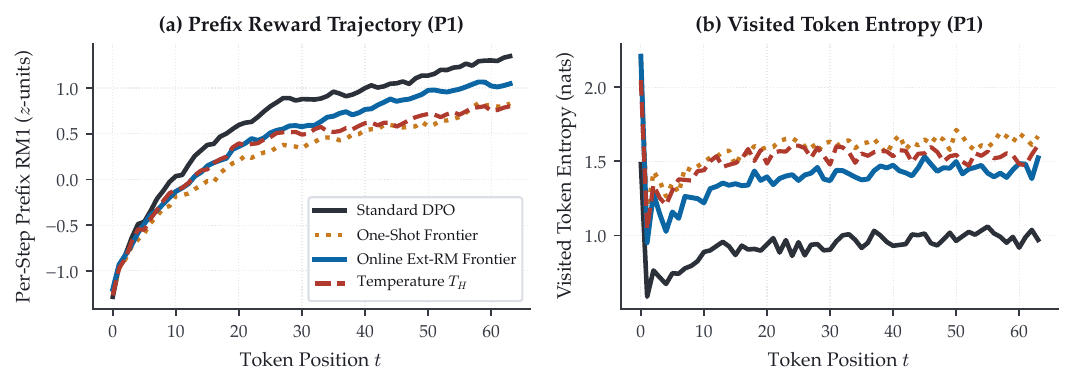}
\caption{\textbf{Per-position external-RM prefix drift and entropy trajectories (P1, \texttt{OLMo-2-1B}).} \emph{Left:} Mean per-token partial-prefix RM1 reward across generation steps $t=1,\dots,64$. \emph{Right:} Mean conditional entropy at visited prefixes across DPO, one-shot external-RM frontier, online external-RM frontier, and entropy-matched temperature $T_H$.}
\label{fig:trajectories}
\end{figure}

\textbf{Summary of External-RM Prefix-Decoding Limitations.} First, myopic external-RM online decoding incurs a sequence-level RM1 shortfall relative to the replaced policy ($-0.457$ and $-0.487$ against DPO; $-0.315$ and $-0.269$ against BoN-4 on P1 and P2), and raising the per-step reward target closes only part of this gap. Second, under position-keyed Gumbel-max on $1\text{B}$ models, detection gains concentrate at short horizons ($16$--$32$ tokens) while entropy-matched temperature scaling matches frontier power only by violating the reward and KL constraints. Third, response-level BoN-$k$ gaps over uniform candidate sets are modest ($71\%$--$74\%$ of prompts gaining individually). Fourth, external-RM online decoding lowers held-out RM2 against BoN-4 ($-0.444$ and $-0.577$), whereas the ARGS-style online edge matches BoN-4 in reward with weak detectability.

\section{Additional Related Work}
\label{app:additional-related}

Section~\ref{sec:related} introduced the distortion-free entropy ceiling and unified standard alignment and decoding rules within the two-scalar quotient $q_{\theta,\mu}(y\mid x)\propto p_x(y)^\theta e^{\mu r(x,y)}$ (Table~\ref{tab:quotient}). Here we provide an extended comparison across five adjacent research areas—generalized preference optimization, low-entropy and forensic watermark couplings, inference-time logit arithmetic and serving systems, weight-distilled or semantic watermarks, and agentic trajectory and cross-modal provenance—summarized in Table~\ref{tab:related-axes}.

\subsection{Generalized Preference Optimization, \texorpdfstring{$f$}{f}-Divergences, and RLVR Entropy Collapse}
\label{app:rel-alignment}

Standard RLHF~\citep{stiennon2020learning,ouyang2022training,bai2022training} and Direct Preference Optimization (DPO)~\citep{rafailov2023direct} regularize a policy $\pi$ toward $\piref$ via reverse KL divergence $\KL{\pi}{\piref}$, which empirically contracts generation diversity and output entropy across dialogue and reasoning tasks~\citep{kirk2024understanding,cui2025entropy,verma2026watermarking}. Recent preference-optimization extensions modify either the preference loss or the divergence generator: Identity Preference Optimization ($\Psi$PO / IPO)~\citep{azar2024general} replaces the unbounded Bradley--Terry logit transformation with a quadratic margin objective to prevent deterministic overfitting when preferences are near-deterministic, while $f$-DPO~\citep{wang2024beyond} generalizes reverse KL to arbitrary convex $f$-divergences $D_f(\pi\|\piref)=\E_{\piref}[f(\pi/\piref)]$ (such as forward KL, Jensen--Shannon, and $\alpha$-divergences). In parallel, online reinforcement learning with verifiable rewards (RLVR), typified by Group Relative Policy Optimization (GRPO)~\citep{shao2024deepseekmath}, eliminates the learned critic and applies a token-level reverse-KL $k_3$ penalty against $\piref$, where rapid collapse of policy entropy has been identified as a primary bottleneck to sustained reasoning exploration~\citep{cui2025entropy}.

\textbf{Algebraic distinction on reward-indifferent contours.} Although $f$-DPO and IPO alter how strongly probabilities concentrate across \emph{different} reward levels, regularizing against the untempered reference $\piref$ via any strictly convex $C^1$ generator $f$ solves $\max_{\pi_x\in\simplex(\V_x)}\E_{\pi_x}[r(x,\cdot)]-\beta D_f(\pi_x\|\piref(\cdot\mid x))$, whose interior KKT condition is
\begin{equation*}
f'\!\left(\frac{\pi_x^\star(y)}{\piref(y\mid x)}\right)=\frac{r(x,y)-\nu_x}{\beta}.
\end{equation*}
Because $f'$ is strictly increasing and invertible, any pair of reward-indifferent continuations $y_1,y_2\in\V_x$ satisfying $r(x,y_1)=r(x,y_2)$ obeys
\begin{equation*}
\frac{\pi_x^\star(y_1)}{\pi_x^\star(y_2)}=\frac{\piref(y_1\mid x)}{\piref(y_2\mid x)}.
\end{equation*}
Consequently, \emph{every} $f$-divergence penalty anchored at untempered $\piref$ ($\theta=1$) preserves pretraining frequency skew verbatim across indifferent phrasing choices. By contrast, \emph{Frontier-DPO} (Theorem~\ref{thm:lift}) and our unbiased RLVR $k_3$ penalty (Proposition~\ref{prop:rlvr}) replace $\piref$ by the locally normalized tempered Markov prior $\pitilde$ ($\theta\in(0,1)$), contracting indifferent odds ratios to $(\piref(y_1\mid x)/\piref(y_2\mid x))^\theta$ while retaining reverse-KL partition cancellation and full exponential suppression of low-reward tokens.

\textbf{Post-hoc entropy gating and detection reweighting vs.\ outer-policy frontier recovery.} Treating a sharpened post-trained or code-generation checkpoint $q_R$ as frozen, several recent watermarking methods adapt either logit perturbation or test-statistic weights to local token entropy. On the generation side, \texttt{SWEET}~\citep{lee2024sweet} disables green-list logit shifts on low-entropy code tokens to avoid syntax errors, adaptive text watermarking~\citep{liu2024adaptive} scales green-list bias continuously with conditional entropy, \citet{le2026semantic} exploit semantic differentiation across constrained low-entropy candidates, and \texttt{R-CoT}~\citep{zhang2026rcot} embeds signal into redundant intermediate chain-of-thought reasoning traces. On the detection side, entropy-weighted detection (\texttt{EWD}~\citep{lu2024ewd}) and entropy-calibrated testing (\texttt{textGrain}~\citep{li2026textgrain}) upweight high-entropy tokens so deterministic tokens do not dilute $z$-scores. While valuable for variance reduction on a fixed generator $q_R$, gating and detector reweighting remain bounded by $q_R$'s surviving entropy $\Hb(q_R)$: once multi-stage alignment compresses indifferent phrasing tokens toward pretraining modes (Theorem~\ref{thm:margin}(i)), skipping low-entropy tokens leaves too few active positions on $16$--$32$ token replies. \emph{Frontier-DPO} and \emph{Bellman-Frontier} operate upstream of all these detectors—automatically keeping unique digits and syntax ($j=1$) near zero entropy like \texttt{SWEET}, while actively restoring $+0.14$--$+0.54$\,nats/tok of phrasing entropy ($m_\tau\ge 2$) that downstream detectors (\texttt{SynthID-Text}, \texttt{Gumbel-max}, \texttt{EWD}, \texttt{textGrain}) can immediately harvest.

\subsection{Distortion-Free Couplings, Low-Entropy Samplers, and Asymmetric Provenance}
\label{app:rel-couplings}

Distortionary green-list schemes~\citep{kirchenbauer2023watermark,zhao2024provable} shift generation logits prior to sampling, creating detectable signal even at low entropy by sacrificing exact marginal fidelity ($\KL{\bar Q}{q}>0$; Table~\ref{tab:fdpo}). Distortion-free watermarks enforce $\E_\Xi[\kappa(\cdot\mid x,\Xi)]=q_x$ (or debias distortionary samplers toward $q_x$ via maximal coupling~\citep{xie2025maximal}) using Gumbel-max exponential racing~\citep{aaronson2022watermark}, Levenshtein-aligned inverse-transform sampling~\citep{kuditipudi2024robust}, computationally undetectable bit-decomposed sampling~\citep{christ2024undetectable}, unbiased vocabulary reweighting and permutation couplings (\texttt{DiPmark})~\citep{hu2024unbiased,wu2024dipmark}, $M$-layer iterated tournament sampling (\texttt{SynthID-Text})~\citep{dathathri2024scalable}, copula mixing with memoryless races (\texttt{TextSeal2})~\citep{sander2026textseal2}, or pairwise two-token couplings (\texttt{TTMark})~\citep{chen2026ttmark}. Subsequent statistical decision-theoretic analyses establish pivotal hypothesis-testing efficiency and minimax optimal detection rules~\citep{huang2023optimal,fernandez2023three,li2025statistical,bahri2026improving,li2026forensics}, finite-sample goodness-of-fit test power across sparse and dense watermark regimes~\citep{he2025gof}, Huber-contamination robustness under human token substitution, insertion, and deletion edits~\citep{li2025robustedits}, anytime-valid sequential $e$-process monitoring over streaming text~\citep{su2026eprocess}, conformal adaptive false-positive control across heterogeneous user cohorts~\citep{xie2025classroom}, fundamental limits under fixed versus optimizable common randomness~\citep{he2025theoretically,tsur2025heavywater,he2026fundamental}, optimal collision-aware testing under repeated $n$-gram context hashing~\citep{wu2024collision,cai2025collision} (motivating our unique-$4$-gram deduplication $|\mathcal{U}_n|$ in Section~\ref{sec:exp}), and privacy-preserving provenance guarantees~\citep{han2026reconciling}. Beyond zero-bit full-document detection, statistical inference and cryptographic constructions extend to minimax watermark-proportion estimation in hybrid AI-human documents~\citep{li2025proportions}, optimal change-point span localization in mixed-source texts~\citep{blanchet2026localization}, pseudorandom error-correcting codes (PRCs)~\citep{christ2024prc,golowich2024edit}, optimal-transport multi-byte couplings (\texttt{ArcMark})~\citep{gilani2026arcmark}, long-message multi-bit codes (\texttt{MC$^2$Mark})~\citep{cui2026mc2mark}, and public-key signatures~\citep{fairoze2023publicly}.

\textbf{Complementary roles in the gap decomposition and multi-bit/hybrid forensic ladder.} Theorem~\ref{thm:frontier}(iv) unifies all inner-coupling and pivotal-testing advances through the additive identity $\Hs(R,B)-W(\kappa)=\Gpol(q)+\Gcpl(\kappa)$. Inner-coupling and debiasing methods~\citep{xie2025maximal,dathathri2024scalable,he2025theoretically,tsur2025heavywater,sander2026textseal2,he2026fundamental} minimize $\Gcpl(\kappa)=\Hb(q)-W(\kappa)\ge 0$ for a fixed model policy $q$, while pivotal, goodness-of-fit, and $e$-process detectors~\citep{li2025statistical,he2025gof,cai2025collision,su2026eprocess} extract statistical power from the resulting score stream without requiring unknown prompt logits. Our $14{,}000$-context audit across $1\text{B}$--$32.8\text{B}$ models (Table~\ref{tab:full-7model-profiler}) shows that while shallow tournaments ($M\le 4$) are indeed coupling-limited, $30$-layer \texttt{SynthID-Text} and \texttt{Gumbel-max} already capture $87.8\%$--$100\%$ of $\Hb(q)$—leaving $70.6\%$--$81.7\%$ of total shortfall in $\Gpol(q)$. Furthermore, moving up the generative \emph{forensic ladder}~\citep{li2026forensics}—from binary synthetic detection to edit-contaminated detection~\citep{li2025robustedits}, hybrid AI-human proportion estimation~\citep{li2025proportions}, mixed-source span localization~\citep{blanchet2026localization}, multi-bit payload extraction~\citep{christ2024prc,golowich2024edit,gilani2026arcmark,cui2026mc2mark}, and public-key verification~\citep{fairoze2023publicly}—incurs sample-length, estimation-variance, and localization-delay bounds scaling inversely with per-step keyed evidence $W(\kappa)\le\Hb(q)$. Consequently, outer-policy entropy recovery via \emph{Frontier-DPO} or \emph{Bellman-Frontier} acts as a universal upstream signal amplifier that tightens detection, hybrid-proportion, and span-localization guarantees across all downstream statistical frameworks alike.

\begin{table}[!htbp]
\caption{Orthogonal design axes across post-training alignment, entropy gating, inner and multi-bit couplings, weight-level distillation, semantic and agentic-trajectory watermarks, and our outer-policy frontier framework.}
\label{tab:related-axes}
\centering
\scriptsize
\setlength{\tabcolsep}{2.0pt}
\renewcommand{\arraystretch}{1.12}
\begin{tabular}{>{\raggedright\arraybackslash}p{2.85cm} c c c c >{\raggedright\arraybackslash}p{3.65cm}}
\toprule
Method Family & Exact Marginal & Dynamic Key $\mathsf{sk}$ & Serving Speed & Short-Text ($16$--$32$) & Primary Mechanism / Bottleneck \\
\midrule
Green-List~\citep{kirchenbauer2023watermark,zhao2024provable} & No ($\delta>0$) & Yes & $\approx 99\%$ & Collapses on $7\text{B}$--$32\text{B}$ & Shifts logits; degrades \texttt{GSM8K} by $-3$ to $-12$\,pts \\
Entropy Gate / Weight~\citep{lee2024sweet,lu2024ewd,li2026textgrain} & Partial / Yes & Yes & $\approx 99\%$ & Starved when $\Hb\to 0.40$ & Skips or downweights low-$H$ tokens; bounded by $\Hb(q_R)$ \\
Std.\ DPO / $f$-DPO~\citep{rafailov2023direct,wang2024beyond} & Yes & Yes & $100\%$ & Blind ($\Hb\to 0.40$) & Retains $\piref^1$ skew on indifferent tokens ($\theta=1$) \\
Inner \& Multi-Bit~\citep{dathathri2024scalable,tsur2025heavywater,gilani2026arcmark,sander2026textseal2} & Yes & Yes & $99\%$ & Capped by $\Hb(q)$ & Reduces $\Gcpl\to 0$; payload rate capped by $\Hb(q)$ \\
Weight Distill / Basins~\citep{gu2024learnability,sander2026textseal,chang2026basins} & Approx.\ ($\neq q$) & No (fixed in $W$) & $100\%$ & Medium & Hard-codes 1 key in weights; retraining to rotate $\mathsf{sk}$ \\
Semantic / Chunk~\citep{hou2024semstamp,giboulot2024watermax,huo2026pmark} & Approx.\ / Yes & Yes & $7\%$--$35\%$ & Multi-sentence only & Chunk/sentence sampling; sensitive to \texttt{CSI}~\citep{gao2026breaking} \\
Agentic Trajectory~\citep{gao2026trace,zeng2026trajmark,xu2026dualchannel} & Action-level & Yes & $\approx 98\%$--$100\%$ & Multi-step traces & Dual-channel / segment trajectory marks; bounded by action $H$ \\
Proxy-Tuning / ARGS~\citep{liu2024tuning,khanov2024args} & Yes & Yes & $8\%$--$50\%$ & Lower ($\theta=1,\mu>\lambda$) & Dual/RM forward passes; sharpens mode along $\theta=1$ \\
\rowcolor{blue!6}
\textbf{Bellman-Frontier (Ours)} & \textbf{Yes} & \textbf{Yes} & $\mathbf{36\%\text{--}55\%}$ & \textbf{High ($0<\theta^\star<1$)} & \textbf{Zero-RM GPU dual ($3.6\,\mu$s/ctx); frozen weights} \\
\rowcolor{blue!6}
\textbf{Frontier-DPO (Ours)} & \textbf{Yes} & \textbf{Yes} & $\mathbf{98.7\%\text{--}99.0\%}$ & \textbf{High ($2\times$--$3\times$ TPR)} & \textbf{Single merged checkpoint; key-agnostic $\Hs$ lift} \\
\bottomrule
\end{tabular}
\end{table}

\subsection{Inference-Time Logit Arithmetic and Production Serving Systems}
\label{app:rel-serving}

Test-time alignment methods steer frozen models via external reward search (\texttt{ARGS}~\citep{khanov2024args}), best-of-$n$ rejection (\texttt{BoN}~\citep{beirami2024bon}), or contrastive logit arithmetic (\texttt{Proxy-Tuning}~\citep{liu2024tuning}, which shifts a large base model by $\ell_{\mathrm{large}}+\alpha(\ell_{\mathrm{small,align}}-\ell_{\mathrm{small,base}})$). Algebraically, linear logit extrapolation $\ell_{\mathrm{ref}}+\alpha(\ell_{\mathrm{align}}-\ell_{\mathrm{ref}})$ corresponds to $\theta=1$ and $\mu=\alpha\lambda_R$ in Table~\ref{tab:quotient}: for $\alpha\ge 1$ it moves further out along the sharpened $\theta=1$ ray, \emph{decreasing} token entropy rather than expanding it, whereas $0<\alpha<1$ interpolates back toward the unaligned prior and sacrifices expected reward. \emph{Bellman-Frontier} instead feeds the implicit advantage $\widehat A_t=\ell_{\mathrm{align},t}-\ell_{\mathrm{ref},t}$ into our compiled $2\times 2$ GPU dual solver (Algorithm~\ref{alg:gpu-dual-full}), holding expected implicit advantage at or above $\pialn$ while solving for $0<\theta^\star<1$. When weight updates or QLoRA adapters~\citep{hu2022lora} are permitted, \emph{Frontier-DPO} compiles the tempered frontier law into a single standard checkpoint compatible out of the box with IO-aware attention (\texttt{FlashAttention}~\citep{dao2022flashattention}), paged KV-cache management (\texttt{PagedAttention}~\citep{kwon2023efficient}), open-source watermarking toolkits (\texttt{MarkLLM}~\citep{pan2024markllm}), and speculative decoding~\citep{leviathan2023fast}. In particular, recent analyses of watermarked speculative sampling~\citep{hu2024inevitable,he2026speculative,liu2026speculative} show an inherent tension between draft acceptance efficiency and keyed coupling strength when draft and target distributions diverge; because \emph{Frontier-DPO} embeds its entropy gain directly into the target checkpoint's native conditionals without runtime dual overhead, it pairs seamlessly with speculative verification protocols (formalized further in Open Problem~\ref{prob:speculative}).

\subsection{Weight-Distilled Watermarks, Stealing/Spoofing, and Semantic Defenses}
\label{app:rel-distill-semantic}

\textbf{Weight-level distillation protection and key-stealing resilience.} \citet{gu2024learnability} distill a decoding-time watermark directly into student model weights so that plain ancestral sampling emits watermarked text, while \citet{sander2024watermarking}, \texttt{TextSeal}~\citep{sander2026textseal}, and \texttt{Watermark Basins}~\citep{chang2026basins} demonstrate that localized watermarks can track synthetic-data ``radioactivity'' and enable black-box detection of unauthorized student models distilled from watermarked teachers. However, baking a watermark directly into model parameters hard-codes a \emph{single} static key into all weights: if an adversary extracts or spoofs the watermark via black-box query frequency estimation (\emph{watermark stealing}~\citep{jovanovic2024stealing}) or adaptive-prompting key recovery against fixed-key distortion-free samplers~\citep{reynolds2025breaking}, rotating the compromised key or issuing per-tenant keys requires re-distilling and re-deploying separate multi-gigabyte checkpoints. \emph{Frontier-DPO} resolves this tension structurally: weights store \emph{key-agnostic entropy capacity} along the $(R,B)$-optimal frontier, while cryptographic keys $\mathsf{sk}$ remain isolated at the zero-overhead sampling epilogue (\texttt{SplitMix64}), enabling instant per-session or per-customer key rotation on a single shared checkpoint.

\textbf{Paraphrase attacks and chunk- or semantic-level watermarks.} Generative paraphrasers such as \texttt{DIPPER}~\citep{krishna2023paraphrasing} rewrite local token $n$-grams, motivating learned semantic-invariant logit projections (\texttt{SIR}~\citep{liu2024sir}), sentence-level semantic LSH rejection (\texttt{SemStamp}~\citep{hou2024semstamp}), chunk-level multi-candidate scoring (\texttt{WaterMax}~\citep{giboulot2024watermax}), and channel-constrained distortion-free semantic median partitioning (\texttt{PMark}~\citep{huo2026pmark}), alongside theoretical impossibility bounds under arbitrary meaning-preserving edits~\citep{zhang2024watermarks}. Even semantic-binding schemes face adaptive LLM-assisted evasion: \citet{gao2026breaking} demonstrate that LLM-guided coherence-preserving semantic injection (\texttt{CSI}) shifts global embeddings enough to bypass content-coupled watermarks while preserving contextual coherence. Furthermore, chunk- and sentence-level samplers~\citep{hou2024semstamp,giboulot2024watermax,huo2026pmark} incur multi-candidate generation overhead and still require the underlying post-trained LLM to propose diverse surface or clause realizations—a capability crippled when $\theta=1$ alignment collapses trajectory entropy. Token-level \emph{Frontier-DPO} sustains $98.7\%$--$99.0\%$ native throughput on $7.6\text{B}$--$32.8\text{B}$ models, substantially boosts survival under $10\%$--$30\%$ token-edit attacks (Figure~\ref{fig:app-solver-edits}, right), and serves as an upstream diversity engine for both token- and semantic-level couplings.

\subsection[Agentic Trajectory and Cross-Modal Provenance]{Agentic Trajectory Watermarking and Cross-Modal Generative Provenance}
\label{app:rel-agentic-multimodal}

\textbf{Behavioral and dual-channel watermarking for LLM-agent trajectories.} As post-trained language models transition from single-turn chatbots to autonomous coding and workflow agents, provenance verification must operate over multi-step action-observation logs subject to truncation, step deletion, and unauthorized reselling. Recent agentic watermarking frameworks embed keyed signals directly into high-level decision trajectories: \texttt{TRACE}~\citep{gao2026trace} couples a local content-keyed action-selection channel with a global skeleton-keyed tally channel so attribution survives step pruning and reseller log rewriting; \texttt{TrajMark}~\citep{zeng2026trajmark} separates robust ownership attribution from segment-level tamper localization across coding-agent file-read and tool trajectories; and \citet{xu2026dualchannel} develop dual-channel watermarking architectures for auditable agentic Health, Safety, and Environment (HSE) software-engineering workflows. Algebraically, every distortion-free action-level trajectory watermark is governed by the same Fano action-multiplicity boundary established in Theorem~\ref{thm:margin}(ii): mandatory tool schemas or unique target files ($j=1$) offer near-zero decision entropy, whereas interchangeable tool-invocation orders, equivalent exploration actions, and natural-language reasoning rationales ($m_\tau\ge 2$) carry the usable trajectory entropy that \emph{Frontier-DPO} and \emph{Bellman-Frontier} preserve during post-training.

\textbf{LLM-driven code rendering and cross-modal watermark robustness.} A parallel line of work studies provenance across visual, diffusion, and audio-visual generators, as well as hybrid pipelines mediated by language models. Notably, \citet{gao2026rethinking} compare provenance detection and watermarking across direct pixel-space visual synthesis versus \emph{LLM-driven code rendering} (where an aligned LLM generates executable SVG, TikZ, HTML/CSS, or Manim code that renders visual artifacts). In code-rendered visual pipelines, watermark capacity resides entirely in the host LLM's token distribution—where our selective phrasing-over-digit separation (keeping rigid syntax delimiters sharp while diversifying equivalent styling, naming, and structural choices) directly governs embeddable provenance signal. More broadly, recent offensive and defensive studies in diffusion and multimodal watermarking reinforce the need for compartmentalized, trajectory-aware signal allocation: stochastic trajectory-deflection attacks (\texttt{SHIFT}~\citep{bao2026shift} and \texttt{DRIFT}~\citep{bao2026drift}) and semantic injection (\texttt{CSI}~\citep{gao2026breaking}) strip single-channel diffusion watermarks by deflecting reverse-sampling paths, motivating compartmentalized semantic-latent injection (\texttt{SLICE}~\citep{gao2026slice}), visual-semantic forgery-resistant binding (\texttt{IRIS}~\citep{feng2026iris}), layered audio-visual anti-tampering localization (\texttt{LAVA}~\citep{zeng2026lava}), and spectral watermarking for synthetic tabular generation~\citep{zhao2025tabular}. Extending our contextual entropy frontier to such multi-tier forensic~\citep{li2026forensics,blanchet2026localization}, paraphrase-resilient, and discrete multimodal or structured token streams directly motivates Open Problems~\ref{prob:paraphrase}--\ref{prob:multimodal} in Appendix~\ref{app:future-work}.

\section{Future Work and Open Problems}
\label{app:future-work}

Our theoretical characterization and $0.5\text{B}$--$32.8\text{B}$ evaluations resolve the single-draw and factorized autoregressive entropy frontier under expected reward and KL budgets, exposing sharp open problems across speculative serving kernels, online reasoning RL, adversarial paraphrase channels, finite-sample large deviations, and multi-tenant attribution. We formalize six open problems below.

\subsection{Joint Keyed Speculative Decoding and Fused Epilogue Kernels}
\label{app:open-speculative}

Production inference engines increasingly combine paged KV-caching~\citep{kwon2023efficient} with speculative decoding~\citep{leviathan2023fast}: a small draft model $p_{\mathrm{draft}}$ proposes a block of $\gamma$ tokens $\tilde y_{1:\gamma}$, and the target model verifies all $\gamma$ positions in one parallel forward pass, accepting $\tilde y_t$ with probability $\min\{1,\,\qs_t(\tilde y_t)/p_{\mathrm{draft},t}(\tilde y_t)\}$ and resampling the first rejected position from the normalized residual $(\qs_t - p_{\mathrm{draft},t})_+$. Naively applying $4$-gram \texttt{SynthID-Text} or \texttt{Gumbel-max} only during draft proposal—or independently during residual resampling—corrupts the exact keyed transition law $\kappa(\cdot\mid x,\Xi_t)$, because the rejection coin depends on the ratio $\qs_t/p_{\mathrm{draft},t}$ and leaks key correlation whenever $p_{\mathrm{draft},t}\neq \qs_t$.

\begin{openproblem}[Marginal-Exact Keyed Speculative Coupling]
\label{prob:speculative}
Let $p_{1:\gamma}$ denote causal draft conditionals and $\qs_{1:\gamma}$ target frontier conditionals (from a merged \emph{Frontier-DPO} checkpoint), and let $\Xi_t=\mathrm{PRF}(\mathsf{sk},y_{t-3:t-1})$ denote prompt-free $3$-gram pseudorandom seeds. Construct a single-pass block-verification coupling $\Pi(\tau, Y_{1:\tau}\mid p_{1:\gamma},\qs_{1:\gamma},\Xi_{1:\gamma})$ over stopping length $\tau\in\{1,\dots,\gamma+1\}$ and accepted tokens $Y_{1:\tau}$ that simultaneously satisfies:
\begin{enumerate}[label=(\roman*), leftmargin=1.8em, itemsep=1pt, topsep=2pt]
\item \emph{Exact target distortion-freeness:} $\E_{\Xi_{1:\gamma}}\!\big[\Pi(Y_{1:t}=y_{1:t},\,\tau\ge t)\big]=\prod_{j=1}^{t}\qs_j(y_j\mid y_{<j})\,\mathbb{P}(\tau\ge t\mid y_{<t})$;
\item \emph{Maximal acceptance efficiency:} $\mathbb{P}(\tau > t\mid Y_{<t}=y_{<t}) = 1 - d_{\mathrm{TV}}\big(p_t(\cdot\mid y_{<t}),\,\qs_t(\cdot\mid y_{<t})\big)$; and
\item \emph{Zero evidence loss:} per-accepted-token watermark evidence $\frac{1}{\E[\tau]}\KL{P_{1,\Pi}}{P_{0,\qs}}$ matches direct single-step \texttt{Gumbel-max} ($\Hb(\qs)$) or $M$-layer \texttt{SynthID-Text} ($W(\kappa_{\mathrm{SynthID},M})$) under the same black-box prompt-free detector (Algorithm~\ref{alg:bellman-synthid-full}, Part~B).
\end{enumerate}
\end{openproblem}

\textbf{Systems direction.} Recent theoretical analyses prove and optimize fundamental Pareto trade-offs between watermark strength and draft-token acceptance rates in single- and multi-draft speculative sampling~\citep{hu2024inevitable,he2026speculative,liu2026speculative}. When draft and target models share a vocabulary and top-$K$ mask, sharing $3$-gram Gumbel variables $G_t(v)=-\log(-\log U_{t,v})$ between draft and target yields a deterministic argmax tree, though its acceptance rate $\mathbb{P}(\arg\max_v\{\log p_t(v)+G_t(v)\}=\arg\max_v\{\log\qs_t(v)+G_t(v)\})$ lies strictly below the unkeyed maximal coupling $1-d_{\mathrm{TV}}(p_t,\qs_t)$. Characterizing this acceptance-vs.-evidence Pareto surface on tempered \emph{Frontier-DPO} targets and fusing top-$K$ projection, $30$-layer tournament reweighting, and speculative verification into one Triton epilogue kernel would push serving overhead below $0.5\%$ in speculative clusters.

\subsection{Trajectory-Level Bellman Potentials and Exploration-Preserving Online RLVR}
\label{app:open-rlvr}

Theorem~\ref{thm:lift} and Algorithm~\ref{alg:fdpo-full} construct $\pitilde(y\mid x)=\prod_{t=1}^{|y|}\piref(y_t\mid h_t)^\theta / z_{\theta,t}(h_t)$ via local normalization $z_{\theta,t}(h_t)=\sum_{v}\piref(v\mid h_t)^\theta$, eliminating sequence-partition explosions and verbosity drift (Table~\ref{tab:fdpo}) while introducing an additive potential $\Delta V_\theta(x,y)=\beta\sum_{t=1}^{|y|}\log z_{\theta,t}(h_t)\le 0$. Proposition~\ref{prop:rlvr} further lifts $\pitilde$ to an unbiased nonnegative $k_3$ penalty $\psi(\tilde\rho_t)=\tilde\rho_t-1-\log\tilde\rho_t\ge 0$ for online RLVR / GRPO~\citep{shao2024deepseekmath}.

\begin{openproblem}[Causal Entropy Frontier and \texttt{pass@k} Preservation in Online RLVR]
\label{prob:rlvr-exploration}
Consider an episodic autoregressive MDP with terminal verifiable reward $r(x,y_{1:T})\in\{0,1\}$ (e.g., competition mathematics or unit-tested code synthesis) and causal soft Bellman recursion
\begin{equation}
V_{\theta,\beta}^\star(h_t)=\beta(1-\theta)\log\sum_{v\in\V}\piref(v\mid h_t)^{\frac{\theta}{1-\theta}}\exp\!\left(\frac{V_{\theta,\beta}^\star(h_t\circ v)}{\beta(1-\theta)}\right),\qquad V_{\theta,\beta}^\star(h_T)=r(x,y_{1:T}).
\label{eq:open-bellman}
\end{equation}
\begin{enumerate}[label=(\roman*), leftmargin=1.8em, itemsep=1pt, topsep=2pt]
\item Quantify the total-variation and causal-entropy gap between the myopically normalized \emph{Frontier-DPO} stationary policy $\pi_{\mathrm{tok}}^\star(y\mid x)\propto\pitilde(y\mid x)\exp(r(x,y)/\beta)$ and the exact trajectory-level causal frontier policy induced by~\eqref{eq:open-bellman} across variable-length reasoning trees.
\item Under $K_{\mathrm{step}}$ iterations of online GRPO regularized by $\beta_k\sum_{t=1}^{T}\psi(\tilde\rho_t)$ (Proposition~\ref{prop:rlvr}), characterize annealing schedules $(\theta_k,\beta_k)\in(0,1]\times\R_{>0}$ that prevent premature exploration collapse—maintaining both $\mathrm{pass@}1(\pi_{\phi_k})\ge \mathrm{pass@}1(\pi_{\mathrm{GRPO},\theta=1})$ and a non-vanishing phrasing-entropy floor $\Hb_{\mathrm{phr}}(\pi_{\phi_k})\ge H_{\min}>0$ sufficient for $32$--$64$ token provenance verification and high $\mathrm{pass@}k$ ($k\ge 16$).
\end{enumerate}
\end{openproblem}

\subsection{Minimax Paraphrase-Channel Capacity Over Feasible Post-Trained Policies}
\label{app:open-paraphrase}

Theorem~\ref{thm:frontier}(iv) proves that in the uncorrupted observation channel, maximum distortion-free evidence over $\mathcal{F}(R,B):=\{q\in\simplex:\Rb(q)\ge R,\,\Bb(q)\le B\}$ equals $\Hs(R,B)$. Under random or human token-level edits $\eta\in[0,0.30]$~\citep{li2025robustedits}, expanding $\Hb(q)$ toward $\Hs(R,B)$ preserves a dense set of uncorrupted $4$-grams (Figure~\ref{fig:app-solver-edits}, right). Under full neural paraphrasing~\citep{krishna2023paraphrasing}, however, surface $4$-grams are rewritten globally while semantic meaning is preserved~\citep{zhang2024watermarks,hou2024semstamp}.

\begin{openproblem}[Semantic-Quotient Minimax Watermark Capacity]
\label{prob:paraphrase}
Let $\mathfrak{A}(\delta_{\mathrm{sem}})$ denote the class of adversarial rewrite channels $\mathcal{A}(z\mid x,y)$ that operate without knowledge of $\Xi$ and degrade expected reward by at most $\delta_{\mathrm{sem}}\ge 0$: $\E_{(X,Y)\sim d\otimes q,\,Z\sim\mathcal{A}(\cdot\mid X,Y)}[r(X,Y)-r(X,Z)]\le\delta_{\mathrm{sem}}$. Define the minimax post-attack distortion-free capacity
\begin{equation}
C_{\mathrm{rob}}(R,B,\delta_{\mathrm{sem}}):=\sup_{q\in\mathcal{F}(R,B)}\;\sup_{\kappa:\,\E_\Xi[\kappa]=q}\;\inf_{\mathcal{A}\in\mathfrak{A}(\delta_{\mathrm{sem}})}\KL{\mathcal{A}\circ P_{1,q,\kappa}}{\mathcal{A}\circ P_{0,q}},
\label{eq:open-minimax}
\end{equation}
where $(\mathcal{A}\circ P_1)(x,\xi,z)=d(x)\nu(\xi)\sum_y\kappa(y\mid x,\xi)\mathcal{A}(z\mid x,y)$.
\begin{enumerate}[label=(\roman*), leftmargin=1.8em, itemsep=1pt, topsep=2pt]
\item When $\mathcal{A}$ permutes responses freely within semantic equivalence classes $[y]_\sim\subset\V_x$ of diameter $\le\delta_{\mathrm{sem}}$, prove or disprove that $C_{\mathrm{rob}}(R,B,\delta_{\mathrm{sem}})$ equals the \emph{quotient-entropy frontier} $\sup_{q\in\mathcal{F}(R,B)}\sum_x d(x)H\big(q_x([\cdot]_\sim)\big)$, and derive the corresponding two-level Gibbs maximizer over macro-classes $[y]_\sim$ and micro-tokens $y\in[y]_\sim$.
\item Construct a single-pass autoregressive coupling $\kappa$ (zero sentence-level rejection resampling) that keys macro-semantic transitions via hidden-state locality-sensitive hashes while maintaining strict single-token marginal invariance $\E_\Xi[\kappa_t(\cdot\mid h_t,\Xi)]=q_t^\star(\cdot\mid h_t)$.
\end{enumerate}
\end{openproblem}

\subsection{Non-Asymptotic Chernoff and R\'enyi Frontiers for Ultra-Short Texts}
\label{app:open-chernoff}

Per-token KL evidence $W(\kappa)=\KL{P_1}{P_0}\le\Hb(q)$ governs asymptotic error exponents and sequential $e$-process stopping times (Proposition~\ref{prop:samplesize}; cf.~\citet{su2026eprocess}). At fixed ultra-short horizons ($n\in\{8,12,16\}$ tokens), however, policies with equal Shannon entropy $\Hb(q)$ can differ in fixed-$n$ goodness-of-fit and likelihood-ratio power~\citep{he2025gof} via their \emph{varentropy} $\Var_{q_x}(-\log q_x(Y))$ (Appendix~\ref{app:detect-full}): Neyman--Pearson Type-II error $\beta_n(\alpha)$ at level $\alpha$ is governed by $\Lambda_{q,\kappa}(s):=\log\E_{P_0}[(dP_1/dP_0)^s]=-(1-s)D_s(P_1\|P_0)$ for R\'enyi order $s\in(0,1)$.

\begin{openproblem}[Fixed-Horizon R\'enyi / Chernoff Frontier]
\label{prob:renyi}
Fix a short token horizon $n\in\mathbb{N}$, false-positive threshold $\alpha\in(0,\frac{1}{2})$, continuous-key Gumbel-max or $M$-layer tournament kernel $\kappa_q$, and operational budgets $(R,B)$.
\begin{enumerate}[label=(\roman*), leftmargin=1.8em, itemsep=1pt, topsep=2pt]
\item Characterize the feasible policy $q_{n,\alpha}^\star\in\mathcal{F}(R,B)$ minimizing exact $n$-draw Type-II error $\beta_n(\alpha;q,\kappa_q)$ (or maximizing the saddlepoint Chernoff exponent $\sup_{s\in(0,1)}\{(1-s)D_s(P_{1,q}\|P_{0,q})-\frac{1}{n}\log\frac{1}{\alpha}\}$). Does the R\'enyi-optimal policy collapse to a low-dimensional generalized $q$-exponential / Tsallis-tempered family parameterized by $(\theta_s,\mu_s,s)$ across heterogeneous contexts $x\in\X$?
\item Establish explicit non-asymptotic upper bounds on the finite-$n$ power suboptimality $\beta_n(\alpha;\qs_{\theta^\star,\mu^\star},\kappa)-\inf_{q\in\mathcal{F}(R,B)}\beta_n(\alpha;q,\kappa)$ of the Shannon frontier law $\qs_{\theta^\star,\mu^\star}$ in terms of context varentropy $\sum_x d(x)\Var_{\qs_x}(-\log\qs_x(Y))$.
\end{enumerate}
\end{openproblem}

\subsection{Multi-Tenant Key Attribution and Synthetic-Data Radioactivity Bounds}
\label{app:open-multitenant}

Because \emph{Frontier-DPO} separates weight-level entropy capacity from inference-time key injection, one merged $32.8\text{B}$ checkpoint can issue an independent secret key $\mathsf{sk}_m\in\mathbb{Z}_{2^{64}}$ to each of $M_{\mathrm{ten}}$ API tenants (or embed public-key blocks~\citep{fairoze2023publicly}), while strengthening radioactivity detection on unauthorized distilled students~\citep{sander2024watermarking}.

\begin{openproblem}[Multi-Tenant Identification Scaling and Distillation Radioactivity]
\label{prob:multitenant}
Suppose a single \emph{Frontier-DPO} policy $\qs\in\mathcal{F}(R,B)$ serves $M_{\mathrm{ten}}$ tenants via independent keys $\mathsf{sk}_1,\dots,\mathsf{sk}_{M_{\mathrm{ten}}}$ under $4$-gram deduplicated \texttt{SynthID-Text}.
\begin{enumerate}[label=(\roman*), leftmargin=1.8em, itemsep=1pt, topsep=2pt]
\item Derive tight upper and lower bounds on the minimum text length $n_{\mathrm{id}}(M_{\mathrm{ten}},\alpha,\delta)$ required to simultaneously reject the unwatermarked human null at family-wise error $\le\alpha$ and identify the true originating tenant $\hat m\in\{1,\dots,M_{\mathrm{ten}}\}$ with error $\le\delta$ (as well as localize tenant transitions in mixed-source documents~\citep{li2025proportions,blanchet2026localization}), accounting for the $\log M_{\mathrm{ten}}$ union/Fano overhead and empirical $4$-gram pseudorandom collision rate $1-|\mathcal{U}_n|/n$~\citep{wu2024collision,cai2025collision}.
\item Let a student model $\pi_\psi$ be trained by cross-entropy minimization on a mixed corpus $(1-\epsilon)\mathcal{D}_{\mathrm{human}}\cup\epsilon\,\mathcal{D}_{\qs,\kappa}$ ($\epsilon\in(0,1]$). Quantify how the signal-to-noise ratio of white-box and black-box radioactivity tests~\citep{sander2024watermarking} on $\pi_\psi$ scales with the teacher's recovered frontier entropy $\Hs(R,B)-\Hb(q_R)$.
\end{enumerate}
\end{openproblem}

\subsection{Risk-Sensitive Tempering and Multimodal Token Streams}
\label{app:open-multimodal}

Finally, Theorem~\ref{thm:frontier} proves that constant scalars $(\theta^\star,\mu^\star)$ are globally optimal when reward and KL constraints hold in \emph{expectation} over $d(x)$, and Figure~\ref{fig:robustness}(b) shows that constant $\theta=0.55$ keeps arithmetic tokens sharp ($H_{\mathrm{dig}}\le 0.084$\,nats) via Theorem~\ref{thm:margin}(ii). Still, safety-critical deployments (clinical support, formal verification syntax, or interleaved code) may impose tail-risk floors on worst-case prompts, while autoregressive audio, image, and video models align discrete VQ/RVQ vocabularies with strong spatial-temporal correlations.

\begin{openproblem}[Risk-Sensitive $\theta_\omega(h_t)$ and Multimodal Frontiers]
\label{prob:multimodal}\leavevmode
\begin{enumerate}[label=(\roman*), leftmargin=1.8em, itemsep=1pt, topsep=2pt]
\item Replace $\Rb(q)\ge R$ in~\eqref{eq:frontier} by a conditional value-at-risk floor $\mathrm{CVaR}_{\beta_{\mathrm{tail}}}(\E_{q_X}[r(X,\cdot)]) \ge R_{\mathrm{tail}}$ at tail level $\beta_{\mathrm{tail}}\in(0,1)$. Derive the context-weighted tempered Gibbs law $q^\star(y\mid x)\propto p_x(y)^{\theta^\star(x)}e^{\mu^\star(x)r(x,y)}$ and design a zero-RM amortized head $\theta_\omega(h_t)\in(0,1)$ trained jointly inside \emph{Frontier-DPO}.
\item Extend the Policy vs.\ Coupling Gap Profiler (Algorithm~\ref{alg:gpu-dual-full}) and $4$-gram deduplicated verification (Algorithm~\ref{alg:bellman-synthid-full}) to multi-stream discrete RVQ audio and autoregressive visual tokenizers, characterizing distortion-free capacity under lossy acoustic re-encoding and image cropping/recompression channels.
\end{enumerate}
\end{openproblem}

\addtocontents{toc}{\protect\end{appendixtocblock}}

\end{document}